\documentclass[11pt,reqno,oneside]{amsart}
\ifdefined\pdfinfoomitdate\pdfinfoomitdate=1\fi
\ifdefined\pdftrailerid\pdftrailerid{}\fi
\usepackage[T1]{fontenc}
\usepackage{amssymb,mathpazo,courier,microtype}
\usepackage[a4paper,textwidth=152mm,textheight=246mm,centering,headheight=15pt,headsep=16pt]{geometry}
\usepackage{booktabs,array,tabularx,longtable,tikz}
\usepackage{hyperref}
\definecolor{link}{rgb}{0.04,0.26,0.32}
\hypersetup{colorlinks=true,citecolor=link,linkcolor=link,urlcolor=link,
  pdftitle={Tensor restriction and next-token response in Power Law Graph Attention},
  pdfauthor={Burc Gokden},
  pdfsubject={A comparison of PLDR-LLM with Euclidean and arithmetic tensor geometry},
  pdfdisplaydoctitle=true,bookmarksnumbered=true,bookmarksdepth=3}
\ifdefined\pdfglyphtounicode
  \pdfglyphtounicode{parenleftbig}{0028}
  \pdfglyphtounicode{parenrightbig}{0029}
  \pdfglyphtounicode{parenleftBig}{0028}
  \pdfglyphtounicode{parenrightBig}{0029}
  \pdfglyphtounicode{parenleftbigg}{0028}
  \pdfglyphtounicode{parenrightbigg}{0029}
  \pdfglyphtounicode{bracketleftbig}{005B}
  \pdfglyphtounicode{bracketrightbig}{005D}
  \pdfglyphtounicode{circlemultiplytext}{2297}
  \pdfglyphtounicode{circlemultiplydisplay}{2297}
  \pdfglyphtounicode{ceilingleftbig}{2308}
  \pdfglyphtounicode{ceilingrightbig}{2309}
  \pdfglyphtounicode{ceilingleftBig}{2308}
  \pdfglyphtounicode{ceilingrightBig}{2309}
  \pdfglyphtounicode{ceilingleftbigg}{2308}
  \pdfglyphtounicode{ceilingrightbigg}{2309}
  \pdfglyphtounicode{ceilingleftBigg}{2308}
  \pdfglyphtounicode{ceilingrightBigg}{2309}
  \pdfglyphtounicode{radicalbig}{221A}
  \pdfglyphtounicode{radicalBig}{221A}
  \pdfglyphtounicode{radicalbigg}{221A}
  \pdfglyphtounicode{radicalBigg}{221A}
  \pdfglyphtounicode{braceleftbig}{007B}
  \pdfglyphtounicode{braceleftBig}{007B}
  \pdfglyphtounicode{braceleftbigg}{007B}
  \pdfglyphtounicode{braceleftBigg}{007B}
  \pdfglyphtounicode{bracerightbig}{007D}
  \pdfglyphtounicode{bracerightBig}{007D}
  \pdfglyphtounicode{bracerightbigg}{007D}
  \pdfglyphtounicode{bracerightBigg}{007D}
  \pdfglyphtounicode{floorleftbig}{230A}
  \pdfglyphtounicode{floorleftBig}{230A}
  \pdfglyphtounicode{floorleftbigg}{230A}
  \pdfglyphtounicode{floorleftBigg}{230A}
  \pdfglyphtounicode{floorrightbig}{230B}
  \pdfglyphtounicode{floorrightBig}{230B}
  \pdfglyphtounicode{floorrightbigg}{230B}
  \pdfglyphtounicode{floorrightBigg}{230B}
  \pdfglyphtounicode{hatwide}{0302}
  \pdfglyphtounicode{integraltext}{222B}
  \pdfglyphtounicode{integraldisplay}{222B}
  \pdfglyphtounicode{summationtext}{2211}
  \pdfglyphtounicode{summationdisplay}{2211}
\fi
\newtheorem{theorem}{Theorem}[section]
\newtheorem{lemma}[theorem]{Lemma}
\newtheorem{proposition}[theorem]{Proposition}
\newtheorem{corollary}[theorem]{Corollary}
\theoremstyle{definition}
\newtheorem{example}[theorem]{Example}
\theoremstyle{remark}

\numberwithin{equation}{section}

\numberwithin{table}{section}
\makeatletter
\newenvironment{localtable}{\begin{minipage}{\linewidth}\centering
  \def\@captype{table}\def\@captionfont{\normalfont\small}\setlength{\captionindent}{0pt}\setlength{\abovecaptionskip}{0pt}\setlength{\belowcaptionskip}{4pt}\let\localmakecaption\@makecaption
  \def\@makecaption{\@tempcnta=64\relax\localmakecaption}}{\par\end{minipage}}
\makeatother
\newcommand{\R}{\mathbb R}
\newcommand{\Z}{\mathbb Z}
\newcommand{\E}{\mathbb E}
\newcommand{\one}{\mathbf 1}
\newcommand{\T}{^{\mathsf T}}
\newcommand{\AL}{A_{\mathrm{LM}}}
\newcommand{\GL}{G_{\mathrm{LM}}}
\newcommand{\D}{\mathcal D}

\newcommand{\PS}{\mathcal P}
\newcommand{\B}{\mathcal B}
\newcommand{\Sy}{\mathcal S}
\newcommand{\EE}{\mathcal E}
\newcommand{\TT}{\mathcal T}
\newcommand{\nrm}[1]{\lVert #1\rVert}
\newcommand{\nf}[1]{\nrm{#1}_{\mathrm F}}
\newcommand{\op}[1]{\nrm{#1}_{\mathrm{op}}}
\newcommand{\lb}{\log_2}
\newcommand{\ip}[2]{\langle #1,#2\rangle}
\DeclareMathOperator{\tr}{tr}
\DeclareMathOperator{\rank}{rank}
\DeclareMathOperator{\diag}{diag}
\DeclareMathOperator{\LN}{LN}
\DeclareMathOperator{\softmax}{softmax}
\DeclareMathOperator{\sigmoid}{sigmoid}
\DeclareMathOperator{\diam}{diam}
\newcolumntype{Y}{>{\raggedright\arraybackslash}X}
\newcolumntype{L}[1]{>{\raggedright\arraybackslash}p{#1}}
\makeatletter
\renewcommand{\@setauthors}{\begingroup
  \centering
  \addvspace{9pt}{\small\bfseries\authors\par}\footnotesize
  \def\address##1##2{##2\par}\def\email##1##2{\href{mailto:##2}{\texttt{##2}}\par}\addresses
  \endgroup
  \global\let\addresses\@empty}
\makeatother

\newcommand{\cJ}{\mathcal J}
\newcommand{\cV}{\mathcal V}
\newcommand{\cU}{\mathcal U}
\newcommand{\cH}{\mathcal H}
\newcommand{\cK}{\mathcal K}
\newcommand{\cB}{\mathcal B}
\newcommand{\cL}{\mathcal L}
\newcommand{\cD}{\mathcal D}
\newcommand{\cS}{\mathcal S}
\newcommand{\RR}{\mathbb R}
\newcommand{\ZZ}{\mathbb Z}
\newcommand{\FF}{\mathbb F}
\newcommand{\PP}{\mathbb P}
\newcommand{\dd}{\mathrm d}
\newcommand{\eps}{\varepsilon}
\DeclareMathOperator{\sym}{sym}
\DeclareMathOperator{\Var}{Var}
\DeclareMathOperator{\im}{im}
\newcommand{\thh}[1]{\textbf{#1}}
\title[Tensor restriction and next-token response in PLGA]{Tensor restriction and
next-token response\\ in Power Law Graph Attention}
\author{Burc Gokden}
\address{Fromthesky Research Labs LLC, Oregon, USA}
\email{burc@fromtheskyresearchlabs.com}
\date{16 December 2026}
\keywords{Power Law Graph Attention, PLDR-LLM, tensor restriction,
next-token response, Gram matrix, arithmetic tensor geometry, mean width}

\begin{document}
\begin{abstract}
How large an extra index suffices to recover a full matrix product
from the symmetric polarization of a Gram map? For \(s\ge2\)
contracted rows, \(d\ge3\)
features and \(N\ge1\), the minimum is \(\lceil(d^2/r)^N\rceil\)
for the regrouped tensor power under local linear maps.
The two input slots and the output are the three sites. Only
the first input and the output share the extra index. The slice dimension \(r=d(d+1)/2\) drops by one
under row centering. Real maps and integer maps on the rational
coefficient tensor both attain the output rank bound at every power.

This contraction connects the feature geometry of Power Law Graph
Attention with fixed-site conversions in OpenAI's Euclidean and
arithmetic tensor geometries. We also bound the cost of masked
scores. In a final layer we vary earlier queries while fixing the
last query, keys and values. On a specified subspace the first
variation of next-token log odds vanishes. The mixed second variation
is a linear image of the centered polarization. A rank test determines
whether it retains every slice. In the specified untied and tied
decoders, full rank generically requires and admits
\(\lfloor d/2\rfloor+1\) prefixes, with an unpaired rotary coordinate
fixed when \(d\) is odd.

In five PLDR-LLMs we fitted one Gram direction per head on
64 validation prefixes of 128 tokens. Recomputing the centered-logit
derivative along that direction on 64 test prefixes of the same length
retained a median \(87.21\%\) of squared derivative energy across 70 heads.
Freezing the full map at its validation mean gave a median gain of
\(-0.64\%\) over predicting zero. On the eighth sampled target per test
article, a cheaper construction fitted on test outperformed the
transferred direction for one head. Reusing the validation mean
operator and mean tangent while recomputing attention and the suffix
derivative gave \(86.37\%\) median gain at 128 tokens. Extending the
prefixes at the same targets to 512 tokens with rotary positions
restarting at zero gave negative median gain without rescaling the
128-token tangent. Halving the predictions \emph{post hoc} gave
positive gain on every head. These local measurements can accompany
very small absolute sensitivities and do not estimate generation
accuracy. We propose a separate test of mean width as a predictor
of local score error.
\end{abstract}
\maketitle

\section{Introduction}\label{sec:intro}

Can the queries of earlier tokens change the prediction at the last
position if we hold every key, value and the final query fixed? In
ordinary scaled dot-product attention the answer in the final layer
is no. In Power Law Graph Attention (PLGA) the queries also enter
a common operator through their feature Gram \(D=Q\T Q\)
\cite{G21,G24}, \cite[Vol.~I, Eq.~(2.3)]{G26d}. This path allows us
to test which geometric information a PLDR-LLM transmits to
next-token log odds.

A PLGA head uses parameters learned during training to map the
query Gram of the current prefix to a score operator
\cite{G26b,G26c}, \cite[Vol.~I, Eqs.~(2.3)--(2.8)]{G26d}.
The product \(Q\T Q\) describes a configuration of
feature points and contracts a shared token index. We use OpenAI's Euclidean
and arithmetic tensor geometries \cite{EG,AT} to compare the information
in this calculation with the cost of converting its coefficients at
fixed sites. At those sites a shared index has a calibrated
price. A change of prefix can move the learned rows themselves.
Arithmetic conversion further specifies coefficient grids and
divisibility of errors. We ask which distinctions affect the
available slices and which affect the prediction made with them.
Table~\ref{tab:literature} separates the inputs to this comparison
from the deductions made here.

\smallskip\noindent\emph{From the Gram to prediction.}
Theorem~\ref{thm:response} identifies the part of the query Gram
visible in next-token log odds. Corollary~\ref{cor:wire} gives the
smallest shared index that recovers the full product from the
polarized Gram. Theorem~\ref{thm:integral} attains this size with
integer maps on rational coefficients. Section~\ref{sec:pilot-transfer}
asks what transfers when the prefix changes and the output must
be predicted.

The head dimension \(d\) counts query features per attention head.
Each of the five PLDR-LLMs studied in Section~\ref{sec:pilot}
has 14 heads with \(d=64\), giving model width \(D_{\rm m}=896\).
We use this head dimension to illustrate results for general \(d\).

For \(s\ge2\) rows and \(d\ge3\) features, put
\(C=I_d-\one\one\T/d\). Polarizing the Gram gives
\[
 S_{P_0}(X,Y)=\tfrac12(X\T Y+Y\T X)P_0,\quad
 X,Y\in\R^{s\times d},\quad P_0\in\{I_d,C\}.
\]
Write \(\Sy_{P_0}\) for its coefficient tensor. How much extra
information must input one share with the output to recover
\((X,Y)\mapsto X\T Y\) by real local linear maps? For the regrouped
\(N\)-fold tensor powers, \(N\ge1\), the least index size is
\[
 m_N^*=\left\lceil d^{2N}/r^N\right\rceil,\qquad
 r=\begin{cases}d(d+1)/2&P_0=I_d,\\ d(d+1)/2-1&P_0=C.\end{cases}
\]
The source with \(m\) labels has output flattening rank \(mr^N\).
The target has rank \(d^{2N}\). At the first admissible integer,
left multipliers span all target slices with a common second
input map (Corollary~\ref{cor:wire}). Theorem~\ref{thm:integral}
proves this with integer site matrices on the rational tensors,
hence also over the reals. The independent real proof in
Appendix~\ref{sec:corner-proof} needs less slack and only four
direct rank computations.
At \(d=64\), a joint recovery for \(N=10\) copies needs 877
labels for the ordinary polarization or 882 for the centered one.
Repeating a two-label recovery gives \(2^{10}=1{,}024\) label tuples.
The extra index alone costs \(\ell_{13}\lb m_N^*\), where
\(\ell_{13}\) separates input one and the output. Subtracting
this cost from the price of the \(N\)-fold product gives a lower
bound on the price of the \(N\)-fold polarization. On a unit
equilateral triangle the bound per copy tends to
\(\lb(sd^2)-\lb(d^2/r)=\lb(sr)\). Theorem~\ref{thm:polar}
strictly improves this lower bound. We determine the minimum
auxiliary dimension exactly for every \(d\ge3\). The exact price
of the polarized Gram tensor itself remains open in general,
including at \(d=64\).

\subsection{A response that recovers the coefficient problem}
Perturb earlier rotated queries in the orthogonal complement of their column space, using
common coordinates \(Z\) across a panel of prefixes. The Gram then
changes by \(Z\T Z\). Half the mixed derivative of centered
final logits in directions \(X,Y\) factors as
\[
  (X,Y)\longmapsto \Pi(X\T Y)\longmapsto\cJ\Pi(X\T Y).
\]
Here \(\Pi\) projects onto symmetric matrices orthogonal to the
all-ones matrix, and \(\cJ\) collects decoder differentials.
Theorem~\ref{thm:response} gives a necessary and sufficient rank test
for reversing this last map. It requires
\(\rank\cJ=r_C=d(d+1)/2-1\). Each call contributes at
most \(d\) independent directions. At \(d=64\), recovering all
\(2{,}079\) directions therefore requires at least
\(\lceil 2079/64\rceil=33\) calls. The fixed panels in
Theorem~\ref{thm:witness} attain this minimum on an open dense set
of parameters in each decoder family. With \(\nu=2\) probe rows
the untied calls use 67 positions and the tied stream uses 99.
Under the rotation assumptions of Theorem~\ref{thm:reuse}, both
families attain 33 calls with one head, 64 symbols and model
width \(D_{\rm m}=64\). These are the minimum vocabulary size
and model width at this call count for \(d=64\).

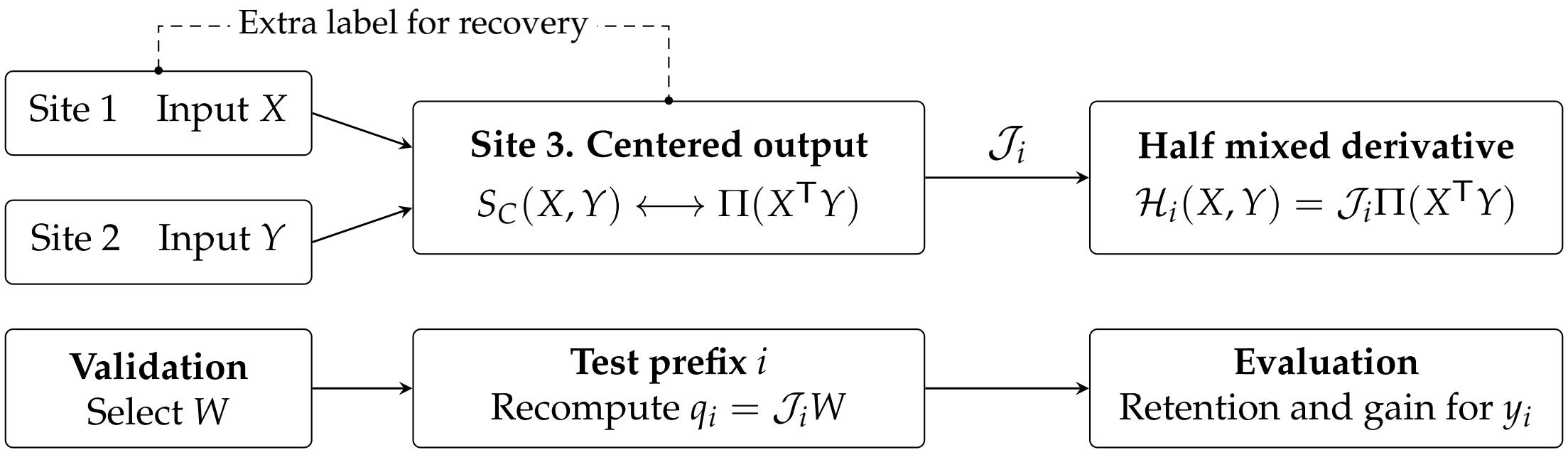
\begin{figure}[htbp]
\centering
\begin{tikzpicture}[x=1cm,y=1cm,>=stealth,
  box/.style={draw=black,rounded corners=2pt,inner sep=3pt,align=center,
              minimum height=1.10cm,font=\small},
  arr/.style={->,line width=.55pt}]
\node[box,minimum width=2.85cm,minimum height=.78cm] (x) at (1.5,1.73)
  {Site 1\quad Input \(X\)};
\node[box,minimum width=2.85cm,minimum height=.78cm] (y) at (1.5,.53)
  {Site 2\quad Input \(Y\)};
\node[box,minimum width=4.76cm,minimum height=1.42cm] (out) at (6.25,1.13)
  {\textbf{Site 3. Centered output}\\[3pt]
   \(S_C(X,Y)\longleftrightarrow\Pi(X\T Y)\)};
\draw[arr] (x.east) -- ([yshift=8pt]out.west);
\draw[arr] (y.east) -- ([yshift=-8pt]out.west);
\draw[densely dashed,thin] (x.north) -- (1.5,2.54) -- (6.25,2.54) -- (out.north);
\fill (x.north) circle(1.1pt);\fill (out.north) circle(1.1pt);
\node[fill=white,inner sep=2pt,font=\footnotesize] at (3.875,2.54)
  {Extra label for recovery};
\node[box,minimum width=4.40cm,minimum height=1.42cm] (read) at (12.37,1.13)
  {\textbf{Half mixed derivative}\\[3pt]\(\cH_i(X,Y)=\cJ_i\Pi(X\T Y)\)};
\draw[arr] (out.east) -- node[above] {\(\cJ_i\)} (read.west);
\node[box,minimum width=2.85cm] (fit) at (1.5,-.83)
  {\textbf{Validation}\\Select \(W\)};
\node[box,minimum width=4.76cm] (test) at (6.25,-.83)
  {\textbf{Test prefix \(i\)}\\Recompute \(q_i=\cJ_i W\)};
\node[box,minimum width=4.40cm] (score) at (12.37,-.83)
  {\textbf{Evaluation}\\Retention and gain for \(y_i\)};
\draw[arr] (fit.east) -- (test.west);
\draw[arr] (test.east) -- (score.west);
\end{tikzpicture}
\caption{Tensor recovery and the measurement of a decoder response.
The two forms at site 3 are equivalent output coordinates.
Only the first input and the output share the extra label for recovery.
The decoder receives no such label. On each test prefix we compare
a prediction \(y_i\) with the native directional output \(q_i\).}\label{fig:response-path}
\end{figure}

For one head let \(\cJ_i\) denote the block for call \(i\),
\(W\) a unit direction chosen on validation, \(q_i=\cJ_i W\)
and \(E_h=\sum_i\|\cJ_i\|_{\rm F}^2>0\). Use the same scaling
of vocabulary coordinates throughout.
Figure~\ref{fig:response-path} separates the shared index in the
coefficient problem from the inputs to the decoder experiment.
Table~\ref{tab:response-questions} distinguishes four questions
about the response.
\par\medskip
{\small\renewcommand{\arraystretch}{1.14}
\noindent\begin{localtable}
\caption{Four questions about the decoder response.}\label{tab:response-questions}
\begin{tabularx}{\linewidth}{@{}L{.213\linewidth}Y L{.29\linewidth}@{}}
\toprule
Question&Fixed quantities and new computations&Criterion\\
\midrule
Can we recover every slice?&
Fix the model, panel and intervention. Stack the native differentials on the symmetric quotient.&
\(\rank\cJ=r_C\).\\[3pt]
What does \(W\) retain?&
Freeze \(W\). Recompute the native operator, attention and suffix derivative for \(q_i\).&
\(R=\sum_i\|q_i\|^2/E_h\).\\[3pt]
Can we predict \(q_i\)?&
Freeze a rule for \(y_i\). A constant needs no new derivative.
The prefix rule reruns attention at mean operators and passes a mean tangent through the current suffix.&
Gain over zero is \(R-\sum_i\|q_i-y_i\|^2/E_h\).\\[3pt]
Can we replace operators?&
Keep earlier layers native. Substitute one mean or all 14, then rerun attention, residual blocks, readout and softmax.&
Centered-logit RMS change and total variation of probabilities.\\
\bottomrule
\end{tabularx}
\end{localtable}\par}\medskip
With two probe rows, a rank-two \(W\) and nonzero output, the
coefficient \(I_2\otimes W\) has rank four and costs \(\lb 4=2\)
bits at unit input separation. This price gives no bound on the
time needed to compute \(q_i\). Energy here means squared norm.

Theorem~\ref{thm:bottleneck} quantifies the loss under linear output compression.
When the rank test in Theorem~\ref{thm:response} holds, a real
left inverse recovers the centered polarization. This inverse need
not preserve the coefficient lattice of Theorem~\ref{thm:integral}.
For a single input direction in trained heads,
Section~\ref{sec:pilot-transfer} compares the native output,
a fixed linear map and a predictor
that reuses two matrices while recomputing prefix-dependent factors.
A diagonal probe tests what changes when \(X=Y\). Section~\ref{sec:prediction}
proposes a separate test of whether the geometry of the learned
rows predicts score error across checkpoints.

\begin{table}[htbp]\centering\small
\caption{Sources and deductions for the PLGA comparison.}
\label{tab:literature}
\setlength{\tabcolsep}{4.5pt}\renewcommand{\arraystretch}{1.12}
\begin{tabularx}{\linewidth}{@{}L{.178\linewidth}YY@{}}
\toprule
\textbf{Object} & \textbf{Established result} & \textbf{Connection derived here}\\
\midrule
Feature columns
& Query Gram \cite[\S3.2.1]{G21}, anchored reconstruction
\cite[Eq.~(10)]{D15}, binary wire calibration \cite[Thm.~1.1]{EG}.
& Anchored prices recover \(D\). Unanchored distances give \(CDC\),
while row centering gives \(DC\).\\\addlinespace[4pt]
Residual input
& Normalization \cite[\S2.1]{G24}, \cite[Vol.~I, Def.~2.2]{G26d}, radial
geometry \cite{R24} and centered inverse \cite[Lemma~C.1]{KM26}.
& Gram symmetry gives the equivalence in Theorem~\ref{thm:fiber}.
Corollary~\ref{cor:short} characterizes uniqueness at fixed length.\\\addlinespace[4pt]
Decoder response
& Query-dependent operator \cite[Vol.~I, Eqs.~(2.3)--(2.8)]{G26d} and softmax derivative.
& An intervention identifies the centered polarization up to a decoder
map. A rank test decides reversibility (Theorem~\ref{thm:response}).\\\addlinespace[4pt]
Learned rows
& Pair energy, final gains and Lipschitz propagation
\cite[Vol.~I, Lemma~7.1, Thm.~7.2, Prop.~25.5]{G26d}.
Common bit price \cite[Thms.~1.1 and 5.3]{EG} and Gaussian maximum
\cite[Eq.~(1.3)]{He26}.
& A shared bit detects collapse at fixed \(d\). Theorem~\ref{thm:transfer}
keeps both normalization factors. Equation~\eqref{eq:widthtransfer}
compares mean widths directly.\\\addlinespace[4pt]
Context families
& Local linear restrictions \cite{St88}, row energy
and the last affine step \cite[Vol.~I, Eq.~(7.6), Thm.~7.2]{G26d}.
& Theorem~\ref{thm:common} identifies the surviving matrix rank and
the cost of one common row. Corollary~\ref{cor:selector} bounds
the error of a single index, also under prompt weights.\\\addlinespace[4pt]
Gram coefficients
& Quadratic map \cite[Vol.~I, Eq.~(2.3)]{G26d}, wire prices \cite[Thm.~1.1]{EG},
two-error and correlation bounds \cite[Thms.~2.1 and 8.3]{AT} and tensor blow-ups
\cite[Def.~1.5]{DM16}.
& Tight support \cite{CVZ} improves every price bound from spanning.
A single edge attains the output cut for all powers
(Corollary~\ref{cor:wire}).\\\addlinespace[4pt]
Fixed scores
& Schmidt projection \cite{BBPS96}, fixed-length coding
\cite{H06}, tree costs \cite{YSM17} and shared-label
correlation \cite[Thm.~8.3]{AT}. Hypercontractivity
\cite[Thm.~1]{N14} and tensorization \cite[Thm.~3, Ex.~4]{BG16}.
& Theorems~\ref{thm:maskprice} and~\ref{thm:maskrate} give
exact line prices and a mutual information bound for masks.
The prefix bound~\eqref{eq:causal-prefix} gives the ribbon point
\((2/3,2/3)\) and the causal minimum on the unit triangle
(Proposition~\ref{prop:causal}).\\\addlinespace[4pt]
Attention
& Score shifts, cache risk and readout at collapse
\cite[Vol.~I, Prop.~4.2(iii), Eqs.~(23.15), (25.17)]{G26d}.
Centered gain derivative \cite[Vol.~II, Prop.~29.28]{G26d}.
& Equation~\eqref{eq:localhead} centers allowed keys and values for
finite perturbations. Equation~\eqref{eq:selected-head} bounds the
error of one selected index at fixed native inputs.\\
\bottomrule
\end{tabularx}
\end{table}

\subsection{Information at the residual input}
In the Large Language Model from Power Law Decoder Representations
(PLDR-LLM), each head projects the token representations of a context
\(x\) to queries, rotates them by position and stacks them as rows of
\(Q(x)\in\R^{s\times d}\). The metric learner computes
\begin{equation}\label{eq:main}
  x\longmapsto Q(x)\longmapsto
  D(x)=Q(x)\T Q(x)\longmapsto
  A_\theta(x)=\Phi_\theta\bigl(\LN_0(D(x))\bigr).
\end{equation}
The parameters \(\theta\) are shared across contexts. The
\emph{metric generator} \(A\) depends on the call. We distinguish it
from the positive interaction matrix \(\AL\) and the score operator
\(\GL\) derived from it \cite[\S2]{G26a}, \cite[Vol.~I, Def.~2.2]{G26d}.

Translating all columns of \(Q\) preserves their pairwise distances
but can change \(U=\LN_0(D)\).
Fix the gains and shifts with at most one zero gain and take a positive
offset. Then \(U\) encodes exactly those distances and the centered vector
\(C\diag D\) of squared distances to the origin (Theorem~\ref{thm:fiber}).
At fixed length \(s\), the recovered \(B=DC\) gives the least Gram
\(D_*=B(CB)^\dagger B\T\). The full set of compatible Grams is
\[
 \{D_*\}\quad\text{if }\rank(QC)=s,\qquad
 \{D_*+\lambda\one\one\T:\lambda\ge0\}\quad\text{if }\rank(QC)<s
\]
(Corollary~\ref{cor:short}). An unused direction in token space
allows the mean feature column to move orthogonally to the centered
columns. This changes only the common offset in the Gram. Even in the
unique case, short length alone gives little numerical protection.
For one token and two features, take unit gains and offset, zero
shift and the queries
\[
 (1+t,1-t),\qquad (2+t/2,2-t/2),\qquad 0<t\le1 .
\]
Both Grams are identifiable. As \(t\downarrow0\) their Frobenius
gap tends to six while the gap at the residual input is
\(3t^2/2+O(t^4)\). The amplification is asymptotic to \(4/t^2\)
even as the radial margins tend to one. Section~\ref{sec:precision-readout}
derives the estimate and separates the two steps of inversion.

\subsection{The cost of a shared index}
The output rank bound in Corollary~\ref{cor:wire} determines the
label rate \(\lim_{N\to\infty}N^{-1}\lb m_N^*=\lb(d^2/r)\) in
bits per copy. Multiplication by \(\ell_{13}\) gives the price
per copy of the extra index in the limit.
Appendix~\ref{sec:integer} also treats simultaneous norm and
congruence errors.

A tensor power groups all first inputs, all second inputs and all
outputs by site. The target has \(d^{2N}\) output coordinates.
A list of \(N\) separate products would have \(Nd^2\).
Knowing the minimum auxiliary dimension does not determine
the price \(H(\Sy_{P_0})\) of the polarized Gram tensor itself.
On a unit equilateral triangle,
\emph{each} compatible ordinary real price on the plane satisfies
(Theorem~\ref{thm:polar}) \[
 \lb(sr)<\lb s+h(\mu)+\tfrac12\lb r\le H(\Sy_{P_0})\le\lb(sd^2),
\]
where \(\mu\) is the endpoint law of a uniformly sampled feature
slice with random orientation and \(h\) is Shannon entropy in bits.
For \(C\), optimizing the support law strengthens the lower bound to
\(\lb s+\lb(d^2-1)+\tfrac12\lb((d+1)/(2d))\).
For \(I_d\), \(\mu\) is uniform. Subtracting the respective lower
bounds from \(\lb(sd^2)\), using the optimized bound for \(C\),
gives the gaps in bits
\[
 \Delta_I(d)=\tfrac12\lb\frac{2d}{d+1},\qquad
 \Delta_C(d)=\Delta_I(d)+\lb\frac{d^2}{d^2-1}.
\]
Both gaps in Theorem~\ref{thm:polar} are positive for every
\(d\ge3\). At the head dimension \(d=64\) used in the experiments,
each is about \(0.489\) bits (Section~\ref{sec:polar-estimates}).

\subsection{What varies in each comparison?}
The contraction \(D_{ab}=\sum_t Q_{ta}Q_{tb}\) has three roles.
Table~\ref{tab:reading-guide} groups the sections by question.
\begin{center}\small
\begin{localtable}
\caption{Guide to the three comparisons.}\label{tab:reading-guide}
\begin{tabular*}{\linewidth}{@{\extracolsep{\fill}}lll@{}}
\emph{Recovery} & \emph{Response} & \emph{Mean width and prediction}\\
\S\ref{sec:response} \(\to\) \S\ref{sec:arith} \(\to\) Appendix~\ref{sec:corner-proof}
& \S\ref{sec:response} \(\to\) \S\ref{sec:pilot}
& \S\ref{sec:rows} \(\to\) \S\ref{sec:discussion}
\end{tabular*}
\end{localtable}
\end{center}

\smallskip\noindent\emph{Euclidean placement.}
Hold a shared label fixed and place its sites at feature columns
\(Qe_a\) or learned rows (Sections~\ref{sec:gram}, \ref{sec:metric}
and~\ref{sec:rows}). A pair bit costs distance. A bit common to all
sites costs normalized mean width. Anchored distances determine
\(D\), unanchored distances determine \(CDC\), and under
Theorem~\ref{thm:fiber} the residual input identifies \(DC\).
Among length-\(s\) Grams the solution is unique exactly when
\(\rank(QC)=s\). Learned rows can coincide within each call and
still vary across calls.

\smallskip\noindent\emph{Coefficient conversion.}
Fix three sites and change coefficients by local linear maps.
The output rank gives the sharp shared dimension in
Corollary~\ref{cor:wire}. Tensor powers regroup copies at each site.
For integral recovery fix the lattice as well. A real inverse may
fail to preserve it. Appendices~\ref{sec:corner-proof}
and~\ref{sec:integer} give the spanning arguments and the trade-off
between norm and divisibility errors.

\smallskip\noindent\emph{Decoder response.}
Fix the last query, keys, values, entering residual and other heads.
Vary the earlier rotated queries in the nullspace specified in
Section~\ref{sec:response}. The mixed derivative tests which
coefficient directions reach log odds. Even an invertible coefficient
change can reverse a key preference (Section~\ref{sec:inference}).
Section~\ref{sec:pilot} measures derivatives and, separately, finite
operator substitutions. Section~\ref{sec:prediction} proposes a test
of local score prediction across training runs.

\section{From query embeddings to an instantaneous geometry}\label{sec:gram}

\subsection{Which vectors are being compared?}
Let \(s\) be the context length and \(d\ge2\) the head dimension. The projected
query at token \(t\) is a vector \(q_t\in\R^d\). Write \(R_t\) for its rotary
position embedding and let row \(t\) of \(Q\in\R^{s\times d}\) be
\((R_tq_t)\T\). For odd \(d\) we rotate adjacent coordinate pairs
and fix the last coordinate. This convention keeps every
\(R_t\) orthogonal. There are two complementary views of the same matrix,
\begin{equation}\label{eq:gram}
 D=\sum_{t=1}^s R_t q_t q_t\T R_t\T,\qquad
 D_{ab}=\ip{u_a}{u_b},\qquad u_a=Qe_a\in\R^s.
\end{equation}
Each token contributes an outer product. Each \emph{feature} \(a\)
corresponds to a column \(u_a\), its values across all positions. Thus
\(D\) has shape \(d\times d\). The token Gram \(QQ\T\) instead has shape
\(s\times s\). Only the former enters the metric learner
\cite[Vol.~I, Defs.~2.2, 3.3]{G26d}. In particular \(D/s\) is an uncentered empirical
second moment with no unit-trace requirement. For a coefficient vector \(v\),
\(v\T Dv=\nrm{Qv}_2^2\). This quadratic form is positive definite precisely
when \(Q\) has full column rank. For \(s<d\) it necessarily has a kernel.

\subsection{The spectral language}
Fix a nonempty finite set of sites \(S\), a field \(\mathbb F\) and
one finite-dimensional space at each site. Group the legs at each
coincident location into one tensor factor. A tensor \(X\) is a
\emph{restriction} of \(Y\), written \(X\le Y\), if
\(X=(\bigotimes_{p\in S}L_p)Y\) for local linear maps \(L_p\). For at least
two sites a spectral point \(F_S\) is a nonnegative function monotone
under restriction which preserves zero and one and obeys
\begin{equation}\label{eq:spectrum}
 F_S(X\otimes Y)=F_S(X)F_S(Y),\qquad
 F_S(X\oplus Y)=F_S(X)+F_S(Y).
\end{equation}
Direct sums use separate blocks at every site. We call \(X\) an
\emph{asymptotic restriction} of \(Y\) if for some integers \(m_N\ge1\)
with \(\lb m_N=o(N)\),
\(X^{\otimes N}\le\bigoplus_{j=1}^{m_N}Y^{\otimes N}\).
Each spectral point gives a necessary inequality \(F_S(X)\le F_S(Y)\)
by taking \(N\)th roots in~\eqref{eq:spectrum}. The converse uses
the full spectrum for the field and party set \cite{St88},
\cite[\S\S1.2, 2]{EG}. A selected family of geometric prices need only
supply tests in the necessary direction.

For sites in a real Hilbert space, the Euclidean theory gives compatible
prices \(H(T;p)=W(S)\lb F_S(T)\) for positive diameter. Compatibility
allows the addition of unused sites without changing prices. A label
of size \(q\ge1\) on a nonempty \(I\subseteq S\) shares one symbol
among the sites in \(I\). Suppressing trivial factors, we have
\begin{align}
  \D_I(q)&=\sum_{a=1}^{q}\bigotimes_{i\in I}e_a,
  & H(\D_I(q))&=W(I)\lb q,\label{eq:shared}\\
  W(I)&=\sqrt{2\pi}\,\E\max_{p\in I}\ip{g}{p},
  &g&\sim N(0,\mathrm{Id}) .\label{eq:width}
\end{align}
The Gaussian is standard on the finite span of the sites. The normalized
mean width \(W\) equals the length of a segment or half the perimeter of a
planar convex hull. A nonzero tensor at one site has price zero, and
\(H(0)=-\infty\). The tensor field may be arbitrary even though the sites
live in a real space \cite[Thms.~1.1, 5.3]{EG}. The arithmetic paper extends
the shared-label law to Euclidean convex regions in spectral spaces
\cite[Thm.~4.2]{AT}.

\subsection{Anchoring a feature configuration}
We now choose the sites to be \(u_1,\ldots,u_d\). A binary wire between
two columns has price \(h_{ab}=\nrm{u_a-u_b}_2\). Add one site at the origin,
denote its wire prices by \(h_{0a}\), and set
\[
       \Delta_{ab}=h_{ab}^{\,2},\qquad r_a=h_{0a}^{\,2}.
\]
Here \(\Delta\) is a matrix of squared distances, distinct from the label
tensor \(\D_I(q)\). Expanding the square gives the polarization identity
\begin{equation}\label{eq:anchor}
  D_{ab}=\tfrac12(r_a+r_b-\Delta_{ab}),\qquad
  C D C=-\tfrac12 C\Delta C,\qquad C=I_d-d^{-1}\one\one\T .
\end{equation}
Consequently the anchored wire prices reconstruct the complete input Gram
matrix. When the origin is dropped, distances still determine the Gram
matrix of the centered feature columns \(QC\). Repeated columns simply give
coincident sites. The construction prices auxiliary labels placed at the
features. Pricing the two indices of the array \(D\) itself would give only
their separation times \(\lb\rank D\) for \(D\ne0\), since every rank-\(k\)
matrix is mutually restrictable with the \(k\)-dimensional identity.

A common orthogonal map in token space preserves \(Q\T Q\).
The position-dependent \(R_t\) in~\eqref{eq:gram} act on individual
query vectors before summation and can change the Gram. Moreover,
a causal mask on scores leaves the global Gram of the call intact.
Online prediction uses the last row of the known prefix
\cite[Vol.~I, \S3.5]{G26d}.

\section{What the metric learner retains}\label{sec:metric}

\subsection{The learned map}
Gokden's earlier molecular attention model used an inverse-square distance
on specified edges \cite[\S2.1]{G19}. The graph transformer moved the
interaction rule into a network learned from language samples
\cite[\S3.2]{G21}. In the decoder, the residual units use gated activations
and the Gram is normalized row by row \cite[\S2.1]{G24}. Write
\(\rho=\LN_0\) for the initial normalization. On a row written as a
column \(z\in\R^d\), it acts by
\begin{equation}\label{eq:ln}
 \rho(z)=\gamma\odot
       \frac{Cz}{\sqrt{d^{-1}\nrm{Cz}_2^2+\varepsilon}}+\beta,
 \qquad \varepsilon>0 .
\end{equation}
The learned gains \(\gamma\) and shifts \(\beta\) are fixed when comparing
contexts. Let \(U=\rho(D)\) denote rowwise application. For a fixed layer,
the same network \(\phi_\theta\) acts on every row and every head.
In the reference design it contains eight residual units.
\begin{equation}\label{eq:res}
 A_{a,:}=\phi_\theta(U_{a,:}),\qquad
 \phi_\theta=f_8\circ\cdots\circ f_1,\qquad
 f_j(z)=\LN_j\bigl(z+g_{j,2}(g_{j,1}(z))\bigr).
\end{equation}
The information available at \(U\) is independent of this depth.
Each \(g_{j,k}\) is a complete SwiGLU block. It multiplies a SiLU-transformed
affine projection by a second affine projection coordinatewise and maps
the result back to \(d\) dimensions. Shared weights make the row map
permutation equivariant in the row index. They impose no requirement
that the network commute with arbitrary changes of feature coordinates
\cite[Vol.~I, Prop.~2.11, \S7.1]{G26d}.

\subsection{An exact comparison of the available information}
In~\eqref{eq:anchor}, centering the features on both sides of the Gram
removes the origin. The first operation in~\eqref{eq:ln}
centers \emph{within} each row. In matrix form it multiplies on the right,
\begin{equation}\label{eq:right}
       D C=\tfrac12\bigl(\one(Cr)\T-\Delta C\bigr).
\end{equation}
The extra information is the centered vector of squared distances to
the origin. Squaring precedes subtraction of the mean,
\[
 (Cr)_a=\nrm{Qe_a}_2^2-\frac1d\sum_{b=1}^d\nrm{Qe_b}_2^2 .
\]
The vector \(\diag(CDC)\) measures squared distances to the centroid
and is already determined by \(\Delta\).

\begin{theorem}[Information at the residual input]\label{thm:fiber}
Let \(Q,Q'\) have the same head dimension \(d\ge2\) and possibly different
numbers of rows. Use primes for the second Gram and its prices. Fix the
same \(\varepsilon>0\), shifts \(\beta\) and gains \(\gamma\) in both
normalizations. If at most one gain is zero, the following are equivalent.
\[
 \text{\rm(i)}\ U=U',\quad
 \text{\rm(ii)}\ D'-D=c\one\one\T\ (c\in\R),\quad
 \text{\rm(iii)}\ \Delta'=\Delta\ \text{and}\ Cr'=Cr .
\]
Each condition implies \(A_\theta(Q)=A_\theta(Q')\) for any fixed shared
residual map. This last equality can hold even when {\rm(i)} fails.
If two or more gains vanish, {\rm(i)} need not imply {\rm(ii)}.
\end{theorem}

\begin{proof}
Write \(y\) for a normalized row before the affine step. The projection
and radial scaling \cite[p.~1]{R24} admit an explicit inverse on centered
rows, as in the final display of Step~2 of
\cite[App.~C, Lemma~C.1]{KM26}. In our notation,
\[
 y=\frac{Cz}{\sqrt{\nrm{Cz}_2^2/d+\varepsilon}},
 \qquad \one\T y=0,\quad \nrm y_2<\sqrt d,\qquad
 Cz=\frac{\sqrt{\varepsilon}\,y}{\sqrt{1-\nrm y_2^2/d}} .
\]
Indeed \(1-\nrm y_2^2/d=\varepsilon/(\nrm{Cz}_2^2/d+\varepsilon)\).
Subtract \(\beta\) and divide by each nonzero gain. If one coordinate
of \(y\) is missing, it equals the negative sum of the others.
Consequently {\rm(i)} holds exactly when \((D'-D)C=0\).
Every row of the difference is then constant. Symmetry forces all
these constants to agree, giving {\rm(ii)}.

Adding \(c\one\one\T\) adds \(c\) to every squared radius and cancels
from every squared distance. Conversely, {\rm(iii)} gives \(r'-r=c\one\),
so~\eqref{eq:anchor} gives {\rm(ii)}. The shared map preserves equality.
Zero gains in its final normalization make the map constant even on
distinct inputs.

Finally, if \(\gamma_i=\gamma_j=0\) for \(i\ne j\), take
\(v=e_i-e_j\). The Grams of the single rows \(0\) and \(v\T\)
are \(0\) and \(vv\T\). Every row of \(vv\T\) is centered and supported
on \(\{i,j\}\). Both normalized arrays equal \(\one\beta\T\), yet
\(\Delta_{ij}\) changes from zero to four.
\end{proof}

\begin{figure}[htbp]
\centering
\begin{tikzpicture}[x=1.45cm,y=.85cm,>=stealth,
 every node/.style={font=\small}]
\foreach \y/\x/\lab/\rad in {1.65/0/Q/{(0,1)},0/1/Q'/{(1,4)}}{
 \draw[gray!65,thin] (-.22,\y)--(2.28,\y);
 \draw[gray,densely dashed] (0,\y-.36)--(0,\y+.32);
 \node[anchor=east] at (-.45,\y){\(\lab\)};
 \draw[link,very thick] (\x,\y)--(\x+1,\y);
 \fill[link] (\x,\y) circle(2.05pt) (\x+1,\y) circle(2.05pt);
 \node[above] at (\x,\y+.05){\(u_1\)};
 \node[above] at (\x+1,\y+.05){\(u_2\)};
 \node[below] at (0,\y-.23){\(0\)};
 \node[anchor=west] at (2.75,\y){\(h_{12}=1\)};
 \node[anchor=west] at (4.17,\y){\(r=\rad\)};
}
\end{tikzpicture}
\caption{The two features stay one unit apart. Translating them changes
their squared distances \(r\) to the origin.}\label{fig:origin}
\end{figure}
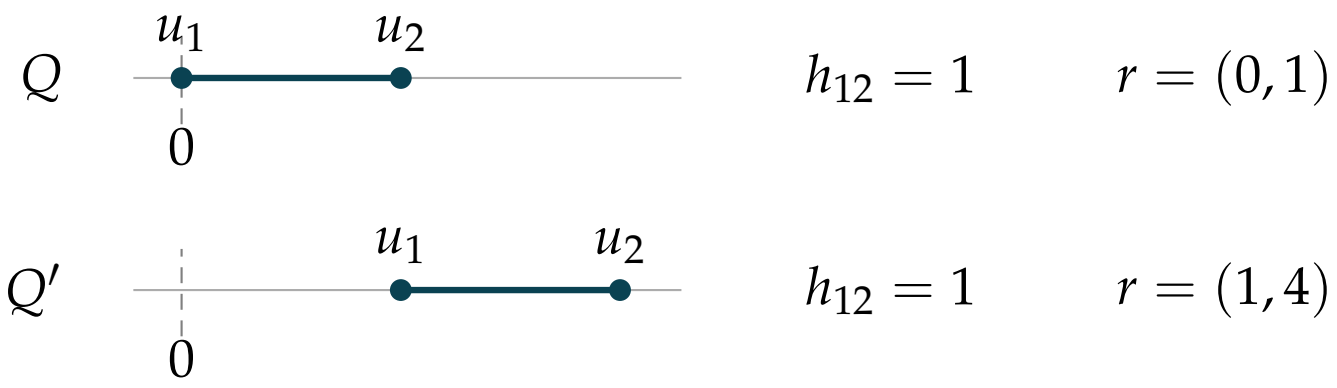

\begin{example}[Moving the origin]\label{ex:translation}
Take \(s=1,d=2\) and two possible post-rotation query rows \(Q=(0,1)\),
\(Q'=(1,2)\). The unanchored configurations differ by translation, so the
binary wire between the features costs one in both cases. Yet
\[
 D=\begin{pmatrix}0&0\\0&1\end{pmatrix},\qquad
 D'=\begin{pmatrix}1&2\\2&4\end{pmatrix}.
\]
With \(\gamma=\one\) and \(\beta=0\), the first row changes from zero to
\((-1,1)/\sqrt{1+4\varepsilon}\) after normalization.
Figure~\ref{fig:origin} shows what changes. For the converse phenomenon,
append a new row \(\sqrt c\,\one\T\) to any \(Q\), with \(c>0\).
This adds \(c\one\one\T\) to \(D\), changing all squared anchor distances
equally and leaving \(A\) exactly unchanged. Both are algebraic examples
at the query interface. They need not correspond to reachable prompts.
\end{example}

For a general translation \(Q'=Q+t\one\T\), expanding squared norms gives
\(C(r'-r)=2CQ\T t\). Under the hypotheses of Theorem~\ref{thm:fiber},
\(U\) is unchanged exactly when \(t\) is orthogonal to the span of
the feature differences \(Q(e_a-e_b)\).

Fixing the context length can remove the scalar ambiguity entirely.
The following statement concerns all real query matrices of the given
shape, independently of which matrices a model can produce.

\begin{corollary}[Gram uniqueness at fixed length]\label{cor:short}
Fix \(s\ge1\), \(d\ge2\) and \(Q\in\R^{s\times d}\). Under the gain,
shift and offset hypotheses of Theorem~\ref{thm:fiber}, the normalized
input \(U\) determines \(D\) uniquely among Grams of \(s\)-row queries
if and only if \(\rank(QC)=s\).
\end{corollary}
\begin{proof}
We determine all compatible Grams. Theorem~\ref{thm:fiber} and its
row inverse give \(B=DC\) from \(U\). Write
\[
 X=QC,\qquad \mu=Q\one/d,\qquad
 Q=X+\mu\one\T,\qquad B=Q\T X,\qquad K_c=CB=X\T X .
\]
Let \(K_c^\dagger\) be the Moore--Penrose inverse and
\(P_X=XK_c^\dagger X\T\). In a singular value decomposition of \(X\),
each positive singular value \(\sigma\) contributes
\(\sigma(\sigma^2)^{-1}\sigma=1\) on its left singular vector.
Thus \(P_X\) projects orthogonally onto the column space of \(X\).
Since \((I_s-P_X)X=0\),
\[
 D_*=B K_c^\dagger B\T=Q\T P_X Q,\qquad
 D=D_*+\nrm{(I_s-P_X)\mu}_2^2\one\one\T .
\]
Both \(D_*\) and \(\rank X=\rank K_c\) are fixed by \(B\), irrespective
of the factor realizing it. If \(\rank X=s\), every such factor has
\(P_X=I_s\), which leaves only \(D_*\).

If \(\rank X<s\), take a unit \(w\) orthogonal to the columns of \(X\).
For any \(\lambda\ge0\) put
\[
 Q_\lambda=X+(P_X\mu+\sqrt\lambda\,w)\one\T .
\]
This has the same shape as \(Q\). Since \(Q_\lambda C=X\) and
\(Q_\lambda\T X=B\), it gives the same normalized input.
Its mean has orthogonal component \(\sqrt\lambda\,w\), so its Gram
is \(D_*+\lambda\one\one\T\).
These are all the possibilities, so uniqueness fails.
\end{proof}

Uniqueness in Corollary~\ref{cor:short} concerns \(D\). Multiplying
\(Q\) on the left by an orthogonal matrix leaves \(D\) unchanged.
Even for \(D\), uniqueness gives no uniform stability as \(QC\)
approaches rank loss.

\smallskip\noindent\emph{Do the rows come from one Gram?}
A collection of individually invertible normalized rows need not have
a common realization. After row inversion, let \(B\one=0\). There is a
real \(s\times d\) matrix \(Q\) with \(B=Q\T QC\) exactly when
\[
 K_c=CB\ \text{is symmetric positive semidefinite},\qquad
 \rank K_c\le s,\qquad \ker K_c\subseteq\ker B .
\]
For necessity, \(K_c=X\T X\) and \(B=Q\T X\) with \(X=QC\), so
\(\ker K_c=\ker X\subseteq\ker B\). Conversely,
\(D_*=BK_c^\dagger B\T\) is positive semidefinite of rank at most \(s\).
Symmetry gives \(B\T C=K_c\). As \(K_c^\dagger K_c\) projects onto
\((\ker K_c)^\perp\), the kernel condition gives
\[
       D_* C=BK_c^\dagger K_c=B.
\]
A Gram factorization of \(D_*\), padded with zero rows if necessary,
gives \(Q\) of the required shape. To see the role of the kernel test,
take \(B=\one v\T\) for nonzero \(v\perp\one\). Each row is centered
and can be normalized, yet \(CB=0\) and \(B\ne0\). The rows cannot
come from one Gram.

\smallskip\noindent\emph{The scalar left by centering.}
The same completion has a generalized Schur complement interpretation
\cite[Thm.~1]{A69}. Use an orthonormal basis of the feature space
beginning with \(e=\one/\sqrt d\). In this basis
\[
 D=\begin{pmatrix}\alpha&b\T\\b&K\end{pmatrix},\qquad
 B=DC=\begin{pmatrix}0&b\T\\0&K\end{pmatrix},\qquad
 K_c=CB=\begin{pmatrix}0&0\\0&K\end{pmatrix}.
\]
Positivity of \(D\) implies \(K\succeq0\) and \(b\in\operatorname{im}K\).
Indeed for \(v\in\ker K\) the quadratic form on \((1,tv)\) equals
\(\alpha+2t b\T v\), so \(b\T v=0\). Write \(z=K^\dagger b\).
Completing the square gives
\[
 \alpha u^2+2u b\T v+v\T Kv
   =(\alpha-b\T z)u^2+(v+uz)\T K(v+uz).
\]
Thus the scalar \(\alpha-b\T z\) is nonnegative and contributes
one to the rank precisely when positive. It equals \(d\lambda\)
in the completion above, since \(\one\one\T=d\,ee\T\).
The rank budget \(s\) forces it to vanish when \(\rank K=s\).
At lower rank the minimum completion is still determined, even
though the Gram need not be unique.

\smallskip\noindent\emph{Why the inverse requires a nonlinear step.}
For \(1\le s<d\) choose \(X\) with \(XC=X\) and rank \(s\), for
example the matrix with rows \((e_i-e_d)\T\) for \(1\le i\le s\).
Fix \(0\ne v\in\R^s\) and let \(T_a=X+a v\one\T\), \(M_a=T_a\T T_a\).
Every \(T_a C=X\) has full row rank. Yet
\[
 M_a C=X\T X+a\one v\T X,\qquad
 M_1+M_{-1}-2M_0=2\nrm v_2^2\one\one\T .
\]
The first expression is affine in \(a\), so its second difference
vanishes. A fixed linear map from \(DC\) to \(D\) would preserve that
zero, contradicting the second identity. The same argument excludes
any fixed affine map, since its constant term cancels as well. This distinction matters when
we apply linear maps to the output of a Gram calculation in
Section~\ref{sec:arith}.

\subsection{Precision and the readout}\label{sec:precision-readout}
\emph{Recovering the centered rows.}
With \(\varepsilon=0\), positive rescaling of a nonconstant row would
preserve its normalized direction. For \(\varepsilon>0\) the forward
map approaches scale invariance at large variance, with
\(\nrm y_2<\sqrt d\) \cite[Vol.~I, Lemma~4.11(ii)--(iii)]{G26d}. The denominator
in the inverse tends to zero as \(\nrm y_2\) approaches \(\sqrt d\).

Even in the interior the conditioning depends on direction. For
\(x=Cz\), \(a=\sqrt{\nrm x_2^2/d+\varepsilon}\) and \(y=x/a\), the
derivative of the inverse on the centered subspace is
\(aI+a^3yy\T/(d\varepsilon)\). Its multipliers along \(y\ne0\) and
orthogonal to \(y\) are \(a^3/\varepsilon\) and \(a\), respectively,
where those directions exist. Small nonzero gains can further amplify
errors when the affine step is undone.

\smallskip\noindent\emph{What a recorded row can hide.}
The radial margin and the zero sum are necessary tests of an exact
pre-affine row. A rounding error can violate either test or leave
both intact. For example, the forward variance can be lost before the
offset is added. A check that starts from the saved output then asks
whether \emph{some} centered row could have produced it. It need not
recover the row used in the original computation.

The reduction order can matter even at \(\varepsilon=10^{-6}\).
In exact arithmetic a constant Gram gives the shift in every row.
With unit gains and zero shifts, two memory layouts of the same
constant binary32 Gram gave first entries \(0\) and \(0.09117\) on
the test system. An error of order \(10^{-4}\) in the row mean is
amplified by a denominator close to \(10^{-3}\). This effect occurs
before the inverse and requires no subnormal arithmetic.

With the smallest positive subnormal offset in binary32, a forward
square can round to zero. In the binary32 example on
p.~\pageref{sec:wrong-gram}, replay gives zero residual even though
the relative Gram error is \(41.42\%\). The saved-row screen can reject valid data.
Passing it guarantees neither accuracy nor joint Gram feasibility.

\smallskip\noindent\emph{Recovering the Gram.}
A separate instability arises as \(QC\) approaches rank loss. Take
\(s=1\), \(d=2\), \(\varepsilon=1\), \(\gamma=\one\), \(\beta=0\) and set
\[
 Q_a(t)=(a+t,a-t),\qquad a\in\{1,2\},\qquad 0<t\le1 .
\]
Use subscripts \(a\) for the corresponding data. Both centered queries
are \((t,-t)\) with singular value \(\sqrt2\,t>0\). Each Gram is
therefore unique at this length. The two rows of \(D_a C\) are
\(b_\pm(1,-1)\) with \(b_\pm=t(a\pm t)\). Normalization replaces each
\(b\) by \(b/\sqrt{1+b^2}=b+O(b^3)\), so as \(t\downarrow0\),
\[
 \nf{U_2-U_1}=2t+O(t^3),\qquad
 D_2-D_1=\begin{pmatrix}3+2t&3\\3&3-2t\end{pmatrix},\qquad
 \nf{D_2-D_1}=\sqrt{36+8t^2}.
\]
At \(t=10^{-6}\) the two gaps are approximately \(2\times10^{-6}\)
and \(6\). All normalized rows tend to zero, where the radial inverse
is well conditioned. Even on this bounded family the map from \(U\)
to \(D\) fails to be uniformly continuous.

\smallskip\noindent\emph{A bound between two exact completions.}
Use the block basis above for two identifiable Grams of the same
shape. Put \(z=K^\dagger b\), \(z'=(K')^\dagger b'\),
\(\tau=\max(\nrm z_2,\nrm{z'}_2)\), and write \(\delta D=D'-D\)
and similarly for the other differences. Then
\[
       \nf{\delta D}\le\sqrt{2+4\tau^2+\tau^4}\,\nf{\delta B}.
\]
Indeed, both Schur complements vanish. The block columns
\(\binom{1}{-z}\) and \(\binom{1}{-z'}\) therefore lie in the kernels
of \(D\) and \(D'\), respectively. Evaluating \(\delta D\) between
these vectors gives
\[
 \delta\alpha=(z+z')\T\delta b-z\T(\delta K)z'.
\]
Cauchy--Schwarz on the vector and matrix blocks yields
\[
 |\delta\alpha|^2
 \le (4\tau^2+\tau^4)(\nrm{\delta b}_2^2+\nf{\delta K}^2)
 =(4\tau^2+\tau^4)\nf{\delta B}^2 .
\]
The two off-diagonal blocks and the \(K\) block together contribute
at most \(2\nf{\delta B}^2\) to \(\nf{\delta D}^2\).
Writing the query in this basis as \([Qe\ \ X_\perp]\) gives
\(K=X_\perp\T X_\perp\), \(b=X_\perp\T Qe\). A singular value
decomposition gives \(z=X_\perp^\dagger Qe\), hence
\(\nrm z_2\le\nrm{Qe}_2/\sigma_s(QC)\). The estimate compares
exact feasible data. It gives no prescription for projecting noisy
rows onto the feasible set.

The inverse-square dependence can occur. Compare \(Q_1(t)\) with
\(Q_2(t/2)\) in the preceding family. Take \((1,-1)\T/\sqrt2\)
as the second basis vector. Both have \(b=2t\), while
\((\alpha,K)\) changes from \((2,2t^2)\) to \((8,t^2/2)\).
Consequently
\[
 \nf{\delta B}=\tfrac32 t^2,\qquad
 \nf{\delta D}^2=36+\tfrac94t^4,\qquad
 \nf{\delta U}=\tfrac32t^2+O(t^4).
\]
For the last equality, the row coefficients before normalization
are \(t\pm t^2\) and \(t\pm t^2/4\). Between each corresponding
pair the derivative of \(u/\sqrt{1+u^2}\) is
\((1+u^2)^{-3/2}=1+O(t^2)\). The mean value theorem now gives
the stated norm. Thus \(\nf{\delta D}/\nf{\delta U}\sim4/t^2\)
as \(t\downarrow0\), while both radial margins on each input tend to one.

\smallskip\noindent\emph{From the normalized input to the Gram.}
The two steps combine into a bound that allows one vanishing gain.
Take two exact feasible inputs of the same shape with the same
normalization parameters and identifiable Grams. Let \(g_{(2)}>0\)
be the second smallest absolute gain, counting multiplicities. Suppose
\(1-\nrm y_2^2/d\ge m_0>0\) for every pre-affine normalized row at
both endpoints. For \(v=y'-y\), omit an index \(j\) of smallest
absolute gain. Since \(v_j=-\sum_{k\ne j}v_k\), Cauchy--Schwarz gives
\begin{equation}\label{eq:gainfloor}
 \nrm v_2^2\le d\sum_{k\ne j}v_k^2
        \le\frac{d}{g_{(2)}^2}\nrm{\gamma\odot v}_2^2 .
\end{equation}
The margin constraint defines a convex ball in the centered subspace.
Along each segment the inverse derivative has norm at most
\(\sqrt{\varepsilon}\,m_0^{-3/2}\), by the radial and tangential
multipliers above. Integrating and summing the squared row bounds,
then applying the completion estimate to \(B=DC\), gives
\begin{equation}\label{eq:stability}
 \nf{\delta D}\le
 \sqrt{2+4\tau^2+\tau^4}\,
 \frac{\sqrt{d\varepsilon}}{g_{(2)}m_0^{3/2}}\,\nf{\delta U}.
\end{equation}
One small gain can be bypassed. Two small gains, a small margin, or
a large value of \(\tau\) can each weaken the bound. This comparison
of feasible pairs cannot be applied to an arbitrary rounded record.

\smallskip\noindent\emph{The gain factor for a particular head.}
An orthonormal basis \(J\) of \(\one^\perp\), written as a matrix of
columns, gives the least stretch of the gains on centered rows,
\[
 \kappa_\gamma=\min_{\substack{v\perp\one\\\nrm v_2=1}}
                  \nrm{\gamma\odot v}_2
 =\sqrt{\lambda_{\min}\bigl(J\T\diag(\gamma_i^2)J\bigr)} .
\]
Indeed, writing \(v=Ju\) reduces the squared minimum to a Rayleigh
quotient. A nonzero centered vector can be supported on the zero gains
exactly when at least two gains vanish. Otherwise
\(\kappa_\gamma\ge g_{(2)}/\sqrt d>0\) by~\eqref{eq:gainfloor}.
Each pre-affine row difference is centered. Bounding its norm by
\(\nrm{\gamma\odot v}_2/\kappa_\gamma\) in the same argument gives
\[
 \nf{\delta D}\le
 \sqrt{2+4\tau^2+\tau^4}\,
 \frac{\sqrt{\varepsilon}}{\kappa_\gamma m_0^{3/2}}\,\nf{\delta U}.
\]
For unit gains \(\kappa_\gamma=1\), removing a factor of eight at
\(d=64\). For \(\gamma=(0,1,\ldots,1)\), the vector
\((1-d,1,\ldots,1)\) attains equality in~\eqref{eq:gainfloor}, so
\(\kappa_\gamma=1/\sqrt d\). This refinement leaves the instability
near rank loss intact.

The two smallest absolute gains also give an independent upper test.
At their indices \(i,j\) the unit vector \((e_i-e_j)/\sqrt2\) is centered.
Testing it in the minimum, and using~\eqref{eq:gainfloor} for the lower
bound, yields
\[
 \frac{g_{(2)}}{\sqrt d}\le\kappa_\gamma
 \le\sqrt{(g_{(1)}^2+g_{(2)}^2)/2}.
\]
For gains \(0,10^{-24},1,\ldots,1\), a smallest singular value computed
on the scale of the unit gains can exceed this ceiling by orders of
magnitude. An overestimate understates the possible amplification.
Section~\ref{sec:precision} gives a rescaling that uses a largest singular value.

Since \(\rank C=d-1\), uniqueness requires \(s<d\). The prompts of
32--43 tokens at \(d=64\) in \cite[Vol.~II, App.~B.1.1, p.~222]{G26d} meet this necessary
condition. Their lengths establish neither rank nor numerical stability.
A numerical assessment should compare \(\sigma_s(QC)\) with the error
scale in \(QC\), or \(\sigma_s(QC)^2\) with that in \(K_c\), in operator
norm. It should also report \(g_{(2)}\), \(\kappa_\gamma\) and the row
margins \(1-\nrm y_2^2/d\).

A numerical rank decision should specify its cutoff and the error
scale against which it was chosen. The cache example in Section~\ref{sec:scaled-control} illustrates
the effect of retaining an extra direction.

\smallskip\noindent\emph{The interaction matrix.}
A head-specific transformation acts on the learned rows.
\begin{equation}\label{eq:alm}
 \AL=\psi(W_A A+b_W)+\epsilon_+\one\one\T,\qquad
 \psi(z)=z^2\sigmoid(z),\qquad \epsilon_+=10^{-9}.
\end{equation}
Here \(W_A\), called \(W\) in \cite[Vol.~I, Def.~2.2]{G26d}, multiplies \(A\)
on the left. The bias \(b_W\) is a full \(d\times d\) matrix and
\(\psi\) acts entrywise. The floor permits real powers in exact
arithmetic. Positive entries allow asymmetry and negative eigenvalues. For example,
\(\left(\begin{smallmatrix}1&2\\2&1\end{smallmatrix}\right)\)
has eigenvalue \(-1\). A Gram matrix is positive semidefinite by construction.

\smallskip\noindent\emph{Measuring the effective floor.}
A positive mathematical offset in~\eqref{eq:ln} need not change a
rounded variance. For a precision study retain the accumulator type
and order for the Gram, the absolute error against a higher-precision
Gram of the stored queries, and the centered residuals before
normalization. Record the represented offset, the variance before and
after addition, the fraction of rows with no change and the smallest
resolved radial gain. Recompute borderline cases from the stored
inputs at higher precision. A relative error is undefined for a zero
reference. Precision lost before the inputs were stored is inaccessible
to this check.

\section{The polarized Gram in next-token log odds}\label{sec:response}
\subsection{An intervention on earlier queries}
Fix one head in the final layer of a PLDR-LLM \cite{G24}. On each of \(k\) fresh prefixes
score only the last position. Keep the final query, all keys and values, residual
stream entering the layer and all other heads fixed. Intervene on earlier \emph{rotated
queries} at this head. The positionwise decoder suffix and final-layer placement ensure
that changes to earlier head outputs do not re-enter the prediction.

We use an unpadded call with at least \(\nu+d\) earlier positions,
\(\nu\ge2\) and \(d\ge3\). In call \(j\), write \(Q_j\) for the chosen
earlier rows and take \(\nu\) orthonormal columns \(U_j\) in
\(\ker Q_j\T\), possible by rank-nullity. Use the same
\(Z\in\R^{\nu\times d}\) in each call. Then
\[
  (Q_j+U_jZ)^\top(Q_j+U_jZ)=Q_j^\top Q_j+Z^\top Z .
\]
Let \(D_j\) denote the complete native Gram. Let \(\Phi_j(D)\) return the vocabulary
logits centered by subtracting their mean, with the fixed inputs just specified. These
are also centered log probabilities and determine all pairwise log odds. Let \(f(Z)\)
stack the vectors \(\Phi_j(D_j+Z^\top Z)\).

Write \(E=\one\one\T/d\), \(\sym M=(M+M\T)/2\),
\(\cV=\{L=L\T:\ip{L}{E}_{\rm F}=0\}\) and
\(\Pi M=\sym M-\ip{M}{E}_{\rm F}E\). Put \(r_C=d(d+1)/2-1\).
The original Gram contracts over \(s\) token rows. Its increment
\(Z\T Z\) contracts over the \(\nu\) probe rows of \(Z\), one for
each orthonormal perturbation direction in \(U_j\). For example,
at \(d=64\) and \(s=128\) there are 127 earlier positions. Using
all of them gives \(\dim\ker Q_j\T\ge127-64=63\), enough for
\(\nu=2\).

\begin{theorem}[Centered response and reversibility]\label{thm:response}
Suppose the maps \(\Phi_j\) are twice continuously differentiable
near the native Grams and see the Gram only through initial row
normalization. For \(\cJ L=(\dd\Phi_j(D_j)[L])_{j=1}^k\) on \(\cV\),
\begin{equation}\label{eq:response}
 \dd f(0)=0,\qquad
 \cH(X,Y):=\tfrac12\dd^2 f(0)[X,Y]=\cJ\Pi(X\T Y).
\end{equation}
The coefficient tensors of \(\cH\) and \(S_C\) each restrict to
the other exactly when \(\rank\cJ=r_C\). At full rank they have
the same ordinary prices at the same three sites and the same
minimum auxiliary dimension \(\lceil(d^2/r_C)^N\rceil\) for
recovering the regrouped \(N\)-fold tensor power of the full product.
\end{theorem}
\begin{proof}
Work in one call, suppressing its index. For \(Z=sX+tY\)
the Gram increment is
\[
 Z\T Z=s^2 A+stB+t^2F,\qquad
 A=X\T X,\quad B=X\T Y+Y\T X,\quad F=Y\T Y.
\]
Its first differential at zero vanishes. At \(t=0\) the
\(t\)-derivative of \(\Phi(D+Z\T Z)\) is
\(s\,\dd\Phi_{D+s^2 A}[B]\). Differentiating at \(s=0\)
gives \(\dd\Phi_D[B]\) by continuity of the differential.
Thus half the mixed derivative uses \(B/2=\sym(X\T Y)\).
Initial row centering kills \(E\) identically because \(EC=0\). For \(R=(\sym M)C\), one has
\(R+R^\top E=\Pi M\) and \((\Pi M)C=R\). Here \(R+R\T E=\sym M-E(\sym M)E\) and
\(E(\sym M)E=\ip{M}{E}_{\rm F}E\). Hence these are inverse
linear coordinate changes on the respective images. Only an
output map separates the tensors. At full rank a left inverse exists. Otherwise the
output flattening rank drops. In fact
\(X\T Y\) includes every matrix unit by using a single common
nonzero row, so its projections span \(\cV\). This prevents reverse restriction.

The equalities of costs follow by composing restrictions in both
directions and applying Corollary~\ref{cor:wire}. More generally,
at positive rank \(t\) the output cut requires \(m t^N\ge d^{2N}\).
At rank zero no auxiliary dimension suffices.
\end{proof}

\subsection{Which factors can suppress a response?}
For clarity, write \(G(D)\) for the generated head operator in
Section~\ref{sec:inference}. Final scores before softmax are
\(q_j\T G(D)K_j\T/\sqrt d\).
At fixed inputs write \(p_j\) for the final attention vector, \(K_j,V_j\) for keys and
values, and \(B_j\) for the differential from the head output to centered logits. In
row coordinates the contribution of \(L\) is obtained by applying \(B_j\) to
\[
 \frac{q_j^\top\dd G(D_j)[L]}{\sqrt d}
 K_j^\top\big(\diag p_j-p_jp_j^\top\big)V_j .
\]
This follows by differentiating softmax. It isolates the learned metric, observed keys
and values, and the downstream decoder in three separate factors.
In standard scaled dot-product attention the last row uses no earlier query once its
own query and all keys and values are fixed. Its response in Theorem~\ref{thm:response}
is zero. A PLGA head with a constant substituted operator also has zero response.
Conversely, vanishing response on a panel need not imply a constant operator. Key
differences, value projections or downstream maps can erase a change. This intervention
distinguishes computational paths. A change of actual tokens would also change other
paths.
Only the \(d\) entries of \(q_j^\top G(D_j)\) transmit this change to the last head
output. This limits the number of independent measurements per call.

\subsection{A panel with an injective differential}
\begin{theorem}[Generic visibility for untied and tied decoders]\label{thm:witness}
Let \(d\ge3,\ \nu\ge2,\ t=\lfloor d/2\rfloor,\ k=t+1\).
Use a positive-depth PLDR-LLM with the specified PLGA maps,
model width \(D_{\rm m}\) a multiple of \(d\) at least \(2d\), and
vocabulary size at least \(d+k+1\). Assume deterministic evaluation,
positive normalization floors, affine biases and a positive power
base. Rotate adjacent pairs and fix the last coordinate when \(d\)
is odd. Take the connected real analytic parameter family for each
choice below, with the remaining parameters free.

Start each call with \(\nu\) copies of one symbol followed by \(d\)
distinct key symbols. Reserve \(k\) further distinct probe symbols.
The three sets of symbols are disjoint.
\begin{itemize}
\item With an untied output and free matrix bias \(b_W\), end each
call with a different probe. Use a window of at least \(\nu+d+1\).
\item Tie the readout to the embeddings and fix \(b_W=b_a=0\).
Keep the final metric shift and entrywise exponents free. Append
the \(k\) probes in order and end a fresh call at each successive
probe. Use a window of at least \(\nu+d+k\).
\end{itemize}
On each fixed panel the stacked centered-logit differential has
rank \(r_C=d(d+1)/2-1\) on an open dense set in the indicated
family. No smaller panel attains this rank at any parameter.
\end{theorem}
\begin{proof}
Every call factors through the \(d\) coordinates of
\(q_j\T\dd G(D_j)[L]\). For \(d=2t\), \(r_C=dt+t-1\) and \(t\ge2\).
For odd \(d\), \(r_C=d(t+1)-1\). Thus in both cases
\begin{equation}\label{eq:odd-count}
 dt<r_C\le d(t+1),\qquad \lceil r_C/d\rceil=t+1=k .
\end{equation}

\smallskip\noindent\emph{One cyclic test for both parities.}
Index the features modulo \(d\). Let \(V\in\R^{k\times d}\) have
every cyclic window of \(k\) columns invertible. For example, take
\(V_{pi}=x_i^p\), \(0\le p<k\), at distinct real nodes. A linear
combination of rows vanishing on a window is a polynomial of degree
less than \(k\) with \(k\) distinct roots, hence is zero. Signed
probes with explicit bounds are given in Section~\ref{sec:finite-examples}.
Put
\begin{equation}\label{eq:window-kernel}
 B_{ia}=\mathbf 1\{1\le(i-a)\bmod d\le k\},\qquad
 T(L)=V\big(B\odot(LC)\big),\qquad
 \ker(T|_{\cV})=\{0\}.
\end{equation}
Indeed, if \(T(L)=0\), inversion on columns \(a+1,\ldots,a+k\)
of \(V\) gives \((LC)_{ia}=0\) at every selected entry of column
\(a\). For \(u=L\one/d\) this means \(L_{ia}=u_i\).
The reverses of offsets \(t,t+1\) are \(t,t-1\) for even \(d\)
and \(t+1,t\) for odd \(d\). All are selected. By symmetry,
\(u_a=u_{a+t+1}=u_{a+1}\). Every distinct pair occurs in at
least one orientation since one cyclic distance is at most \(t\).
All off-diagonal entries equal the common mean. The diagonal
entries must agree with it by the row sums, and orthogonality
to \(E\) forces the mean to vanish.

\smallskip\noindent\emph{Realization in the key coordinates.}
Since \(k\le d-1\), the centered model space has room for
\(d+k\le 2d-1\) orthonormal key and probe embeddings. Set all
other embeddings to zero. Disable the earlier attention branches,
feed-forward branches and other heads. Unit gains and zero shifts
preserve each nonzero direction up to a known positive scale.
Each nonzero symbol has a fixed position, so projections on the
independent embedding directions can compensate that scale and
invert the rotary maps. Set projection biases to zero. Give key
symbol \(i\) matching rotated key and value \(e_i\), and give
probe \(j\) rotated query \(h v_j\), where \(v_j\T\) is its row
of \(V\) and \(h>0\). All remaining query, key and value
projections vanish. Send the active head isometrically into the
key embedding span.

Set the metric gates to zero, gains to one and left multipliers
to the identity. Use zero shifts except where indicated. In the
untied family take \(b_W=B\), all exponents one and the final
additive bias canceling \(G(0)\). In the tied family use final
metric shift \(\one\) and exponent matrix \(B\). At zero Gram the
argument of \(\psi(z)=z^2/(1+e^{-z})\) in~\eqref{eq:alm} is
then \(B\) or \(\one\one\T\), respectively.
In both cases \(\dd A(0)[L]=cLC\), since the metric normalizations
at zero act on variations by \(C/\sqrt{\eps_j}\) on the right,
\(C^2=C\), and \(c=\prod_j\eps_j^{-1/2}>0\). The last shift
does not affect this derivative. Now \(\psi'(0)=0\),
\(\psi'(1)>0\), and exponent zero gives a constant on a positive
base. For \(I_j=\{j\}\) in the untied panel and \(I_j=\{1,\ldots,j\}\)
in the tied stream (calls numbered from one), continuity gives
\begin{equation}\label{eq:tied-limit}
 D_j=h^2\sum_{p\in I_j}v_pv_p\T,\qquad
 \lim_{h\downarrow0}h^{-1}\operatorname{stack}_{j}
 (q_j\T\dd G(D_j)[L])=c\,\psi'(1)\,T(L).
\end{equation}

\smallskip\noindent\emph{Passage to the logits.}
Scores tend to zero even when \(G(0)\ne0\). The remaining
attention factor is the key-value covariance divided by \(\sqrt d\).
The limiting law gives positive mass to \(0,e_1,\ldots,e_d\), so
every nonzero linear functional has positive variance.
On centered vectors each suffix normalization \(z\mapsto z/a\),
\(a^2=\nrm z_2^2/D_{\rm m}+\eps\), has tangential derivative
\(1/a\) and radial derivative \(\eps/a^3\). The two normalizations
share a radial line. Their product is positive definite, as is
its compression to the key directions. Choose the untied output
to embed those coordinates isometrically in centered vocabulary
space. In the tied case differences between key logits and the
zero-symbol logit read off the same coordinates and survive
vocabulary centering.

By~\eqref{eq:window-kernel} the scaled limit is injective.
A nonzero minor of order \(r_C\) persists at small positive \(h\),
also before scaling. For these fixed calls the minor is real
analytic in the parameters, including the entrywise power on a
positive base. It is nonzero somewhere in each connected family,
so the identity theorem makes its nonvanishing set open and dense.
The choice of nullspace frames drops out of \(\cJ\).
\end{proof}

At \(d=64,\nu=2\) the minimum is 33 calls for 2,079 dimensions.
The sufficient windows have lengths 67 and 99. These lengths
are necessary given the stipulated \(\nu+d\) earlier positions
and, in the tied stream, \(k\) successive endpoints. The symbols
reserved for the probes need not all be distinct from the keys.
We next determine the minimum vocabulary and model width at the
minimum call count under additional assumptions on rotation.

\begin{theorem}[Visibility with repeated symbols]\label{thm:reuse}
Fix \(d\ge3,\ \nu\ge2\). Use the final-layer intervention of
Theorem~\ref{thm:response} with consecutive positions. Allow
a positive integer multiple \(D_{\rm m}\) of \(d\) as model width,
including one head. Let \(v\) denote vocabulary size. Assume a
positive-depth PLDR-LLM with deterministic evaluation, positive
normalization floors and power base, an affine query projection
with free bias, and a final normalization over model coordinates.
Use either an untied readout with free \(b_W,b_a\) or a readout
tied to the embeddings with \(b_W=b_a=0\), free final metric
shift and free entrywise exponents. The remaining model
parameters vary freely in the connected real analytic family.

Rotate adjacent pairs at frequencies \(\omega_j\), fixing the
remaining coordinate for odd \(d\). Assume distinct nodes
\(e^{\pm\mathrm i\omega_j}\), together with 1 for odd \(d\),
and no eigenvalue \(-1\) for relative rotations at offsets
\(1,\ldots,d\). Set \(b=\min(d,D_{\rm m}-1,v-1)\).
Each row of Table~\ref{tab:reuse-panels} admits a fixed panel of \(k\) calls
whose stacked differential has rank \(r_C=(d-1)(d+2)/2\) on
an open dense parameter set in either family. Each call count
is minimal at the displayed dimensions.
\begin{center}\small
\begin{localtable}
\caption{Minimum call counts with repeated symbols.}\label{tab:reuse-panels}
\begin{tabular*}{.90\linewidth}{@{\extracolsep{\fill}}lrrrr@{}}
\toprule
Head dimension \(d\) & \(D_{\rm m}\) & \(v\) & \(b\) & \(k\)\\
\midrule
Even & \(d\)&\(d\)&\(d-1\)&\(d/2+1\)\\
Odd & \(2d\)&\(d+1\)&\(d\)&\((d+1)/2\)\\
Odd, one head & \(d\)&\(d\)&\(d-1\)&\((d+3)/2\)\\
\bottomrule
\end{tabular*}
\end{localtable}
\end{center}
The first two rows attain the least model width and vocabulary
at \(k=\lfloor d/2\rfloor+1\). For separate calls the minimum
generic window is \(d+\nu+1\) positions. For fresh, expanding prefixes ending
at \(k\) successive positions of a single stream the last
requires \(d+\nu+k\) positions. The untied construction uses
separate calls and the tied construction uses the stream.
\end{theorem}
\begin{proof}
A call factors through the active score row of dimension \(d\).
The last normalization kills constant shifts in model coordinates
and vocabulary centering kills one logit direction. Hence
\(kb\ge r_C\) is necessary. Substitution gives
\(k=\lceil r_C/b\rceil\) in each row. At the smallest count
allowed by \(b\le d\), both \(v\) and \(D_{\rm m}\) must be at least
\(1+\lceil r_C/k\rceil\). This is \(d\) for even \(d\) and \(d+1\)
for odd \(d\). Rounding the model dimension up to a multiple of
\(d\) gives the first two rows.

For any fixed sequence set the query weights to zero and take a
bias nonzero in every rotary plane and on any unpaired coordinate.
Passing to complex coordinates gives a Vandermonde array on the
specified nodes, up to nonzero column factors. Thus \(a\)
consecutive earlier queries have rank \(\min(a,d)\) here and
generically, by analyticity of a nonzero maximal minor.
Generically the left nullspace has dimension \((a-d)_+\), which cannot
increase upon restricting the allowed support. This gives both
window bounds, also when the fixed sequence contains repeats.

\smallskip\noindent\emph{Selected entries.}
Write \(q=v-1\). For \(q=d\) use the cyclic test
\eqref{eq:window-kernel}. For \(q=d-1\) index features by
\(0,\ldots,q\). In a binary matrix \(B\) leave column zero empty.
For column \(a>0\) select row zero and \(k-1\) consecutive positive
rows starting at \(a\), cyclically among \(1,\ldots,q\). Take
\(V=\diag(1,V_q)\) where \(V_q\) has \(k-1\) rows and every
window of \(k-1\) columns is invertible. Distinct real Vandermonde
nodes suffice, or take the signed matrix of
Section~\ref{sec:finite-examples}, with \(V_2=I_2\).

Suppose \(L\in\cV\) and \(V(B\odot(LC))=0\). Inverting each
window gives \(L_{ia}=u_i\) on selected entries, where
\(u=L\one/d\). In particular \(L_{0a}=L_{a0}=u_0\) for \(a>0\),
so the first row sum gives \(L_{00}=u_0\). Every diagonal with
positive index is selected. Since \(k-2\ge\lfloor q/2\rfloor\), every
distinct positive pair is selected in at least one orientation.
By symmetry each entry is therefore one of the means. If the
largest mean exceeded \(u_0\), a row attaining it would average
entries at most that large, including the strictly smaller
\(u_0\). This is impossible. The minimum gives the reverse
inequality. Thus every entry equals \(u_0\) and
\(\ip L E_{\rm F}=0\) forces \(L=0\).

\smallskip\noindent\emph{Queries and values.}
Give symbol zero embedding zero and give the other \(q\) symbols
orthonormal centered embeddings. Disable earlier attention,
feed-forward branches and inactive heads. With unit gains and
zero shifts the \(q+1\) token states remain affinely independent.
Start with \(\nu+d-q\) zeros followed by \(1,\ldots,q\).
Append probes \(1,\ldots,k\) separately or successively as stated,
using \(1,2,0\) when \(d=3,q=2\). The indicated endpoints have
the required window lengths.

Since the probes are distinct, the affine query map can prescribe
\(hV_{j,:}\) after rotation at endpoint \(j\), with \(h>0\).
Assign zero to unprescribed symbols. The prescribed vectors are linear in \(h\). Even repeated
occurrences have queries of size \(O(h)\), so all Grams are \(O(h^2)\).
For each positive symbol prescribe the corresponding active
basis vector as value and as rotated key at its first occurrence.
Use coordinates \(1,\ldots,q\) for these vectors and assign zero
key and value to symbol zero. Send active value coordinates
isometrically into the embedding span.

\smallskip\noindent\emph{Passage to logits.}
Disable the metric branches and take unit gains and identity left
multipliers. Use zero shifts except as follows. In the untied
case take \(b_W=B\), powers one and choose \(b_a\) to cancel
\(G(0)\). In the tied case use final metric shift \(\one\) and
powers \(B\). At zero Gram each metric normalization differentiates by
right multiplication by \(C/\sqrt{\eps_j}\). Since \(C^2=C\),
their product is a positive multiple of row centering. Since
\(\psi'(0)=0,\ \psi'(1)>0\) and exponent zero gives a constant,
\(\dd G(0)[L]\) is a positive multiple of \(B\odot(LC)\).
Dividing the stacked rows \(q_j^\top\dd G(D_j)[L]\) by \(h\)
and taking \(h\downarrow0\) gives the selected test up to that
factor. When \(q=d-1\) the unused column is zero in this limit.

Scores tend to zero. At uniform attention let \(p\) be the vector
of masses of the positive symbols and \(\bar K\) the matrix of
their conditional mean keys in active coordinates, one per column.
The active key-value covariance is
\(\bar K(\diag p-pp\T)\). Its right factor is positive definite. Its quadratic form
at \(z\) is the variance of the values \(0,z_1,\ldots,z_q\),
with positive mass on each symbol.
Unrepeated columns of \(\bar K\) are identity columns.
A repeated positive symbol occurs twice at offset \(q\) in the
stream, or at a single offset in \(\{1,\ldots,q\}\) in a
separate call. Expanding along the unrepeated columns leaves a
principal minor of \((I+R_\delta)/2\), where \(R_\delta\) is
the common relative rotation for the repeated symbols in that
call. For \(x\ne0\),
\[
 x\T(I+R_\delta)x=\tfrac12\nrm{x+R_\delta x}_2^2>0 .
\]
This also holds on coordinate subspaces, proving nonsingularity.

The residual and active output lie in the centered embedding
span. Each suffix normalization there has tangential and radial
derivatives \(1/a\) and \(\eps/a^3\), respectively, for
\(a^2=\nrm x_2^2/D_{\rm m}+\eps\). Both are positive. Choose
the embedding readout also when it is free. Differences from the
zero-symbol logit then read the span injectively.
An \(r_C\)-minor of the scaled differential is nonzero in the
limit, hence also at small positive \(h\) before scaling.
Analyticity on the connected family completes the proof.
\end{proof}

At \(d=64,\nu=2\), the one-head construction needs only
64 symbols and model width \(D_{\rm m}=64\) to attain the minimum
of 33 calls. The trained models in Section~\ref{sec:pilot} have
14 heads and \(D_{\rm m}=896\). In either setting, a 128-token
prefix leaves at least \(127-64=63\) null directions. Generic
full rank gives no guarantee that the stacked differential
\(\cJ\) is well conditioned at trained weights.

\subsection{Sensitivity and output compression}\label{sec:compression}
\begin{theorem}[Output spectrum and compression]\label{thm:bottleneck}
Give \(\cV\) the Frobenius metric. Let \(\sigma_i\) be the singular values of \(\cJ\),
using the same scaling of logit coordinates across calls. The nonzero singular values
of the output flattening of \(\cH\) are \(\sqrt{\nu}\,\sigma_i\). If \(\cH\ne0\), set
\(p_i=\sigma_i^2/\sum_j\sigma_j^2\). The minimum squared relative Frobenius error from
a linear output bottleneck of \(b\) coordinates is
\[
                 1-\sum_{i=1}^{b}p_i^\downarrow .
\]
Pad the list by zeros. On \(N\) copies use the same rule with the sorted product law
\(p^{\otimes N}\). The optimal asymptotic cost in bits per copy for vanishing error is
the entropy \(h(p)=-\sum_i p_i\lb p_i\).

\end{theorem}
\begin{proof}
In orthonormal coordinates the map \(M\mapsto\Pi M\) has orthonormal rows. The token
contraction repeats this matrix on \(\nu\) disjoint blocks. The output flattening times
its transpose is therefore \(\nu\cJ\cJ^\top\). Orthogonal projection onto the leading
left singular space is optimal by the singular value decomposition. Indeed, every linear factorization
through \(b\) coordinates lands in a subspace of dimension at most
\(b\). Orthogonal projection there is the best approximation with
that image, and its squared energy is at most the sum of the
largest \(b\) squared singular values. Products multiply singular values. Typical words
have mass approaching one and probability between \(2^{-N(h\pm\epsilon)}\). Keeping the
typical set suffices. A set of rate strictly below entropy has vanishing mass by the
upper bound on each typical probability.

Here typicality follows by the law of large numbers applied to
\(-\lb p_i\) on the positive support. For each fixed tolerance
\(\epsilon>0\) at most \(2^{N(h+\epsilon)}\) typical words are needed.
Let the tolerance decrease in steps after the omitted mass falls
below the current tolerance.
\end{proof}

A wire for exact recovery supplies a missing resource. Compression
of a response uses the chosen output metric and can be inexpensive
even at full rank. The following special case makes the distinction
measurable.
For a symmetric unit Frobenius direction \(W\in\cV\), project the input of \(\cJ\) onto
its span. The resulting response takes values in at most one dimension,
\[
 \cH_W(X,Y)=(\cJ W)\,\langle W,X^\top Y\rangle_F.
\]
For \(\nf{\cJ}>0\), orthogonal projection and the flattening identity
of Theorem~\ref{thm:bottleneck} give
\[
  \frac{\nf{\cH-\cH_W}^2}{\nf{\cH}^2}
  =1-\frac{\|\cJ W\|_2^2}{\nf{\cJ}^2}.
\]
Indeed, the total squared norm is \(\nu\nf{\cJ}^2\) and the
projection retains \(\nu\|\cJ W\|_2^2\). If \(\cJ W=0\),
the approximating tensor vanishes and the relative error is one.

The price calculation requires \(\cJ W\ne0\). In this case
every ordinary Euclidean price gives
\[
 H(\cH_W)=\ell_{12}\lb(\nu\,\rank W).
\]
An output functional sends \(\cJ W\) to one and a linear map restores
it. In row order the remaining matrix has \(\nu\) disjoint copies of
\(W\). Its image is the direct sum of their images, so
\begin{equation}\label{eq:probe-rank}
 \rank(I_\nu\otimes W)=\nu\,\rank W .
\end{equation}
Changes of basis on the two inputs and restriction to their
supports give a wire of this rank. This calculation
prices a specific approximation. It does not minimize over all tensors of that price.

\smallskip\noindent\emph{Cheaper inputs for one output direction.}
For a direct price comparison, let \(A\) be the output flattening of \(\cH\ne0\),
and let \(\nf B=1\) for a bilinear coefficient matrix \(B\). Least squares chooses
\(y=A\operatorname{vec}B\) in \(y(\operatorname{vec}B)\T\). Write \(p_1\ge p_2\) for
the two leading eigenvalues of \(A\T A/\nf A^2\). If \(V_1\) is a unit leading right
singular direction of \(\cJ\), the repeated token blocks give a leading unit
eigenvector reshaped as \(T=I_\nu\otimes V_1/\sqrt\nu\). Thus for \(\rank B\le b\),
\[
 \frac{\nrm{A\operatorname{vec}B}_2^2}{\nf A^2}
 \le p_2+(p_1-p_2)|\ip{B}{T}_{\rm F}|^2
 \le p_2+(p_1-p_2)\sum_{j\le b}\sigma_j(T)^2 .
\]
The first bound resolves the vector along \(T\) and its orthogonal complement. For
the second, project \(T\) onto the column space of \(B\) and apply Cauchy--Schwarz
and singular-value truncation.

For \(\nu=2,\ b=3\) the sum is \(\sigma_1(V_1)^2+\sigma_2(V_1)^2/2\). A nonzero
single-output factor is equivalent by local maps to a wire of the matrix rank, so it
has price \(\lb\rank B\) at unit input separation. When \(W\) has rank two, the
projected model has \(\rank(I_2\otimes W)=4\), so every cheaper competitor in this
class has rank at most three. For unit rank-one \(W=\pm uu\T\) in \(\cV\), we have
\(\nrm u_2=1\) and \(u\perp\one\). The maximum squared overlap with \(V_1\) is
\(\op{CV_1 C}^2\) by the symmetric Rayleigh principle.

\smallskip\noindent\emph{Allowing every output direction.}
Set \(\nu=2\), \(d\ge3\) and \(\cH\ne0\). Place the three sites on a
unit equilateral triangle. Fix a compatible calibrated ordinary real
price \(H\) on the plane and charge it once for the entire candidate tensor
\(T\) in the format of \(\cH\). If \(H(T)<2\), each input flattening
has rank at most three by Lemma~\ref{lem:price-cut}, since
\(\lb 4=2\). The zero candidate has zero gain and can
be treated separately. For a rank-two \(W\) with \(\cJ W\ne0\),
the two-bit model \(\cH_W\) therefore admits a comparison with every
strictly cheaper tensor, even one with several output directions.

Represent the rows of \(\cJ/\nf{\cJ}\) by symmetric matrices
\(F_i\in\cV\) in the Frobenius metric. The slices of the unit response
are \(A_i/\sqrt2\) with \(A_i=I_2\otimes F_i\), since
\(\sum_i\nf{F_i}^2=1\). Let \(P,Q\) be orthogonal projections onto
the spans of the columns and rows, respectively, of all slices of
\(T\). The best tensor supported there is the orthogonal projection
of the response onto that product of spaces. Consequently, for
\(D_0=\sum_i F_iF_i\T\) with eigenvalues in decreasing order,
\begin{equation}\label{eq:input-cut}
\begin{aligned}
 G(T)&:=1-\frac{\nf{\cH-T}^2}{\nf{\cH}^2}
 \le \tfrac12\sum_i\nf{P A_i Q}^2\\
 &\le \tfrac12\tr\bigl(P(I_2\otimes D_0)\bigr)
 \le \lambda_1(D_0)+\tfrac12\lambda_2(D_0).
\end{aligned}
\end{equation}
The middle inequality drops the right projection. In an eigenbasis,
the diagonal of \(P\) lies in \([0,1]\) and sums to at most three.
The three largest eigenvalues of \(I_2\otimes D_0\) count the first
eigenvalue of \(D_0\) twice and its second once.

For an alternative retaining both projections put
\(\cL(X)=\sum_i F_i X F_i\T\) on all real \(d\times d\) matrices.
Then \(\sum_i\nf{P A_i Q}^2=\ip{P}{\cL^{[2]}(Q)}_{\rm F}\),
where \(\cL^{[2]}\) applies \(\cL\) to each of the four blocks.
Indeed \(P^2=P\), \(Q^2=Q\) and
\(\sum_i A_i Q A_i\T=\cL^{[2]}(Q)\). The block action preserves
the induced operator norm. Cauchy--Schwarz and
\(\nf P,\nf Q\le\sqrt3\) give
\begin{equation}\label{eq:power-cut}
 G(T)\le\tfrac32\nrm{\cL}_{\mathrm F\to\mathrm F}
       \le\tfrac32\nf{\cL^8}^{1/8}.
\end{equation}
Symmetry of each \(F_i\) makes \(\cL\) self-adjoint, so the eighth
power of its norm equals the norm of its eighth power, bounded by
the Frobenius norm of the representing matrix. Its entries before
taking powers are \(\cL_{(a,c),(b,d')}=\sum_i F_{i,ab}F_{i,cd'}\).
This is a rearrangement of the normalized right Gram in full matrix
coordinates. Thus separate output isometries on each call preserve
both bounds. Section~\ref{sec:output-checks} gives a refinement using
the projection constraints.

\smallskip\noindent\emph{A bound retaining both supports.}
Enlarge the two supports to rank three, still denoting the
orthoprojectors by \(P,Q\). Projection onto the larger spaces
can only increase the best gain. Suppose on the full matrix
space, in the order of self-adjoint forms, that
\[
 -bI\preceq\cL\preceq aI+Z\ip Z{\cdot}_{\rm F},\qquad Z=Z\T .
\]
Write \(S=(P+Q)/2,\ D=(P-Q)/2\) and
\(B(S)_{uv}=\ip Z{S_{uv}}_{\rm F}\) on the four blocks.
Self-adjointness cancels the cross terms in the pairing, while
\(\nf S^2+\nf D^2=3\) by the parallelogram identity. Hence
\begin{equation}\label{eq:support-split}
\begin{aligned}
 2G(T)&\le \ip S{\cL^{[2]}(S)}_{\rm F}
              -\ip D{\cL^{[2]}(D)}_{\rm F}\\
      &\le 3b+(a-b)\nf S^2+\nf{B(S)}^2 .
\end{aligned}
\end{equation}
This estimate permits indefinite \(Z\) and repeated eigenvalues.

Write \(P=UU\T,\ Q=VV\T\) with orthonormal columns.
The Gram of \([U\,V]/\sqrt2\) has diagonal blocks \(I_3/2\)
and cross block \(U\T V/2\). A singular value decomposition of
the cross block reduces the Gram to three two-dimensional
problems. Since reversing the factors preserves nonzero eigenvalues,
the eigenvalues of \(S\), padded or truncated at six, are
\[
 s(x)=(x_1,x_2,x_3,1-x_3,1-x_2,1-x_1),\qquad
 1\ge x_1\ge x_2\ge x_3\ge1/2 ,
\]
where \(2x_j-1=\sigma_j(U\T V)\).

Dualize \(\nf{B(S)}\) against a symmetric \(2\times2\) matrix
\(Y\) of unit Frobenius norm. This suffices since \(B(S)\) is
symmetric. The pairing is \(\ip{Y\otimes Z}S_{\rm F}\).
Its absolute value is at most the dot product of \(s\) with
the six largest products in the two decreasing lists
\(\sigma_u(Y)\sigma_j(Z)\). To see this, expand in orthonormal
eigenbases of the two symmetric matrices and replace the signed
eigenvalues of \(Y\otimes Z\) by their magnitudes. The squared
overlaps of the bases have all row and column sums one. Thus the
sum along the first \(j\) directions of \(S\) is bounded by
the \(j\) largest magnitudes, since each receives weight at most
one and the weights sum to \(j\). Multiply each partial sum bound
by \(s_j-s_{j+1}\), with \(s_7=0\), and add.

Fix an interleaving and take decreasing caps \(z_j\ge\sigma_j(Z)\)
for \(1\le j\le6\), padding by zeros when needed. For list \(u\)
let \(q_u\) sum \(s_i z_j\) over positions \(i\) assigned to it,
where \(j\) counts occurrences of that list through \(i\).
The bound becomes \(\sum_u\sigma_u(Y)q_u\le\nrm q_2\).
All orders are covered by the 32 binary words of length six
starting with zero, up to exchanging the lists.

For each word both \(s\) and \(q\) are affine on the tetrahedron
of ordered \(x\). On a simplex in it, form
\[
 K(v,w)=\tfrac12\big[3b+(a-b)s(v)\cdot s(w)+q(v)\cdot q(w)\big]
\]
at every pair of vertices, including equal vertices. At barycentric
weights \(\lambda_v\) the gain bound for this word equals
\(\sum_{v,w}\lambda_v\lambda_w K(v,w)\), hence is at most the
largest entry even if \(a<b\). Bisection of a longest edge replaces
a simplex by two covering it. Maximizing over leaves and words
therefore gives a finite upper bound. The calculation on
p.~\pageref{par:fixed-rows} uses rational arithmetic.

\smallskip\noindent\emph{Why rank two can occur.} The derivative of a scalar readout of
one centered Gram row has a symmetric coefficient \(\sym(e_i z^\top)\) with
\(z^\top\one=0\), of rank at most two. A sum across rows need not obey this bound. The
single-row control in Section~\ref{sec:pilot} tests that simpler explanation.

\smallskip\noindent\emph{A single perturbation in a random direction.}
The two inputs to the mixed response can vary independently.
For a single earlier-query intervention \(\epsilon U_jZ\) the
Gram increment is \(\epsilon^2 Z\T Z\). Under the hypotheses of
Theorem~\ref{thm:response}, the coefficient of \(\epsilon^2\) in
the logit change is \(\cJ L\) with \(L=\Pi(Z\T Z)\). The input
before projection is positive semidefinite. Its mean matters when
we assess approximation under a probability law.

Use independent standard normal entries in \(Z\in\R^{\nu\times d}\)
in the orthonormal frames of Section~\ref{sec:response}.
For any linear map \(D\) from \(\cV\) to a finite-dimensional
Euclidean space,
\begin{equation}\label{eq:diagonal-moment}
 \E L=\nu C,\qquad
 \E\nrm{DL}_2^2=2\nu\nf D^2+\nu^2\nrm{DC}_2^2.
\end{equation}
Indeed \(\Pi I=C\). For \(A,B\in\cV\), projection preserves
the inner products with \(A,B\). Each row \(z\T\) contributes
the quadratic forms \(z\T A z,z\T B z\). In their product
the fourth moment of the entries is the sum over three pairings,
since odd moments vanish, distinct entries are independent with
variance one and a standard normal has fourth moment three.
One pairing gives \(\tr A\,\tr B\), the product of the means.
The other two each give \(\tr(AB)\) by symmetry. Independence
across rows gives covariance \(2\nu\ip AB_{\rm F}\). Summing the
variance and squared mean for each output coordinate proves
\eqref{eq:diagonal-moment}.

For unit \(W\in\cV\), set \(W^*L=\ip WL_{\rm F}\),
\(q=\cJ W,\ r=\cJ C,\ e=\nf{\cJ}^2>0\) and
\(a=\ip WC_{\rm F}=\tr W\). Apply~\eqref{eq:diagonal-moment}
to \(\cJ-yW^*\) and \(\cJ\). The fractional reduction in
expected squared error from using \(yW^*\) in place of zero is
\begin{equation}\label{eq:diagonal-gain}
 g_\nu(y)=
 \frac{2\ip{y}{2q+\nu a r}-(2+\nu a^2)\nrm y_2^2}
      {2e+\nu\nrm r_2^2},
 \qquad y_{\rm opt}=\frac{2q+\nu a r}{2+\nu a^2}.
\end{equation}
Here \(\nf{\cJ-yW^*}^2=e-2\ip yq+\nrm y_2^2\) and
\((\cJ-yW^*)C=r-ay\). Completing the square gives the unique
maximizer displayed. For the centered input \(L-\nu C\), the
mean term vanishes. The optimum then occurs at \(q\), restoring
the mixed fraction \(\nrm q_2^2/e\) exactly. The Gaussian law
specifies a diagnostic of the local response. Token substitutions
may change keys, values and other paths at the same time.

\section{Geometry of the learned rows}\label{sec:rows}

\subsection{Two placements of the same labels}
We now keep the labels \(a=1,\ldots,d\) but move their sites from columns
of \(Q\) to rows of \(A\). The site dimension changes from \(s\) to \(d\).
Distances in the latter configuration give a genuine Euclidean
pseudometric on the labels, even when \(A\) itself has negative entries.
Two labels have distance zero exactly when their rows coincide.

For any matrix \(X\) with \(d\) rows \(x_a\), write
\[
 \EE(X)=\nf{CX}^2,\qquad h_{ab}(X)=\nrm{x_a-x_b}_2,\qquad
 w_X=W(\{x_1,\dots,x_d\}).
\]
The first quantity is the absolute row energy of
\cite[Vol.~I, Eq.~(7.6)]{G26d}. The distance \(h_{ab}(X)\) prices
a bit shared by two rows. The normalized mean width \(w_X\) of
the row configuration prices a bit shared by all \(d\) rows.

\begin{proposition}[Pairwise and common labels]\label{prop:width}
For every such \(X\),
\begin{equation}\label{eq:rows}
 \EE(X)=\frac1d\sum_{a<b} h_{ab}(X)^2,\qquad
 \sqrt{\frac{2\EE(X)}{d-1}}\le w_X\le\sqrt{\pi\EE(X)}.
\end{equation}
In particular, for fixed \(d\), the common-label price tends to zero
exactly when the absolute row energy tends to zero.
\end{proposition}

\begin{proof}
Expanding the sum of squared differences gives \(d\sum_a\nrm{x_a-\bar x}_2^2\),
where \(\bar x\) is the mean row \cite[Vol.~I, Lemma~7.1]{G26d}.
A common label restricts to any pair. Thus its price is at least the
largest pair distance, which dominates their root mean square.
For the upper bound let \(z_a=\ip{g}{x_a-\bar x}\).
By Gaussian symmetry and~\eqref{eq:width},
\[
 w_X=\frac{\sqrt{2\pi}}2\,\E(\max_a z_a-\min_a z_a)
 \le\sqrt\pi\,\E\nrm z_2
 \le\sqrt{\pi\,\E\nrm z_2^2}
 =\sqrt{\pi\EE(X)}. \qedhere
\]
\end{proof}

These estimates suffice to detect collapse. For the sharp population
constants see the width-to-energy comparison in
Section~\ref{sec:synthetic-states} (p.~\pageref{sec:ratio}). For 64 rows of positive total energy the ratio
\(w_X/\sqrt{\EE(X)}\) ranges over \([1/4,3/2]\).

The lower estimate factors through the diameter,
\(\sqrt{2\EE(X)/(d-1)}\le\diam X\le w_X\).
Mean width can distinguish configurations even at the same energy and
diameter. Take the four rows \(\{\pm e_1,\pm v/2\}\) in \(\R^4\).
For \(v=e_1\) and \(v=e_2\) the mean is zero, the energy is \(5/2\)
and the diameter is \(2\). The first hull is a segment of length
\(2\). The second is a rhombus of side \(\sqrt5/2\), so its mean width,
half the perimeter, is \(\sqrt5\).

Fixing the row count matters. With even \(d\), half the rows at each
of \(\pm e_1/\sqrt d\) have \(w_X=2/\sqrt d\to0\) and \(\EE=1\).
A normalized row fraction \(\EE(X)/\nf X^2\) for \(X\ne0\) depends
additionally on the common component.

\subsection{Propagation through the learner}
The row energy at the entrance of the normalization admits an exact
expression in the unanchored distances. Set \(K_c=CDC=(QC)\T(QC)\).
Before applying the radial factor in~\eqref{eq:ln},
\begin{equation}\label{eq:gram-energy}
 \EE(DC)=\nf{K_c}^2=\tfrac14\nf{C\Delta C}^2
       =\sum_j \sigma_j(QC)^4 .
\end{equation}
In particular, a translation can preserve the energy of \(DC\) and
still change the normalization of its individual rows. This is why an
energy estimate alone cannot reconstruct \(U\).

For a Lipschitz row map, \cite[Vol.~I, Prop.~25.5, Eq.~(25.10)]{G26d} already
bounds the mean squared deviation of the output by that of the input
times the squared Lipschitz constant. Multiplying by \(d\) gives the
first inequality below. Here a bound on the finitely many secants of
one call suffices. The next step retains the two normalization factors
for each pair of rows.

\begin{theorem}[A bound from input distances to output prices]\label{thm:transfer}
Suppose the distance between the images of any two rows of \(U\)
under \(\phi_\theta\) is at most \(L\ge0\) times their Euclidean distance.
Write \(x_i=(DC)_{i,:}\) and \(a_i=\sqrt{\nrm{x_i}_2^2/d+\varepsilon}\).
Then
\begin{equation}\label{eq:sensitivity}
 \EE(A)\le L^2\EE(U)
 \le \frac{L^2\nrm\gamma_\infty^2}{d}
    \sum_{i<j}\frac{\nrm{x_i-x_j}_2^2}{a_i a_j}
 \le \frac{L^2\nrm\gamma_\infty^2}{4\varepsilon}\nf{C\Delta C}^2 .
\end{equation}
Fix a tensor \(T\ne0\) with one leg of dimension \(n_a\) at each
row \(a\) and set \(b_a=\lb n_a\). Choose the isometry-invariant
price system of \cite[Thm.~6.1]{EG}. For any two placements of these
same legs by the rows of \(A,A'\),
\begin{align}
 |H(T;A)-H(T;A')|
   &\le \nrm b_2\,\nf{C(A-A')},\label{eq:transport}\\
 0\le H(T;A)&\le \nrm b_2\sqrt{\EE(A)}.\label{eq:allprices}
\end{align}
\end{theorem}

\begin{proof}
Apply the hypothesis to each pair in~\eqref{eq:rows}. To estimate
\(\EE(U)\), expand both squares below and substitute
\(\nrm{x_i}_2^2=d(a_i^2-\varepsilon)\), and likewise for \(j\). The
inner products cancel and leave
\[
 \nrm{x_i-x_j}_2^2-a_i a_j\nrm{x_i/a_i-x_j/a_j}_2^2
 =d(a_i-a_j)^2\left(1+\frac{\varepsilon}{a_i a_j}\right)\ge0 .
\]
The shifts cancel in each difference and the gains multiply its norm
by at most \(\nrm\gamma_\infty\). Summing proves the middle inequality.
Finally \(a_i a_j\ge\varepsilon\), and the unweighted sum divided by
\(d\) is \(\EE(DC)=\nf{C\Delta C}^2/4\) by~\eqref{eq:gram-energy}.

Translate each placement separately to mean zero. This preserves the
chosen prices. The transport inequality \cite[Eq.~(2.2)]{EG} bounds their
difference by the sum over legs of \(b_a\) times the distance moved.
Cauchy--Schwarz gives~\eqref{eq:transport}. All legs at the origin have
price zero, giving~\eqref{eq:allprices}.
\end{proof}

\smallskip\noindent\emph{A direct comparison of common labels.}
For the common bit, the secants of Theorem~\ref{thm:transfer} give a
bound that keeps the width itself. Let
\(a_*=\min_{i<j}\sqrt{a_i a_j}>0\). Then
\begin{equation}\label{eq:widthtransfer}
 w_A\le L w_U\le\frac{L\nrm\gamma_\infty}{a_*}w_{DC}
             =\frac{L\nrm\gamma_\infty}{a_*}w_{CDC}.
\end{equation}
Indeed, the centered Gaussian vector \(Xg\) has increment variances
\(\E\bigl[((Xg)_i-(Xg)_j)^2\bigr]=h_{ij}(X)^2\). The secant hypothesis bounds these variances for \(A\)
by those for \(LU\). The radial identity above gives
\(h_{ij}(U)\le\nrm\gamma_\infty h_{ij}(DC)/\sqrt{a_i a_j}\).
The finite Sudakov--Fernique inequality \cite[Thm.~1.1]{Ch05}
orders expected maxima under just these increment comparisons.
Apply it twice and use~\eqref{eq:width}. Centering the rows of \(DC\)
translates them all by the same vector, proving the equality.

Example~\ref{ex:translation} illustrates the role of \(a_i a_j\).
For \(Q=(0,1)\) the rows of \(U\) tend to \(0,(-1,1)\) as
\(\varepsilon\downarrow0\). For \(Q'=(1,2)\) both rows tend to
\((-1,1)\). With unit gains and zero shifts this gives
\(\EE(U)\to1\) and \(\EE(U')\to0\) at identical \(\Delta\).
For \(Q'\) the squared distance of the two rows of \(D'C\) is \(1/2\)
and \(a_1a_2\to1/2\). With \(L=1\), the weighted upper bound
in~\eqref{eq:sensitivity} thus tends to \(1/2\). It distinguishes
the two inputs but leaves a gap to zero. The discarded term
\(d(a_1-a_2)^2(1+\varepsilon/(a_1a_2))\) in the radial identity
accounts for this gap.

For the isometry-invariant system, an orthogonal transformation of the
second placement preserves its price. Applying~\eqref{eq:transport}
to \(A,A'R\) and minimizing over the compact group \(O(d)\) gives
\[
 |H(T;A)-H(T;A')|\le \nrm b_2\min_{R\in O(d)}\nf{CA-CA'R}.
\]
This freedom concerns the placement of the fixed tensor \(T\).
The readout operates in learned coordinates and need not respect
the same symmetry.

The format matters because \(\nrm b_2\) can grow. At fixed row count,
testing the one common bit suffices to detect collapse. Treating a
nonzero \(A\) as a coefficient matrix on two fixed sites a unit apart
instead gives price \(\lb\rank A\). For \(A=\one\one\T+\eta I_d\),
\(\eta>0\), this price stays at \(\lb d\) as
\(\EE(A)=(d-1)\eta^2\to0\).

\subsection{What could produce the observed concentration?}
The bound on \(\sqrt{\EE(A)}\) obtained by replacing every \(a_i a_j\)
by \(\varepsilon\) carries a factor \(1/\sqrt{\varepsilon}\), already
\(10^3\) for \(\varepsilon=10^{-6}\). Retaining the observed denominators
can help, but contraction requires separate control of the row map.
Gokden analyzes three mechanisms in \cite[Vol.~I, \S4.4]{G26d}.
Rotary averaging suppresses some components of a \emph{fixed} second
moment. Concentration of \(D/s\) about the resulting average is conditional
on a sampling model, including independence, bounded queries and a
common pre-rotation second moment. The actual input is \(\rho(D)\).
Finally, contraction of the composite row map on the visited inputs
can reduce their spread even if individual blocks expand some directions.

For the released v51-SOC-110M-5 checkpoint, \cite[Vol.~II, App.~B.1.2, p.~222]{G26d}
reports a within-head ratio of row variance to entry variance of
approximately \(4\times10^{-13}\) for \(A\). This is direct evidence of
\emph{relative} row agreement. Proposition~\ref{prop:width} uses the
absolute spread \(\nf{CA}^2\). Even rank one alone allows maximal
relative spread in the sense that \(A=uv\T\) with \(u,v\ne0\) and
\(u\perp\one\) has \(CA=A\).

The sample comprised eight prompts crossed with five layers and fourteen
heads \cite[Vol.~II, App.~B.1.1, B.1.2, B.1.6]{G26d}. All 560 combinations gave numerical
rank one for \(A\) at threshold \(64\epsilon_{\rm f32}\sigma_1\).
The median numerical rank of \(\AL\) was \(62.5\) of \(64\).
At 128 sampled rows per layer the largest composite Jacobian norm was
\(3.6\times10^{-7}\), while a single unit reached \(20.8\).
For the secants in \cite[Vol.~II, App.~B.1.6, p.~224]{G26d}, 1,000 draws were attempted
within prompts and 1,000 across prompts. Exclusions included coincident
prompt indices and denominators below \(10^{-12}\). Of the 765
within-prompt and 694 cross-prompt pairs retained, about \(95\%\)
had \(\nrm{\phi_\theta(u)-\phi_\theta(v)}_2/\nrm{u-v}_2=0\)
at floating-point resolution. The other ratios were at most
\(4.6\times10^{-6}\). Neither these samples nor sampled Jacobians
control all pairs.

\smallskip\noindent\emph{What saved pairs can establish.}
Theorem~\ref{thm:transfer} requires a bound for every pair.
A deterministic function sends identical inputs to identical outputs,
but rounding its inputs and outputs separately can erase a distinction
only on the input side. Separate counts of repeated rows cannot tell
whether the same pairs coincide in both arrays.

In this diagnostic let \(U,A\) denote the recorded arrays, viewed as
real matrices. Write \(u_{ij}=h_{ij}(U)\), \(a_{ij}=h_{ij}(A)\) for
\(i<j\). Put
\[
 P=\{(i,j):u_{ij}>0\},\qquad
 Z=\{(i,j):u_{ij}=0,\ a_{ij}>0\},\qquad
 L_+=\max_{(i,j)\in P}a_{ij}/u_{ij},
\]
with \(L_+=0\) if \(P\) is empty. For finite \(L\ge0\),
\begin{equation}\label{eq:recorded-bound}
 \bigl(\forall i<j,\ a_{ij}\le L u_{ij}\bigr)
 \quad\Longleftrightarrow\quad
 Z=\varnothing\ \text{and}\ L\ge L_+ .
\end{equation}
Indeed, on \(P\) divide by \(u_{ij}\). On the remaining pairs the
right side of the inequality is zero, forcing \(a_{ij}=0\).
When both sets are empty, zero works on the records but tells us
nothing about distinct inputs.

Even with conflicting pairs, splitting the pair sum in~\eqref{eq:rows}
and using \(a_{ij}\le L_+u_{ij}\) only on \(P\) gives
\begin{equation}\label{eq:recorded-energy}
 \EE(A)=\frac1d\sum_{(i,j)\in P}a_{ij}^2+R^2
 \le L_+^2\EE(U)+R^2,\qquad
 R^2=\frac1d\sum_{(i,j)\in Z}a_{ij}^2 .
\end{equation}
Thus \(w_A\le\sqrt{\pi(L_+^2\EE(U)+R^2)}\). A nonempty \(Z\)
invalidates the increment comparison for \(w_A\le L_+w_U\)
in~\eqref{eq:widthtransfer}.

For example, take \(v=e_1\in\R^3\),
\(U=(0,0,1)\T v\T\) and \(A=(1,-1,0)\T v\T\).
The two pairs involving row three have ratio one. The other pair
has input distance zero and output gap two. Hence \(L_+=1\) yet
\[
 \EE(U)=2/3,\qquad R^2=4/3,\qquad \EE(A)=2,\qquad
 w_U=1,\quad w_A=2 .
\]
Equality holds in~\eqref{eq:recorded-energy}, and the two widths
are the segment lengths. Starting from \((0,2^{-26},1)\T v\T\) in
binary64 gives maximum \(2^{27}\). Rounding just this input to
binary16 gives the displayed example. This tests the diagnostic
without assuming that a decoder reaches these arrays.

At each call, layer and head, record the checkpoint, computation
precision, both storage formats and \(\nf{CA}\). Count distinct rows,
repetitions and equal pairs in each array. Inspect all \(\binom d2\)
pairs (\(2{,}016\) at \(d=64\)) without a positive cutoff. Report
\(L_+\), whether \(P\) is empty, the number of zero ratios on \(P\),
\(|Z|\), the largest output gap on \(Z\) (zero if empty) and \(R\).
If \(|Z|>0\), mark the bound for all pairs unavailable. These
measurements use the outputs and give no bound on unseen inputs.
Classify equal rows by their stored coordinates. For a nonzero difference
\(v\), scale by \(\max_j|v_j|\) before accumulating its length.
Retain both length scales through division, since even correctly rounded
subnormal lengths can give a poor quotient. Equations
\eqref{eq:recorded-bound} and~\eqref{eq:recorded-energy} concern exact
distances on the stored data. A floating-point estimate of \(L_+\)
carries no guarantee of upward rounding.

A complementary identity in \cite[Vol.~I, Thm.~7.2, Eq.~(7.10)]{G26d} locates the effect of the
last normalization. If \(Y\) contains the normalized rows just before its
affine part, then
\[
    A=Y\diag(\gamma_8)+\one\beta_8\T,\qquad
    \EE(A)=\sum_k\gamma_{8,k}^2\,\nrm{(CY)_{:,k}}_2^2 .
\]
Small lengths can reflect reduced input spread to the affine step or
small learned gains in the directions that still vary. This decomposition
is descriptive. A causal comparison would require an intervention.

\subsection{One row map for all contexts}\label{sec:common}
Fix the checkpoint, layer and head. Let \(A_k=A(x_k)\in\R^{d\times d}\)
be the generator on each of \(m\ge1\) contexts. We now place the
\emph{indices} of a single coefficient tensor at three distinct sites.
They index context, row and feature, in that order. Write
\[
 \mathcal A_{kij}=(A_k)_{ij},\qquad
 M_{kj}=\frac1d\sum_i\mathcal A_{kij},\qquad
 C_m=I_m-\one_m\one_m\T/m .
\]
The rows of \(M\in\R^{m\times d}\) are the mean rows of the individual
generators. At the row site take the fixed linear maps
\[
 \pi(v)=\one\T v/d,\qquad \iota(t)=t\one,\qquad
 \pi\iota=1,\qquad \iota\pi=I_d-C.
\]
With identities on the other two sites, averaging gives
\(\Pi\mathcal A=M\) and copying gives \((\mathcal I V)_{kij}=V_{kj}\).
The compressed tensor has a one-dimensional factor at the row site,
which we suppress. In particular neither map is fitted to a context.

Write \(R(T)\) for real tensor rank, the least number of pure tensors
whose sum is \(T\), with \(R(0)=0\). Regroup tensor powers by site.

\begin{theorem}[A common row restriction across contexts]\label{thm:common}
The restriction \(\Pi\) followed by \(\mathcal I\) recovers
\(\mathcal A\) exactly if and only if \(CA_k=0\) for every \(k\).
Equivalently, each \(A_k\) has identical rows, which may depend on \(k\).
For arbitrary generators and every \(V\in\R^{m\times d}\),
\begin{equation}\label{eq:rowloss}
 \nf{\mathcal A-\mathcal I V}^2
 =\sum_{k=1}^m\EE(A_k)+d\nf{M-V}^2.
\end{equation}
Thus \(M\) is the unique best choice. If all contexts have exact row
collapse and \(r=\rank M\), then
\begin{equation}\label{eq:familyrank}
 R(\mathcal A^{\otimes N})=r^N\quad(N\ge1),\qquad
 \widetilde R(\mathcal A)
 :=\lim_{N\to\infty}R(\mathcal A^{\otimes N})^{1/N}=r .
\end{equation}
\end{theorem}

\begin{proof}
The composite at context \(k\) is \((I_d-C)A_k\), with every row equal
to \(M_{k,:}\). Its residual is \(CA_k\), whose rows sum to zero.
This proves the fixed point criterion. For a candidate \(V\) the
residual in that slice is
\[
 CA_k+\one(M_{k,:}-V_{k,:}).
\]
The two summands are orthogonal in the Frobenius inner product since
\(\one\T CA_k=0\). The second has squared norm
\(d\nrm{M_{k,:}-V_{k,:}}_2^2\). Summation gives~\eqref{eq:rowloss}
and its equality condition at the minimum.

Under collapse \(\mathcal A=\mathcal I M\). A rank factorization
\(M=\sum_{a=1}^r p_a q_a\T\) gives
\(\mathcal A=\sum_{a=1}^r p_a\otimes\one\otimes q_a\).
Conversely, averaging the row factor of each pure tensor in any
decomposition leaves at most one rank-one matrix per term. This
recovers \(M\), so at least \(r\) terms are necessary. At power \(N\)
use \(\pi^{\otimes N}\) and \(\iota^{\otimes N}\) on the row words.
The resulting minimum is the matrix rank of \(M^{\otimes N}\).
Invertible row and column operations reduce \(M\) to a rectangular
matrix with \(r\) diagonal ones and zeros elsewhere. Their tensor
powers are invertible and leave exactly \(r^N\) such ones in the
reduced matrix. Taking roots proves~\eqref{eq:familyrank}, including
the zero case.
\end{proof}

\smallskip\noindent\emph{What the restriction preserves.}
At exact collapse the two tensors are mutually restrictable in
Strassen's sense \cite{St88}. For \(r>0\), the factor at the
row site is trivial and the other two sites share a rank-\(r\) matrix.
By~\eqref{eq:shared}, at context and feature sites separated by
\(\ell\) every compatible Euclidean price is \(\ell\lb r\).
This may be positive even when every within-context width \(w_{A_k}\)
is zero. Those widths use the rows as locations for auxiliary labels.
Here the contexts and features are indices at fixed locations.

The direction \(\one\) matters. For \(m=d=2\) and \(v\ne0\),
the slices \(e_1v\T,e_2v\T\) each have rank one. Any common linear
map at the row site fixing both must fix \(e_1,e_2\), so it cannot
factor through one dimension. A nonzero family supported on a
common row line other than \(\R\one\) also fails the averaging and
copying test.

For exact collapse even the averaging step can be replaced by
\(\pi_a(v)=v_a\) for \emph{any} fixed \(a\). Selection and copying
have only zero and one as entries, including at every tensor power.
They preserve integral and dyadic coordinates. This conclusion uses
the common row directly and needs no bound on rounding errors.

\begin{corollary}[One selected row for all contexts]\label{cor:selector}
Let \(L_a=\sum_k\nf{A_k-\one(A_k)_{a,:}}^2\) be the error of copying
row \(a\) in every context. For arbitrary generators,
\begin{equation}\label{eq:selector}
 \min_{1\le a\le d}L_a\le \frac1d\sum_a L_a=2\sum_k\EE(A_k).
\end{equation}
The factor two relative to the optimal error in~\eqref{eq:rowloss}
is sharp for real arrays.
\end{corollary}

\begin{proof}
In the sum over \(a\), each context contributes every ordered pair
of rows once. The diagonal contributes zero, so~\eqref{eq:rows}
gives \(2d\EE(A_k)\). Some fixed index attains at most the average.
If every \(A_k=I_d\), then \(\EE(A_k)=d-1\) and each choice incurs
squared error \(2(d-1)\) per context.
\end{proof}

\smallskip\noindent\emph{One index under prompt weights.}
Fix weights \(w_k\ge0\) and write
\(L_a(w)=\sum_k w_k\nf{A_k-\one(A_k)_{a,:}}^2\).
Averaging the index before choosing it gives
\[
 \min_a L_a(w)\le\frac1d\sum_a L_a(w)
 =\frac1d\sum_k w_k\sum_{a,i}
   \nrm{(A_k)_{i,:}-(A_k)_{a,:}}_2^2
 =2\sum_k w_k\EE(A_k).
\]
The last equality counts each unordered pair twice in~\eqref{eq:rows}.
By the orthogonal splitting in~\eqref{eq:rowloss}, the weighted sum of
energies is still the minimum error of retaining a mean row per context.
Identity slices give equality in the bound, so the factor two is sharp
for positive total weight. In particular, a prompt can receive fixed
total weight even if it contributes many prefixes. The same index is
used on every prefix. The value of its row can vary.

The distinction matters for computation. For a chosen \(a\), form
only the Gram row \((Qe_a)\T Q\) in the learner. Apply the row
normalization and the shared network in~\eqref{eq:res} once and copy
the result. This computes exactly the candidate used in \(L_a\).
Under exact collapse it recovers the generator. In the approximate
case the good index can depend on the family. The guarantee concerns
total generator error on that family. To control a head output one
also needs the readout and the native query, keys and values, as in
\eqref{eq:selected-head}. The selection rule alone gives no guarantee
on future contexts or runtime.

\smallskip\noindent\emph{One vector for the entire family.}
Let \(\bar u=M\T\one_m/m\). For a single vector \(u\in\R^d\),
substitute \(V=\one_m u\T\) in~\eqref{eq:rowloss}. The rows of
\(C_mM\) sum to zero, so a second orthogonal splitting gives
\begin{equation}\label{eq:contextloss}
 \sum_k\nf{A_k-\one u\T}^2
 =\sum_k\EE(A_k)+d\nf{C_mM}^2+md\nrm{\bar u-u}_2^2 .
\end{equation}
The extra cost of imposing one optimal row across contexts is
\(d\nf{C_mM}^2\). A single row suffices exactly when the within-context
and between-context terms both vanish. Rank alone cannot test the latter, since
two different multiples of one nonzero vector already give rank one.

For example, let \(m=d\) and \(A_k=\one e_k\T\). Then \(M=I_d\),
so the family has tensor rank \(d\) despite exact collapse in every
slice. Its best single row is \(\one/d\), with total squared error
\(d(d-1)\). This example respects the last normalization in
\eqref{eq:res}. Give it rows \(z_k=e_k-\one/d\), common scalar gain
\(\sqrt{(d-1)/d^2+\varepsilon}\) and shift \(\one/d\), with
\(\varepsilon>0\) its offset. Since \(\one\T z_k=0\) and
\(\nrm{z_k}_2^2=(d-1)/d\), it returns \(e_k\).
This verifies the last step alone. It makes no claim that the
preceding layers of a trained head produce those inputs.

More generally, average the pre-affine normalized rows at each
context to obtain \(Y\in\R^{m\times d}\). Even without collapse,
\(Y\one=0\) and
\[
 M=Y\diag(\gamma_8)+\one_m\beta_8\T,\qquad
 C_mM=C_mY\diag(\gamma_8).
\]
Since \(C_mY\) annihilates \(\one\), the variation across contexts
has rank at most \(\min(m-1,d-1)\), including when some gains vanish.
A fixed shift can raise the rank of \(M\) to \(d\) while leaving
this variation unchanged. The restriction describes the saved
generators. The effect on attention also depends on the readout
and the allowed keys, as shown in Section~\ref{sec:inference}.

\section{Arithmetic geometry and the Gram calculation}\label{sec:arith}

Rounding a learned row can move a site in~\eqref{eq:transport}.
Approximation in the arithmetic theory changes the coefficients of a
target tensor while its sites stay fixed. We consider two targets,
a product of labels at learned sites and a polarized Gram map at three
prescribed sites. For the latter target, take \(s\ge2,\ d\ge3\) and
a unit equilateral triangle. Theorem~\ref{thm:polar} places every
compatible real price of the symmetric polarization in the interval
\[
 [\lb s+h(\mu)+\tfrac12\lb r_{P_0},\,\lb(sd^2)],\qquad
 r_I=d(d+1)/2,\qquad r_C=r_I-1,
\]
where \(P_0=I_d\) gives the Gram and \(P_0=C\) gives its row-centered
form. The endpoint law \(\mu\) is defined just before the theorem. The integer
\(r_{P_0}\) counts independent output slices.

\subsection{A fixed configuration of learned rows}
Fix a checkpoint, a context and three distinct noncollinear rows of \(A\).
Their affine span is a Euclidean plane. A price system is
\emph{ordinary} here if it uses the field-based order of
Section~\ref{sec:gram}, with arbitrary linear maps over the specified
field at each site. Let \(Y\) share one binary label among the three sites,
with \(w(Y)\) equal to half their perimeter. More generally a product
\(Y=\bigotimes_j\D_{I_j}(q_j)\) at planar sites has price
\(w(Y)=\sum_j W(I_j)\lb q_j\).
The two-error theorem uses ordinary \emph{complex} price systems on the
whole plane with binary wires calibrated by Euclidean distance. Real
restrictions extend to complex ones by extending scalars. Fix the sites,
the product \(Y\) and the indicated coordinate bases. Suppose
\begin{equation}\label{eq:twoerror}
 Y^{\otimes N}=Z_N+B_N+L_N,\qquad
 Z_N\in2^{-b_N}\Z,\quad B_N\in2^{k_N}\Z
 \quad\text{entrywise},
\end{equation}
where \(b_N\ge0,\ k_N\ge1\) are integers,
\(b_N/k_N\to0\) and \(\nf{L_N}/\nf Y^N\to0\).
If \(Z_N\) is a sum of \(2^{o(N)}\) local linear images of wire products
on those sites, at least one product has total weighted length
\(\ge Nw(Y)-o(N)\) \cite[Thm.~1.1 and Cor.~1.2]{AT}. An edge of
dimension \(q\) contributes its length times \(\lb q\).

The fixed target here comprises auxiliary labels. We have not assumed
that the entries of \(A\) satisfy~\eqref{eq:twoerror}. In the arithmetic paper
\cite[Def.~5.1 and \S16]{AT}, the modular comparison uses
dyadic maps with height bounds, and applications across embeddings
and finite primes use a number-field trace and uniform certificates. Floating-point
evaluation of a residual network supplies none of those certificates by
itself.

\subsection{The coefficient tensor of the metric learner's input}
There is also a direct algebraic application which requires no choice of
data-dependent sites. Put two independent arrays \(X,Y\in\R^{s\times d}\)
at sites 1 and 2, and the output at site 3. Take \(s\ge2\), \(d\ge3\)
and let \(P_0=I_d\) or \(P_0=C\), of rank \(k\). Define
\begin{align}
 B_{P_0}(X,Y)&=X\T YP_0,\label{eq:bmap}\\
 S_{P_0}(X,Y)&=\tfrac12\bigl(B_{P_0}(X,Y)+B_{P_0}(Y,X)\bigr).
 \label{eq:smap}
\end{align}
On the diagonal \(X=Y=Q\), both maps give \(D\) or \(DC\).
The second map is the unique symmetric polarization of that quadratic
calculation. Write \(\B_{P_0},\Sy_{P_0}\) for their coefficient tensors.
The input slots use the coordinate dual bases. For the uncentered map
the coefficients are
\begin{equation}\label{eq:threewires}
 \B_I=\sum_{t=1}^s\sum_{a,b=1}^d
 e_{ta}^{(1)}\otimes e_{tb}^{(2)}\otimes e_{ab}^{(3)} .
\end{equation}
This is the rectangular matrix multiplication tensor. The token
label \(t\) joins sites 1 and 2. The two feature labels \(a,b\)
join each input to the output. They are independent labels.

\begin{proposition}[The price of forming and centering a Gram]\label{prop:cross}
For intersite lengths \(\ell_{ij}\), every compatible Euclidean price gives
\begin{equation}\label{eq:cost}
 H(\B_{P_0})=\ell_{12}\lb s+\ell_{13}\lb d+\ell_{23}\lb k .
\end{equation}
\end{proposition}
\begin{proof}
Choose \(J\in\R^{d\times k}\) with orthonormal columns spanning
the range of \(P_0\), so \(JJ\T=P_0\). In bases adapted to \(J\), the
last index in~\eqref{eq:threewires} runs over \(k\) coordinates.
In detail, replace the wire \(\sum_b e_b\otimes e_b\) on sites 2 and 3
by \(\sum_{j=1}^k Je_j\otimes Je_j\). Applying \(J\T\) on each end
recovers the standard \(k\)-wire. The two descriptions are mutually
restrictable by isometric inclusions and their transposes. The other wires
are unchanged. Add their prices using~\eqref{eq:spectrum}.
\end{proof}

At unit distances, with \(s=128\) and \(d=64\), the independent-input
price drops from \(19\) to \(13+\lb63\simeq18.9773\) on row centering.
Equation~\eqref{eq:twoerror} applies directly to the canonical three-wire
target. A real change of basis can destroy its arithmetic grids. Moreover,
a PLGA head uses the same query twice. We next price the unique
symmetric bilinear extension of \(Q\mapsto Q\T QP_0\). Indeed,
subtracting the two diagonal terms from \((X+Y)\T(X+Y)P_0\) leaves
twice~\eqref{eq:smap}, as any symmetric bilinear extension must.

\subsection{A bound for the symmetric polarization}
For real coefficients, let \(H\) range over compatible ordinary
real price systems on the whole Euclidean plane, normalized so that a
binary wire costs the distance between its ends. Write
\(\PS_{\R}(Z)=\sup_H H(Z)\) at a given placement \(S\).
The spectral laws in~\eqref{eq:spectrum} apply to each underlying
spectral point. We take the supremum only after applying those laws.

Let \(Y_0\) be a product of shared labels, each with at least two sites
and at least two symbols. For \(Z\) of the same format with positive
absolute Frobenius cosine \(\xi=|\ip{Z}{Y_0}_{\rm F}|/(\nf Z\nf{Y_0})\),
the correlation theorem \cite[Thms.~5.8 and 8.3]{AT} gives
\begin{equation}\label{eq:correlation}
             \PS_{\R}(Z)\ge w(Y_0)-W(S)\lb(\xi^{-2}).
\end{equation}
This is a lower bound on a supremum. For the polarization we can prove
a bound for every individual price using tight support.

\smallskip\noindent\emph{A three-site entropy inequality.}
Fix three distinct planar sites, with distances \(\ell_{ij}\). Put
\(a_i=(\ell_{ij}+\ell_{ik}-\ell_{jk})/2\) for distinct \(i,j,k\) and \(w=\sum_i a_i\).
Thus \(\ell_{ij}=a_i+a_j\) and \(w\) is half the perimeter, also for collinear sites.
Use calibrated ordinary real prices \(H\) on the whole plane \cite[Thms.~1.1 and
5.3]{EG}. Wires cost distance times log dimension. A three-party diagonal of size \(D\)
has price \(w\lb D\).

\begin{proposition}[Tight support at three sites]\label{prop:tight}
A support is tight if each alphabet admits injective integer weights summing to zero on
every supported triple. If a nonzero tensor \(T\) has tight support and \(\pi\) is any
probability law on that support, then, writing \(h_i=h(\pi_i)\) for the marginal
entropies,
\[
                   H(T)\ \ge\ \sum_i a_i h_i .
\]
\end{proposition}
\begin{proof}
Choose \(B\) large enough that \(x_{ij}=(B-h_i-h_j+h_k)/2\ge0\) for all edges. At block
length \(b\) attach independent wires of sizes \(\lceil2^{b x_{ij}}\rceil\) to
\(T^{\otimes b}\). The new support is tight by combining injective weight digits in a
sufficiently large radix, with opposite weights at the ends of each wire. All three
entropies are at least \(bB\) under independent product sampling. Strassen's
tight-support theorem \cite[Thm.~4.4 and Eq.~(29)]{CVZ} gives an extractable diagonal
in further powers at log rate at least \(bB\). The extraction is by coordinate
selection and local rescaling of nonzero entries. Monotonicity gives
\[
             bH(T)+\sum_{i<j}\ell_{ij}\lb\lceil2^{b x_{ij}}\rceil\ \ge\ wbB .
\]
Divide by \(b\) and let it grow. Since \(x_{ij}+x_{ik}=B-h_i\), the claim follows.

\end{proof}

\begin{lemma}[Flattening price on the unit triangle]\label{lem:price-cut}
Let \(T\ne0\) be a real tensor at the three vertices of a unit
equilateral triangle. For every compatible calibrated ordinary real
price \(H\) on the plane and every flattening of rank \(r\),
\(H(T)\ge\lb r\).
\end{lemma}
\begin{proof}
Choose the first site as the cut. Keep \(r\) independent
slices. Order the entries at the other sites by distinct weights
\(Lj+k\), using integer indices and \(L\) larger than the range of
\(k\). Row elimination among the slices gives distinct first
nonzero weights \(b_i\). Both selection and elimination act at the
first site.

For \(z\ne0\) scale the coordinates at the three sites by
\(z^{-b_i},z^{Lj},z^k\), respectively. Every term has nonnegative
exponent. The resulting polynomial tensor \(T(z)\) has a constant
coefficient \(T_0\) supported exactly on the pivot triples. These
are tight with injective weights \(-b_i,Lj,k\). Under the uniform
pivot law \(h_1=\lb r\) and \(h_2+h_3\ge h_{23}=\lb r\), since the
pivot pairs are distinct. Proposition~\ref{prop:tight} gives
\(H(T_0)\ge(h_1+h_2+h_3)/2\ge\lb r\).

It remains to compare the prices without assuming continuity.
If \(T(z)\) has degree \(D\), interpolate \(T(z)^{\otimes N}\) at
\(DN+1\) distinct nonzero real values. Its constant coefficient
\(T_0^{\otimes N}\) is a linear combination of these evaluations.
A diagonal index of size \(DN+1\) shared by all three sites selects
a summand in the direct sum of copies of \(T^{\otimes N}\). Apply the local
maps for that evaluation to \(T^{\otimes N}\), putting the
interpolation scalar on one site, then sum over the index.
This is a restriction and costs at most
\(NH(T)+\tfrac32\lb(DN+1)\). Divide by \(N\) and pass to the limit
to obtain \(H(T)\ge H(T_0)\). Permuting the roles of the sites
proves the other two cuts.
\end{proof}

\begin{samepage}
\smallskip\noindent\emph{Applying tight support to polarization.}
For \(P_0=I\) or \(C\) use the feature basis beginning with
\(\one/\sqrt d\), indexed from zero. Choose an unordered pair of
feature indices uniformly, allowing repetition and excluding the pair
\((0,0)\) when \(P_0=C\). Let \(\mu\) be the law of a uniformly
chosen endpoint of this pair.
\par\end{samepage}
\begin{theorem}[Prices of the polarized Gram]\label{thm:polar}
Let \(s\ge2,\ d\ge3\) and place the three sites at a unit equilateral
triangle. Put \(w_d=\lb(sd^2)\), \(r_I=d(d+1)/2\), \(r_C=r_I-1\).
For \(P_0=I_d\) or \(C\), every compatible real system as above satisfies
\begin{equation}\label{eq:polarbound}
 \lb(s r_{P_0})<\lb s+h(\mu)+\tfrac12\lb r_{P_0}\le H(\Sy_{P_0})\ \le\ w_d .
\end{equation}
For \(C\), optimizing the law on this support gives the stronger bound
\[
 H(\Sy_C)\ge\lb s+\lb(d^2-1)+\tfrac12\lb\frac{d+1}{2d}.
\]
\end{theorem}

\begin{proof}
The output at site 3 is a whole matrix. Thus the linear map
\[
 F_{P_0}(M)=\tfrac12(M+M\T)P_0
\]
applied there takes \(B_I(X,Y)=X\T Y\) to \(S_{P_0}(X,Y)\).
This single restriction and Proposition~\ref{prop:cross} give the
upper bound.

\smallskip\noindent\emph{The feature slices.}
Factor out the token wire between the input sites. Contracting the
output with a covector leaves a slice in the two feature spaces. For
\(\B_I\) the coordinate slices are the matrix units. For \(\Sy_{P_0}\)
the slices span \(V=\operatorname{im}F_{P_0}^*\), using the Frobenius
inner product. Take an orthonormal basis with \(e_0=\one/\sqrt d\), so
\(C=I-e_0e_0\T\). For \(P_0=I\) the space \(V\) is the symmetric
subspace. For \(P_0=C\), a symmetric \(L\) satisfies \(LC=0\) exactly
when it is a multiple of \(e_0e_0\T\). Thus the kernel of \(F_C\) is
the sum of the skew-symmetric subspace and this line. Its orthogonal
complement \(V\) consists of symmetric matrices with entry \((0,0)\)
zero. In both cases \(\dim V=r=r_{P_0}\).

Choose one independent output coordinate per unordered pair in
the image, omitting the pair \((0,0)\) when \(P_0=C\). The coordinate selection and
its inverse on the image are local maps. Rescale the nonzero
coefficients to one. The resulting feature support
\((i,j,\{i,j\})\) is tight with weights \(3^i,3^j,-3^i-3^j\).
Ternary digits distinguish loops and all distinct pairs. Under the
law above both feature marginals are \(\mu\), uniform for \(I\).
For \(C\) they have \(\mu_0=(d-1)/(2r)\) and
\(\mu_i=(d+1)/(2r)\) otherwise. The output entropy is \(\lb r\).
Proposition~\ref{prop:tight} and the token wire give
\[
 H(\Sy_{P_0})\ge\ell_{12}\bigl(\lb s+h(\mu)\bigr)+a_3\lb r .
\]
At unit distances \(a_3=1/2\). Also
\(h(\mu)\ge-\lb\max_i\mu_i=\lb(2r/(d+1))>\tfrac12\lb r\),
since \(4r>(d+1)^2\) for \(d\ge3\).

For \(C\), maximize half the sum of the three feature marginal
entropies in Proposition~\ref{prop:tight}. Write \(h_2\) for binary
entropy. Put mass \(x\) on the \(d-1\) pairs \(\{0,i\}\) and the remainder on the
\(d(d-1)/2\) pairs of positive letters with repetition. Choose uniformly within each
class and orient fairly.

Averaging over input exchange and permutations of positive letters cannot decrease
the objective by concavity. At fixed \(x\) this fixes the input marginals, and
uniformity within each class maximizes output entropy. The feature term is therefore
\[
 \begin{aligned}
 f(x)&=h_2(x/2)+(1-x/2)\lb(d-1)\\
     &\quad+\tfrac12\bigl[h_2(x)+x\lb(d-1)+(1-x)\lb(d(d-1)/2)\bigr],\\
 f'(x)&=\tfrac12\lb\frac{2(2-x)(1-x)}{d(d-1)x^2}.
 \end{aligned}
\]
The derivative changes from positive to negative at \(x=2/(d+1)\).
Substitution and restoration of the token wire give the stated bound.
The uniform slice law in~\eqref{eq:polarbound} uses \(x=2/(d+2)\).
\end{proof}

\subsection{Which sites read the shared index?}
A direct spanning argument gives the weaker bound \(\lb(sr)\)
for each price and constructs maps whose cost approaches the
optimal conversion rate. We give the argument because the sites
reading the index matter in the finite problem. Write the selector as
\(\D_{\{1,3\}}(m)=\sum_{i=1}^m e_i^{(1)}\otimes e_i^{(3)}\).
Input one and the output may each use a separate matrix at
each \(i\). Input two must use one common map. The result is the
sum over \(i\). We use the slice space \(V\) above, now numbering
the feature basis from one with \(e_1=\one/\sqrt d\).

\smallskip\noindent\emph{A fixed map on the second input.}
Prescribing marginals by local changes of coordinates is a general
problem in tensor scaling \cite{BFG+18}. Here we need a specific
identity for the projector onto a transformed slice space. We seek
an invertible \(B\) for which the orthogonal projector \(\Pi\)
onto \((I\otimes B)V\) satisfies
\[
 \tr_1\Pi=(r/d)I,\qquad
 (\tr_1\Pi)_{jk}=\sum_{i=1}^d \Pi_{(i,j),(i,k)} .
\]
For \(P_0=I\), take \(B=I\). The symmetric projector is half the sum
of the identity and the swap. Their partial traces are \(dI\) and
\(I\), giving the claimed \((d+1)I/2\).

For \(P_0=C\), take \(B=\diag(t,1,\ldots,1)\) with
\(t=\sqrt{(d+2)/(d-2)}\). This is finite since \(d\ge3\). An
orthonormal basis of the transformed space consists of the usual
orthonormal symmetric basis on \(e_1^\perp\) together with
\[
      \frac{e_1\otimes e_j+t e_j\otimes e_1}{\sqrt{1+t^2}},
      \qquad 2\le j\le d .
\]
Each basis projector has diagonal partial trace. The mixed vectors
contribute a total first entry of
\[
  \frac{(d-1)t^2}{1+t^2}
  =\frac{(d-1)(d+2)}{2d}=\frac{r_C}{d}.
\]
The remaining entries agree by permutation symmetry. Since their sum
plus the first entry is \(\tr\Pi=r_C\), they also equal \(r_C/d\).

Here is an explicit factorization through the original slices.
Write \(E=e_1e_1\T=\one\one\T/d\) and
\(\operatorname{Sym}(M)=(M+M\T)/2\). For \(P_0=C\), the slice at
output covector \(M\) is \(X(M)=F_C^*(M)=\operatorname{Sym}(MC)\).
In the original coordinates take
\[
 B=C+tE,\qquad
 R_0(M)=CMC+\frac{2}{1+t^2}E(M+tM\T)C .
\]
Then \(\Pi(M)=X(R_0(M))B\). Indeed, this map kills \(E\) and
symmetrizes the block on \(e_1^\perp\). On the remaining planes, put
\(a=e_1v\T,\ b=ve_1\T\) for a unit \(v\perp e_1\). For \(M=\alpha a+\beta b\)
we have
\[
 R_0(M)=\frac{2(\alpha+t\beta)}{1+t^2}a,\qquad
 X(R_0(M))B=\frac{\alpha+t\beta}{1+t^2}(a+t b).
\]
This is the orthogonal projection onto the mixed line above.
For \(P_0=I\), \(X(M)=\operatorname{Sym}(M)\) and both \(B\)
and \(R_0\) are identities on their respective spaces.

\smallskip\noindent\emph{Spanning with changes on the first input.}
Regroup \(N\) copies into two feature spaces of dimension \(d^N\)
each and put \(D_N=d^{2N}\), \(R_N=r^N\). For a uniform signed
permutation matrix \(g\) on the first space define
\[
 J_g=(g\otimes I)\Pi^{\otimes N}(g\T\otimes I),\qquad
 \E J_g=\frac{I_{d^N}}{d^N}\otimes(\tr_1\Pi)^{\otimes N}
       =\frac{R_N}{D_N}I_{D_N}.
\]
Indeed, the independent signs eliminate the off-diagonal blocks in
expectation and the permutation averages the diagonal blocks.

Suppose the chosen translates span a subspace of codimension \(h\).
Let \(P\) be the orthogonal projector onto its complement and \(P'\)
the corresponding projector after adding the range of \(J_g\).
The uncovered spaces are nested, so \(P-P'\) is itself an orthogonal
projector, and \(P'J_g=0\). The dimension gained satisfies
\[
 \tr P-\tr P'-\tr(PJ_g)=\nf{(P-P')(I-J_g)}^2\ge0 .
\]
Indeed, expand the squared norm as a trace, use cyclicity and
idempotence, and then use \(P'J_g=0\). Since \(\tr P=h\), the mean of
\(\tr(PJ_g)\) is \(hR_N/D_N\). Some translate therefore leaves at most
\(h(1-R_N/D_N)\) dimensions uncovered. Starting with \(h=D_N\),
the deficit after \(m_N\) choices is an integer bounded above by
\[
 D_N(1-R_N/D_N)^{m_N}\le e^{-1}<1,\qquad
 m_N=\left\lceil(D_N/R_N)(1+\ln D_N)\right\rceil .
\]
Thus the chosen translates span the full feature space.

\smallskip\noindent\emph{A single restriction.}
Express every coordinate slice of \(\B_I^{\otimes N}\), with the token
wire suppressed, as a sum of vectors from the chosen translates.
For translate \(j\), its vectors are linear combinations of the slices
obtained by \(g_j\) on the first feature space and \(B^{\otimes N}\)
on the second. The coefficients of these combinations, one row per
desired coordinate slice, form one output map \(L_j\). Attach the wire
\(\D_{\{1,3\}}(m_N)=\sum_j e_j^{(1)}\otimes e_j^{(3)}\).
At its ends apply the linear maps
\[
   x\otimes e_j\longmapsto g_j x,\qquad
   z\otimes e_j\longmapsto L_j z .
\]
At site 2 use \(B^{\otimes N}\) for every term. To restore the token
factors, write a feature slice matrix \(Z\) with input pairs as rows
and outputs as columns. For token words \(t,u\) of length \(N\), set
\[
 \widehat Z_{(t,i),(u,k),o}=\mathbf1_{\{t=u\}}Z_{(i,k),o}.
\]
If the feature maps \(F_1,F_2,L\) give
\((F_1\otimes F_2)ZL\T=Y_0\), then
\[
 ((I\otimes F_1)\otimes(I\otimes F_2))\,\widehat Z L\T=\widehat Y_0 .
\]
Indeed, the identities fix \(t,u\), so the indicator factors out of
every remaining sum. This applies also when the first input and
output indices include the selector. Only those two sites read it.
Hence, using the restriction order of Section~\ref{sec:gram},
\[
 \B_I^{\otimes N}\le
 \Sy_{P_0}^{\otimes N}\otimes\D_{\{1,3\}}(m_N),\qquad
 Nw_d\le NH(\Sy_{P_0})+\lb m_N .
\]
The price inequality uses monotonicity, the product law and the unit
length of edge \(13\). The wire size may grow exponentially. Dividing
by \(N\) and using \((\lb m_N)/N\to\lb(d^2/r)\) gives \(H(\Sy_{P_0})\ge\lb(sr)\).

\begin{corollary}[Minimum dimension of the auxiliary wire]\label{cor:wire}
Let \(s\ge2\), \(d\ge3\), \(P_0\in\{I_d,C\}\), and put
\(r=r_{P_0}\) as in Theorem~\ref{thm:polar}. For \(N\ge1\) let
\(m_N^*\) be the least positive integer \(m\) permitting the exact
real restriction
\[
 \B_I^{\otimes N}\le
 \Sy_{P_0}^{\otimes N}\otimes\D_{\{1,3\}}(m).
\]
Then \(m_1^*=2\) and
\begin{equation}\label{eq:wiremin}
 m_N^*=
 \left\lceil(d^2/r)^N\right\rceil,\qquad
 \lim_{N\to\infty}\frac{\lb m_N^*}{N}=\lb(d^2/r).
\end{equation}
\end{corollary}

\begin{proof}
Flatten across the output site. The token wire joins the two
inputs and contributes a rank factor of one across this cut. The target rank is
\(d^{2N}\). The source has rank \(r^N m\), since each copy has \(r\)
independent output slices and the auxiliary wire crosses the cut.
Local linear maps cannot raise this rank. Hence \(m\ge(d^2/r)^N\).
For sufficiency one can already use Theorem~\ref{thm:integral}.
The integer site matrices acting on the rational coefficients give
the same identities over \(\R\). We also give an independent real
proof, starting with one copy. The rectangular maps and finite rank calculations in
Appendix~\ref{sec:corner-proof} prove attainability of the ceiling
for all other powers. Four cases use exact elimination modulo two
on integer matrices of slice indicators. Full row rank gives an
odd maximal minor and hence a nonzero minor over the reals. This
proves real surjectivity. The minor need not be a unit in the
integers, and the calculation gives no conditioning bound.
The real argument requires \(lR\ge qn\) in
Proposition~\ref{prop:pivot}, where the integral construction
uses \(lR\ge(q+4)n\). The square criterion in
Proposition~\ref{prop:corners} needs \(c\tau^4\ge48\alpha\beta\)
in the notation of Appendix~\ref{sec:corner-proof}. Its integral
counterpart uses \(1512\alpha\beta\) and \(N\ge12\).
For an integer right inverse the maximal minors must have gcd one.
For \(\rho=d^2/r>1\),
\(\rho^N\le\lceil\rho^N\rceil<2\rho^N\) gives the limit.

For one copy, work in the original feature coordinates. The slice
space \(V\) consists of symmetric matrices, subject for \(C\) to the
additional equation \(\one\T M\one=0\). Choose a diagonal \(D_0\)
with distinct positive entries. If \(L\in V\) and \(D_0L\in V\),
then \(D_0L=LD_0\), so \(L\) is diagonal. For \(I_d\) every such
diagonal works. For \(C\) it must satisfy exactly the two independent
conditions \(\tr L=\tr(D_0L)=0\). Thus \(\dim(V\cap D_0V)\) equals
\(d\) or \(d-2\), respectively, and
\[
 \dim(V+D_0V)=2r-\dim(V\cap D_0V)=d^2 .
\]
Use \(I_d,D_0\) on the first feature input and the identity on the
second. The two translates span, so expressing the matrix units in
their sum supplies the two output maps as above. A wire of dimension
two suffices. The output cut excludes dimension one.

Now tensor successful restrictions for \(a\) and \(b\) copies and
regroup the factors at each site. If the two wires have labels \(i,j\),
their product shares the ordered pair \((i,j)\) between sites 1 and 3.
Site 2 applies the product of its two maps independently of this pair.
Thus \(m_{a+b}^*\le m_a^*m_b^*\) for \(a,b\ge1\), and induction gives
\(m_N^*\le2^N\).
\end{proof}

\smallskip\noindent\emph{How the cut is attained.}
In Appendix~\ref{sec:corner-proof}, failure to span would produce
a smoothly varying annihilator. Counting the independent variations
of its entries and of the missing slices yields two dimension
inequalities. Probabilities of corners of unordered feature pairs
bound the fraction of missing slices. For large powers these
bounds contradict the variation inequalities. At smaller powers,
two rectangular surjections can be composed inside one input map.
Repetition and four explicit binary rank certificates complete the
remaining cases. This construction keeps the second input unchanged.

For \(d=64\), at \(N=10,11,12\) the minima are respectively
\(877,1727,3401\) for \(I\) and \(882,1737,3421\) for \(C\).
Ten separate one-copy recoveries would share \(2^{10}=1024\)
index values.
Joint maps save \(147\) values for \(I\) and \(142\) for \(C\).
The limiting savings relative to one bit per copy are
\(1-\lb(d^2/r)\), about \(0.022368\) and \(0.021674\) bits per copy,
respectively. The real construction gives no bound on conditioning or the
cost of computing an inverse.

The same ceiling holds at every power with integer site maps
on the rational coefficient tensor (Theorem~\ref{thm:integral}). Theorem~\ref{thm:distortion}
addresses a smaller index. Write \(\rho=d^2/r\). Under its dyadic
grid and divisibility conditions, if \(m_N/\rho^N\to\theta\in[0,1]\)
the least squared relative norm error tends to \(1-\theta\), even
when a divisible error is free. This conclusion uses the specified
coefficient bases. A real decoder inverse transfers the exact real
cost under the rank test but need not preserve a grid.

For general \(d\), the strict inequality \(d^2/r<2\) gives a rate
improvement over repetition. The optimum in
Corollary~\ref{cor:wire} concerns this particular conversion. It
does not determine the exact price of the polarization.

The feature slice space is symmetric in the two inputs. Repeating the
construction with their roles exchanged puts the auxiliary wire on
edge \(23\). For three distinct planar sites of arbitrary separations
we may choose the cheaper of the two edges. The same proof gives
\[
 H(\B_I)-\min(\ell_{13},\ell_{23})\lb(d^2/r)
 \ \le\ H(\Sy_{P_0})\ \le\ H(\B_I).
\]
Both constructions act at the given sites. Neither requires the price
to be invariant under relabeling.

\smallskip\noindent\emph{An obstruction to using the centered product.}
One might try to reduce the upper bound for \(\Sy_C\) by starting
from \(\B_C\), which has the smaller price in~\eqref{eq:cost}.
In fact \(\Sy_C\) cannot be a restriction of \(\B_C\), even with
maps at all three sites. The second-input flattening sends \(Y\) to
the linear map on \(X\) obtained by fixing \(Y\). For \(\B_C\) its
kernel is \(YC=0\), since \(X\T YC=0\) for every \(X\) forces
each row of \(YC\) to vanish. Its rank is \(s(d-1)\). For \(\Sy_C\)
take a nonzero row \(y\T\) of \(Y\) and choose \(X\) supported at that
row with value \(x\T\). If \(Cy\ne0\) take \(x=y\). Otherwise choose
a nonzero \(x\) with \(Cx=x\). In either case
\((xy\T+yx\T)C\ne0\), so this flattening has rank \(sd\).
A restriction composes a flattening with linear maps on either side
and cannot raise its rank.

\subsection{What the correlation inequality gives}\label{sec:polar-estimates}
A single projection gives a separate estimate for the supremum.
Put \(e=\one/\sqrt d\), \(E=ee\T=I-C\) and \(L=(M+M\T)/2\). For \(P_0=I\) the output
already gives \(L\). For \(P_0=C\) the output \(R=LC\) determines
\[
         R+R\T E=LC+CLE=L-ELE .
\]
This is the orthogonal projection of \(M\) onto the symmetric matrices
orthogonal to \(E\), since \(ELE=\ip{L}{E}_{\rm F}E\) and \(\nf E=1\).
In each case denote the resulting projector by \(J_0\), and its
coefficient tensor applied to the full product \(\B_I\) by \(Z\).
The token index replicates the matrix units \(s\) times. Consequently
\[
 \ip Z{\B_I}_{\rm F}=s\tr J_0=sr_{P_0},\qquad
 \nf Z^2=s\nf{J_0}^2=sr_{P_0},\qquad
 \nf{\B_I}^2=sd^2 .
\]
The squared cosine is \(r_{P_0}/d^2\). Apply~\eqref{eq:correlation}
with \(Y_0=\B_I\), whose three labels have sizes \(s,d,d\).
Since \(Z\) is an output restriction of \(\Sy_{P_0}\), we obtain
\begin{equation}\label{eq:polarcorrelation}
  w_d-\tfrac32\lb(d^2/r_{P_0})\le\PS_\R(\Sy_{P_0})\le w_d .
\end{equation}
The upper bound follows from the same output map as in
Theorem~\ref{thm:polar}. The correlation estimate bounds the supremum separately for each
polarization. It requires no common maximizer. Its lower bound is weaker
and has a different quantifier. The spanning construction improves
it by \(\tfrac12\lb(d^2/r_{P_0})\) for the supremum and also applies
to each system separately.

The proof of \cite[Thm.~8.3]{AT} averages signs and permutations to
project onto the line of the target, then samples a sum with small
norm error. In the spanning construction, a fixed change on the second
input balances the slice projector. Averaging on the first input
gives exact spanning, and only two sites share the summation index.
This explains the different coefficients of the logarithmic loss.

\medskip\noindent
\begin{minipage}{\linewidth}
On the unit equilateral triangle, take \(s=128\) token rows and
head dimension \(d=64\). Table~\ref{tab:polar-prices} gives the exact price of each
independent-input product \(\B_{P_0}\) and bounds on the price of
its symmetric polarization \(\Sy_{P_0}\), in bits. Decimals are
rounded to the nearest millionth.
\begin{center}\small

\begin{localtable}
\caption{Product prices and polarization bounds in bits.}\label{tab:polar-prices}
\begin{tabular*}{\linewidth}{@{\extracolsep{\fill}}lrrrrrr@{}}
\toprule
Form & Slices & Independent & Correlation & Spanning & Tight & Upper\\
\(P_0\)&\(r_{P_0}\)& \(H(\B_{P_0})\)& \(\PS_\R\) lower & \(H\) lower & \(H\) lower & \(H\)\\
\midrule
\(I\)&2080&19.000000&17.533552&18.022368&18.511184&19\\
\(C\)&2079&18.977280&17.532511&18.021674&18.510832&19\\
\bottomrule
\end{tabular*}
\end{localtable}
\end{center}
Tight support improves the spanning lower bound for every
compatible price system. For \(C\) the uniform law gives
\(18.510826\) bits and the optimized law gives the tabulated bound.
The gaps between the last two columns are approximately \(0.4888\)
bits for \(I\) and \(0.4892\) bits for \(C\). The exact prices
of both polarizations remain undetermined. The finite examples
(p.~\pageref{sec:finite-examples}) illustrate the maps at smaller
head dimensions. The bounds concern the symmetric polarization
alone and give no estimate of decoder runtime.
\end{minipage}

\smallskip\noindent\emph{A smaller upper bound in low dimensions.}
The upper endpoint can be excluded for some \(d\) by a star bound
\cite[Prop.~3.2]{T26}. Here is the construction for a price system on
the whole plane. Set aside the token wire and compress the feature
tensor at the output to its \(r\)-dimensional support. The
inclusion and its left inverse preserve the price. Connect an
auxiliary point to sites \(1,2,3\) by wires of dimensions \(d,d,r\).
A linear functional at the auxiliary point with the desired coefficients
produces the feature tensor at the other ends. Compatibility removes
the unused point. Place it a distance \(u\) down the altitude from the
output vertex of the unit triangle. Restoring the token wire gives
\[
 H(\Sy_{P_0})\le \lb s+
 2(\lb d)\sqrt{\tfrac14+(\sqrt3/2-u)^2}+u\lb r,
 \qquad 0\le u\le\sqrt3/2 .
\]
At \(u=0\) the right side equals \(w_d\). Its right derivative there
is \(\lb r-\sqrt3\lb d\), negative for both projectors when
\(3\le d\le8\) and also for \(C\) at \(d=9\). In these cases a small
positive \(u\) strictly improves the upper bound. This excludes
the original upper endpoint in those dimensions but leaves the
exact price of the polarization undetermined.

\section{From the learned geometry to attention}\label{sec:inference}

\subsection{Where the geometric argument stops}
With \(A,\AL\) as above, define the potential, score operator and output
of one head by
\begin{align}
 (A_P)_{ij}&=\exp\!\bigl(P_{ij}\ln[(\AL)_{ij}]\bigr),
 &G&=\GL=a A_P+b_a,\label{eq:g}\\
 E&=QG K\T/\sqrt d,
 &V_{\rm LM}&=\softmax_{\rm row}(\operatorname{mask} E)V .
 \label{eq:scores}
\end{align}
Here \(K,V\) are the rotated keys and unrotated values, respectively.
For each query \(i\), masking removes disallowed keys before normalization,
equivalently setting their logits to \(-\infty\). The allowed set \(J_i\)
is nonempty and its logits are finite. Thus the weight at \(j\in J_i\)
is \(\exp E_{ij}/\sum_{k\in J_i}\exp E_{ik}\), with weight zero elsewhere.
This ideal mask follows \cite[Vol.~I, Def.~2.2]{G26d}. For a causal mask
\(J_i=\{1,\ldots,i\}\).

The head-specific \(P\) acts entrywise, \(a\) multiplies \(A_P\) on
the left and \(b_a\) is a full matrix \cite[Vol.~I, Def.~2.2]{G26d}. If
\(\AL=2\one\one\T\) and \(P=I_d\), then \(A_P=\one\one\T+I_d\)
has rank \(d\), although \(\AL\) has rank one. A restriction on two fixed
sites could not raise matrix rank this way. In addition, the weighted
cycle statistic \(\tr\exp_{\rm mat}(M\odot M)-d\) uses the matrix
exponential, whereas~\eqref{eq:g} exponentiates individual entries.
It measures a different graph property from the price of independent
wires. For \(\AL\) and \(A_P\) the first-order trace term is positive
and all higher trace terms are nonnegative, so the statistic is positive
\cite[\S2.2]{G24}, \cite[Vol.~I, Thm.~3.4, Remark~3.5]{G26d}.

To see what happens even at exact row collapse, write \(G=f(A)\)
and \(\bar A=(I_d-C)A\). The decomposition in \cite[Vol.~I, Thm.~10.1, Eq.~(10.4)]{G26d} gives
\begin{equation}\label{eq:defect}
     C G=C\bigl[f(A)-f(\bar A)\bigr]+C f(\bar A).
\end{equation}
The second term can survive when the first vanishes.
Gokden \cite[Vol.~I, \S25.3, Eq.~(25.17), pp.~329--330]{G26d} gives the full
readout at \(A=\one u\T\) and identifies two freedoms. First,
\(a=0,\ b_a=G_*\) realizes any prescribed constant operator \(G_*\).
Second, the common row \(u\) may vary across inputs at zero row energy.
To see this variation in the operator explicitly, set \(W_A=a=I_d\), \(P=\one\one\T\)
and \(b_W=b_a=0\). For \(A=\one u\T\) we have \(w_A=0\), yet
\(G_{ij}=\psi(u_j)+\epsilon_+\). Increasing a positive component of \(u\)
changes \(G\) because \(\psi\) is strictly increasing on the positive
half-line. This is a readout example. Its algebra requires no assumption
about which \(u\) a particular model can reach.

\subsection{A placement across contexts}
Theorem~\ref{thm:common} allows a different common row at each
context. Even the loss in~\eqref{eq:contextloss} measures error
before applying \(f\). Operator caching \cite[\S2]{G25} motivates
a different choice of sites.
Fix a layer, head and checkpoint. For contexts \(x_i\), place site \(i\) at
\(\operatorname{vec}G_i\), where \(G_i=G(x_i)\). Put
\(h_{ij}=\nf{G_i-G_j}\). Given weights \(\lambda_i\ge0\) summing to one
and \(\bar G=\sum_i\lambda_iG_i\), any fixed cache \(c\) satisfies
\begin{equation}\label{eq:risk}
 \sum_i\lambda_i\nf{G_i-c}^2
 =\sum_{i<j}\lambda_i\lambda_j h_{ij}^2+\nf{\bar G-c}^2 .
\end{equation}
Indeed, expanding around \(\bar G\) removes the cross term, and expanding
the pairwise distances gives the centered variance
\cite[Vol.~I, Prop.~23.6, Eq.~(23.15)]{G26d}. Within-context distances between rows of \(A\)
cannot detect the first term. If the cache is frozen after the initial
prompt \cite[\S2]{G25}, apply~\eqref{eq:risk} separately to the continuations
of each prompt. A single calibration mean per layer and head instead
gives the same \(c\) across prompts \cite[Vol.~I, \S24.2]{G26d}. Equation~\eqref{eq:risk}
identifies the weighted mean as the unique best constant for squared
Frobenius loss on the weighted sample. Giving each prompt the same
total weight leads to the calibration rule in
Section~\ref{sec:prediction}. The operator norm, attention score error and
predictive loss can favor other choices.

\subsection{An exact test on allowed scores}
If \(G\) is exactly input independent at each layer and head, replacing the
generator by the appropriate constants preserves inference
\cite[Vol.~I, Thm.~4.4(i)--(ii)]{G26d}. When \(G=I_d\),~\eqref{eq:scores} recovers scaled
dot-product attention. General constants need not commute with rotary
embeddings \cite[Vol.~I, Prop.~3.1]{G26d}.

Fix the rotated query \(\tilde q_i\) and the common allowed set \(J_i\)
of size \(k_i\). Write \(K_i,V_i\) for the allowed rotated keys and
values. For \(M\in\{G,c\}\) let
\[
 z_M=\tilde q_i\T M K_i\T/\sqrt d,\qquad p_M=\softmax(z_M).
\]
The weights \(p_G,p_c\) agree exactly when
\begin{equation}\label{eq:logit}
 \delta_i=\frac{\tilde q_i\T(G-c)K_i\T C_{k_i}}{\sqrt d}=0,\qquad
 C_{k_i}=I_{k_i}-\one\one\T/k_i .
\end{equation}
Indeed, the logarithm of the ratio of any two softmax probabilities
is the corresponding logit difference. Equality of all such ratios
means the rows differ by a constant, precisely the kernel of right
centering \cite[Vol.~I, Prop.~4.2(iii)]{G26d}. The outputs agree exactly when
\((p_G-p_c)V_i=0\), which can hold even with unequal weights.

A large finite penalty can change this conclusion. Suppose only the
first key is allowed. The ideal mask gives weight one to this key and
\(C_1=0\). For finite \(B>1\) the full penalized rows \((0,-B)\)
and \((0,1-B)\) give respective first-key weights \(1/(1+e^{-B})\)
and \(1/(1+e^{1-B})\), which differ in real arithmetic.

For a local derivative with respect to a uniform score gain,
\cite[Vol.~II, Prop.~29.28, Eq.~(29.50), p.~24]{G26d} already centers scores and
values. We consider a finite change from \(c\) to \(G\) at fixed inputs.
Centering the keys as well and integrating the softmax derivative
sharpens the same-input estimate of \cite[Vol.~I, Prop.~4.7]{G26d}.
Put \(C_i=C_{k_i}\) and \(\delta v_i=(p_G-p_c)V_i\). Then
\begin{equation}\label{eq:localhead}
 \nrm{\delta v_i}_2\le\tfrac12\nrm{\delta_i}_2\,\op{C_iV_i}
 \le\frac{\nrm{\tilde q_i}_2\,\op{G-c}\,\op{C_iK_i}\,\op{C_iV_i}}{2\sqrt d}.
\end{equation}
Centering the logits leaves softmax unchanged.
Its symmetric Jacobian \(\diag(p)-pp\T\) has absolute row sums
\(2p_j(1-p_j)\le1/2\), hence operator norm at most \(1/2\)
\cite[Vol.~I, proof of Prop.~23.5, p.~304]{G26d}. The global \(1/2\) Lipschitz bound
also holds across \(\ell_p\) norms \cite[Thm.~1]{N25}. Integrating the
Jacobian along the segment
from \(z_c C_i\) to \(z_G C_i\) bounds \(\nrm{p_G-p_c}_2\) by
\(\nrm{\delta_i}_2/2\). The weight difference sums to zero, so
\((p_G-p_c)V_i=(p_G-p_c)C_i V_i\). Submultiplicativity of the operator
norm and \(K_i\T C_i=(C_iK_i)\T\) now give~\eqref{eq:localhead}.

The factor \(1/2\) is sharp even for the full head estimate.
Take two allowed keys \(e_1,-e_1\), scalar values \(1,-1\),
\(\tilde q_i=\sqrt d\,e_1\), \(c=0\) and \(G=t e_1e_1\T\), \(t>0\).
The two logit rows are \((t,-t)\) and \((0,0)\). Thus
\(p_G-p_c=\tfrac12\tanh(t)(1,-1)\) and the output gap is \(\tanh t\).
Both \(\op{C_i K_i}\) and \(\op{C_i V_i}\) are \(\sqrt2\),
while \(\op{G-c}=t\). Both upper bounds in~\eqref{eq:localhead}
therefore equal \(t\), and \(\tanh(t)/t\to1\) as \(t\downarrow0\).

\smallskip\noindent\emph{One selected row at a fixed head.}
Consider a finite family of contexts \(k\). In each one fix a native
query \(\tilde q_k\), a common nonempty allowed set for the two
evaluations and the corresponding rotated keys \(K_k\) and values
\(V_k\). Let \(C'_k\) center over this set. Write \(G_k=f(A_k)\)
and \(R_{ka}=\one(A_k)_{a,:}\). Assume the readout \(f\) is defined
on all these generators and their copies. Put
\[
 L_k=\max_{a:R_{ka}\ne A_k}
      \frac{\op{G_k-f(R_{ka})}}{\nf{A_k-R_{ka}}},
 \qquad
 b_k=\frac{\nrm{\tilde q_k}_2\,\op{C'_kK_k}\,\op{C'_kV_k}}{2\sqrt d},
\]
where an empty maximum is zero. Let \(\delta v_{ka}\) be the change
in this head output on substituting \(f(R_{ka})\) for \(G_k\).
For fixed \(w_k\ge0\) we obtain
\begin{equation}\label{eq:selected-head}
 \min_{1\le a\le d}\sum_k w_k\nrm{\delta v_{ka}}_2^2
 \le 2\sum_k w_k b_k^2 L_k^2\EE(A_k).
\end{equation}
Indeed, \eqref{eq:localhead} gives
\(\nrm{\delta v_{ka}}_2\le b_k L_k\nf{A_k-R_{ka}}\),
including the case of equality of the two generators. Squaring and
averaging over \(a\) counts every ordered pair of rows once in
each context, so
\[
 \frac1d\sum_a\sum_k w_k\nrm{\delta v_{ka}}_2^2
 \le \sum_k\frac{w_k b_k^2 L_k^2}{d}
     \sum_{a,i}\nrm{(A_k)_{i,:}-(A_k)_{a,:}}_2^2
 =2\sum_k w_k b_k^2 L_k^2\EE(A_k)
\]
by~\eqref{eq:rows}. The minimum is at most this average.

The readout secants use the same family and can be large.
A chosen row still depends on the context. Even zero row energy
leaves the between-context term in~\eqref{eq:contextloss} for a
frozen row. Equation~\eqref{eq:selected-head} controls neither a new
prompt nor the effect of changing the native inputs during a rollout.

\smallskip\noindent\emph{Holding mean width and operator error fixed.}
A head can distinguish two configurations with the same mean row,
energy, mean width and operator error. Take \(d=3\), \(W_A=a=I_3\), all exponents
one and both biases zero, so \(f(A)_{ij}=\psi(A_{ij})+\epsilon_+\).
For \(\mu=\one\), \(0<t<1\), use
\[
 A_v=\one\mu\T+t(e_1-e_2)v\T,\quad
 v\in\{e_1-e_2,e_2-e_3\},\quad
 G=f(A_v),\quad c=f(\one\mu\T).
\]
Each mean row is \(\mu\T\) and each energy is \(4t^2\).
The convex hull is a segment of length \(2\sqrt2\,t\), equal to both
its diameter and mean width. A column permutation takes one cloud to
the other, commutes with this entrywise \(f\) and fixes \(c\).
Consequently \(\op{G-c}\) is the same in both cases.

Take \(\tilde q=\sqrt3\,e_1\), allowed keys \(e_1,-e_1\) and values
\(e_1,0\). The logits are \((G_{11},-G_{11})\).
Only the first choice of \(v\) changes \(G_{11}\) from \(c_{11}\).
At \(t=0.4\) both operator errors are \(1.339844\) to six decimals.
The cached probability of the first key is \(0.811856\), while the
two native probabilities are \(0.958694\) and \(0.811856\), respectively.
The output is this probability times \(e_1\). The example concerns
algebraic inputs to the readout. Whether a trained model reaches these
joint states is a separate question.

\smallskip\noindent\emph{From one head to a rollout.}
During a cached rollout subsequent queries, keys and values can change.
Even identical prices cannot guarantee predictive agreement. Multiplying
\(G=I_d\) by \(-1\) is reversible at the coefficient level. With
\(\tilde q=\sqrt d\,e_1\) and keys \(e_1,-e_1\), this changes the
first key's softmax weight from \(0.881\) to \(0.119\).

\section{What the comparison establishes}\label{sec:related}

PLGA's quantization--manifold duality \cite[\S7]{G21}, \cite[Vol.~I, \S2.2.1]{G26d}
relates discrete tokens to learned continuous representations. Spectral
duality relates tensor conversions to scalar monotones. Table~\ref{tab:literature}
shows where the two theories meet through distances and shared indices. The
common-bit law and the centered normalization inverse supply the
starting points. The rank budget for completing the Gram and the
restriction with a single shared edge answer different questions
about that same contraction.

The auxiliary labels in~\eqref{eq:shared} price the distances
in~\eqref{eq:anchor} and the width in~\eqref{eq:rows} exactly. A head
need never construct them. Pricing coefficients requires a choice.
A head evaluates a quadratic map on one query matrix. Polarization
extends it to two independent inputs. Although \(B_C\) and \(S_C\)
agree on the diagonal, the flattening ranks rule out a local
restriction from \(\B_C\) to \(\Sy_C\).

The feature columns of \(Q\) give three information levels.
Distances to the origin together with pairwise distances determine
\(D=Q\T Q\). Pairwise distances alone determine \(CDC\). Initial
row normalization with a positive floor, fixed affine parameters
and at most one zero gain determines \(DC\)
(Theorem~\ref{thm:fiber}). At fixed length \(DC\) can determine
the full Gram uniquely (Corollary~\ref{cor:short}), yet no fixed
affine output map recovers it for all identifiable queries.

Both geometries calibrate shared labels at fixed sites. For the
rational Gram coefficients, the output cut and slice construction
determine the cost of full recovery. A single extra index of size
\(\lceil(d^2/r)^N\rceil\) suffices even with integer site maps
(Theorem~\ref{thm:integral}). Arithmetic tensor geometry also
constrains which coefficient errors are admissible. The frame in
Proposition~\ref{prop:cross} preserves real wire prices in
both directions. Its entries can be irrational, so it need not preserve
the grids in~\eqref{eq:twoerror}. Observing nearly equal rows concerns
the placement of sites and supplies no such arithmetic constraint.

For a fixed score operator, the allowed pairs select a second
contraction problem (Appendix~\ref{sec:appendix}). With the output
between the inputs, an entropy maximization gives the exact price
of every mask. In the norm problem a uniform draw from the allowed
pairs determines the marginal entropies. Sending the connected component of the edge
leaves a gap equal to the output weight times the conditional
mutual information of the endpoints. At positive output weight
the refined bounds agree exactly when every connected component
containing an edge is complete bipartite
(Theorem~\ref{thm:maskrate}). A deterministic label of the edge
can save bits even
on a connected mask~\eqref{eq:edge-gap}. A stochastic label gives
a weighted sum of the three coordinates of the region of tension
\cite[Def.~2.2]{PP} as its gap above the lower bound
\eqref{eq:stochastic-gap}. Proposition~\ref{prop:bridge} determines
the best such saving for two squares joined by a bridge.
The same per-edge saving is approached by deterministic descriptions
of long edge words in~\eqref{eq:block-description}.
For uniform causal edges, the weighted prefix inequality
\eqref{eq:causal-prefix} places \((2/3,2/3)\) in the
hypercontractivity ribbon \cite[Ex.~4]{BG16}. On the unit
equilateral triangle a finite stochastic description is optimal
exactly when independent of the edge
(Proposition~\ref{prop:causal}). For each mask it
remains open whether unrestricted tensor approximation can
achieve a lower rate than the best common description.

These distinctions also matter at the decoder. At fixed sites a
shared bit measures a pairwise distance or the normalized mean width
of a cloud \cite[Thms.~1.1 and 5.3]{EG}. The learner can change the
cloud. With keys, values and the last query held fixed, an orthogonal
perturbation of earlier queries changes the Gram only quadratically.
Under the hypotheses of Theorem~\ref{thm:response}, the half
mixed derivative \(\cJ\Pi(X\T Y)\) retains every centered slice
exactly when \(\rank\cJ=r_C\). The count of \(\lfloor d/2\rfloor+1\)
calls at \(d\ge3\) holds generically for the decoder families in
Theorem~\ref{thm:witness}, with the
unpaired coordinate fixed for odd \(d\). With the distinct
rotary nodes and relative rotations of Theorem~\ref{thm:reuse},
reusing symbols attains the dimension bounds imposed by the last
normalization and vocabulary centering. The readout
can suppress directions. Neither the call count nor the wire
dimension bounds the trained sensitivity away from zero.

The application determines which data can be fixed. The operator \(G\)
is common to all copies in Appendix~\ref{sec:appendix} but can change
with each decoder prefix. Even at one prefix, adding \(v\) to the
final shift \(\beta_8\) translates every learned row. The readout can
change while all row distances and Gram coefficients stay fixed.
The sign example in Section~\ref{sec:inference} shows that an
invertible map at a coefficient site can preserve prices and
change softmax weights.

\section{Response and substitution in five PLDR-LLMs}\label{sec:pilot}
We follow the four questions in Table~\ref{tab:response-questions}.
To test whether the decoder preserves every slice, we first check
the constructed panels (Section~\ref{sec:panel-checks}) and then
measure sensitivity at trained weights
(Section~\ref{sec:trained-derivatives}). For each trained head,
we fix a unit Gram direction \(W\) on validation. Recomputing
the centered-logit derivative \(\cJ_i W\) on each test prefix
measures what \(W\) retains (Section~\ref{sec:retention}).
Predicting that vector requires an output rule
(Section~\ref{sec:output-prediction}). We test how the results
depend on prefix length and the distribution of the perturbations
(Section~\ref{sec:length-probes}). Finally, we replace the
operators themselves and measure the change in next-token
probabilities (Section~\ref{sec:finite-intervention}).

\subsection{Can we recover every slice?}\label{sec:panel-checks}
We first test the constructed decoder parameters.
Section~\ref{sec:trained-derivatives} measures sensitivity at
trained weights. For the short panels in Theorem~\ref{thm:witness}
we used
the signed probes of Section~\ref{sec:finite-examples} at
\(h=0.1,\nu=2,D_{\rm m}=2d\), with unit floors and probe residual
norm one. Starting at the prescribed projections, we computed the
binary64 differential on the full symmetric basis. At cutoff
\(10^{-10}\sigma_1\) both families had just one null mode for
\(d=3,4,5,7,8,15,16,31,32,63,64\). At \(d=64\) each reached
numerical rank 2,079 in 33 calls. The ratios of the smallest retained singular
value to the largest were \(0.00013527\) untied and \(0.00029962\)
tied. At the same cutoff both families also reached rank
2,079 in the one-head construction with model width and
vocabulary size both reduced to 64 (Theorem~\ref{thm:reuse},
Section~\ref{sec:finite-examples}).

In separate wider controls we checked the cyclic test with normalized Gaussian
rows, \(h=0.1\), \(\nu=2\), \(D_{\rm m}=4d\), unit probe residuals
and unit floors. Using a cutoff of \(10^{-10}\sigma_1\) on the
differential divided by \(h\), the ranks were \(9,20,35,135,527,2079\)
at head dimensions \(4,6,8,16,32,64\). At \(d=64\) the extreme singular values
were \(3.33\cdot10^{-7}\) and \(1.66\cdot10^{-3}\). Dropping the
last of 33 calls gave rank 2,048.

For the nested prefixes in~\eqref{eq:tied-limit} we used normalized
Vandermonde rows at equally spaced nodes in \([-1,1]\), the same
amplitude, dimensions and floors, and a tied vocabulary of size
\(2d+1\). Starting at the prescribed query, key and value projections,
we differentiated the nine metric normalizations, binary power map,
attention and two suffix normalizations. With the same relative
cutoff the ranks were \(9,20,35,77,135\) at \(d=4,6,8,12,16\).
The ratio of the smallest retained singular value to the largest fell
from \(0.0974\) to \(2.00\cdot10^{-6}\).

For each odd \(d\) from 3 through 15 we used \((d+1)/2\)
calls. In order of increasing \(d\), the cyclic and nested tests
both gave ranks \(5,14,27,44,65,90,119\). Each test starts from the prescribed rotated
coordinates and uses binary64 with the same relative cutoff.
This checks the finite witnesses in~\eqref{eq:odd-count}.
Section~\ref{sec:finite-examples} also reports the wider tied
test with signed probes for even \(d\).

For comparison, keep the key and value construction but take
\(d=4,\nu=2,\ D_{\rm m}=16\), four coordinate queries \(e_j\),
unit normalization floors, unit probe residual norm and constant
matrix bias 3. Each query reads one centered row. Map the value coordinates isometrically to
the centered vocabulary with matrix \([I,-I,0]\T/\sqrt2\).
The nine singular values ranged from \(0.05997\) to \(0.15486\).
For \(X=e_1e_1\T,\ Y=e_1e_2\T\) in the \(2\times4\) panel coordinates
we compared the analytic response with
\[
 \frac{f(tX+tY)-f(tX-tY)-f(-tX+tY)+f(-tX-tY)}{8t^2}
\]
using centered log probabilities. At steps \(2^{-4},2^{-7},2^{-10}\),
relative errors were \(4.88\cdot10^{-3},7.67\cdot10^{-5},1.20\cdot10^{-6}\).
The symmetric first difference and the frozen response vanished.

With one through four coordinate probes the ranks were \(3,6,8,9\).
Three cyclic probes thus see one additional dimension.
A nonzero earlier branch that scales each token by the same positive
factor before unit-gain normalization preserves the embedding
directions. One can absorb the resulting scales in the projections.
For a tied readout with orthogonal key and probe embeddings, a
disjoint value space leaves only radial modulation of the probe.
Mapping values to the key space exposes the full vector. In a
four-probe calculation at residual norm \(1.3\) the two ranks were
4 and 9. As an additional test on unit centered embeddings,
an earlier block first normalized the token, doubled it by adding
an identity feed-forward branch with a constant gate, then
normalized it again. At unit floors the resulting probe norm was
\(1.74574\). Rescaling the query, key and value projections restored
the prescribed tables, and the untied panel retained rank nine.
These variations test the construction. They supply no
genericity claim for other architectures.

\subsection{Calls and the scale of the derivative}\label{sec:trained-derivatives}
We evaluated all 14 final-layer heads in each of five released
110M-parameter PLDR-LLMs
\cite{G26a,PLDR} on WikiText-2 \cite{WT2}. Each head has \(d=64\)
query features. Each panel contained 64 fresh, unpadded prefixes
of 128 tokens. Within each split we took the earliest of eight sampled offsets per
eligible article, then second offsets in article order until 64. This covered 59
validation and 58 test articles. The two sets of article titles
are disjoint. Pretraining overlap is unknown. Each call excludes
its own target. We fit input directions from derivatives without
using next-token labels.

The models are numbered as in the released v51-SOC-110M series.
We concatenated rows within articles, used the common tokenizer
without extra symbols, required 1,032 tokens and sampled eight
offsets without replacement from \(0,\ldots,L-1025\) for article
length \(L\). We added 1,024 to each offset to index the held-out token
from zero. We used only its 128 predecessors in a fresh call. The
generator seed for article \(j\), numbered from zero, was \(82000+j\)
on validation and \(83000+j\) on test, using NumPy's default PCG64.
The repository records source revisions and SHA-256 digests.

Two calls from the same article can share context. At zero-based
target position \(t\) the input spans \(t-128,\ldots,t-1\).
A later prefix contains the earlier target position exactly when
the gap \(g\) between targets satisfies \(1\le g\le128\). At 128
the prefixes themselves would be disjoint. The five validation
gaps in article order were \(7,91,28,18,1344\) tokens and the six
test gaps were \(49,1006,235,1822,212,597\). Thus four validation
articles and one test article had such an inclusion. This check
uses positions within articles, independent of token identity.

We used \(\nu=2\), any two orthonormal directions annihilated by the earlier queries'
transpose, and a separate \(\cJ\) for each head. We scaled centered logits by
\(1/\sqrt{|\mathrm{vocab}|}\), stacked the calls without averaging and used an
orthonormal basis of \(\cV\). Starting at coordinates \(\sin(l+0.1)\), \(0\le l<2079\),
we used 150 steps of power iteration to estimate the leading right singular direction
\(v\) on validation. We report the test fraction \(\|\cJ_{\rm test}v\|_2^2/\nf{\cJ_{\rm
test}}^2\) and stable rank \(\nf{\cJ_{\rm test}}^2/\sigma_1^2\). The mean fraction for
a uniform random unit direction is \(1/2079\).

We evaluated the smooth real formulas numerically in a binary64
reimplementation at the pinned weights, including rotary operations,
attention softmax, normalizations and vocabulary readout.
The \href{https://huggingface.co/fromthesky/PLDR-LLM-v51-SOC-110M-1/blob/7a34e2ca9aa78038683677cfda17fe3a9fe6da8a/modeling_pldrllm.py}{pinned model 1 implementation} uses float32 operations in the rotary and eager softmax paths. Detectability in a deployed decoder requires a separate run in its actual arithmetic.

Symmetric coordinates scale off-diagonals by \(\sqrt2\) and a
Householder reflection separates \(E\). We compressed each call
before stacking to preserve column inner products. Let \(m\) be the vocabulary size,
\(W_c\) the vocabulary weight matrix centered over tokens, \(S_i\) the suffix
differential for a head, and \(H_i\) the differential into that head's output. For
call \(i\) set
\[
  \cJ_i=m^{-1/2}W_c S_i H_i,\qquad
  L\T L=W_c\T W_c/m,\qquad LS_i=Q_iR_i,\qquad Q_i\T Q_i=I .
\]
Writing \(\widehat{\cJ}_i=R_iH_i\) gives the exact identities
\[
 \cJ_i\T\cJ_i=H_i\T R_i\T R_i H_i
              =\widehat{\cJ}_i\T\widehat{\cJ}_i,\qquad
 \cJ\T\cJ=\sum_i\widehat{\cJ}_i\T\widehat{\cJ}_i .
\]
Stacking adds the right Grams without averaging. The left Gram changes dimension
here. The right Gram determines singular values, right singular directions up to
degeneracy, and directional energies. A synthetic direct-versus-compressed check
gave a relative Frobenius discrepancy of \(4.73\cdot10^{-16}\) in this identity.
We computed singular values on the compressed stack and evaluated
directions separately on test calls. The factors \(Q_i\) can
differ across calls. Averaging compressed outputs would therefore
mix different bases. For the constant-output comparison in
\eqref{eq:output-loss} we use a common centered vocabulary basis.

\begin{center}\small
\begin{localtable}
\caption{Test spectra and energy retention by model.}\label{tab:derivative-scale}
\begin{tabular*}{\linewidth}{@{\extracolsep{\fill}}crrrrrr@{}}
\toprule
Model&\(\sigma_1\)&Stable rank&\(r_{-3}\)&\(r_{-6}\)&Leading&Rank two\\
\midrule
1&\(3.18\cdot10^{-5}\)&1.18&155&923.5&81.78\%&81.87\%\\
2&\(2.87\cdot10^{-9}\)&1.11&64&141.5&88.88\%&88.88\%\\
3&\(3.39\cdot10^{-11}\)&1.28&145.5&775.5&77.21\%&77.26\%\\
4&\(4.51\cdot10^{-10}\)&1.12&64&431&88.10\%&88.15\%\\
5&\(6.01\cdot10^{-13}\)&1.11&63&78&88.47\%&88.48\%\\
\bottomrule
\end{tabular*}
\end{localtable}
\end{center}
Table~\ref{tab:derivative-scale} reports test medians over 14 heads per model. \(r_{-k}\) counts singular
values above \(10^{-k}\sigma_1\). Half-integers come from even sample
sizes. The first singular value measures stacked logit RMS per unit
Frobenius input. The last two columns use validation directions.
Threshold counts cannot establish algebraic rank.

For the first head and first call of each split and checkpoint we
also differentiated twice through the perturbed query rows. A
separate evaluation on model 1, first validation call and head,
compared the four signed log probabilities with the derivative in
the symmetric Gram direction. Here \(X_{ij}=\sin(l+0.15)\),
\(Y_{ij}=\cos(1.73l)\), \(l=64i+j\) with zero-based indices.
At \(t=2^{-5},2^{-7},2^{-9},2^{-10}\) relative errors were
\(0.0232,0.00145,0.0000964,0.000121\) at target RMS
\(4.70\cdot10^{-6}\). Across \(2^{-2}\) through \(2^{-10}\)
the largest symmetric first-difference RMS was below \(2\cdot10^{-12}\)
and freezing the operator gave zero. This checks the suffix using
the same input loader and prefix activations.

\subsection{How much transfers in one input direction?}\label{sec:pilot-transfer}
We fitted one direction \(W\) per head on 64 validation prefixes
from 59 articles and tested it on 64 prefixes from 58 other
articles. All prefixes had 128 tokens. Across the 70 final-layer
heads of five PLDR-LLMs, recomputing the centered-logit derivative
along \(W\) on each test prefix retained a median \(87.21\%\)
of the squared derivative energy. Reusing the validation mean
output gave a median gain of \(-0.44\%\) over predicting zero.
Reusing the validation mean operator and mean tangent while
recomputing attention and the suffix derivative gave a median
gain of \(86.37\%\) (Table~\ref{tab:output-rules}).

The measurements use binary64. With two probe rows, unit input
separation and nonzero output, the coefficient \(I_2\otimes W\)
has rank four and costs two bits for a nearby exact rank-two
direction. Using the normalized projection of the stored matrix
instead gives rank 128 and seven bits by~\eqref{eq:probe-rank}.

\smallskip\noindent\emph{Which matrix has rank two?}
Reshape the validation direction into \(V\in\cV\). Let \(P_2\)
project onto the span of two eigenvectors with the largest absolute eigenvalues.
Put \(B=P_2VP_2\), \(D_P=P_2EP_2\) and
\[
 F=B-\frac{\ip{B}{D_P}_{\rm F}}{\nf{D_P}^2}D_P,\qquad
 W_{\rm fac}=F/\nf F .
\]
Take \(F=B\) when \(D_P=0\). Since \(F=P_2FP_2\),
\(\ip{F}{E}_{\rm F}=\ip{F}{D_P}_{\rm F}=0\). The orthogonal
projection followed by normalization maximizes alignment with
\(V\) among unit symmetric matrices in \(\cV\) supported on
this fixed plane. We do not optimize over planes after imposing
the constraint. The rank of \(W_{\rm fac}\) is at most two
and equals two exactly when its restriction to the plane is
nonsingular. If the residual \(F\) vanishes, it cannot be normalized
to give a direction. For a defined unit direction \(W\), the retained
fraction is undefined when the response map \(\cJ\) has zero
Frobenius norm. If \(\cJ\ne0\) and \(\cJ W=0\), the fraction is zero.
In the pilot both \(F\) and the stacked response map were nonzero
for every head. We chose this comparison after
inspecting the pilot.

The measurements use dense binary64 approximations \(W_{\rm fp}\).
The first two singular values ranged over \(0.723\)--\(0.871\)
and \(0.492\)--\(0.691\), respectively. The numerical test in
\path{pilot/directions.py} requires the second to exceed
\(10^{-4}\) and the third to be below \(10^{-10}\). Small
singular values can still be nonzero. All 70 archived primary
arrays and their exact projections \(\Pi W_{\rm fp}\) have
rank 64. For each array we also found a unit \(W_\star\in\cV\)
of exact rank two within \(2\cdot10^{-15}\) in Frobenius norm
up to sign (p.~\pageref{par:exact-directions}).

The two-bit price applies to \(W_\star\) or a nondegenerate
\(W_{\rm fac}\). The seven-bit price applies to
\(\Pi W_{\rm fp}/\nf{\Pi W_{\rm fp}}\). Below, ranks and prices
refer to exact constructions. Fractions and gains are binary64
estimates unless an exact bound is stated.

\smallskip\noindent\emph{A common denominator for prediction.}
For one head, fix a unit direction \(W\in\cV\) from validation
and put \(q_i=\cJ_i W\) in common centered vocabulary coordinates.
A separate orthogonal change of output coordinates on each call
preserves energies but can change vector averages.
A call with \(\cJ_i=0\) contributes zero to both sums defining
retention. The panel denominator \(E_h=\sum_i\nf{\cJ_i}^2\)
is positive if any call has a nonzero map.
For \(E_h>0\) on test, expanding the squared
error as in~\eqref{eq:output-loss} gives retention \(R\) for the
recomputed derivatives \(q_i\) and gain \(g\) over zero for
predictions \(y_i\),
\[
 R=\frac{\sum_i\nrm{q_i}_2^2}{E_h},\qquad
 g=R-\frac{\sum_i\nrm{q_i-y_i}_2^2}{E_h}.
\]
For a fixed full map \(A\) the gain is
\(1-\sum_i\nf{\cJ_i-A}^2/E_h\). Negative gain means larger
squared error than predicting zero. For Table~\ref{tab:output-rules} we sum within each head before taking the median across heads.
\begin{center}\small
\begin{localtable}
\caption{Median retention and prediction gain at 128 tokens.}\label{tab:output-rules}
\begin{tabularx}{\linewidth}{@{}L{.34\linewidth}Yr@{}}
\toprule
\thh{Rule at 128 tokens}&\thh{What the test prefix supplies}&\thh{Median (\%)}\\
\midrule
Native output at \(W\)&Current derivative in that direction&87.21\\
Validation mean output&No new fit or derivative&\(-0.44\)\\
Validation mean map&No new fit or derivative&\(-0.64\)\\
Test mean output at \(W\)&In-sample fit to test responses&2.13\\
Test mean map&In-sample fit to test maps&2.35\\
Mean tangent&Fresh attention and suffix derivative&86.37\\
One-entry update (\emph{post hoc})&Also a current readout preactivation&86.37\\
\bottomrule
\end{tabularx}
\end{localtable}
\end{center}
The mean tangent is the validation mean of the native
directional derivatives. We insert it at the mean operator.
The update refreshes one readout slope per head at a coordinate
chosen on validation. Although both medians round to \(86.37\%\),
the update raises model 1's gain pooled by energy from
\(39.42\%\) to \(83.91\%\). We devised it after seeing the
pooled loss in this model.

\subsubsection{What does \texorpdfstring{\(W\)}{W} retain?}\label{sec:retention}
We recompute the native output for every test call. Only the
choice of input direction varies in Table~\ref{tab:direction-choice}.
\begin{center}\small
\begin{localtable}
\caption{Test energy retained by each choice of input direction.}\label{tab:direction-choice}
\begin{tabular*}{\linewidth}{@{\extracolsep{\fill}}lrrr@{}}
\toprule
\thh{Direction estimated from validation}&\thh{Median}&\thh{Minimum}&\thh{Over 50\%}\\\midrule
Leading validation direction&87.20\%&55.02\%&70/70\\
Plane projection&87.21\%&55.06\%&70/70\\
Rank-one alignment in \(\cV\)&31.48\%&15.89\%&0/70\\
One direction shared across 14 heads&75.07\%&8.65\%&52/70\\
Best single row by validation alignment&49.82\%&20.57\%&35/70\\
Centered trace direction \(C/\nf C\)&0.020\%&0.0008\%&0/70\\
\bottomrule
\end{tabular*}
\end{localtable}

\end{center}
Entries are fractions of squared test response. The single-row control projects \(V\)
onto the best space \(\{\sym(e_i z^\top):z^\top\one=0\}\) and normalizes.
This control can have rank two. Within each model the selected
row was strikingly consistent. The one-based indices in model
order were \(63,40,52,42,13\), except for model 3, head 8, which
selected row 19. A comparison with learned gains across independent
initializations would require aligned coordinates or a permutation
control. For rank one, use \(uu\T\) with \(u\)
a unit eigenvector of \(CVC\) of largest absolute eigenvalue. For a
shared direction, stack the 14 vectorized unit validation directions
of one model as rows and use a leading right singular vector. This
maximizes the sum of squared alignments and ignores sign choices. The median
absolute change from the full direction to the plane projection
is 0.044 percentage points.

The median fraction using the best direction chosen on test itself
was \(88.41\%\). For the plane projection the range was
\(55.06\%\)--\(93.24\%\). The measured vector \(\cJ_{\rm test}W\)
uses test prefixes. The median \(87.21\%\) measures transfer of the input direction.
A full map fixed at its validation mean instead gives median gain
\(-0.64\%\) against zero on these same 70 heads
using~\eqref{eq:fixed-map}. Predicting a response requires an output
rule. Neither measurement estimates next-token accuracy. The price applies to a single coefficient tensor.

\smallskip\noindent\emph{Weighting and dependence.}
For each head set \(n_i=\nrm{\cJ_iW}_2^2,\ e_i=\nf{\cJ_i}^2\).
The primary ratio \(\sum_i n_i/\sum_i e_i\) weights calls by energy.
The median over heads of the equal-call mean of \(n_i/e_i\) was
\(86.78\%\), with every head above half. All 4,480 denominators were
positive. Individual fractions ranged from \(0.68\%\) to \(98.06\%\).
The 172 fractions below half came from models 1 and 3.
The concentration statistic \(K=(\sum_i e_i)^2/\sum_i e_i^2\)
had median 18.59 and range 5.00 to 33.00. One call supplied
\(41.18\%\) of its head's energy. Correlated prefixes preclude
reading \(K\) as a count of independent observations. With \(W\)
fixed, deleting one test article at a time left all \(58\times70\)
primary ratios above \(53.24\%\). The largest absolute shift was
15.20 percentage points. Heads also share inputs and parameters
upstream. These are descriptive checks on this panel.

\smallskip\noindent\emph{One call per article.}
We retained the earliest sampled call of each article on validation,
on test or on both. Reducing validation means repeating all 150
power steps and the plane projection in every head. Reducing
test changes only the calls entering the ratio. In all four cases
in Table~\ref{tab:panel-sizes} the decoder recomputes the output on each test call.
\begin{center}\small
\begin{localtable}
\caption{Retention after reducing the fit or test panel.}\label{tab:panel-sizes}
\begin{tabular*}{\linewidth}{@{\extracolsep{\fill}}rrrrr@{}}
\toprule
\thh{Fit calls}&\thh{Test calls}&\thh{Median}&\thh{Minimum}&\thh{Over 50\%}\\
\midrule
64&64&87.2093\%&55.0616\%&70/70\\
64&58&87.3751\%&51.1733\%&70/70\\
59&64&87.1958\%&54.9951\%&70/70\\
59&58&87.3432\%&51.1147\%&70/70\\
\bottomrule
\end{tabular*}
\end{localtable}
\end{center}
The last median exceeds the first by \(0.134\) percentage points.
Taking differences within heads first gives a median of
\(-0.056\) points and a range from \(-6.824\) to \(+2.378\).
Model 3, head 1 gives both endpoint minima. The two 64-call panels
remain primary. The smaller panels reuse the same articles and
provide a sensitivity check on sampling.

\smallskip\noindent\emph{Price at fixed output dimension.}
We applied the bounds of Section~\ref{sec:response} with the leading
test direction for each head. We used 150 power steps initialized at
the validation direction. For \(\cJ_{\rm test}\T\cJ_{\rm test}\)
divided by its trace, the largest eigenpair residual norm was
\(3.72\cdot10^{-16}\) or less and the leading Rayleigh quotients
agreed with the spectral fractions to within \(5\cdot10^{-13}\).
In Table~\ref{tab:price-margins} each margin subtracts the computed upper bound from the fraction
retained by the binary64 plane projection on that same head.

\begin{center}\small
\begin{localtable}
\caption{One-output bounds and margins over cheaper tensors.}\label{tab:price-margins}
\begin{tabular*}{\linewidth}{@{\extracolsep{\fill}}lrr@{}}
\toprule
One-output comparison & Median bound & Minimum margin (points)\\
\midrule
Rank-one \(W\) in \(\cV\)&34.65\%&12.95\\
Arbitrary \(\rank B\le2\)&51.72\%&8.73\\
Arbitrary \(\rank B\le3\)&69.98\%&4.08\\
\bottomrule
\end{tabular*}
\end{localtable}
\end{center}
The closest case was model 3, head 1, at \(55.06\%\) against
\(50.98\%\). Even allowing a fit on test, every cheaper member of
this single-output class falls short of the plane projection on the
primary 64-call validation and 64-call test panels according to the
computed bounds.

\smallskip\noindent\emph{One price for the entire tensor.}
On the unit equilateral triangle, we can also allow every output
dimension. With \(\nu=2\), compare the measured retention with
the bounds for price strictly below two bits in
Section~\ref{sec:compression}. Lemma~\ref{lem:price-cut} bounds
both input ranks by three. On the primary panel
\eqref{eq:input-cut} separates 69 heads and~\eqref{eq:power-cut}
separates the remaining head, model 3, head 1. Using the first
bound when sufficient and the better bound otherwise, the median
paired margin was 12.32 percentage points and the minimum was
1.3832 points in model 1, head 12. After reducing both panels
the two bounds leave one comparison undecided. The refinement in
Table~\ref{tab:reduced-bounds} of Appendix~\ref{sec:output-checks}
gives a margin of just 0.0497 points there. These are exploratory binary64 estimates.
A separate calculation on p.~\pageref{par:fixed-rows} uses
\eqref{eq:support-split} and nearby exact rank-two directions
for model 3, head 1 (Tables~\ref{tab:row-subdivision}--\ref{tab:certified-gaps}). On the frozen projected arrays the gaps
exceed 0.529 points for 59/58 calls and 3.830 for 64/64.
The certificate begins at the unpacked rows. Equal prices,
separately priced sums and inference time lie outside this comparison.

\smallskip\noindent\emph{Dependence on the sampled prefix.}
The separation for all 70 heads holds in the computed bounds
for two choices of validation and test calls. These are the primary
64/64 panels and the 59/58 panels using the earliest sampled call
per article. The ordering depends on the prefixes and the fit.

Keep the 64-call validation directions. In each of 58 test
articles, sort the eight sampled targets by position and use
the \(j\)th for panel \(j\). Across these panels the head medians
of retained centered-logit derivative energy range from \(86.92\%\)
to \(87.71\%\). The minimum falls below half on panels 5 and 8.

On panel 8 in model 3, head 5, the binary64 fit on test for
the rank-three construction of price \(\lb 3\) retains \(47.51\%\), exceeding the transferred direction's
\(46.92\%\). Refitting on the earliest validation call in each of
59 articles raises the latter fraction to \(48.67\%\), above this
particular competitor on the original panel. Replacing just one
of the 58 test prefixes lets the same cheaper coefficient exceed
both validation fits, with all three inputs fixed and the outputs
recomputed on each prefix
(Tables~\ref{tab:offset-retention}--\ref{tab:offset-replacement}). On the original panel a single call accounts for \(34.12\%\)
of the energy. Removing it raises the primary direction's share
to \(55.38\%\). On panel 5 the same construction does not beat
the transferred direction for the head below half. Neither
competitor is known to be optimal.

For model 1, head 3 we also chose both inputs on 64 validation
calls. On a common panel chosen to minimize their gap using
test responses, the plane projection retained \(67.00\%\) and the
rank-three construction \(70.46\%\). This search gives no
frequency estimate for new articles. Section~\ref{sec:output-checks}
gives the calculations. These exploratory binary64 comparisons
transfer only the input direction. Every test call still requires
its own output.

\subsubsection{Can we predict the output?}\label{sec:output-prediction}
We return to the primary 64/64 panels and fix the validation
direction \(W\). We first require one output for all test prefixes,
then let the prediction depend on the current prefix. Write \(q_i=\cJ_i W\) in common
vocabulary coordinates and \(e_i=\nf{\cJ_i}^2\). Here \(q_i\)
denotes an output response, distinct from an attention query.
Bars indicate means over the named panel. For a constant centered
output \(y\), the map \(L\mapsto y\ip{W}{L}_{\rm F}\) has squared
Frobenius norm \(\nrm y_2^2\) because \(\nf W=1\). Summing its
inner products with \(\cJ_i\) over an orthonormal input basis
gives \(\ip{y}{q_i}\). Expanding the squared loss therefore gives
\begin{equation}\label{eq:output-loss}
 \nf{\cJ_i-y\ip{W}{\cdot}_{\rm F}}^2
 =e_i-\nrm{q_i}_2^2+\nrm{q_i-y}_2^2 .
\end{equation}
The best output for each prefix is \(q_i\), with test energy
fraction \(R=\sum_i\nrm{q_i}_2^2/\sum_i e_i\). Relative to the
zero map the gain from a fixed \(y\) on test is
\[
 g(y)=\frac{2\ip{y}{\bar q_{\rm test}}-\nrm y_2^2}{\bar e_{\rm test}} .
\]
All measured denominators were positive. On either panel the
residuals around the mean sum to zero, so averaging
\(\nrm{q_i-y}_2^2\) gives the mean squared deviation from
\(\bar q\) plus \(\nrm{\bar q-y}_2^2\). Thus the validation fit
is \(y=\bar q_{\rm val}\), while \(g_*=\nrm{\bar q_{\rm test}}_2^2/
\bar e_{\rm test}\) is the best in-sample test gain at fixed \(W\).
The two losses are
\[
 R-g_*=\frac{\sum_{i\in{\rm test}}\nrm{q_i-\bar q_{\rm test}}_2^2}
                   {\sum_{i\in{\rm test}} e_i},
 \qquad
 g_*-g(\bar q_{\rm val})=
 \frac{\nrm{\bar q_{\rm test}-\bar q_{\rm val}}_2^2}{\bar e_{\rm test}} .
\]

\smallskip\noindent\emph{Removing the restriction on the input.}
Allow an arbitrary fixed map \(A:\cV\to\R^m\) in the same centered,
RMS-scaled vocabulary coordinates, where \(m\) is the vocabulary
size. Put \(E_*=\bar e_{\rm test}>0\). Expanding around the test
mean in the Frobenius inner product gives
\begin{equation}\label{eq:fixed-map}
 \overline{\nf{\cJ_i-A}^2}_{\rm test}
 =E_*-\nf{\bar\cJ_{\rm test}}^2+\nf{A-\bar\cJ_{\rm test}}^2 .
\end{equation}
Indeed the residuals \(\cJ_i-\bar\cJ_{\rm test}\) sum to zero,
so the cross term vanishes. Taking \(A=0\) determines the first
two terms. The fractional gain over zero is thus
\[
 g_{\rm map}(A)=
 \frac{\nf{\bar\cJ_{\rm test}}^2-\nf{A-\bar\cJ_{\rm test}}^2}{E_*}.
\]
The validation fit is \(A=\bar\cJ_{\rm val}\). The test mean
maximizes gain in sample among all common maps. Splitting the
input along \(W\) and its orthogonal complement gives a check.
On \(W\) the best common map contributes \(g_*\). On the
complement the squared norm of the mean is bounded by the mean
squared norm. Hence \(g_{\rm map}(\bar\cJ_{\rm test})\le g_*+1-R\).

\smallskip\noindent\emph{A probability-weighted comparison.}
For the native vocabulary law \(p_i\), put \(F_i=\diag(p_i)-p_i p_i\T\).
Differentiating log-sum-exp twice gives this covariance matrix,
the local quadratic metric for Kullback--Leibler divergence under
a logit perturbation. Recompute the output at the same \(W\) and form
\[
 R_{\rm KL}=\frac{\sum_i q_i\T F_iq_i}{\sum_i\tr(\cJ_i\T F_i\cJ_i)} .
\]
The common RMS scaling and the factor of one half in the quadratic
term cancel. This ratio measures local sensitivity with a different
metric. A finite change in probability requires its own evaluation.

\begin{center}\small
\begin{localtable}
\caption{Per-prefix retention and constant-output gains.}\label{tab:fixed-outputs}
\begin{tabular*}{\linewidth}{@{\extracolsep{\fill}}lrrrr@{}}
\toprule
Medians in percent & Per prefix \(R\) & Validation fit \(g(\bar q_{\rm val})\)
 & Test fit \(g_*\) & \(R_{\rm KL}\)\\
\midrule
Model 1&81.87&\(-0.61\)&1.75&81.91\\
Model 2&88.88&\(-0.15\)&2.38&89.31\\
Model 3&77.26&\(-0.31\)&2.18&76.93\\
Model 4&88.15&\(-0.60\)&2.16&87.52\\
Model 5&88.48&\(-0.87\)&1.91&89.26\\
\midrule
All 70 heads&87.21&\(-0.44\)&2.13&87.44\\
\bottomrule
\end{tabular*}
\end{localtable}
\end{center}
Each model contributes 14 heads to Table~\ref{tab:fixed-outputs}. The validation mean gave a larger
loss than the zero map on 50 heads. Even the best test constant gained at
most \(12.37\%\). Taking differences within each head before
computing medians, fixing the output on test cost 84.43 percentage
points and fitting the constant on validation cost a further 2.59
points. Most of the loss reflects variation across prefixes.

For full maps the validation mean gave median gain \(-0.64\%\)
and larger squared error than the zero map on 52 of 70 heads. The test mean gave median gain
\(2.35\%\) with a maximum of \(12.57\%\). The upper check
\(g_*+1-R\) was below \(46.05\%\) in every head. Allowing all
input directions therefore leaves a large difference between
recomputing an output and predicting a fixed response.
The predictor on p.~\pageref{par:prefix-predict} uses the current
prefix to vary its output.
With the local KL metric, 69 heads retained
more than half. Model 3, head 1 fell from \(55.06\%\) to
\(41.30\%\). Both comparisons are exploratory.

We checked all 4,480 test head--prefix pairs by applying explicit
chain rules in the final layer. Compared with the compressed
calculation, the largest relative difference in the numerator or
denominator of the per-call energy fraction was below
\(1.013\cdot10^{-13}\). A forward directional derivative through
the active head, suffix and readout, using the archived total
energies, agreed on \(R,g(\bar q_{\rm val}),g_*\) to within
\(4.6\cdot10^{-15}\) in absolute units. The methods share upstream
states, input panels and validation directions. See
Appendix~\ref{sec:output-checks} (p.~\pageref{sec:output-checks})
for the common-coordinate calculation.

\smallskip\noindent\phantomsection\label{par:prefix-predict}\emph{Predicting the output from the current prefix.}
Which parts of the differential can we reuse? On both primary
panels each call uses the 128 tokens immediately preceding its
target, without padding. No target labels enter the direction
fit. On the 64 validation calls freeze \(W_h\) for each head \(h\) and form
\[
 \bar G_h=\operatorname{mean}_{i\in{\rm val}}G_h(D_{ih}),\qquad
 \bar T_h=\operatorname{mean}_{i\in{\rm val}}\dd G_h(D_{ih})[W_h].
\]
We differentiate at each native Gram before averaging.
Use all 14 mean operators in the last layer on each of the
64 primary test calls. To predict the response for head \(h\),
vary just that operator along the external path
\(\bar G_h+s\bar T_h\) and take the centered-logit derivative
at \(s=0\). Call it \(\widehat q_{ih}\). This uses fresh
earlier states, queries, keys, values, attention and a suffix
Jacobian-vector product. Differentiating a fixed operator with
respect to earlier queries would give zero through that path.

Suppress \(h\) and retain the native \(q_i=\cJ_i W,\ e_i=\nf{\cJ_i}^2\)
for evaluation. The predictor uses no fitted scale. Applying
\eqref{eq:output-loss} separately with \(y=\widehat q_i\) gives
the gain over zero
\begin{equation}\label{eq:prefix-gain}
 g=1-\frac{\sum_i\nf{\cJ_i-\widehat q_i W^*}^2}{\sum_i e_i}
   =R-\frac{\sum_i\nrm{q_i-\widehat q_i}_2^2}{\sum_i e_i},
 \qquad W^*L=\ip WL_{\rm F}.
\end{equation}
This post hoc comparison uses binary64. Table~\ref{tab:tangent-pooling} gives percentages.
Each median uses 14 heads.
Pooling sums numerators and denominators over calls and heads
within a model before dividing.
\begin{center}\small
\begin{localtable}
\caption{Median and energy-pooled gains for the mean tangent.}\label{tab:tangent-pooling}
\begin{tabular*}{.93\linewidth}{@{\extracolsep{\fill}}lrrrr@{}}
\toprule
\thh{Model}&\thh{Median \(R\)}&\thh{Median \(g\)}&
\thh{Pooled \(R\)}&\thh{Pooled \(g\)}\\
\midrule
1&81.87&79.85&84.50&39.42\\
2&88.88&88.19&89.41&88.54\\
3&77.26&76.60&83.23&82.62\\
4&88.15&87.35&88.64&87.80\\
5&88.48&87.75&90.23&89.44\\
\bottomrule
\end{tabular*}
\end{localtable}
\end{center}
Across 70 heads the median gain was \(86.37\%\). The median
of the paired losses \(R-g\) was \(0.754\) percentage points.
All head gains were positive and 68 exceeded half. Of the 4,480
individual head--call gains, 15 were negative. In model 1,
heads 1 and 4 fell from \(80.70\%\) and \(85.31\%\) to
\(31.63\%\) and \(32.83\%\), respectively. Together they carried
\(86.15\%\) of the model's energy, including \(79.30\%\) from
head 4. Their summed prediction errors divided by model 1's total
energy account for \(44.98\) of the \(45.08\) percentage points
between the two pooled fractions. Even fitting a separate constant
scale for each head on the test responses raised the pooled gain
by only 0.26 percentage points. Variation in the best signed
scale across calls accounted for 40.42 points. These fitted bounds
diagnose the errors in~\eqref{eq:prefix-gain}. In a \mbox{\emph{post hoc}}
test, updating one readout derivative entry per head chosen
on validation raised the primary model 1 pool from
\(39.42\%\) to \(83.91\%\). The median over all 70 heads moved
by less than 0.004 percentage points. The rule was devised after
seeing the pooled loss and reuses the test articles
(p.~\pageref{par:readout-entry}).

Keeping the same fit on the eight test panels defined in
Section~\ref{sec:output-checks}, the median gain ranged from
\(86.07\%\) to \(86.89\%\). Pooling the 464 calls within each
head gave median \(86.57\%\) and minimum \(42.18\%\).
These comparisons are exploratory. Tables~\ref{tab:scale-pools}
and~\ref{tab:readout-controls} in Appendix~\ref{sec:output-checks}
give the scale and tangent controls. The two-bit price for the
exact bilinear coefficient excludes the cost of evaluating this predictor.

\subsubsection{What changes with length or probe law?}\label{sec:length-probes}
We extended the test prefixes to 512 tokens at the same 64
targets. Rotary positions restarted at zero on each call. Thus
both the history and the last input position changed, the latter
from 127 to 511. We fixed each input direction at its 128-token
validation fit and calibrated each predictor at 128 or 512 tokens.
Both recomputed attention and the suffix derivative on each prefix.
Table~\ref{tab:long-prefix} compares the two calibrations.
The last column counts heads with negative gain against zero.
\begin{center}\small
\begin{localtable}
\caption{Prediction at 512 tokens with rotary positions starting at zero.
The first two rows use the 128-token tangent without rescaling.}\label{tab:long-prefix}
\begin{tabular*}{\linewidth}{@{\extracolsep{\fill}}lrrrr@{}}
\toprule
\thh{Rule at 512 tokens}&\thh{Fit tokens}&\thh{Median \(R\)}&\thh{Median \(g\)}&\thh{\(g<0\)}\\
\midrule
Mean tangent&128&88.69\%&\(-72.05\%\)&69/70\\
One-entry update (\emph{post hoc})&128&88.69\%&\(-71.81\%\)&70/70\\
Mean tangent&512&88.69\%&88.07\%&0/70\\
One-entry update (\emph{post hoc})&512&88.69\%&88.25\%&0/70\\
\bottomrule
\end{tabular*}
\end{localtable}
\end{center}
Without rescaling the 128-token tangent, squared error exceeded
that of predicting zero on 69 of 70 heads for the mean rule
and on all 70 for the \emph{post hoc} one-entry update. Model 1, head 4 accounts for the difference.
Its gains were \(+6.68\%\) and \(-66.38\%\), respectively.
By linearity, halving the tangent halves the predicted output
while preserving its direction. In this \emph{post hoc} scale
control both rules gave positive gain on all 70 heads, with
medians of \(84.65\%\) and \(85.47\%\), respectively.
The same rule for scaling by the square root of the length ratio
gave negative gains on three of 70 heads for each predictor
at 1,024 tokens (Table~\ref{tab:length-scales}).
The length comparison on p.~\pageref{par:length-transfer}
examines why high retention and negative gain can coexist.
Tables~\ref{tab:length-transfer}--\ref{tab:length-scales} in
Appendix~\ref{sec:output-checks} report the gains and output scales.

\smallskip\noindent\emph{A diagonal probe.}
Return to the primary 64/64 panels, the same validation \(W\)
and the native test output \(q=\cJ_{\rm test}W\). For a single
Gaussian query perturbation Table~\ref{tab:probe-laws} uses the analytic moments
in~\eqref{eq:diagonal-gain} (calculation on
p.~\pageref{par:diagonal-check}). Values are binary64 percentages across
70 heads. The last column optimizes the output on test at fixed
\(W\). For mixed coefficients the best output is \(q\).
\begin{center}\small
\begin{localtable}
\caption{Mixed and diagonal probes at a fixed input direction.}\label{tab:probe-laws}
\begin{tabular*}{\linewidth}{@{\extracolsep{\fill}}lrrrr@{}}
\toprule
\thh{Probe}&\thh{Median at \(q\)}&\thh{Minimum}&\thh{Over half}&\thh{Median at optimum}\\
\midrule
Mixed&87.21&55.06&70/70&87.21\\
Diagonal, \(\nu=2\)&86.91&54.58&70/70&86.92\\
Diagonal, \(\nu=8\)&86.46&42.27&69/70&86.74\\
Diagonal, \(\nu=32\)&84.23&27.04&67/70&85.31\\
Diagonal, \(\nu=63\)&83.12&22.76&67/70&85.99\\
\bottomrule
\end{tabular*}
\end{localtable}
\end{center}
For model 4, head 10, the mixed fraction was \(69.66\%\).
The diagonal gains at \(q\) for \(\nu=2,8,63\) were \(58.38\%\),
\(42.27\%\) and \(22.76\%\). There are at least \(127-64=63\)
available query-null directions. Increasing \(\nu\) increases
the relative weight of the mean in~\eqref{eq:diagonal-moment}
and changes the bilinear price at unit separation to
\(\lb(2\nu)\). This comparison concerns the leading quadratic
coefficient under a specified probe distribution.

\subsection{Can we replace operators?}\label{sec:finite-intervention}
To measure a finite change in the next-token distribution, we
computed the mean of the 64 validation operators
\(G_j\) for each head. On every test prefix we replaced all 14 final-layer operators by
their respective means, kept earlier layers native, and recomputed attention,
residuals, normalizations, feed-forward outputs and vocabulary probabilities.
We also changed one head at a time. Table~\ref{tab:joint-substitution} gives the joint
substitution in binary64 with matching layouts on both sides.

\begin{center}\small
\begin{localtable}
\caption{Joint substitution of all 14 final-layer operators.}\label{tab:joint-substitution}
\begin{tabular*}{\linewidth}{@{\extracolsep{\fill}}crrrr@{}}
\toprule
\thh{Model}&\thh{Row spread}&\thh{Logit RMS change}&\thh{Mean TV}&\thh{Maximum TV}\\\midrule
1&\(3.60\cdot10^{-4}\)&\(5.54\cdot10^{-5}\)&\(2.62\cdot10^{-5}\)&\(2.00\cdot10^{-4}\)\\
2&\(1.57\cdot10^{-8}\)&\(1.03\cdot10^{-9}\)&\(3.16\cdot10^{-10}\)&\(1.57\cdot10^{-9}\)\\
3&\(3.55\cdot10^{-10}\)&\(1.45\cdot10^{-11}\)&\(6.36\cdot10^{-12}\)&\(4.19\cdot10^{-11}\)\\
4&\(2.99\cdot10^{-9}\)&\(1.38\cdot10^{-10}\)&\(4.42\cdot10^{-11}\)&\(2.27\cdot10^{-10}\)\\
5&\(3.50\cdot10^{-10}\)&\(7.85\cdot10^{-14}\)&\(2.63\cdot10^{-14}\)&\(1.56\cdot10^{-13}\)\\
\bottomrule
\end{tabular*}
\end{localtable}
\end{center}
Row spread is the median of \(\nf{CA}/\nf A\) over test calls and heads for the
residual generator \(A\). RMS is the square root of the mean squared centered change
across the vocabulary and test calls. Total variation (TV) is half the \(\ell^1\)
distance between next-token probabilities. We assessed numerical resolution
separately for each aggregate RMS and mean TV over 64 calls.
A native replay feeds the call's own operators through the
replacement routine, so the exact change is zero. One path compares
all query rows in the reference with the final row in the replacement,
and suffix batches of two with two sets of 15 variants. A matched
path uses identical final-row computations and suffix batch shapes
on both sides. Every matched replay gave zero. We keep both controls
without subtracting them.

For all 75 interventions we also recomputed the validation means and
final layer from the same projected binary64 inputs at extended precision
(spacing at one \(1.08\cdot10^{-19}\)). Flag a metric if either binary64
estimate is at most ten times the larger replay, any estimate is zero,
any value is nonfinite, or two estimates among the three differ by more
than \(10\%\) of the larger magnitude. This inspection rule gives no
error guarantee. All five joint results and every individual result in models 1
through 4 cleared this screen. In model 5, 10 of 14 individual RMS values and 12 of 14
mean TVs were flagged. We regard these binary64 effects as unresolved.
For head 10 the mixed, matched and extended mean TVs were
\(0.598,0.439,0.264\) in units of \(10^{-15}\), against a mixed replay
of \(0.427\). The corresponding joint values were \(26.348,26.311,26.343\).
Section~\ref{sec:precision-pilot} gives the calculation. The check
cannot recover precision lost in earlier layers.

Two matched binary32 paths in Section~\ref{sec:precision-pilot}
gave similar joint TV for model 1. Rounded changes in models
2--4 could exceed the binary64 effects by orders of magnitude.
Both paths gave zero centered-logit changes on all 64 model 5 calls.
A zero native replay checks repeatability within a path. It cannot
exclude a loss of signal through rounding.

All five selected checkpoints have small substitution effects on this panel. Even
similar row spreads can accompany very different changes. Models 3 and 5 illustrate why
downstream sensitivity matters. No held-out model comparison has been run here. The
common architecture, single phase label and differing training schedules make causal
interpretation particularly hazardous.

The row spread is relative to the generator norm, while the
response includes the operator derivative and a decoder readout.
Both those derivatives and the finite operator deviations can
vary independently of that one spread. In particular, numerical
agreement near the precision floor supplies little evidence about
practical importance.

\subsection{A prospective test of training effects}
Freeze the validation direction estimator, plane projection, precision policy and
primary endpoint before looking at new test results. The endpoint will be the squared
response fraction captured on unseen articles by the projected direction selected on
validation data. Report absolute sensitivity and its numerical floor first. Treat a
zero or unresolved denominator separately. Give upper limits at the precision floor and
repeat at higher precision.

For a secondary test preselect calibration and test lengths,
rules and scale controls. Hold the fitted direction fixed across
lengths and pair target positions within each new article. Report
absolute energy, native retention \(R\) and gain \(g\) for every
pair of lengths. Keep entire articles and runs together when
resampling, including the related checkpoints of each run. Report
local score errors, derivative prediction and changes in finite
log loss from operator substitution separately.

One prospective control uses the first normalization. For
\(X=DC,\ V=WC,\ a_j^2=\nrm{X_j}_2^2/d+10^{-6}\) with \(a_j>0\),
put \(Y_j=X_j/a_j\). Differentiating the normalized rows with
gain \(\gamma\) gives
\[
 T^{(1)}_j=\gamma\odot
 \big(V_j-Y_j\ip{Y_j}{V_j}/d\big)/a_j .
\]
Compare \(\nf{T^{(1)}}\) with two simpler quantities, the row
scale \(\nf{(V_j/a_j)_j}\) and the global scale \(1/\nf X\).
For each quantity divide its value on call \(i\) by its mean on
that head's 128-token validation calls. Flag undefined quantities
and zero denominators and report the coverage of each ratio.
These controls require the current queries and Gram. Freeze
the direction, mean operator and tangent. Compare these ratios
with unit scale, \(128/L\) and \(\sqrt{128/L}\) for test length
\(L\). Separately recalibrate on validation prefixes of length
\(L\) at the same direction.

Let \(y_i\) be the unscaled prediction in the common centered
vocabulary coordinates of~\eqref{eq:prefix-gain}, with the same
RMS convention. For real multipliers \(\mathbf{s}=(s_i)_i\) and positive
\(E_h=\sum_i e_i\), score each head by
\begin{equation}\label{eq:scaled-gain}
 E_h g(\mathbf{s})
 =\sum_i\big(\nrm{q_i}_2^2-\nrm{q_i-s_i y_i}_2^2\big)
 =\sum_i\big(2s_i\ip{q_i}{y_i}-s_i^2\nrm{y_i}_2^2\big).
\end{equation}
The first equality compares the scaled prediction with zero
as in~\eqref{eq:prefix-gain}. Expanding each squared norm
before summing gives the second.

\smallskip\noindent\emph{Paired rotary controls.}
Write \((L,o)\) for a call starting at rotary position \(o\).
At fixed inputs a common rotation \(R_o\) of queries and keys
preserves their dot products and sends \(D\) to \(R_o D R_o\T\).
The learned operator need not satisfy
\(G(R_o D R_o\T)=R_oG(D)R_o\T\).
First keep the same 128 tokens and compare offsets 0 and 384.
Then hold the last input position at 511 by pairing \((128,384)\)
with \((512,0)\). Repeat at position 1,023 with \((128,896)\)
and \((1024,0)\). Shift every layer's rotary positions together,
recompute all layers without padding and keep the calibration
fixed. Report paired changes in unscaled gain. Holding the last
position fixed still allows history, upstream states and
normalization to vary together.

Use unseen initialization families, intermediate and final checkpoints, and a design
crossing depth, model width and context length. Include matched initializations, shuffled
operators, a single direction shared across heads, a frozen metric, a native run and
matched scaled dot-product attention (SDPA). With keys, values and the last query
fixed, SDPA and a constant operator have zero earlier-query response. A vanishing PLGA
response could also result from downstream annihilation. For earlier-layer
interventions recompute every downstream layer.

\emph{Decision rule.} Attribute concentration to training only if changes from
initialization replicate across independent runs and survive the structural controls.
Comparable concentration at initialization favors an architectural explanation.
Preserve article clusters across heads and checkpoints. Keep broader comparisons of
model classes and spectral-edge training dynamics in separate studies.

Compare final-layer, single-layer and simultaneous replacement on
the same documents. Report per-prefix maxima and accumulated
sequence loss, and measure latency and memory on matched workloads.
Require incremental out-of-run prediction beyond operator variation,
row spread and native vocabulary sensitivity before drawing conclusions
about caching. The prediction study in Section~\ref{sec:prediction} asks about
pre-softmax attention scores at a fixed native head. It cannot by
itself establish a vocabulary or rollout effect.

\section{Discussion}\label{sec:discussion}

The CAT(0) curvature comparison in \cite[Thm.~4.3]{EG} concerns complete
geodesic spectral spaces. The energy--curvature name for \(G\) is a
physical analogy \cite[Vol.~I, Remarks~2.4--2.5]{G26d}. The criticality hypothesis
in \cite[\S\S4, 6]{G26a} concerns training and inference. Even the centered
state \(Z_t=CA_t\) can gain energy during training. With
\(\delta_t=Z_{t+1}-Z_t\), the change
\(2\ip{Z_t}{\delta_t}_{\rm F}+\nf{\delta_t}^2\) can have either sign.
Monotonicity under restriction implies no optimizer convergence,
critical exponent, renormalization flow or thermodynamic limit.
Gokden distinguishes finite training identities and measured
fluctuations \cite[Vol.~I, Thms.~8.1, 14.1, Ch.~22]{G26d} from
the assumptions needed for a critical limit
\cite[Vol.~II, \S29.2]{G26d}.

\subsection{Sampling and outcomes}\label{sec:prediction}
Does the mean width of the learned rows predict cache error beyond
row energy, diameter and motion of the mean row? We propose a study on held-out prompts. Our primary test asks whether adding estimated mean width to a
geometry baseline lowers the held-out mean squared error in
predicting a local change in centered pre-softmax attention scores. The
finite substitutions of Section~\ref{sec:pilot} measure vocabulary
logits and probabilities after the suffix. The tests of the procedure in
Section~\ref{sec:controls} use synthetic configurations only.

We propose to use the 24 endpoints at 4,096 updates described in
\cite[Vol.~I, \S24.2, Table~24.2, p.~312]{G26d}. For each of the four cells
\((N,g)\in\{8,24\}\times\{0,1.5\}\) in that study's notation,
fit a shared predictor per design and outcome on initializations
\mbox{915101--915104}, with equal weight per checkpoint. Reserve
\mbox{915105--915106} in that cell for transfer. This keeps the same
initialization identities on the same side of the split in every cell.
The transfer comparison concerns these held-out checkpoints.
Lead with all eight paired differences, one per cell and
held-out initialization, before showing a pooled estimate.
The four cells share just two held-out initialization identities.
Resampling prompts cannot increase that count.
Before calibration, freeze a manifest of all candidate sources,
required records and split assignments, with checkpoint identifiers
and eligibility, architecture, tokenizer and prompt counts. Require the same layer and
head levels within each cell. List any missing runs and report incomplete
cells separately from the pooled comparison of complete cells.
Keep initialization roles fixed. Freeze the panel seeds, precision settings, cutoffs
and penalty grid in the manifest.

Split by source prompt before collecting prefixes. Use disjoint
prompts for calibration, fitting, validation and assessment. Keep the
same split at every checkpoint, with all layers and heads of a prompt
together. For each document with at least 65 tokens run the first 16,
32 and 64 tokens as three fresh calls. Score only the last query of
each call, withholding its own next token. A longer prefix from the
same prompt includes the earlier target as context. No next-token
label enters the local score fit. Even under causal masking, earlier
queries in a longer call use the Gram of the entire call.
Require a complete set of prefixes, checkpoints and policies
for each paired comparison within a split. Freeze the required
records before inspecting outcomes.

\smallskip\noindent\emph{Which operator is cached?}
Fix a checkpoint, layer and head. The prompt cache
\(c_{\rm prompt}=G(x_0)\) freezes the initial operator \cite[\S2]{G25}.
Take \(x_0\) to be the first 16 tokens. For the mean cache, use a separate panel of \(P\) calibration prompts.
Prompt \(p\) supplies \(n_p\ge1\) prefixes. At prefix \(j\) let
\(G_{pj}\) be the native operator and \(\mu_{pj}=A_{pj}\T\one/d\)
the mean row written as a column.

Before computing any cache, check that all required native
operators and generator rows are present, of the prescribed
shape, finite and within the supported range. For score fits
also check the native queries, allowed keys and nonempty supports.
Singleton supports are valid and give zero centered score.
A raw failure removes the whole source prompt across the paired
calibration conditions for that comparison. No score tolerance
is applied to raw entries.

Let \(a_p\) indicate raw eligibility and \(m_p\) be the source
multiplicity, initially one. With \(M=\sum_p m_pa_p>0\) set
\begin{equation}\label{eq:calibration-mass}
 \lambda_{pj}=\frac{m_pa_p}{M n_p},\qquad
 (c_{\rm mean},\mu_{\rm ref})=
 \sum_{p:a_p=1}\sum_{j=1}^{n_p}\lambda_{pj}(G_{pj},\mu_{pj}).
\end{equation}
The total mass of source \(p\) is \(m_pa_p/M\). If \(M=0\)
withhold the comparison. Round each weighted mean once to the
declared storage format and require independent higher-precision
accumulation to resolve the rounding. Use the same retained calls
and weights for paired secondary score fits. For two eligible
sources supplying \(0\) once and \(2H\) three times at unit
multiplicity, the mean is \(H\). Pooling calls would give \(3H/2\).

The published experiment
\cite[Vol.~I, \S24.2, Table~24.2, p.~312]{G26d} evaluated mean substitution at the 24 checkpoints
with 16 calibration and 128 assessment documents from RefinedWeb. Each
call used a 64-token prefix with token 65 withheld as the target.
Those counts describe that substitution study. The proposed
prediction study needs its own split manifest. The synthetic splits
below serve only to test the procedure. For trained networks it remains open whether adding estimated
mean width to this geometric baseline improves prediction of
centered score error on held-out prompts.

\smallskip\noindent\emph{Primary outcome and sampling unit.}
Use \(c_{\rm mean}\) for the primary analysis. This avoids the forced
zero error of the prompt cache at the initial prefix.
For native operator \(G_i\) the outcome is the root mean square
change in centered pre-softmax attention scores at the last query on its \(k_i\) allowed keys,
\[
 Y_i=\nrm{\delta_i}_2/\sqrt{k_i}
    =\frac{\nrm{\tilde q_i\T(G_i-c_{\rm mean})K_i\T C_{k_i}}_2}{\sqrt{dk_i}} .
\]
Here \(C_i=C_{k_i}=I_{k_i}-\one\one\T/k_i\). Record in the frozen
manifest the comparison of the ridge baseline \(B_0\) of
Section~\ref{sec:estimation} with the same design extended by
estimated mean width alone. For held-out
checkpoint \(c\) and panel repeat \(b\), compute both mean squared
prediction errors (MSE) on the same records. Prespecify the signed
difference in MSE units
\[
 \Delta_{\rm MSE}=\operatorname{mean}_{c,b}
 \left[\mathrm{MSE}_{c,b}(B_0)-
       \mathrm{MSE}_{c,b}(B_0+\widehat w_A)\right].
\]
Weight checkpoints equally. Within each give every source prompt
equal mass in fitting, validation and assessment. Divide prompt
mass equally among prefixes, then among layer and head pairs.
A positive difference favors width on these checkpoints. Zero
or a negative value gives no improvement. This rule includes
zero baseline error. Beside the primary estimate give the gain
at a common penalty and the range over unresolved validation
choices (Section~\ref{sec:estimation}). Show the eight paired
effects before pooling across the two held-out initializations
and four cells.

\smallskip\noindent\emph{Resolution and exclusions.}
Compute \(Y_i\) by contracting the stored inputs before centering.
A finite dense product can lose the entire score. Freeze two checks
against an independently recomputed higher-precision value from the
same operands. For a positive reference require relative discrepancy
at most \(10^{-12}\) in the primary comparison and \(10^{-13}\) in a
stricter analysis. Require exact agreement at zero. Flag unsupported
ranges and unresolved references separately. These proposed tolerances
concern local RMS scores. Section~\ref{sec:scaled-control} separately
checks weighted squared residuals, and Section~\ref{sec:pilot}
uses a different screen for finite substitutions
(Section~\ref{sec:precision-pilot}).

Apply required calibration checks at the stored cache after
the single fit. If a required check or solve fails, withhold
the affected fit and all contrasts that require it. Keep the
sample fixed and do not refit after a failed check. Failure
of an unused diagnostic or of a separate score fit leaves a
valid mean available. The calibration example on
p.~\pageref{par:calibration} illustrates both steps. For the subsequent fitting, validation
and assessment splits, a missing or unresolved required record
excludes its source across paired conditions in that split.
For each split report
the number of distinct source prompts attempted and retained.
Break down record counts by cell and prefix length, distinguishing
direct failures by cause from additional exclusions due to pairing.
This can remove weak signals disproportionately. Repeat calibration,
fitting, tuning, refitting and assessment under each rule with the
same splits and paired draws. Report both estimates and their
difference (stricter minus primary). Pair whole-prompt resamples
across rules and designs. Also score both fits on the
intersection of retained assessment prompts. Mark empty comparisons
unavailable.

\smallskip\noindent\emph{Secondary comparisons.}
Compare the policies at the same native query, keys and support.
A singleton support gives zero score error. Prompt caching, operator
error \(\op{G_i-c}\) and model log loss are secondary comparisons.
For log loss rerun the decoder under each policy. Record one difference
per prefix, cached minus native, on the same withheld target.
Average predictors over heads and layers for this outcome. Report the
first prefix separately for the prompt policy because
\(G(x_0)-c_{\rm prompt}=0\) by construction.

Also fit a constant to squared local score errors on the same
calibration calls. Section~\ref{sec:scaled-control} derives the
minimum-norm and mean-anchored fits. The two-query calculation
(p.~\pageref{sec:anchor-control}) shows why the order of projection
and subtraction matters.

\subsection{Estimation and uncertainty}\label{sec:estimation}
Let \(X=CA\). The expectation of the projected range of \(Xg\) is
invariant under an orthogonal change of features. A finite average
on a fixed set of directions can nevertheless distinguish two
orientations. Use instead the positive semidefinite square root
\(S_X=(XX\T)^{1/2}\). For \(J\) independent draws
\(g_j\sim N(0,I_d)\) set
\begin{equation}\label{eq:invariantwidth}
 \widehat w_A=\sqrt{\frac{\pi}{2}}\,\frac1J\sum_{j=1}^J
 \left(\max_i(S_Xg_j)_i-\min_i(S_Xg_j)_i\right).
\end{equation}
Both \(Xg\) and \(S_Xg\) are centered Gaussian vectors with covariance
\(XX\T\). Thus~\eqref{eq:invariantwidth} has expectation \(w_A\).
For every orthogonal \(R\), \(S_{XR}=S_X\), so a common panel of
directions gives identical estimates in exact arithmetic at fixed
row labels. Compute \(S_X=L\Sigma L\T\) from a singular value
decomposition \(X=L\Sigma R_0\T\) to avoid squaring small singular values.
Separate numerical factorizations need not give identical results.
A tiny discrepancy may become a unit-scale predictor after
standardization. We therefore check the unshifted width scale
as well as the spread of the differences.

\smallskip\noindent\emph{Separating width from scale and regularization.}
For the mean and prompt caches, fit the primary geometry baseline
\(B_0\) by ridge regression for
each outcome using prefix length, \(\EE(A)\), \(\sqrt{\EE(A)}\), exact diameter
\(\max_{a<b}h_{ab}(A)\) and displacement of the mean row
\(\one\T A/d\) from its reference in Euclidean norm.
The reference is the initial prompt mean row for \(c_{\rm prompt}\)
and \(\mu_{\rm ref}\T\) for \(c_{\rm mean}\).
For local outcomes include separate layer and head indicators,
omitting one reference level for each. Leave these indicators unscaled
and give them and the intercept zero penalty. Penalize only the
standardized continuous slopes.

For the local score outcome also fit an augmented baseline \(B_1\).
Write \(\Delta G_i=G_i-c\) for the chosen policy. Add \(u_i,v_i,u_i v_i\)
to \(B_0\), where
\begin{equation}\label{eq:operator-bound}
 u_i=\op{\Delta G_i},\qquad
 v_i=\frac{\nrm{\tilde q_i}_2\,\op{C_iK_i}}{\sqrt{dk_i}},\qquad
 Y_i(c)\le u_i v_i.
\end{equation}
Indeed, apply the operator norm first to \(C_iK_i\) acting on
\(\Delta G_i\T\tilde q_i\) and then to \(\Delta G_i\T\) acting on
\(\tilde q_i\). The bound vanishes on singleton support.
For its scaled evaluation see Section~\ref{sec:scaled-control}. It controls scale while the response also depends on
alignment. With column vectorization put
\(L_i=((C_iK_i)\otimes\tilde q_i\T)/\sqrt{dk_i}\).
Exclude \(L_i\operatorname{vec}(\Delta G_i)\) and its norm
from all predictor sets since the norm equals the outcome.
Apply the same exclusion to exact or higher-precision evaluations. Keep \(u_i\)
as a separate outcome in the geometry comparison. A gain over \(B_0\)
alone tests the geometry comparison. A gain over \(B_1\) would test
what width adds given operator variation and the indicated sensitivity
bound. This is explanatory because computing \(G_i\) incurs the native
operator cost. A cache decision requires predictors available at the
time of the choice.

For each applicable baseline fit three extensions separately
by adding the estimate \(\widehat w_A\), a duplicate diameter column,
or the residual of \(\widehat w_A\) after linear projection onto
the corresponding baseline columns and an intercept.

Tune each design on validation prompts at the four fitting checkpoints
in its cell. Learn transformations on fitting records alone. Store
the ordered grid exactly and compare all six paired differences
of weighted validation losses. Recompute the fits on retained inputs
at higher precision. Use grid order only for confirmed ties
(p.~\pageref{par:ranking}). If a minimum cannot be resolved,
keep all choices that the bounds cannot eliminate. Refit on
fitting plus validation records, recomputing transformations.
Freeze every required predictor before transfer. Use the settings on p.~\pageref{sec:reg-settings}
and the free-intercept calculation on p.~\pageref{sec:free-intercept}.

Separate the gain at a common penalty from the effect of retuning.
Report both terms, the duplicate and residual controls and sensitivity
to adding squared diameter and its product with root energy.
If refitting omits width and leaves identical designs, attribute any
remaining gain to tuning.
The penalty-selection example (p.~\pageref{sec:penalty-only}) shows a
positive tuned gain with zero common-penalty gain even for exact
geometric widths. Width can also survive both fits while a
rounding error in selection changes the sign of the gain
(p.~\pageref{par:penalty-reversal}).

For unresolved choices form all admissible pairs of baseline
and extension penalties. Couple identical tuning designs and use
the same choice at every checkpoint served by a common fit.
For each admissible assignment compute the paired mean over
checkpoints and repeats before taking the minimum and maximum.
Report the range, flag opposite signs and indicate whether the
range includes zero. Mark a comparison unavailable if a required
fit cannot be evaluated. Assessment outcomes never select a penalty.

\smallskip\noindent\emph{Separating panel variation from prompt variation.}
Permuting row labels can still change a finite estimate. For the
checkpoint study, use \(J=128\) Gaussian directions per source
prompt in each of \(J_0=32\) independent repeats. Draw panels
independently across prompts and repeats. Within each repeat reuse a
prompt's directions across checkpoints and paired comparisons. Repeat the entire fit and
assessment on each draw of panels, holding the data splits fixed.
Report variation across repeats separately from uncertainty due
to sampling prompts. Section~\ref{sec:diagnostics} gives a correction
for simulation noise in residual widths.

\smallskip\noindent\emph{Evaluation on checkpoints.}
Record the panel seeds, penalty grid, column and rank tolerances
in the sampling manifest before collecting outcomes. At held-out
checkpoints recalibrate both constant caches on separate prompts
with the predictors frozen. Never assign a reference coefficient
to an unseen level.

For uncertainty conditional on the cache, keep the cache and
eligibility flags fixed. Resample the assessment source identifiers
from the full candidate list once per bootstrap draw. Use the same
multiplicities for all prefixes, layers, heads, checkpoints, designs,
precision rules and Gaussian repeats of each source.

For sensitivity to recalibration, resample the full calibration
list independently of assessment and jointly across checkpoints
that share sources. Apply raw eligibility and~\eqref{eq:calibration-mass}
to the new counts. Rebuild the mean operator and reference row,
then refit the secondary score caches using calibration prompts
alone. Repeat the storage and precision checks for each fit.
Recompute affected features and outcomes on the \emph{full}
assessment list with the regression coefficients, transformations
and admissible penalty choices frozen. Reapply the two precision
rules separately before paired exclusions. A previously excluded
prompt can return. No assessment failure changes a calibration fit.

In each draw apply the resulting prompt flags to the common
multiplicities. Renormalize the surviving weights within checkpoint
and average checkpoints equally. Report each rule on its retained
set, both on their assessment intersection, and the stricter minus
primary difference. Give attempted and retained counts by split
and direct and pairing exclusions by cell, length and cause.
Count draws with empty intersections or no surviving mass as
unavailable. The two-source check on p.~\pageref{par:recalibrate}
illustrates reassessment. Both intervals
condition on the selected runs and fitted predictors. Inference to
new initializations requires independent run replication. Report
paired differences by initialization and cell alongside the
checkpoint mean. The eight transfer checkpoints use two
initialization identities. Predictive value alone implies no
speedup because measuring width requires \(A\).

The balanced synthetic checks in Section~\ref{sec:controls}
exercise equal record weights and a free intercept at fixed layer
and head. The proposed cross-checkpoint analysis requires the
prompt-weighted fit, unpenalized indicators and cluster resampling
specified in Sections~\ref{sec:prediction} and~\ref{sec:estimation}.
The unbalanced control on p.~\pageref{par:unbalanced} checks the
weighting and paired draws on known data. We report no outcome of
the prospective study.

\subsection{Controls and interpretation}\label{sec:controls}
Use absolute widths in the primary analysis. Report a paired diameter
control on the same directions. It is exact on segments but can increase
variance. Divide width by root energy only above the storage floor
derived with the population bounds in Section~\ref{sec:synthetic-states}.
Prediction gain alone establishes no training effect, improvement in
vocabulary predictions or speedup.

\smallskip\noindent\emph{Two tests with known geometry.}
Rotate congruent segments or change a segment to a rhombus at fixed
energy and diameter. Each split repeats four equally weighted states.
With their mean operator, a fixed panel on \(X\) reduces assessment
MSE by \(99.9902\%\) in both families. On \(S_X\) the gains are zero
for rotations and \(99.8942\%\) for the shape change. Shared row
coordinates remove the spurious orientation effect in exact arithmetic.
These synthetic tests leave open whether the proposed mean-width
predictor generalizes to new prompts in trained models.
Section~\ref{sec:synthetic-states} derives the outcomes. The numerical controls (p.~\pageref{sec:diagnostics})
cover the fits and panel variation.

\section{Conclusion}\label{sec:conclusion}
Contracting the token index gives \(D=Q\T Q\), recoverable from
anchored feature distances. With a positive floor, fixed affine
parameters and at most one zero gain, row normalization identifies
\(DC\). At fixed length \(s\), this determines \(D\) exactly when
\(\rank(QC)=s\).

Perturbing earlier queries exposes the centered polarization in
next-token log odds. For \(d\ge3\), the generic minimum for full
visibility is \(\lfloor d/2\rfloor+1\) calls in both families of
Theorem~\ref{thm:witness}. At \(d=64,\nu=2\), the 33 calls fit in
67 positions (untied) or 99 (tied). Under its rotation hypotheses,
Theorem~\ref{thm:reuse} attains both with one head, model width 64
and 64 symbols. It remains open how well conditioned the stacked differential
\(\cJ\) is for recovering all \(2{,}079\) centered Gram directions at
trained weights.

With \(\nu\ge2\) probe rows and full visibility, input one and
the output need exactly \(\lceil(d^2/r_C)^N\rceil\) shared labels to recover
the regrouped \(N\)-fold product. Integer maps attain this minimum on
the rational centered tensor. A real decoder inverse need not preserve
the lattice.

For two probe rows and rank-two \(W\), \(I_2\otimes W\) has rank
four. In five PLDR-LLMs we fitted one direction per head on 64
validation prefixes of 128 tokens. Recomputing its derivative on
64 test prefixes retained a median \(87.21\%\) of squared energy
across 70 heads. Freezing the output or full map at its validation
mean gave median gains of \(-0.44\%\) and \(-0.64\%\) over zero.
At offset eight a cheaper test fit retained more energy in
model 3, head 5.

Reusing the mean operator and tangent with fresh attention and
suffix derivatives gave \(86.37\%\) median gain. A \emph{post hoc}
one-entry update raised model 1's pooled gain from \(39.42\%\) to
\(83.91\%\). At the same targets, 512-token prefixes with rotary
positions restarting at zero gave \(88.69\%\) median retention.
Unscaled transfer from 128 tokens gave negative gains on 69
heads for the mean tangent and all 70 for the update. Halving
predictions \emph{post hoc} gave positive gains on every head. At
1,024 tokens, scaling by \(\sqrt{128/1024}\) left the same three
heads below zero for both rules (Table~\ref{tab:length-scales}).

Absolute sensitivities varied by orders of magnitude. Some
finite effects remained unresolved. Transfer across layers and
checkpoints, training causality and generation accuracy remain
open. Section~\ref{sec:prediction} proposes testing whether mean
width improves local score predictions.

Prefixes, masks, readout, precision and caching vary by application.
Fixed-site restrictions are linear. Learning can move sites, and
invertible coefficient maps can reverse key preferences. The refined
norm bounds agree if every component of the mask graph containing
an edge is complete bipartite. This is necessary at positive output
weight.

On the unit triangle, two labels are optimal among finite stochastic
common descriptions of a uniform edge of the nine-edge bridge.
They beat every deterministic single-edge partition, though long
edge words approach the same saving per edge by deterministic
partitioning. For uniform causal edges a constant label is optimal.
For both masks it remains open whether unrestricted tensor
approximations can improve on the best common-description rates. A separate open problem is
the exact price of the polarized Gram tensor on the unit equilateral
triangle for general \(d\), including the head dimension \(d=64\)
used in our experiments.

\clearpage
\appendix
\section{The downstream case of a fixed score operator}\label{sec:appendix}

Fix \(G\ne0\) and treat queries and keys as independent inputs to the
pre-softmax score map in~\eqref{eq:scores}. At three distinct planar sites
\(Q,K,O\) a nonempty set \(\Omega\) of allowed pairs gives the tensor
\[
 \TT_{G,\Omega}=\sum_{(i,j)\in\Omega}\sum_{a,b}
    G_{ab}\,e_{ia}^{Q}\otimes e_{jb}^{K}\otimes e_{ij}^{O}.
\]
Grouping only factors within each site gives \(G\otimes M_\Omega\), where
\(M_\Omega=\sum_{(i,j)\in\Omega}e_i^Q\otimes e_j^K\otimes e_{ij}^O\).
For a rank factorization \(G=UV\T\), the full-column-rank maps \(U,V\)
take an identity wire to \(G\). Their left inverses recover the wire.
Thus for every compatible real price,
\[
 H(\TT_{G,\Omega})=\ell_{QK}\lb\rank G+H(M_\Omega).
\]
For all \(m\times n\) pairs, the second term is
\(b_{\rm dense}=\ell_{QO}\lb m+\ell_{KO}\lb n\). For \(s\) causal positions,
the rectangle \(i\ge t,\ j\le t\) for \(1\le t\le s\) and the full square
bound it, by local selection of output coordinates, between
\(\ell_{QO}\lb(s-t+1)+\ell_{KO}\lb t\) and
\((\ell_{QO}+\ell_{KO})\lb s\). The nonzero score scale is reversible.
Here the feature label is shared between the two inputs. In
\eqref{eq:threewires} the corresponding label is the token position.

\subsection*{Exact prices on a line}
Put \(a=\ell_{QO}\), \(b=\ell_{KO}\). Define the three
\(a_i\) and \(w\) as in Proposition~\ref{prop:tight}.
\begin{theorem}[Mask prices and collinear equality]\label{thm:maskprice}
For each compatible price and probabilities \(\pi\) supported on \(\Omega\),
\[
\begin{aligned}
 \max_\pi \big[a_Q h(\pi_I)+a_K h(\pi_J)+a_O h(\pi)\big]
       &\le H(M_\Omega)\\
       &\le \max_\pi \big[a h(\pi_I)+b h(\pi_J)\big].
\end{aligned}
\]
If \(O\) lies on the segment from \(Q\) to \(K\), then \(a_O=0\) and both bounds
coincide for \emph{every} mask. For the causal mask \(1\le j\le i\le n\), the exact
token price there is \((a+b)\lb n\).

\end{theorem}
\begin{proof}
The support is tight. Assign \(i\) and \(Mj\) at the first two sites with \(M\) larger
than the first alphabet, and their negative sum at the third. The lower bound follows
from Proposition~\ref{prop:tight}.

Split \(M_\Omega^{\otimes N}\) by the joint empirical frequencies \(\pi\) of its \(N\)
allowed pairs. Each input word class has size at most \(2^{N h(\pi_I)}\) or \(2^{N
h(\pi_J)}\). Use two wires from those input sites to \(O\). At \(O\) retain precisely
the desired pairs of words. This gives each piece at cost at most \(N[a h(\pi_I)+b
h(\pi_J)]\).

The sum of \(m\) tensors is a local image of their direct sum. The underlying spectral
point is additive there, so the sum costs at most the largest price plus \(w\lb m\).
The number of joint types is at most \((N+1)^{|\Omega|}\). Divide by \(N\) and take the
limit. For the causal mask the uniform diagonal coupling achieves both uniform
marginals.

\end{proof}
An exact restriction may use atypical words. A norm approximation
can discard these words, even at flat feature spectrum.

\subsection*{Approximate rates for arbitrary masks}
Normalize \(T=\TT_{G,\Omega}\) to Frobenius norm one. Approximate \(T^{\otimes N}\) by
\(M_N=2^{o(N)}\) local images of products of pair wires on these three sites, summed
with cancellation allowed. Charge \(c_N\), the maximum weighted wire length of a term
before restriction. Let \(R_*\) be the infimum of \(\limsup c_N/N\) at vanishing norm
error.

Take \((I,J)\) uniform on \(\Omega\), with marginals \(u,v\), and independent \(X\)
with probabilities \(p_x=\sigma_x(G)^2/\nf G^2\) on positive singular values. Write
\(h_I=h(u)\), \(h_J=h(v)\), \(h_X=h(p)\).

Let \(C_0\) label the connected component of edge \((I,J)\) in the
bipartite mask graph. Either endpoint determines \(C_0\).
\begin{theorem}[A mutual information bound for masks]
For the real norm approximation of a fixed masked operator, the rate and its bounds satisfy\label{thm:maskrate}
\[
\begin{aligned}
 R_-&=\ell_{QK}h_X+a_Qh_I+a_Kh_J+a_O\lb|\Omega|,\\
 R_+&=\ell_{QK}h_X+a h_I+b h_J,\\
 R_+'&=R_+-a_Oh(C_0),\qquad R_-\le R_*\le R_+'\le R_+,\\
 R_+-R_-&=a_O\,I(I;J),\qquad R_+'-R_-=a_O\,I(I;J\mid C_0).
\end{aligned}
\]
Here \(I(I;J)=h_I+h_J-\lb|\Omega|\). The refined bounds coincide
for every mask when \(a_O=0\), that is, when \(O\) lies between
the inputs. For \(a_O>0\) they coincide exactly when every connected
component containing an edge is complete bipartite. Isolated vertices
do not affect the bounds. Below \(R_-\) by a fixed rate margin,
the best achievable relative error tends to one.

\end{theorem}
\begin{proof}
Local orthogonal changes of feature coordinates produce a normalized feature wire with
amplitudes \(\sqrt{p_x}\). A consistent term in the tensor then carries the indices
\[
                    ((i,x),(j,x),(i,j))
\]
and squared mass \(p_x/|\Omega|\). Across \(N\) copies, keep the typical words for each
of the three alphabets \(I,J,X\). These events hold jointly with probability tending to
one, without assuming independent \(I,J\).

Use independent wires of the three retained sizes on \(QO,KO,QK\), respectively. The
output site discards forbidden pairs. A local diagonal map inserts the feature
amplitudes and the common normalizing scalar. The retained part is exact, the squared
error is the omitted probability, and typical-set sizes give rate at most \(R_+\). A
tolerance decreasing more slowly than \(N^{-1/2}\) suffices on these fixed finite
alphabets.

\smallskip\noindent\emph{Sharing the component word.}
The product of three binary pair wires on a triangle costs \(2w\).
It has tight support. Label the wires by \(x,y,z\in\{0,1\}\).
The three injective site weights \(x+2y,-x+4z,-2y-4z\)
sum to zero. Independent fair bits give two bits at each site,
the maximum on its four symbols. By the tight-support subrank
formula \cite[Thm.~4.4 and Eq.~(29)]{CVZ}, powers of this triangle
extract a common diagonal at rate two bits per triangle.

For any positive slack, convey a typical word \(C_0^N\) to all
three sites by such a diagonal, at asymptotic cost per copy at
most \(w h(C_0)\) plus arbitrarily small slack. Indeed the typical
list has at most \(2^{N(h(C_0)+\epsilon)}\) entries and the extraction
rate can be taken above \(2-\epsilon\). Truncate the diagonal to
the list size. For a deterministic component no diagonal is needed.
For each listed word keep endpoint words of conditional probabilities
at least \(2^{-N(h(I\mid C_0)+\epsilon)}\) and
\(2^{-N(h(J\mid C_0)+\epsilon)}\), respectively. These reciprocal
thresholds bound the list sizes uniformly. Pad to common sizes with
unused indices and send the list indices on \(QO\) and \(KO\).
The local maps decode using the component word. At \(O\) keep only
allowed pairs and discard padding. Each kept pair determines its
component word uniquely, so all retained amplitudes are unchanged.
Keep the feature wire as before. Joint success tends to one by the
law of large numbers for the common and conditional information
and a union bound. Decrease slack in steps as the block length grows.
This gives
\[
 \ell_{QK}h_X+w h(C_0)+a h(I\mid C_0)+b h(J\mid C_0)=R_+',
\]
since \(a+b-w=a_O\).

\smallskip\noindent\emph{Converse under cancellation.}
Take \(N\) independent draws of \((I,J,X)\). Let \(S_Q,S_K,S_O\) be the negative
base-two log probabilities of the respective words \((I^N,X^N)\), \((J^N,X^N)\) and
\((I^N,J^N)\). The three cut matrices of the normalized target have orthogonal nonzero
rows. Their squared row norms are these endpoint probabilities. Set \(Z_N=\sum_i a_i
S_i\), where \(i\) indexes the three sites. Then \(\E Z_N=NR_-\).

Partition the target into \(P_N\) blocks by the joint empirical type of \((I,J)\) and
the type of \(X\). These are orthogonal product-coordinate projections. Specify the
joint type at \(O\) and the feature type at both inputs. Each \(S_i\) is constant on
the supported part of a block, and the largest squared singular value across cut \(i\)
is at most \(2^{-S_i}\). The number \(P_N\) is polynomial.

After the local product projection, the target rows on each cut
remain orthogonal because each column had at most one nonzero.
Restricting coordinates only decreases their squared norms. Thus
a rank-\(r'\) orthogonal projection at site \(i\) retains at most
\(r'2^{-S_i}\) squared mass of the unit target in this block.

Consider a block with \(Z_N>c_N+\Delta\), \(\Delta>0\). For a wire product let \(b_i\)
be the log dimension crossing cut \(i\). Its cost is \(\sum_i a_i b_i\). Hence each
summand has some cut \(i\) with \(b_i<S_i-\Delta/w\). Assign the term to such a cut
after block projection. Its local support dimension there is at most \(2^{b_i}\). At
each site project orthogonally away from the sum of supports assigned there. Together
these projections kill every summand. By the singular value bound and the union bound
for commuting projections they remove at most \(M_N2^{-\Delta/w}\) of the squared
target norm. Summing the remaining block errors gives
\[
      \epsilon_N^2\ge \PP(Z_N>c_N+\Delta)-P_N M_N2^{-\Delta/w}.
\]
Take \(\Delta\) a small linear fraction of \(N\) and use the law of large numbers. This
proves the converse including the strong form.

The zero approximant gives the matching unit error below the
lower rate. Subtract the bounds and use
\(a=a_Q+a_O,\ b=a_K+a_O\) for the first gap. Since \(C_0\)
is determined by each endpoint,
\(I(I;J)=h(C_0)+I(I;J\mid C_0)\). If \(a_O=0\) the refined gap
vanishes. Otherwise it vanishes exactly when the endpoints are
independent in each component of positive mass. Indeed, conditional
mutual information averages the nonnegative mutual information in
each component, weighted by its share of the edges.

Fix such a component with row set \(A\), key set \(B\) and edge
set \(E_0\). Under its uniform edge law the joint probability
at \((i,j)\in A\times B\) is \(\one_{(i,j)\in E_0}/|E_0|\).
The marginals are the two degrees divided by \(|E_0|\), both
positive. Independence therefore forces every pair to be an edge.
Conversely, the uniform law on \(A\times B\) factors into the
two uniform marginals.
\end{proof}

Edge-disjoint rectangles can share a vertex.
For \(\Omega=\{(1,1),(2,1),(2,2)\}\) the two row rectangles
share key 1. The graph is connected, so \(C_0\) is constant and
\[
 I(I;J\mid C_0)=2h_2(1/3)-\lb 3=\lb 3-4/3>0 .
\]
Here \(h_2\) is binary entropy in bits. With two vertex-disjoint
copies of this mask, each component has probability \(1/2\).
On the unit equilateral triangle, sending the component reduces
the gap from \(0.625815\) to \(0.125815\) bits. A positive gap
between these bounds leaves \(R_*\) undetermined.

\smallskip\noindent\emph{Sharing a label of the edge.}
More generally, let \(U=f(I,J)\) be any deterministic label on
the allowed edges. Neither endpoint needs to know it in advance.
The norm rate satisfies
\[
 R_*\le\min_f R(U),\qquad
 R(U)=\ell_{QK}h_X+w h(U)+a h(I\mid U)+b h(J\mid U).
\]
Only the partition of the finite edge set matters. To see the bound,
use the triangle extraction in the proof of Theorem~\ref{thm:maskrate}
for a typical \(U\)-word. Given this word, send endpoint indices
on \(QO\) and \(KO\) from the two conditional lists with thresholds
\(2^{-N(h(I\mid U)+\epsilon)}\) and \(2^{-N(h(J\mid U)+\epsilon)}\).
Pad each list to its uniform size bound. Keep the same feature wire.
At \(O\) discard padding and forbidden pairs, and also reject a pair
unless applying \(f\) coordinatewise reproduces the supplied word.
Each surviving pair then occurs exactly once with its original
amplitude. The joint law of large numbers for the label information,
both conditional log probabilities and the independent feature word
makes the omitted squared mass tend to zero. Let the slack decrease
in steps. These four list sizes give the stated rate.

Use \(a=a_Q+a_O,\ b=a_K+a_O,\ w=a_Q+a_K+a_O\).
The coefficient of \(a_Q\) in the difference from \(R_-\) is
\(h(U)+h(I\mid U)-h_I=h(U\mid I)\), and similarly for \(a_K\).
Since \(h(I,J)=h(U)+h(I,J\mid U)\), the third coefficient is
conditional mutual information. Hence
\begin{equation}\label{eq:edge-gap}
 R(U)-R_-=a_Q h(U\mid I)+a_K h(U\mid J)+a_O I(I;J\mid U).
\end{equation}
A constant label gives \(R_+\), and taking \(U=C_0\) gives \(R_+'\).
The converse under cancellation and the exact price are unchanged.

For a connected example join two complete \(2\times2\) blocks by a
single extra edge. Let \(U\) be the block of the left endpoint.
Then \(h(U)=h_2(5/9)\) and
\(h(U\mid I)=0\). Only the right vertex incident to the bridge
has both labels. Its probability is \(3/9\), and one of its three
edges crosses blocks. Thus \(h(U\mid J)=h_2(1/3)/3\). On a unit
equilateral triangle, subtracting the two achievable bounds gives
\[
 R_+-R(U)=\tfrac12 h_2(5/9)-\tfrac13 h_2(1/3)
              \simeq 0.18944\ \text{bits}.
\]
This improves the upper bound even though \(C_0\) is constant.

\smallskip\noindent\emph{A stochastic common label.}
For any finite conditional law \(P_{U\mid I,J}\), use the
common and private descriptions of Gray and Wyner
\cite[Thm.~4]{GW74}. On the real norm problem for the same fixed
operator and mask, we obtain
\[
 R_*\le R_{\rm st}(U)=\ell_{QK}h_X+w I(U;I,J)
                       +a h(I\mid U)+b h(J\mid U).
\]
The common rate is mutual information because several auxiliary
words can describe the same edge word. For a deterministic label
it reduces to \(h(U)\). By the chain rule,
\begin{equation}\label{eq:stochastic-gap}
 R_{\rm st}(U)-R_-=
 a_Q I(U;J\mid I)+a_K I(U;I\mid J)+a_O I(I;J\mid U).
\end{equation}
Indeed the coefficient of \(a_Q\) is \(I(U;I,J)-I(U;I)\), and
similarly for \(a_K\). The coefficient of \(a_O\) is
\(h(I\mid U)+h(J\mid U)-h(I,J\mid U)\).

In the order shown, the three terms of~\eqref{eq:stochastic-gap}
before weighting are the tension coordinates of Prabhakaran and
Prabhakaran \cite[Def.~2.2]{PP} for the endpoint pair and auxiliary
variable \(U\). Their region of tension \(\mathcal T(I;J)\) is the
upward closure of these triples. Since the three weights are
nonnegative,
\[
 \min_U R_{\rm st}(U)-R_-=
   \min_{t\in\mathcal T(I;J)}(a_Q,a_K,a_O)\cdot t .
\]
To see attainment, hold the finite list of posterior edge laws
fixed and vary the mixing probabilities subject to recovering
the uniform edge law. The objective is affine in these probabilities
because \(I(U;I,J)=h(I,J)-h(I,J\mid U)\).
An extreme minimizer has at most \(|\Omega|\) positive weights.
Otherwise a dependence among the posterior probability vectors
allows a small perturbation of the weights in either direction,
preserving the mixture and total weight. Thus \(|\Omega|\) labels
suffice for the scalar minimum. Compactness of the resulting
set of joint laws and continuity of entropy give attainment.

When \(a_Q,a_K,a_O>0\), this minimum gap vanishes exactly when
every connected component containing an edge is complete bipartite.
Indeed, zero gap forces all three terms to vanish. On each allowed
edge \((i,j)\) the law of \(U\) given that edge then agrees with
its laws given \(i\) alone and \(j\) alone. It is constant along
each connected component. Fix a label of positive probability on
a component. The conditional independence of the endpoints given
this label forces all pairs of vertices on opposite sides of the
component to occur. Conversely, the component label makes the
endpoints independent conditionally and is determined by either
endpoint for a uniform edge on such a union. This characterizes
equality for this coding construction. Other tensor restrictions
could improve the upper bound.

Here is a direct construction of the required restriction.
Write \(E=(I,J)\), fix \(\epsilon>0\) and draw
\(\lceil2^{N(I(U;E)+2\epsilon)}\rceil\) independent common words
from \(P_U^{\otimes N}\). Call an edge word \(e\) and common word
\(u\) good on the joint support if
\[
 \lb\frac{P(u\mid e)}{P(u)}\le N(I(U;E)+\epsilon),\qquad
 -\lb P(v\mid u)\le N(h(V\mid U)+\epsilon),\quad V=I,J,
\]
where \(v\) is the corresponding endpoint word and the probabilities
are for independent copies. The law of large numbers makes the
joint probability of a good pair tend to one. Except for edge words
of vanishing mass, a conditional draw succeeds with probability
at least \(1/2\), since otherwise the total failure probability
would stay positive. The first inequality then gives an independent
draw success probability at least \(2^{-N(I(U;E)+\epsilon)}/2\).
The probability of missing all draws on such an edge word is
at most \(\exp(-2^{N\epsilon}/2)\).

Fix a codebook with uncovered mass tending to zero and assign one
good index to each covered edge word. For each index the two
endpoint lists have sizes at most \(2^{N(h(V\mid U)+\epsilon)}\)
by the second inequality. Supply the common index by the triangle
extraction in Theorem~\ref{thm:maskrate}. Send the two list indices
on \(QO,KO\). Each input decodes its endpoint. The output sees all
three indices and keeps exactly the assigned triple for each covered
edge word. Two different edges cannot use the same triple because
the decoders determine both endpoints. Discarding all unused triples
avoids multiplicities. Truncate the independent feature wire to its
typical set and insert the original amplitudes. The omitted squared
mass vanishes. Decrease the slack in stages to get the stated rate.
The resulting local maps are deterministic.

\smallskip\noindent\emph{An exact comparison on the nine-edge bridge.}
Let \(\mathcal P\) be the partition of the nine equally likely edges
induced by a deterministic label. On the unit triangle the saving is
\[
 S=R_+-R(U)=h(I)+h(J)-h(I,U)-h(J,U)+\tfrac12 h(U).
\]
For each nonempty edge set \(B\), let
\(q(B)=\prod_{v:d_v>0}d_v^{d_v}\) using its degrees \(d_v\)
on both sides, and put \(q(\varnothing)=1\). Substituting
\(h=\lb9-\sum n\lb(n)/9\) for the nonempty class counts gives
\[
 2^{18S}=\frac{9^9}{q(\Omega)^2}
           \prod_{B\in\mathcal P}\frac{q(B)^2}{|B|^{|B|}} .
\]

In one square, let \(u_i\) be the largest degree product for
\(i=0,\ldots,4\) internal edges. Let \(v_i\) count in addition
one incidence at its bridge endpoint. For each shape place a
largest available degree there. The empty set, a single edge,
two adjacent or opposite edges, three edges and a full square give
\[
 u=(1,1,4,16,256),\qquad v=(1,4,27,108,1728).
\]
For instance, two adjacent edges at the bridge endpoint give
\(3^3=27\) including that incidence. The largest \(q(B)\) at size
\(k\) is the maximum of \(u_i u_j\) over \(i+j=k\) and \(v_i v_j\)
over \(i+j=k-1\), ignoring empty choices. Call it \(M_k\).
Starting at \(D_0=1\), set
\[
 D_k=\max_{1\le j\le k}D_{k-j}M_j^2/j^j .
\]
Removing one class at a time bounds the product over classes by
\(D_9\), since the recurrence even allows overlapping maximizing
shapes. Table~\ref{tab:bridge-maxima} gives the nine maxima and the maximizing choices of \(j\).
\begin{center}\small
\setlength{\tabcolsep}{2.5pt}
\begin{localtable}
\caption{Degree products and maximizing splits for the bridge.}\label{tab:bridge-maxima}
\begin{tabular*}{\linewidth}{@{\extracolsep{\fill}}lrrrrrrrrr@{}}
\toprule
\(k\)&1&2&3&4&5&6&7&8&9\\
\midrule
\(M_k\)&1&4&27&256&1,728&6,912&46,656&186,624&2,985,984\\
Best \(j\)&1&2&3&4&5&2, 4, 6&3, 4&4&4, 5\\
\bottomrule
\end{tabular*}
\end{localtable}
\end{center}
Thus \(D_9=256\cdot1728^2/5^5\), attained by one full square and
the other square with the bridge. Since \(q(\Omega)=M_9\),
the maximum of \(2^{18S}\) is \(531441/50000\).

Now give each internal edge its block label and split the bridge
fairly. Then \(h(U)=1\) and \(h(U\mid I,J)=1/9\).
On each side only the bridge vertex mixes labels. Its mass is
\(1/3\) and the opposite label has conditional probability \(1/6\).
Hence \(h(U\mid I)=h(U\mid J)=h_2(1/6)/3\). The saving becomes
\[
 S_{\rm st}=R_+-R_{\rm st}(U)=\tfrac23[1-h_2(1/6)],\qquad
 2^{18S_{\rm st}}=\frac{5^{10}}{3^{12}}>\frac{531441}{50000}.
\]
The savings are \(0.18943942\) bits for the best deterministic
partition of individual edges and \(0.23331839\) for this stochastic choice.
An independent integer
comparison in \path{check_masks.py} visits all 21,147 partitions
once by assigning labels in order of first occurrence.

\begin{proposition}[Optimal stochastic saving for the uniform bridge mask]\label{prop:bridge}
Fix a nonzero score operator and place the three sites on a unit
equilateral triangle. Let \((I,J)\) be uniform on
\(\Omega=\{1,2\}^2\cup\{3,4\}^2\cup\{(1,3)\}\).
Over all finite conditional laws \(P_{U\mid I,J}\), the maximum
\(S_*\) of \(R_+-R_{\rm st}(U)\) is attained with two labels and
satisfies
\[
 0.2366639082451<S_*<0.2366639082452\quad\text{bits per copy}.
\]
\end{proposition}
The optimal unrestricted tensor rate \(R_*\) remains open.
\begin{proof}
Split the bridge fairly. An internal edge chooses its own
square's label with probability \(p\) if it touches a bridge
endpoint and \(q\) otherwise. Each type occurs four times, so
\(h(U)=1\). Put \(A=(2p+1/2)/3\) and \(B=(p+q)/2\).
On each side the bridge endpoint has degree three and takes its
own square's label with probability \(A\). The other vertex on
that side of the same square meets two \(q\)-edges, giving
probability \(q\). Both vertices on that side of the opposite
square meet one edge of each type, giving probability \(B\).
Thus the probabilities in row order are \(A,q,B,B\), and in
column order \(B,B,A,q\). Binary entropy is invariant under
exchange of the labels. Weighting vertices by degree gives
\[
 \begin{aligned}
 h(U\mid I)=h(U\mid J)&=[3h_2(A)+2h_2(q)+4h_2(B)]/9,\\
 h(U\mid I,J)&=[1+4h_2(p)+4h_2(q)]/9 .
 \end{aligned}
\]
Expanding the mutual informations gives the saving
\begin{equation}\label{eq:bridge-saving}
 \begin{aligned}
 S(p,q)&=\tfrac12 h(U)+\tfrac32 h(U\mid I,J)-h(U\mid I)-h(U\mid J)\\
       &=[6+6h_2(p)+2h_2(q)-6h_2(A)-8h_2(B)]/9 .
 \end{aligned}
\end{equation}

\smallskip\noindent\emph{An attaining pair.}
Take a zero \(t\) of \(f\) in the indicated interval, where
\[
 \begin{gathered}
 54969746622659<10^{16}t<54969746622660,\qquad
 q=\frac1{1+t^2},\quad p=\frac2{1+t}-q,\\
 f(t)=p^3t^2(5-4p)^2-(1-p)^3(1+4p)^2 .
 \end{gathered}
\]
The endpoint values have opposite signs by rational substitution.
Continuity suffices, and \(0<p,q<1\) throughout. Given label one,
the posterior edge law \(r\) has masses \(2p/9,2q/9\) by type
in the first square, \(2(1-p)/9,2(1-q)/9\) in the second
and \(1/9\) on the bridge. For label two replace \(p,q\) by
their complements. With \(s=p+q\), the first law has marginals
\[
 \begin{aligned}
 9x&=(1+4p,4q,2(2-s),2(2-s)),\\
 9y&=(2s,2s,5-4p,4(1-q)).
 \end{aligned}
\]
Set \(W_{ij}=r_{ij}/(x_i y_j)^{2/3}\) on the mask and zero
elsewhere. Denote the weights on the two internal types and the
bridge locally by \(a,b,c\). Their cubes are
\[
 a^3=\frac{18p^3}{(1+4p)^2s^2},\qquad
 b^3=\frac{9q}{8s^2},\qquad
 c^3=\frac9{(1+4p)^2(5-4p)^2}.
\]
These weights work in both squares for both posteriors.
Indeed \((2-s)/s=t\) and \(f(t)=0\) preserve \(a^3\) under
complementation, \(1-q=t^2q\) preserves \(b^3\), and the two
factors in the denominator of \(c^3\) exchange places.

Suppose that for all probability vectors \(x,y\) the mass
\(\sum_{ij}W_{ij}x_i^{2/3}y_j^{2/3}\) is at most one.
For any posterior edge law \(r\) with these marginals the mass
is positive. Relative entropy against the normalized array is
nonnegative. Dropping the nonpositive logarithm of the mass gives
\[
 h(x)+h(y)-\tfrac32 h(r)\ge\tfrac32\sum_{r_{ij}>0}r_{ij}\lb W_{ij}.
\]
Average over any finite label. The mixture is uniform on \(\Omega\),
so the right side averages to \(\lb(a^4b^4c)/6\). The two laws
constructed above have mass one in the array and attain equality.
Subtracting the averaged left side from
\(h(I)+h(J)-\tfrac32\lb9\) gives the saving. Consequently
\[
 S_*=S(p,q)=h(I)+h(J)-\tfrac32\lb9
              -\tfrac1{18}\lb\bigl((a^3)^4(b^3)^4c^3\bigr)
\]
once we prove the mass bound.

\smallskip\noindent\emph{Proof of the mass bound.}
Rows three and four have identical weights. Replacing their
masses by their average can only increase the sum by concavity.
Write the resulting left masses as \(u^3,v^3,w^3,w^3\).
The coefficients of \(y_j^{2/3}\) are \(au^2+bv^2\) twice,
\(cu^2+2aw^2\) and \(2bw^2\). H\"older's inequality bounds the
mass by the \(\ell_3\) norm of this list. By homogeneity it
therefore suffices to prove on the nonnegative octant that
\[
 F=(u^3+v^3+2w^3)^2-2(au^2+bv^2)^3-(cu^2+2aw^2)^3-8b^3w^6\ge0 .
\]
Except at the origin, scale a largest variable to one. Each
posterior gives a zero of \(F\), called a contact. In fact, before
rescaling, the column sums give
\(d_j=\sum_i W_{ij}x_i^{2/3}=y_j^{1/3}\).
At these positive masses the row sums give
\[
 \frac{\partial}{\partial x_i}\sum_j d_j^3
   =2x_i^{-1/3}\sum_j W_{ij}y_j^{2/3}=2
   =\frac{\partial}{\partial x_i}\Bigl(\sum_k x_k\Bigr)^2 .
\]
Thus \(F\) is stationary at each contact, also after the change
of variables and scaling to a face.

Here are rational bounds and a finite subdivision verifying the
inequality on each face. With \(t_-,t_+\) the indicated endpoints,
set \(q_-=1/(1+t_+^2)\), \(q_+=1/(1+t_-^2)\) and
\(p_\pm=2/(1+t_\mp)-q_\mp\). Bound each positive factor in the
three cubes separately using these intervals. Comparing cubes gives
\[
 \begin{aligned}
 L&=10^{-11}(56379329585,65757755580,69546836011),\\
 L&<(a,b,c)<H=L+10^{-11}(1,1,1)
 \end{aligned}
\]
componentwise. Start with the unit square at depth zero on each
face. Retain the original order of the two free coordinates.
On any square, substitute the increasing affine map from the
unit square. In the nonnegative Bernstein basis of degree six
the coefficient of \(z^i\) at index \(k\) is
\(\binom{k}{i}/\binom6i\), zero for \(k<i\), by binomial expansion.
Multiply the two factors for each bivariate monomial and sum
with its signed coefficient. The basis sums to one, so the
extreme coefficients bound the polynomial on the square.

Accept a square if all coefficients of \(F\) at weights \(H\)
are positive. Otherwise test whether it contains a contact in its
interior. Compare the cubes of its coordinate endpoints with the
ratios of the corresponding left masses to the fixed mass, using
the intervals for \(p,q\) for both posteriors. On such a square
bound the two pure second derivatives below by their minimum
coefficients at \(H\). Bound the absolute mixed derivative above
by the largest absolute coefficient at either \(L\) or \(H\).
Differentiate before affine substitution. These choices work
because each subtracted monomial and its derivatives are
nondecreasing in the weights. Accept if both lower bounds are
positive and their product exceeds the square of the mixed bound.
Then the Hessian is positive definite throughout the square,
and the stationary zero is its minimum. If neither test succeeds,
bisect both axes and repeat on each child. Rational evaluation gives
the complete cover in Table~\ref{tab:bridge-cover}.
\begin{center}\small
\begin{localtable}
\caption{Subdivision of the three faces in the bridge certificate.}\label{tab:bridge-cover}
\begin{tabular}{@{}lrrl@{}}
\toprule
Face & Positive squares & Max.\ depth & Additional contact square\\
\midrule
\(u=1\)&15&5&\(([14,15]\times[2,3])/16\)\\
\(v=1\)&7&2&None\\
\(w=1\)&48&14&\(([81,82]\times[3,4])/128\)\\
\bottomrule
\end{tabular}
\end{localtable}
\end{center}
For the two contact squares in Table~\ref{tab:bridge-cover}, in row order, valid lower
bounds for the pure derivatives and an upper bound for the absolute
mixed derivative are respectively \((2.17,1.24,1.12)\) and
\((3.48,0.21,0.076)\). Each pair of lower bounds has product
greater than the squared upper bound. This proves the mass bound
including both points of equality.

For the decimal bounds use the factor intervals for the cubes
before rounding to \(L,H\). Remove powers of two from each
logarithm argument to leave \(1\le z\le2\). With
\(v=(z-1)/(z+1)\), sum \(2v^{2k+1}/(2k+1)\) for \(0\le k<24\).
The remaining tail for \(\ln z\) lies between zero and
\(2v^{49}/[49(1-v^2)]\). Enclose \(\ln 2\) the same way before
dividing. For an independent, less precise enclosure, proceed as follows.
The trial pair \(10^{-11}(98909636957,99996978418)\) in
\eqref{eq:bridge-saving} and the smaller weights
\(10^{-10}(5637932958,6575775558,6954683601)\) give the looser
bounds \(0.23666390824<S_*<0.23666390836\). For these weights
the nonnegative coefficient test alone gives \(67,7,67\) leaves
at depths at most \(14,2,14\), respectively.
\end{proof}

\smallskip\noindent\emph{Deterministic partitions of edge words.}
The comparison with 21,147 partitions concerns individual edges.
In fact a deterministic rule for two independent edges already
beats repetition. Call the squares 0 and 1. An internal edge
requires its own digit and the bridge accepts either. Assign the
first compatible word in the order \(00,11,01,10\). The class
sizes are \(25,24,16,16\). The pair of bridges goes only to \(00\).

For a square the degree product is \(q_4=256\), and adjoining
the bridge gives \(q_5=1728\). In a product of classes the
degrees multiply, so \(q(B\times D)=q(B)^{|D|}q(D)^{|B|}\).
The \(11\) class loses the bridge pair from a product of two
five-edge classes. Its affected degrees drop from 1 and 9 to
0 and 8, multiplying the product by \(8^8/9^9\).
For a deterministic pair label \(U\), twice the per-edge saving
\(S_2\) is \(I(U;I^2)+I(U;J^2)-3h(U)/2\). Use the same count
formula with 81 equally likely words in place of nine edges.
Relative to repeating the best single-edge partition of saving
\(S_1=\lb(531441/50000)/18\), with sizes \(25,20,20,16\), this gives
\begin{equation}\label{eq:bridge-pair}
\begin{aligned}
 2^{324(S_2-S_1)}
 &=\left(\frac{1728}{256}\right)^4
   \left(\frac{8^8}{9^9}\right)^2\frac{20^{40}}{24^{24}16^{16}}\\
 &=\left(\frac{3125}{2916}\right)^8>1 .
\end{aligned}
\end{equation}
Thus \(S_2\simeq0.19190523\) bits per edge is achievable.
Optimality at length two is a separate question.

More generally, omit the additive feature cost and define for
independent identically distributed edges \(E_i=(I_i,J_i)\)
and any finite block label \(U\)
\[
 C_n(U)=w I(U;E^n)+a h(I^n\mid U)+b h(J^n\mid U),\qquad
 c_*=\min_{P_{U\mid E_1}} C_1(U).
\]
With \(U_i=(U,E^{i-1})\), independence and the chain rule give
\(I(U;E^n)=\sum_i I(U_i;E_i)\). Conditioning on both past
endpoints gives \(h(I^n\mid U)\ge\sum_i h(I_i\mid U_i)\),
and likewise for \(J\). Since \(a,b\ge0\), each single-edge
cost is at least \(c_*\), whence
\begin{equation}\label{eq:block-description}
 C_n(U)\ge n c_*,\qquad
 \lim_{n\to\infty}\frac1n\min_{f} C_n(f(E^n))=c_* .
\end{equation}
For the reverse limiting bound, fix the covering codebook used
for~\eqref{eq:stochastic-gap} at a minimizing law. Assign the
first good index, with one escape label on uncovered mass \(o(1)\).
The index entropy is at most \(nI(U;E_1)+o(n)\). For each side
\(V=I,J\), the list sizes give conditional entropy at most
\(nh(V_1\mid U)+o(n)\) given the assigned index. Escape adds
at most \(n\lb|\mathcal A_V|\) times its probability for endpoint
alphabet \(\mathcal A_V\), hence at most \(2n\) times that probability
on the bridge. The output keeps one assigned triple per covered
word with the original amplitude. Letting the slack decrease
proves the limit. In particular deterministic partitions of long
words approach \(S_*\) per edge on the bridge. This argument
optimizes the common description model only.

\smallskip\noindent\emph{Common descriptions for the causal mask.}
The bridge permits a positive saving. For the uniform triangular
law we can rule it out by locating one point in the
hypercontractivity ribbon. Fix a joint law \(P\) of \(I,J\)
on finite alphabets. Let \(\lambda_1,\lambda_2\) be the
reciprocals of the two bilinear exponents. By the information
characterization \cite[Ex.~4]{BG16}, a pair in \((0,1]^2\)
belongs to the ribbon precisely when
\[
 \lambda_1 I(U;I)+\lambda_2 I(U;J)\le I(U;I,J)
 \quad\text{for every finite auxiliary variable }U .
\]
At \((2/3,2/3)\) the two bilinear exponents are \(3/2\).
Equivalently, conditional expectation from \(J\) to \(I\)
contracts \(L^{3/2}(P_J)\) into \(L^3(P_I)\). This uses \(p=3\)
and \(q=3/2\) in \cite[Thm.~1]{N14}. For the bilinear form and tensorization
see \cite[Thms.~3 and 5, Ex.~4]{BG16}. The step specific to
the causal mask is the weighted prefix estimate
\eqref{eq:causal-prefix}. We give the implication for information
and the block argument explicitly.

\begin{proposition}[Common descriptions on a causal triangle]\label{prop:causal}
Let \(n\ge1\) and let \(P\) be the uniform law of the edge
\((I,J)\) on \(1\le J\le I\le n\). For every finite stochastic
label \(U\) of the edge,
\[
 I(U;I)+I(U;J)\le\tfrac32 I(U;I,J).
\]
Equality holds exactly when \(U\) is independent of the edge.
For a fixed nonzero score operator on the unit equilateral
triangle, \(\min_U R_{\rm st}(U)=R_+\). The same minimum per
edge and the same independence criterion hold for a finite
label of any positive number of independent copies, with the
whole word in place of the edge. Deterministic minimizers are
constant on the support.
\end{proposition}
\begin{proof}
Write \(M_m=m(m+1)/2\). For nonnegative \(g_1,\ldots,g_n\)
put \(S_m=\sum_{j=1}^m g_j\). We first prove
\begin{equation}\label{eq:causal-prefix}
 \sum_{m=1}^n\frac{S_m^3}{m^2}\le
 \frac1{M_n}\left(\sum_{j=1}^n(n+1-j)g_j^{3/2}\right)^2 .
\end{equation}

\smallskip\noindent\emph{Equally spaced points.}
For \(m\ge2\) set \(r=(m^2-1)^{-1/2}\) and
\(z_j=(m+1-2j)r,\ 1\le j\le m\). Denote the uniform average
on these \(m\) indices by \(\E_m\). Define
\(\phi(t)=\sinh(t)/t\) with \(\phi(0)=1\). Summing the geometric
series of exponentials and using \(m^2r^2=1+r^2\) gives
\[
 \E_m e^{tz}=\frac{\phi(mrt)}{\phi(rt)}\le\phi(t).
\]
For the inequality compare coefficients of \(t^{2k}r^{2j}\) in
\(\phi(t)\phi(rt)\) and \(\phi(t\sqrt{1+r^2})\) for \(0\le j\le k\).
The ratio of the former coefficient to the latter is
\[
 A_{k,j}=\frac{(2k+1)!}{\binom{k}{j}(2j+1)!(2k-2j+1)!}.
\]
The end values are one. Successive ratios
\(A_{k,j+1}/A_{k,j}=(2k-2j+1)/(2j+3)\) decrease through one.
Thus \(A_{k,j}\ge1\). Both series converge absolutely and only
even powers occur. Since \(|z_j|<1\), for \(|c|<1\) integration
at argument \(ct\) yields
\[
 \E_m (1-cz)^{-2}
 =\int_0^\infty t e^{-t}\E_m e^{ctz}\,\dd t
 \le\int_0^\infty t e^{-t}\phi(ct)\,\dd t
 =\frac1{1-c^2}.
\]
The last integral follows by expanding the two exponentials in
the hyperbolic sine, with value one at \(c=0\).

\smallskip\noindent\emph{Increment of the squared sum.}
Set \(x_j=g_j^{3/2}\), \(\mu=\E_m x\), \(\eta=\E_m(zx)\).
If \(\mu>0\), take \(c=\eta/\mu\), so \(|c|<1\). Apply
H\"older with exponents \(3/2,3\) to
\([x(1-cz)]^{2/3}(1-cz)^{-2/3}\). We obtain
\begin{equation}\label{eq:causal-moment}
 (S_m/m)^3\le(\mu-c\eta)^2\E_m(1-cz)^{-2}
 \le\frac{(\mu-c\eta)^2}{1-c^2}=\mu^2-\eta^2 .
\end{equation}
When \(\mu=0\), both \(S_m\) and \(\eta\) vanish. Now put
\(T_m=\sum_{j=1}^m x_j\) and \(B_m=\sum_{i=1}^m T_i\).
We have \(m\mu=T_m\) and
\(m\eta=r[2B_{m-1}-(m-1)T_m]\) by collecting coefficients of
each \(x_j\). Expand \(B_m=B_{m-1}+T_m\) to get
\begin{equation}\label{eq:causal-increment}
\begin{aligned}
 \frac{B_m^2}{M_m}-\frac{B_{m-1}^2}{M_{m-1}}
   &=\frac{T_m^2}{m}
    -\frac{[2B_{m-1}-(m-1)T_m]^2}{m(m^2-1)}\\
   &=m(\mu^2-\eta^2)\ge S_m^3/m^2 .
\end{aligned}
\end{equation}
Since \(B_1^2/M_1=g_1^3\) and
\(B_n=\sum_j(n+1-j)x_j\), summation proves
\eqref{eq:causal-prefix}, including \(n=1\).

\smallskip\noindent\emph{From averages to information.}
The marginal masses are \(P_I(m)=m/M_n\) and
\(P_J(j)=(n+1-j)/M_n\), with
\(\E_P[g(J)\mid I=m]=S_m/m\). Divide~\eqref{eq:causal-prefix}
by \(M_n\) and take cube roots. The conditional average has
\(L^3(P_I)\) norm at most \(\nrm g_{3/2,P_J}\). Hence for
nonnegative \(f,g\), H\"older gives
\[
 \E_P f(I)g(J)\le \nrm f_{3/2,P_I}\nrm g_{3/2,P_J}.
\]
Taking absolute values gives the corresponding bound on the
absolute bilinear form for signed functions. For any posterior
edge law \(Q\) take \(f=(Q_I/P_I)^{2/3}\)
and \(g=(Q_J/P_J)^{2/3}\). Both norms are one. With relative
entropy in bits, Jensen's inequality on the support of \(Q\)
gives
\[
\begin{aligned}
 &\tfrac23[D(Q_I\Vert P_I)+D(Q_J\Vert P_J)]-D(Q\Vert P)\\
 &\qquad=\E_Q\lb\frac{f(I)g(J)P(I,J)}{Q(I,J)}
 \le\lb\E_P f(I)g(J)\le0 .
\end{aligned}
\]
Average over \(Q=P(\,\cdot\mid U=u)\) with weights \(P_U(u)>0\).
This proves the information inequality. On the unit triangle
\(a=b=1,\ w=3/2\) and the feature cost cancels, so
\[
 R_+-R_{\rm st}(U)=I(U;I)+I(U;J)-\tfrac32 I(U;I,J)\le0 .
\]

\smallskip\noindent\emph{Equality.}
Every posterior of positive weight must attain equality if the
average does. Fix one such posterior. Both norms equal one, so
equality of the bilinear estimate requires equality in
\eqref{eq:causal-prefix}. For \(n\ge2\) the last increment
must then be tight. At \(m=n\), \(g\) is nonzero and \(\mu>0\).
If \(c\ne0\), the coefficient \(A_{2,1}=5/3>1\) makes the
exponential bound strict at \(ct\) for every \(t>0\).
Integration preserves strictness and \(\mu-c\eta=\mu(1-c^2)>0\).
Thus~\eqref{eq:causal-moment} and the last increment would be
strict. At \(c=0\), equality in H\"older with the constant
function forces \(g\) constant over the last prefix, hence
\(g=1\). Equality in the final H\"older step gives \(f=1\).
The relative entropy inequality now requires \(D(Q\Vert P)=0\),
so \(Q=P\). Conversely independence gives zero saving. For
\(n=1\) the edge is constant and independence is automatic.

\smallskip\noindent\emph{Independent copies.}
Let \(E_i=(I_i,J_i)\) for \(1\le i\le N\) and
\(U_i=(U,E^{i-1})\). Independence and the chain rule give
\[
 I(U;E^N)=\sum_i I(U_i;E_i),\qquad
 I(U;I^N)\le\sum_i I(U_i;I_i).
\]
The inequality holds because \(U_i\) includes both endpoint
histories. The same bound holds for \(J^N\). Adding the
single-edge inequalities proves the block bound. Equality forces
each single-edge inequality to be tight, so \(I(U_i;E_i)=0\)
for every \(i\) and \(I(U;E^N)=0\). Conversely a label
independent of the word attains the bound. For a deterministic
label independence is equivalent to zero entropy.
\end{proof}

For \(n=128\) and \(G=\diag(3,1)\), the endpoint entropies
are \(h_I=h_J\simeq6.726869\) and \(h_X=h_2(1/10)\).
On the unit equilateral triangle the bounds of
Theorem~\ref{thm:maskrate} are
\(R_-=h_X+h_I+\tfrac12\lb M_n\) and \(R_+=h_X+2h_I\).
Rounding outwards,
\[
             13.70147\le R_*\le13.92274\quad\text{bits}.
\]
Proposition~\ref{prop:causal} fixes the common-description
minimum at \(R_+\). The unrestricted tensor rate remains open.
On a line with \(a=b=1\) and \(O\) in the middle the exact
tensor price is 16 and the norm rate is approximately 14.39173
bits. The placements charge the feature wire differently.
Section~\ref{sec:finite-examples} gives numerical checks.

\smallskip\noindent\emph{Second order when the output lies between inputs.}
Then \(a_O=0\). Every block with \(Z_N\le c_N\) can be made with two wires at cost at
most \(Z_N\). The endpoint word counts are at most \(2^{S_Q},2^{S_K}\) and the middle
site inserts the matching constraints and amplitudes. Thus the tail probability at
\(c_N\) is an achievable squared error with polynomially many terms.

Let \(V=\Var Z_1>0\). With \(c_N=NR_*+z\sqrt N\) and \(\log M_N=o(\sqrt N)\), the
optimal limiting squared error, allowing polynomially many terms, is \(1-\Phi(z/\sqrt
V)\) for the standard normal distribution function \(\Phi\). Indeed choose
\(\Delta=o(\sqrt N)\) dominating \(\log(P_NM_N)+1\) by a diverging factor, and use the
central limit theorem on both tails. This refinement is not asserted for a single term.

If \(V=0\) the word information is constant almost surely.
At the mean budget all supported blocks fit with a polynomial
number of terms. At a deficit of order \(\sqrt N\) the same
projection bound forces limiting error at least one under the
stated logarithmic term allowance.

\subsection*{A direct argument for dense scores}
From here through the end of this appendix write
\(b=b_{\rm dense}=\ell_{QO}\lb m+\ell_{KO}\lb n\),
\(\alpha_i=a_i\) and \(W(S)=w\).
\begin{samepage}
\begin{proposition}[Dense scores under norm approximation]\label{prop:rate}
For \(T=\TT_{G,\mathrm{all}}\), approximate \(T^{\otimes N}\) with vanishing
relative Frobenius error by a sum of \(M_N=2^{o(N)}\) real restrictions
of wire products on the three sites. Let \(c_N\) be the largest total
weighted wire length of any summand before restriction. Over such
sequences the infimum of \(\limsup_N c_N/N\) equals
\[
    b+\ell_{QK}h(p),\qquad
    p_a=\sigma_a(G)^2/\nf G^2,\qquad
    h(p)=-\sum_{a:p_a>0}p_a\lb p_a .
\]
Every admissible sequence also satisfies
\(\liminf_N c_N/N\ge b+\ell_{QK}h(p)\).
\end{proposition}
\end{samepage}

\begin{proof}
The orthogonal changes to singular bases act separately on the
feature factors at \(Q,K\), preserving the Frobenius norm. Projecting
onto positive singular support can only remove error. An isometric
inclusion restores the original format. A common scalar normalizes the
target, leaving feature amplitudes \(\sqrt{p_a}\) and two normalized
token wires. Pairing the token indices for storage entails no joint
operation on \(Q,K\).

Write \(T_N\) for this unit target on \(N\) copies and \(Z_N\) for an
approximant. Each feature word \(x\) has squared mass
\(\prod_{i=1}^N p_{x_i}\). Retain words with each empirical frequency
within \(N^{-1/4}\) of \(p_a\) on the positive support. By Chebyshev's
inequality and a finite union bound the discarded mass is
\(O(N^{-1/2})\). The normalized negative log mass differs from \(h(p)\)
by at most \(N^{-1/4}\sum_{a:p_a>0}|\lb p_a|\). Hence there are at
most \(2^{N(h(p)+o(1))}\) retained words. One wire with these labels,
scaled on one end by their amplitudes, and both full token wires
achieve the claimed upper rate with one term.

\smallskip\noindent\emph{A finite lower check.}
The support argument also bounds cost at a prescribed relative error
\(\eta\). Project the unit target and its approximation onto the feature
words with \(-\lb p^N(x)\ge u\) at both ends, where \(p^N(x)\) denotes
the product probability. Let \(P_u\) be their total mass. The largest
squared singular values across the three cuts of the projected target
are bounded by \(1/D_i\) with
\[
 D_Q=m^N2^u,\qquad D_K=n^N2^u,\qquad D_O=(mn)^N.
\]
Indeed the input squared singular values are \(p^N(x)/m^N\) and
\(p^N(x)/n^N\) on retained words. At the output they equal \(P_u/(mn)^N\).
These \(D_i\) need not be integers, but
\(\sum_i\alpha_i\lb D_i=Nb+\ell_{QK}u\). Assign each projected summand
to a site of rank at most \(qD_i\) as in Theorem~\ref{thm:maskrate}, with
\(q=2^{(c_N-Nb-\ell_{QK}u)/W(S)}\). Projecting
away from the assigned spaces kills the approximation and removes at
most \(M_N q\) squared target mass. Since projections contract the error,
\[
  \eta^2\ge P_u-M_Nq .
\]

\smallskip\noindent\emph{A strong converse.}
Write \(\eta_N\) for the relative Frobenius error. Suppose
\(M_N=2^{o(N)}\) and \(\limsup_N c_N/N<b+\ell_{QK}h(p)\).
Choose \(\delta>0\) small enough that this strict inequality still
holds with \(h(p)-\delta\) in place of \(h(p)\). Set
\(u=N(h(p)-\delta)\). For a random word with distribution \(p^N\),
the quantity \(-\lb p^N(x)/N\) is the average of independent copies
of \(-\lb p_a\), with \(a\) sampled from the positive support of \(p\).
Its mean is \(h(p)\), so \(P_u\to1\) by the law of large numbers.
The strict gap makes \(q\) exponentially small and \(M_Nq\to0\).
The tail bound therefore gives \(\liminf_N\eta_N\ge1\), even with
cancellation among summands.

This argument applies along any subsequence. Thus vanishing error
requires the claimed lower limit.
\end{proof}
\subsection*{A count-class argument and the arithmetic bound}
For an independent converse, group the retained words by identical symbol counts,
as in Schmidt projection \cite{BBPS96}. Let \(\Pi_j\) project both feature
legs onto count class \(j\), with the identity on tokens. These are
local projections with mutually orthogonal images. Therefore
\[
 \min_j\frac{\nf{\Pi_j(Z_N-T_N)}^2}{\nf{\Pi_j T_N}^2}
 \le \frac{\sum_j\nf{\Pi_j(Z_N-T_N)}^2}{\sum_j\nf{\Pi_j T_N}^2}
 \le \frac{\nf{Z_N-T_N}^2}{\sum_j\nf{\Pi_j T_N}^2}=o(1).
\]
The first step averages with weights proportional to the block masses,
which sum to \(1-o(1)\). Choose a minimizing class. For its frequency
vector \(f\) and cardinality \(R_N\), the multinomial formula gives
\(\lb R_N=Nh(f)+O(\log N)=Nh(p)+o(N)\), uniformly by continuity
on the fixed finite alphabet.

All target amplitudes on the class are equal. Reindexing its words at
both ends and removing the common scalar yields a product of wires
of sizes \(R_N,m^N,n^N\). The corresponding compressed sum \(Z\) is
still a sum of local images, with the same term and cost budgets.
Its relative error tends to zero. In particular, \(Z\ne0\) eventually
and its absolute cosine \(\xi_N\) with the target tends to one.

\smallskip\noindent\emph{The three-site support bound.}
Put \(S=\{Q,K,O\}\) and normalize the selected
wire product \(Y\) to unit norm and let \(D_i\) be the product of its
edge dimensions incident at site \(i\). Across that site the flattening
has \(D_i\) equal nonzero singular values \(1/\sqrt{D_i}\), by expanding
the independent wire labels. Set
\(\alpha_i=(\ell_{ij}+\ell_{ik}-\ell_{jk})/2\ge0\) for the other two sites
\(j,k\). Then \(\sum_i\alpha_i=W(S)>0\) and
\(w(Y)=\sum_i\alpha_i\lb D_i\).

For each nonzero summand let \(d'_i\) be its incident dimension products
before restriction. Since \(\sum_i\alpha_i\lb d'_i\le c_N\), some site
has \(d'_i/D_i\le q=2^{(c_N-w(Y))/W(S)}\). Assign the term to such
a site. The column spaces of the flattenings assigned to site \(i\)
span at most \(M_i qD_i\) dimensions for \(M_i\) assigned terms, since
local maps cannot increase flattening rank. Let \(P\) be the product
of the projections away from these spans. Then \(PZ=0\) for the
compressed sum \(Z\). Flat singular values bound the squared loss
at each site by \(M_iq\), and the projections commute. Thus
\[
 \xi_N^2=\frac{|\ip ZY_{\rm F}|^2}{\nf Z^2}
 \le \nf{(I-P)Y}^2\le\sum_i M_i q\le M_Nq .
\]
Taking logarithms and using \(w(Y)=Nb+\ell_{QK}\lb R_N\) gives
\[
 Nb+\ell_{QK}\lb R_N-W(S)\lb(\xi_N^{-2})
       \le c_N+W(S)\lb M_N .
\]
This estimate allows cancellation between terms. Division by \(N\)
removes both logarithmic penalties and gives the asserted lower limit,
hence the matching lower bound on the infimum of upper limits.
The same count class lets us apply~\eqref{eq:correlation} directly.
Both the projected target and the approximant are on the compressed
format. Extending the target by zeros and projecting back at both
feature legs preserves its inner product with the approximant and
cannot increase the approximant's norm or price. The equal-amplitude
target is a product of calibrated wires. Its price is \(w(Y)\) for
every compatible system. The correlation inequality thus bounds
the supremum of the prices of \(Z\) below by
\(w(Y)-W(S)\lb(\xi_N^{-2})\). In the other direction, for each
individual system, monotonicity and the sum bound give a price at most
\(c_N+W(S)\lb M_N\). Taking the supremum now yields the same cost
inequality, without assuming additivity of that supremum. Trivial
wires may be deleted. If all wires are trivial, nonnegativity suffices.

Schmidt projection supplies the equal-amplitude blocks. The support
argument uses the local subspaces of the summands, as in the subspace
characterization of slice decompositions \cite[Lemma~16]{CLZ23}.
For related costs of exact and approximate state preparation
on trees by local operations and classical communication, see
Yamasaki, Soeda and Murao~\cite{YSM17}. Here we allow a triangle of
wires, real local linear maps and cancellation. We charge the largest
weighted wire cost of any one summand.

\smallskip\noindent\emph{A second-order estimate at fixed tolerance.}
The same tail inequality also answers a different question. Fix a
relative norm tolerance \(0<\eta<1\), and let \(C_N\) be the least
possible maximum term cost with at most \(M_N\ge1\) summands and
error at most \(\eta\). This minimum exists. The exact construction
supplies a finite cost bound, and positive edge lengths leave only
finitely many triples of wire dimensions below that bound.
Suppose \(\lb M_N=o(\sqrt N)\).
This is stronger than the budget in Proposition~\ref{prop:rate}.
On the positive support take \(X\sim p^N\) and put
\[
 S_N=-\lb p^N(X),\qquad V=\operatorname{Var}_{a\sim p}(-\lb p_a).
\]
If \(V>0\), then with \(\ell=\ell_{QK}\) and standard normal
distribution function \(\Phi\),
\[
 C_N=N\bigl(b+\ell h(p)\bigr)
          +\ell\sqrt{NV}\,\Phi^{-1}(1-\eta^2)+o(\sqrt N).
\]

Indeed \(S_N\) is a sum of \(N\) independent variables of mean \(h(p)\)
and variance \(V\). Write \(z=\Phi^{-1}(1-\eta^2)\) and
\(u_\pm=Nh(p)+\sqrt{NV}(z\pm\delta)\) for fixed \(\delta>0\).
Keep the words with \(S_N\le u_+\). Each has probability at least
\(2^{-u_+}\), so there are at most \(2^{u_+}\) of them. By the
central limit theorem the discarded mass tends to
\(1-\Phi(z+\delta)<\eta^2\). Keeping both token wires and scaling the
retained feature wire as in the proof gives \(C_N\le Nb+\ell u_+\)
eventually. On the other hand,
\(\Pr(S_N\ge u_-)\to1-\Phi(z-\delta)>\eta^2\).
For some \(c_\delta>0\) this tail eventually exceeds
\(\eta^2+c_\delta\). The tail inequality therefore gives
\[
 C_N\ge Nb+\ell u_- -W(S)\lb M_N+W(S)\lb c_\delta .
\]
Subtract \(N(b+\ell h(p))\), divide by \(\sqrt N\), take limits
inferior and superior and then let \(\delta\downarrow0\).
The normal quantile is the one from fixed-length source coding
\cite[Theorem~3 and the i.i.d.\ formula (1)]{H06}. Here discarding
orthogonal coordinates loses squared norm equal to their probability
mass, so the coding error parameter is \(\eta^2\). The support bound
above transfers the converse to sums of local restrictions.

The term budget matters at this scale. For \(a>0\) allow
\(M_N=\lceil 2^{a\sqrt N}\rceil\) terms. Partition the retained words
as evenly as possible, using both full token wires in each nonempty
term. Adding the restrictions recovers the same truncation, while the
largest feature dimension needed is at most
\(\lceil 2^{u_+}/M_N\rceil\). Since \(V>0\) implies \(h(p)>0\),
rounding changes the logarithm by \(o(1)\). The counting upper bound
therefore drops by \(\ell a\sqrt N+o(\sqrt N)\). Letting
\(\delta\downarrow0\) shows why the subexponential budget of the strong
converse alone cannot give the displayed second-order expansion.

The finite dense examples (p.~\pageref{sec:dense-examples}) give
explicit costs, a one-term projection bound and numerical checks.

This approximation concerns repeated copies of fixed
coefficients. It cannot justify substituting a constant for a learned
operator that depends on the prefix.

\section{Finite certificates for the auxiliary wire}\label{sec:corner-proof}
We prove the upper bound in Corollary~\ref{cor:wire} for every
\(N\ge1,\ d\ge3\). In this appendix abbreviate \(P=P_0\) and
\(r_0=d(d+1)/2\). The letter \(E\) denotes the word space here.
Set
\[
 n=d^N,\quad R=r^N,\quad c=\frac{n^2}{R},\quad m=\lceil c\rceil,\quad
 E=(\RR^d)^{\otimes N}.
\]
Identify \(E\otimes E\) with matrices by \(x\otimes y\mapsto xy\T\). An orthonormal
feature basis with letter 0 representing \(\one/\sqrt d\) makes \(C\) diagonal. After
suppressing the token contraction, the output slices of \(\Sy_P\) span a space \(V\) of
symmetric matrices. Taking a slice against \(M\) gives the symmetric part of \(MP\).
Thus \(V\) is the full symmetric space for \(I_d\), and for \(C\) it is the subspace
whose \((0,0)\) entry is zero. In both cases \(\dim V=r\). The target slices are all
matrix units.

Regrouping the factors gives \(\cU=V^{\otimes N}\subset E\otimes E\), a space of
symmetric matrices of dimension \(R\). The output cut of the target has rank \(n^2\).
For the source with a wire of size \(m'\), it has rank \(m'R\). The common token
contraction lies entirely on the input side. Local maps cannot raise flattening rank,
so \(m_N^*\ge m\).

\smallskip\noindent\emph{The map to be made surjective.}
For \(l\) real \(q\times n\) matrices \(A=(A_1,\ldots,A_l)\), put
\begin{equation}
 \cL_A:\cU^l\longrightarrow\RR^{q\times n},\qquad
          (F_1,\ldots,F_l)\longmapsto\sum_{i=1}^l A_i F_i .
 \label{map}
\end{equation}
The goal is surjectivity for \(q=n,\ l=m\). Indeed, a preimage of each matrix unit
specifies its output coefficients on the available slices and wire labels. Input one
applies \(A_i\) at label \(i\), and input two uses the identity. Tensoring each slice
with the identity of order \(s^N\) restores the token factors. Rectangular \(q\) will
be used for intermediate maps.

To see the precise rectangular blow-up, identify the domain of
\eqref{map} with \(\cU\otimes\R^l\). Identify an output matrix
with the sum of its transposed rows tensored with the respective
coordinate vectors in \(\R^q\). For \(x\in\R^n\) let \(E_x(F)=Fx\).
Symmetry gives, for every output row \(u\),
\begin{equation}\label{eq:blowup}
 \big(\cL_A(F)\big)_{u,:}\T=\sum_{j=1}^n\sum_{i=1}^l
     (A_i)_{uj}F_i e_j,\qquad
 \cL_A=\sum_{j=1}^n E_{e_j}\otimes M_j,\quad
 (M_j)_{ui}=(A_i)_{uj}.
\end{equation}
Conversely arbitrary \(M_j\in\R^{q\times l}\) specify the \(A_i\)
by the same entries. We obtain the rectangular blow-up
of \cite[Def.~1.5]{DM16},
\[
 \{\cL_A:A_1,\ldots,A_l\in\R^{q\times n}\}
 =\operatorname{span}\{E_{e_j}:1\le j\le n\}\otimes\R^{q\times l}.
\]
Iwamasa
\cite{Iw} relates the size needed to attain noncommutative rank
to the ranks of the coefficient matrices. Here both blow-up
dimensions \(q,l\) are prescribed. Even when \(q=n\) we require
surjectivity at \(l=m\). Input two has one common map across
labels. Only input one and the output share the index.
Repeating the one-copy construction of
Corollary~\ref{cor:wire} settles \(m=2^N\).

\smallskip\noindent\emph{Box basis.}
An allowed pair is an unordered pair of letters with repetition, excluding
\((0,0)\) when \(P=C\). A box is a word of \(N\) allowed pairs. Its corners select one letter per pair.
The opposite corner selects the remaining letters. The matrix indicating all ordered
opposite-corner pairs of a given box belongs to \(\cU\). These \(R\) matrices have
disjoint supports and form a basis. In what follows boxes are sampled uniformly.

\subsection*{Three estimates for the slice space}
Order the words by increasing base-\(d\) index. These weights are additive across
coordinates. For pairs of words use the sum of their weights, breaking ties
lexicographically. For \(S\subset E\) a subspace, write \(J(S)\) for the leading
coordinate set of an echelon basis.

\emph{Leading boxes.} In \(S\otimes E+E\otimes X\) every leading pair \((i,j)\)
satisfies \(i\in J(S)\) or \(j\in J(X)\). Indeed, complete each echelon basis by the
coordinate vectors at nonpivots. Products of the completed bases have distinct leading
pairs in this order, and the products with one specified factor span the sum. Likewise
\(S\otimes S\) allows only pairs in \(J(S)\times J(S)\).

The sum of the word weights is constant within a box. For any subspace of \(\cU\),
echelon reduction in the box basis, ordered by this sum, selects as many leading boxes
as the dimension. One may use a generic positive additive perturbation of the word
weights so that distinct boxes have distinct sums, preserving the word order. For
example, add a small multiple of \(\sum_{\nu=1}^N 3^{d(\nu-1)+i_\nu}\) to word \(i\).
Ternary digits distinguish the unordered pairs. Every opposite pair in a leading box
then has the same minimum weight in the corresponding echelon vector. Each of those
pairs is allowed by the preceding basis argument. Indeed, the first pair can be chosen
arbitrarily among tied pairs, because the product of two echelon vectors has a unique
term of smallest weight. This observation will be used with different subspaces for the
two factors.

\smallskip\noindent\emph{The corner laws.}
Write \(\tau=1-\lambda\) and \(\psi(z)=\lambda z+\tau z^2\), with
\[
 \lambda=\begin{cases}1/(d+1)&I_d,\\(3d-2)/((d-1)(d+2))&C,\end{cases}
 \qquad
 \alpha=(r_0/r)^N,\quad \beta=(2r_0/r-1)^N.
\]
Fair opposite corners have individual word probabilities at most \(\alpha/n\). In one
coordinate a nonzero letter has mass \((d+1)/(2r)\), and zero has equal or smaller
mass.

We also sample two corners \(X_1,X_2\) with uniform marginals. Use fair opposites,
except that on a centered pair \(\{0,i\}\), \(i\ne0\), take both letters zero with
probability \(2/d\) and otherwise use fair opposites. The zero mass is then
\((d-1)(1+2/d)/(2r)=1/d\). The \emph{actual opposite} of either sample has word masses
at most \(\beta/n\), since the two endpoints together have expected multiplicity at
most \((d+1)/r\) for any letter. Coordinates are independent.

The exchangeable transition from \(X_1\) to \(X_2\) has norm at most \(\lambda\) off
constants. For \(I_d\) its single-letter matrix is \((I+\one\one\T)/(d+1)\). For \(C\),
contrasts among nonzero letters have eigenvalue \(d/(2r)\). The other contrast has
eigenvalue \(4/(d+2)-(d-2)/(2r)=\lambda\), the difference of the two transition
probabilities to zero. Tensor products of eigenvectors give the same norm bound for all
words. Consequently, for any set of word fraction \(z\),
\[
             \PP(X_1,X_2\text{ both in the set})\le z^2+\lambda z(1-z)=\psi(z).
\]

\subsection*{A differential dimension bound}
For a subspace \(W\subset E\) and a linear space \(\cK\subseteq\cU\) with all images in \(W\), abbreviate
\(a=\dim W/n\) and \(H=\dim\cK/R\). Symmetry gives \(\cK\subset W\otimes W\). Every
corner of a leading box must lie in \(J(W)\), so the uniform corner bound gives
\begin{equation}
                         H\le\psi(a).
                         \label{mainmass}
\end{equation}
If also \(\cK\subset S\otimes E+E\otimes X\), write \(b=\dim S/n,\ z=\dim X/n\). In a
leading box each sampled corner outside \(J(S)\) has its actual opposite in \(J(X)\).
Using first one and then two uniform corners and the union bound gives
\begin{equation}
               H\le b+\beta z,\qquad H\le\psi(b)+2\beta z .
               \label{mass}
\end{equation}
Fair opposites also give, for every \(S\),
\begin{equation}
 \dim[\cU\cap(S\otimes E+E\otimes S)]\le 2\alpha bR .
 \label{fair}
\end{equation}

\smallskip\noindent\emph{Choose a smooth family.}
Suppose that no tuple \(A\) makes \eqref{map} onto for fixed \(q,l\). Every tuple has a
nonzero \(q\times n\) annihilator \(Z\), meaning
\[
     \langle Z,A_i F\rangle_{\rm F}=0
                \quad(1\le i\le l,\ F\in\cU).
\]
On a nonempty open set where the coefficient matrix of this system has maximum rank,
choose \(Z=Z(A)\) smoothly. Fix a maximal nonsingular minor (allow the empty minor at
rank zero), set a free entry of \(Z\) to one, set the other free entries to zero, and
solve. Shrink the open set successively so that each of the following ranks is
constant, choosing a point of maximum rank on the current set and preserving a
witnessing minor,
\[
 t=\rank Z\ge1,\qquad R-h=\dim Z\cU.
\]
Take \(W=\ker Z\), \(u=n-t\), \(a=u/n\), \(p=t/n=1-a\), and \(\cK=\{F\in\cU:ZF=0\}\).
Hence \(\dim\cK=h\) and \(H=h/R\). These spaces have smooth local bases by the same
minor argument.

We will repeatedly use one fact about constant-rank curves. If \(M(\theta)\) has
constant rank near zero, extend any \(v\in\ker M(0)\) to a smooth kernel section using
a local basis. Differentiating \(M(\theta)v(\theta)=0\) shows that \(M'(0)v\in\im
M(0)\).

\smallskip\noindent\emph{Compare ranks of derivatives.}
At a point in this open set let \(\cD\) be the image of the derivative \(\dot
A\mapsto\dot Z\). Differentiating the annihilator equations gives
\[
    \langle\dot A_i,ZF\rangle_{\rm F}
       =-\langle\dot Z,A_iF\rangle_{\rm F}\qquad(F\in\cU),
\]
using \(F=F\T\). The left sides as functionals of \(F\) range over a space of dimension
\(l(R-h)\), since the variations of all \(A_i\) are independent. They factor through
\(\dot Z\). Thus
\begin{equation}
                   l(R-h)\le\dim\cD\le qt+tu-1 .
                   \label{basic}
\end{equation}
Indeed \(\dot Z W\subseteq\im Z\) by differentiating a smooth basis of \(\ker Z\). The
complement of \(W\) allows \(qt\) entries and \(W\) allows \(tu\). The fixed entry
removes one parameter, since \(Z\) itself satisfies the inclusion and has value one
there.

\subsection*{Vary several missing slices together}
Take \(q=n,\ l=m\). Under the failure hypothesis, \eqref{basic} and \(mR\ge n^2\) imply
\(H>a^2\). In particular \(h>0\) and \(0<a<1\).

\smallskip\noindent\emph{A tuple of maximum combined rank.}
Fix an integer \(L\ge2\). Choose \(F_1,\ldots,F_L\in\cK\) so each has maximum rank
\(v\) in \(\cK\), the concatenation \(G=[F_1\ \cdots\ F_L]\) has maximum rank \(w\),
and every tuple obtained by deleting one block has the same maximum rank \(w_-\) for
\(L-1\) blocks. These conditions hold simultaneously. Each required nonzero minor is a
nonzero polynomial in tuple coordinates, and their product cannot vanish everywhere
over \(\RR\).

Set \(S_i=\im F_i,\ S=\sum_i S_i,\ S_-=\sum_{i=2}^L S_i\), and
\[
 X=F_1\T(S_-^\perp),\qquad
 x=v/n,\qquad b=w/n,\qquad z=(w-w_-)/n .
\]
Then \(\dim X=nz\), by projecting \(F_1\) onto \(S_-^\perp\) and transposing. Each
block adds at least \(w-w_-\) dimensions when appended to any subset of the other
blocks. In particular
\begin{equation}
 b\le a,\qquad b\ge x+(L-1)z,\qquad z\le b/L .
 \label{growth}
\end{equation}

For any \(F\in\cK\), varying block one of \(G\) by \(\epsilon F\) gives a curve of
constant rank near zero by maximality. Its derivative maps \(\ker G\) into \(S\). The
possible first components of vectors in this kernel form \(F_1^{-1}(S_-)=X^\perp\).
Therefore \(F(X^\perp)\subseteq S\), equivalently
\(\cK\subseteq S\otimes E+E\otimes X\). Both inequalities in \eqref{mass} now apply. To
see the tensor inclusion explicitly, apply the quotient maps \(E\to E/S\) and \(E\to
E/X\) on the two factors of \(F\). The result is zero precisely when the block from
\(X^\perp\) to \(S^\perp\) vanishes.

\smallskip\noindent\emph{Variation visible on \(S\).}
Before choosing the tuple, shrink the open set used for the annihilator once more so
that the maximum rank \(v\) within \(\cK\) is constant. This follows by extending a
maximizing element in a smooth local basis and keeping a nonzero minor. Extend each
chosen \(F_i\) smoothly with \(A\) in this basis. Its rank stays \(v\) locally.
Therefore \(\dot F_i\) maps \(\ker F_i=S_i^\perp\) into \(S_i\), and
\[
 \dot F_i\in\cU\cap(S_i\otimes E+E\otimes S_i),\qquad
 \dot Z F_i=-Z\dot F_i .
\]
By \eqref{fair} the possible \(\dot Z F_i\) span at most \(R\min(2\alpha x,1-H)\)
dimensions for each \(i\). The kernel on \(\cD\) of all these evaluations consists of
variations vanishing on \(S\). Its dimension is at most \(nt+t(u-w)-1\) by the count in
\eqref{basic}. Consequently
\[
 m(R-h)\le nt+t(u-w)-1+LR\min(2\alpha x,1-H).
\]
Dividing by \(n^2\) and using \(mR\ge n^2\) gives the strict inequality
\begin{equation}
          p b < H-a^2+\frac{L}{c}\min(2\alpha x,1-H).
          \label{necessary}
\end{equation}

\subsection*{A uniform sufficient condition}
\begin{proposition}[Uniform criterion for the square target]\label{prop:corners}
The output cut is attainable whenever \(c\ge48\alpha\beta/\tau^4\).
\end{proposition}
\begin{proof}
Suppose the desired maps do not exist. In the argument with the tuple choose
\[
      L=\big\lceil1+6\beta/\tau^2\big\rceil .
\]
As \(\beta\ge1,\ 0<\tau\le1\), we have \(L\le8\beta/\tau^2\). In particular
\begin{equation}
 \frac{2\alpha L}{c}\le\frac{\tau^2}{3},\qquad
 \frac{2\beta}{L-1}\le\frac{\tau^2}{3},\qquad
 \frac{\beta}{L}\le\frac{\tau^2}{6}.
 \label{numbers}
\end{equation}

\smallskip\noindent\emph{Case 1. The annihilator rank fraction is at least \(\tau/3\).}
Since \(b\le a\), we have \(\psi(b)-a^2\le\lambda p b\). Indeed
\(\psi(b)-\lambda p b=\lambda ab+\tau b^2\le a^2\). Use \eqref{necessary}, \eqref{mass}
and \eqref{growth} in succession,
\[
 \begin{aligned}
     p b &<\psi(b)-a^2+2\beta z+(2\alpha L/c)x\\
         &\le\lambda p b+\frac{2\beta}{L-1}(b-x)+\frac{2\alpha L}{c}x\\
         &\le\lambda p b+\frac{\tau^2}{3}b\le p b .
 \end{aligned}
\]
This is impossible.

\smallskip\noindent\emph{Case 2. The annihilator rank fraction is less than \(\tau/3\).}
Here \(a>1-\tau/3\). Use the second entry in the minimum of \eqref{necessary}. Since
\(L/c<1\), the resulting right side increases with \(H\). Substitute \(H\le\psi(a)\),
use \(1-\psi(a)=p(1+\tau a)\), and divide by \(p>0\) to obtain
\[
 b<\lambda a+(L/c)(1+\tau a)\le\lambda a+\tau^2/3 .
\]
On the other hand \(a^2<H\le b+\beta z\le b(1+\tau^2/6)\). Thus
\[
 b>\frac{a^2}{1+\tau^2/6}\ \ge\ a^2-a^2\tau^2/6
       \ \ge\ \lambda a+\tau^2/3.
\]
For the last inequality, \(a\ge2/3\), \(a-\lambda\ge2\tau/3\), and
\[
 a(a-\lambda)-a^2\tau^2/6
 \ \ge\ \tfrac23(2\tau/3-\tau^2/6)\ \ge\ \tau^2/3 .
\]
\end{proof}

\subsection*{Split the input maps into two stages}
In the remaining argument \(\cU_j=V^{\otimes j}\) and \(E_j=(\RR^d)^{\otimes j}\).
First allow a rectangular output in \eqref{map} for a power with feature dimension
\(n\) and slice dimension \(R\).

\begin{proposition}[Rectangular spanning over the reals]\label{prop:pivot}
Surjectivity holds for some tuple of \(l\) maps into \(q\) rows whenever
\begin{equation}
                     lR\ge qn,\qquad q\tau\ge n.
                     \label{rect}
\end{equation}
\end{proposition}
\begin{proof}
Failure implies \eqref{basic} and \(H\le\psi(a)\). The lower bound for the left side of \eqref{basic} is
\[
 l(R-h)\ge qn[1-\psi(a)]
   = qn p(1+\tau a)
   = qt+q\tau\,tu/n\ \ge\ qt+tu .
\]
This contradicts the upper bound \(qt+tu-1\).
\end{proof}

\smallskip\noindent\emph{Composition.}
Let \(N=i+j\), \(i,j\ge1\), and \(n=d^N\). For an intermediate integer \(k>0\), suppose
\[
 \begin{aligned}
  \mathcal P:\RR^m\otimes\cU_i&\longrightarrow\RR^k\otimes E_i,\\
  \mathcal Q:\RR^k\otimes\cU_j&\longrightarrow\RR^n\otimes E_j
 \end{aligned}
\]
are of the form \eqref{map}, given by matrices \(B_s\) of size \(k\times d^i\) and
\(D_h\) of size \(n\times d^j\). If both maps are onto, so is the composition
\[
 \RR^m\otimes\cU_i\otimes\cU_j
 \ \xrightarrow{\ \mathcal P\otimes I\ }\
 \RR^k\otimes E_i\otimes\cU_j
 \ \xrightarrow{\ \text{reorder, apply }\mathcal Q\ }\
 \RR^n\otimes E_i\otimes E_j .
\]
It is itself of the required form. In word coordinates \(x\) and \(y\) from the first
and second blocks, the \(s\)-th left matrix is
\begin{equation}
                 A_s(e_x\otimes e_y)=
                     \sum_{h=1}^{k}(B_s)_{h x}D_h e_y .
                  \label{compose}
\end{equation}
Expanding a simple slice \(F\otimes G\) verifies that \(A_s(F\otimes G)\) is the
displayed composition at label \(s\). The intermediate index is internal to the first
map. No added wire or communication is needed.

This gives four sufficient inequalities for equality at the cut.
\begin{equation}
       m r^i\ge k d^i,\qquad k\tau\ge d^i,\qquad
       k r^j\ge n d^j,\qquad n\tau\ge d^j .
       \label{split}
\end{equation}
Here \(\tau\) depends only on \(d\) and the polarization. For fixed \(i,j\) use
\(k=\lfloor m r^i/d^i\rfloor\). This maximizes \(k\) under the first inequality and can
only help the next two.

\emph{Example.} For \(d=3,N=4,P=C\), the target has \(n=81\), \(r=5\), \(m=\lceil
6561/625\rceil=11\) and \(\tau=3/10\). Split into \(i=j=2\) and take \(k=30\). The four
comparisons are \(275\ge270\), \(9\ge9\), \(750\ge729\) and \(243/10\ge9\). The first
rectangular map is exactly on the threshold \(k\tau=d^i\).

\subsection*{Reduction to four explicit cases}
Define \(\eta\) by
\[
 \frac{c}{\alpha\beta}=\eta^N,\qquad
 \eta=\frac{d^2r}{r_0(2r_0-r)}
 =\frac{2d}{d+1}
 \begin{cases}
      1 & P=I_d,\\
      (r_0-1)/(r_0+1) & P=C .
 \end{cases}
\]
Both \(\eta\) and \(\tau\) increase with \(d\), and the centered values are the smaller
ones. For \(\tau\) this follows from the formulas \(d/(d+1)\) and
\(d(d-2)/((d-1)(d+2))\). Thus for every \(d\ge3\),
\[
       \eta\ge15/14,\qquad \tau\ge3/10,\qquad
       (15/14)^{128}(3/10)^4>48.
\]
Proposition~\ref{prop:corners} proves the result for \emph{every} \(N\ge128\). For
\(d\ge64\) we have \(\eta\ge19/10\), \(\tau\ge19/20\) and \((19/10)^7(19/20)^4>48\).
Hence all \(N\ge7\) are covered there.

If \(d\ge384\) and \(1\le N\le6\), then
\[
 c\ge 2^N(1-1/(d+1))^N
     \ge 2^N-\frac{N2^N}{d+1}>2^N-1.
\]
As \(c\le2^N\), the one-copy construction in Corollary~\ref{cor:wire} is optimal. This
leaves only the finite rectangle below, some of which is already covered by the
stronger large-width estimate.

\smallskip\noindent\emph{Exhaustive tests.}
For each of the two forms, enumerate \(3\le d\le383\), \(1\le N\le127\). Compute \(m\)
by integer division of \(d^{2N}+r^N-1\) by \(r^N\). First check \(m=2^N\). Otherwise
test \eqref{split} for \(j=1,\ldots,N-1\), with \(i=N-j\) and \(k\) as above.
Cross-multiplication clears the denominator of \(\tau\). Table~\ref{tab:real-tests} counts the cases by the first successful test.
\begin{center}
\begin{localtable}
\caption{Real recovery cases by first successful test.}\label{tab:real-tests}
\begin{tabular*}{.95\linewidth}{@{\extracolsep{\fill}}lrrrr@{}}
\toprule
\thh{Form} & \thh{Repetition} & \thh{Composition} & \thh{Residual} & \thh{Total}\\
\midrule
Ordinary & 1,672 & 46,714 & 1 & 48,387\\
Centered & 1,684 & 46,700 & 3 & 48,387\\
\bottomrule
\end{tabular*}
\end{localtable}
\end{center}
\begin{center}
\begin{localtable}
\caption{Four cases requiring separate rank certificates.}\label{tab:real-residual}
\begin{tabular*}{.95\linewidth}{@{\extracolsep{\fill}}lrrrrrr@{}}
\toprule
\thh{Form} & \(d\) & \(N\) & \(n\)&\(R\)&\(m\)&\thh{Slack \(mR-n^2\)}\\
\midrule
Ordinary&6&2&36&441&3&27\\
Centered&3&3&27&125&6&21\\
Centered&3&5&243&3,125&19&326\\
Centered&4&4&256&6,561&10&74\\
\bottomrule
\end{tabular*}
\end{localtable}
\end{center}
The four cases in Table~\ref{tab:real-residual} fall outside the sufficient tests. We now exhibit full-rank matrices for all four.

\subsection*{Lifting the finite witnesses to the reals}
Build \eqref{map} in the integer indicator basis of boxes. For zero-one matrices
\(A_i\), the column at label \(i\) and box \(B\) is
\begin{equation}
              \sum_{(x,y)\text{ opposite in }B} A_i e_x\otimes e_y .
              \label{column}
\end{equation}
Each ordered pair occurs once, including loops. This uses the integral symmetric
generators before reduction modulo two. There is no division by two in any binary
computation.

\smallskip\noindent\emph{Direct certificate for all four cases.}
Form the full matrix \eqref{column} over \(\FF_2\). Initialize
a 64-bit state \(x=1\) separately for each case. In lexicographic
order of label, output row and input word (word fastest), draw one
bit for each entry of \(A_i\). Use the following SplitMix64
recurrence with unsigned arithmetic modulo \(2^{64}\), logical
shifts and bitwise exclusive or.
{\small
\begin{verbatim}
x = x + 0x9e3779b97f4a7c15
z = (x ^ (x >> 30)) * 0xbf58476d1ce4e5b9
z = (z ^ (z >> 27)) * 0x94d049bb133111eb
bit = (z ^ (z >> 31)) & 1
\end{verbatim}
}
Index the words from zero in base \(d\). For each column in turn
take an unused row with bit one if one exists. Mark it as a pivot
and add it modulo two to every remaining unused row with that bit.
Column order does not affect the pivot count. This finite calculation
gives the certificates in Table~\ref{tab:binary-ranks}.
\begin{center}
\begin{localtable}
\caption{Binary ranks certifying real surjectivity.}\label{tab:binary-ranks}
\begin{tabular*}{.95\linewidth}{@{\extracolsep{\fill}}lrrrrr@{}}
\toprule
\thh{Form} & \(d\) & \(N\) & \thh{Rows} & \thh{Columns} & \thh{Binary rank}\\
\midrule
Ordinary&6&2&1,296&1,323&1,296\\
Centered&3&3&729&750&729\\
Centered&3&5&59,049&59,375&59,049\\
Centered&4&4&65,536&65,610&65,536\\
\bottomrule
\end{tabular*}
\end{localtable}
\end{center}
A full row minor is odd as an integer and is therefore nonzero over \(\RR\). This
proves surjectivity in each case. Combining the uniform
estimates, the finite partition and these ranks proves the claimed
upper bound. No estimate on the norms of the inverse maps follows.

\section{Integer maps and simultaneous errors}\label{sec:integer}
Fix \(s\ge2\), abbreviate \(P=P_0\) and \(\cB=\B_I\), and put
\(\rho=d^2/r\). The index \(0\) below is a coordinate in the
specified integral presentation. The change of basis is different
from the orthogonal one used for prices.

\begin{theorem}[Integer recovery at every power]\label{thm:integral}
For \(s\ge2,\ d\ge3,\ N\ge1\) and either \(P\), the minimum
index size shared by input one and the output for recovery of
\(\cB^{\otimes N}\) by integer site matrices on the rational
tensor \(\cS_P^{\otimes N}\) with that index is
\(\lceil\rho^N\rceil\). After extraction of the integral
presentation below, the recovery identity holds over every
commutative ring with identity.
\end{theorem}
\begin{proof}
The real output cut gives the lower bound. We construct a
surjection on the lattice of output slices. The resulting
integer preimages of all matrix units specify the output map.
For \(n=d^N,\ R=r^N\) we must cover \(n^2\) entries using
\(m=\lceil n^2/R\rceil\) labels. Extending the resulting identity
to real scalars also proves sufficiency in Corollary~\ref{cor:wire}.

\smallskip\noindent\emph{Proof strategy and locality.}
After extracting integral generators, repetition settles
\(m=2^N\). We first seek two rectangular surjections with
four spare rows at each stage. For \(N=i+j\) take a first
family \(B_a\) of size \(k\times d^i\) and a second family
\(D_b\) of size \(q\times d^j\). Use a single integer left
multiplier at each wire label \(a\). On coordinate vectors
and then on slices its action is
\begin{equation}\label{eq:integral-compose}
\begin{aligned}
 A_a(e_x\otimes e_y)&=\sum_{b=1}^k(B_a)_{bx}D_b e_y,\\
 [A_a(F\otimes G)]_{u,(v,w)}
 &=\sum_{b=1}^k(B_aF)_{bv}(D_bG)_{uw}.
\end{aligned}
\end{equation}
The second equality follows by summing over \(x,y\). The index
\(b\) is internal to input one. Only \(a\) reaches the output,
and input two uses one common map. At \(q=n\) this suffices.

When rounding leaves too little room, the square criterion uses a
low-rank slice count and small-prime sampling to control two ranges
of annihilator rank. In each sieve a codimension bound controls
large primes and a local estimate handles the remaining primes.
Primitive maximal minors then give one integer right inverse.
The finite reduction settles 15 cases by sharper rounded bounds
and five by explicit systems of minors.
The rectangular construction will also provide partial recovery
in Theorem~\ref{thm:distortion}.

\smallskip\noindent\emph{Lattice extraction.}
Ignore the token wire during the construction. A slice of \(\cS_P\) against a matrix
\(M\) equals \(\sym(MP)\). Let \(V\) have basis \(E_{ii}\) and \(E_{ij}+E_{ji}\) for
\(i<j\), deleting \(E_{00}\) in the centered case. The tensor whose output slices are
this basis is the \emph{integral presentation}. The ordinary case is immediate by using
these matrices as the output tests.

For \(P=C\), let \(U\) have columns \(e_0,e_i-e_0\) for \(i>0\). It is unimodular and
\(U^\top\one=e_0\). For a basis matrix \(F\) set
\[
 B=UFU^\top,\quad b=B\one,\quad M=B-be_0^\top+e_0b^\top .
\]
Then \(\one^\top b=0,\ M\one=0,\ \sym(MC)=B\). All entries are integral. Apply
\(U^{-1}\) to both feature legs to restore \(F\). This treats the original rational
polarization exactly and does not require an irrational rotation. Over the reals the
change loses no slices, since the number obtained is the original output rank.

\smallskip\noindent\emph{One copy over the integers.}
Let \(J\) shift the rows up by one, appending a zero row. Every integer matrix \(T\) is
\(A+JB\) with \(A,B\in V\) integral. Set \(B_{00}=0\), \(B_{01}=B_{10}=T_{00}\) and
other first-row entries to zero. For \(i<j\) in increasing \(i\), prescribe
symmetrically
\[
      B_{i+1,j}=T_{ij}-T_{ji}+B_{i,j+1},\qquad B_{i,d}=0 .
\]
Then \(A=T-JB\) is symmetric with \(A_{00}=0\). This works for both forms and proves
the integer optimum whenever the ceiling equals \(2^N\), by repetition.

Reduce the extracted integral tensor modulo a prime. Reducing a
denominator \(1/2\) modulo two is undefined. Direct polarization
by the unscaled cross difference in characteristic two loses the
diagonal terms.

\smallskip\noindent\emph{Counting the slices with restricted image.}
For a block of \(h\ge1\) copies, put \(n=d^h,\ R=r^h,\ \cU=V^{\otimes h}\). Regard the
resulting matrices as \(n\times n\) arrays with word indices. In this section use any
field. Define
\[
 \tau_I=\frac{d}{d+1},\qquad
 \tau_C=\frac{d(d-2)}{(d-1)(d+2)},\qquad
 \psi(x)=(1-\tau)x+\tau x^2 .
\]
For every subspace \(W\) of dimension \(u\) in the word space,
\[
 \boxed{\dim\{F\in\cU:\im F\subseteq W\}\le R\psi(u/n).}
\]

The basis matrices indicate boxes. A box is a word of unordered letter pairs, with
repetition allowed and \((0,0)\) omitted when \(P=C\). It supports all ordered opposite
corners of the box. Since every matrix is symmetric, image in \(W\) places it in
\(W\otimes W\).

Give the word \(i\) weight \(\sum_{\nu=0}^{h-1}3^{d\nu+i_\nu}\). Each ordered pair of
words is weighted by the sum. Two pairs have the same weight precisely inside a box, by
ternary digits. Echelonize \(W\) in increasing word weight with pivot set \(J\). In the
tensor products of its basis vectors each smallest pair is unique. These pivots are
distinct across products, so every minimum-weight pair of a nonzero member of
\(W\otimes W\) lies in \(J\times J\). Echelonize the slice subspace in box order. Every
leading box must have all corners in \(J\). It suffices to bound the probability of
that event for a uniform box.

In each pair draw a fair orientation for the two corners \(X,Y\). For \(C\) and pair
\(\{0,i\}\), first give probability \(2/d\) to \(X=Y=0\) and otherwise orient fairly.
These are valid corners, though they need not be opposite. Both marginals are uniform.
The ordinary transition is \((I+\one\one^\top)/(d+1)\). For \(C\) the two nonconstant
eigenspaces are the contrasts among positive letters and the contrast of zero with
those letters. Their eigenvalues are
\[
                   \frac{d}{2r},\qquad \frac4{d+2}-\frac{d-2}{2r}=1-\tau_C .
\]
Thus off constants the norm is at most \(1-\tau\), also for the independent tensor
product over letters. Applying this to the centered indicator of \(J\) bounds
\(\PP(X,Y\in J)\) by \((u/n)^2+(1-\tau)(u/n)(1-u/n)\), as required.

\smallskip\noindent\emph{Rectangular sieve and its target.}
Let \(q,l\) be positive integers. If \(lR\ge(q+4)n\) and \(q\tau\ge n\), some integer
\(q\times n\) matrices \(A_1,\ldots,A_l\) make
\[
       \cL_A:\cU_{\ZZ}^l\longrightarrow\ZZ^{q\times n},\qquad
              (F_i)\longmapsto\sum_i A_iF_i
\]
surjective over the integers. Here \(\cU_{\ZZ}\) is the integer span of the box indicators.
\smallskip\noindent\emph{First, a uniform local estimate.}
Over a field, failure gives a nonzero \(q\times n\) matrix \(Z\) annihilating every
image under the entrywise pairing. If \(\rank Z=t\), put \(u=n-t\). For fixed \(Z\) the
equations have codimension \(l\dim(Z\cU)\) in the tuple \(A\), since the \(A_i\) are
independent and \(F_i\) symmetric. The previous bound gives
\[
 l\dim(Z\cU)\ge lR[1-\psi(u/n)]
       \ge(q+4)t(1+\tau u/n)\ge t(q+n-t)+4t .
\]
Over \(\FF_p\) there are at most \(4p^{t(q+n-t)}\) matrices of rank \(t\). Factor
through a \(t\)-space and divide by \(|{\rm GL}_t|\ge p^{t^2}/4\). The product bound
follows from the first two factors of \(\prod_{j\ge1}(1-2^{-j})\) and the tail bound
\(1-\sum_{j\ge3}2^{-j}\). Here \(\frac12\cdot\frac34\cdot\frac34>1/4\). Hence failure
probability is at most \(4/(p^4-1)<1\).

\smallskip\noindent\emph{Then use the sieve.}
Over the algebraic closure of \(\mathbb Q\), rank-\(t\) matrices up to scale have
dimension \(t(q+n-t)-1\), by solving from an invertible \(t\)-minor. The incidence of
annihilators and tuples therefore projects to a set of codimension at least \(4t+1\).
More explicitly, if the tuple space has dimension \(D\), every fiber at fixed
projective \(Z\) has dimension at most \(D-t(q+n-t)-4t\). Adding the parameter
dimension gives at most \(D-4t-1\). Taking the finite union shows that the maximal
minors of \(\cL_A\) have no common nonconstant factor over \(\mathbb Q\).

Choose a nonzero minor \(f\) and an integer combination \(g\) of minors coprime to
\(f\) over \(\mathbb Q\). Avoid the finitely many proper subspaces corresponding to its
irreducible factors. By Poonen's large-prime lemma \cite[Lemma~5.1]{Po03}, the upper
density in the lemma's boxes of tuples with some prime \(p>M\) dividing both tends to
zero as \(M\to\infty\). For primes up to \(M\), the Chinese remainder theorem gives
success density at least \(\prod_{p\le M}(1-4/(p^4-1))\), bounded away from zero. Thus
a single tuple succeeds at all primes. Its maximal minors have gcd one. Combining the
corresponding adjugates by B\'ezout gives an integer right inverse.

For clarity, a common factor would force a hypersurface of bad
tuples over the algebraic closure, contradicting the dimension
bound. At the finite primes the local estimates are for independent
uniform residues of the entries. For any fixed finite list of primes
the residue classes have their usual limiting proportions in the
boxes of the sieve. Choose the cutoff so that the upper density lost
to larger primes is less than the uniform positive lower bound.
For each maximal minor the adjugate on the corresponding columns
extends by zeros to a right inverse times that determinant.

\smallskip\noindent\emph{Two stages and the ceiling.}
Put \(L=r/d>1,\ \rho=d/L>1,\ n=d^N\). For \(i+j=N,\ i,j\ge1\), use the first \(i\)
factors and the last \(j\) factors successively. From \(m\) labels set
\[
           k=\lfloor mL^i\rfloor-4,\qquad
           q=\min(n,\lfloor kL^j\rfloor-4).
\]
If \(k\tau\ge d^i,\ q\tau\ge d^j\), the two applications of the integral rectangular
lemma give \(k\) rows in the first block and \(q\) rows in the second. In particular
\[
                    q\ge\min(n,mL^N-5L^j-5).
\]

\smallskip\noindent\emph{Composing the two surjections.}
Use the integer left map of~\eqref{eq:integral-compose}.
Tensor the first surjection with the second block's slice lattice, reorder,
then tensor the second surjection with the free first-block column space. The
composition is onto all \(q\times n\) integer matrices. Its preimages of the matrix
units give the output map. Input two is unchanged in the integral presentation.
Restoring the token contraction costs no further index.

\smallskip\noindent\emph{Square criterion independent of rounding.}
For the full power set \(R=r^N,\ c=n^2/R,\ m=\lceil c\rceil\),
\(r_0=d(d+1)/2,\ \alpha=(r_0/r)^N,\ \beta=(2r_0/r-1)^N\).
Here the slice block is the entire power and the matrices
\(A_1,\ldots,A_m\) have size \(n\times n\). We prove that
\(m\) labels suffice for \(q=n\) whenever
\[
                   N\ge12,\qquad c\tau^4\ge1512\alpha\beta .
\]
For fixed nonzero \(Z\) of rank \(t\) use
\[
 \cK=\{F\in\cU:ZF=0\},\quad h=\dim\cK,\quad H=h/R,\quad
 \theta=t/n,\quad a=1-\theta .
\]
The annihilation equations have codimension \(m(R-h)\).
When \(h=0\) this is at least \(n^2+1\). Indeed \(1<\rho<2\)
is rational and its reduced denominator stays greater than one
under positive powers. We need a finer count when \(h>0\).

\smallskip\noindent\emph{Low-rank slice count.}
Put \(E\) equal to the word space. For a matrix \(F\in\cU\) of
rank at most \(v\), let \(J\) be the echelon pivot set of its
image in the ternary weight order above. Fix \(J\). Record just
the coefficients of boxes in which every opposite pair has an
endpoint in \(J\). If \(F,F'\) have the same pivots, their
difference belongs by symmetry to
\[
             (\im F)\otimes E+E\otimes(\im F').
\]
Complete each echelon basis by the missing coordinate vectors.
The products spanning this sum have distinct least pairs, each
with first or second coordinate in \(J\). Each product has a
unique least term. Thus every minimum pair in the difference
has this property, including all orientations of its leading
box. Agreement of the records forces \(F=F'\), even when the
two images differ.

Write \(x=v/n\). In a fair orientation of a uniform box, either
endpoint has word masses at most \(\alpha/n\), by the single-letter
bound \((d+1)/(2r)\). Thus at most \(2\alpha xR\) coefficients
are recorded. Over \(\FF_p\) the pivot sets cost at most
\((n+1)^v\) choices by listing the pivots with padding. Since
\(\lb(n+1)\le R/n\), the choice of pivots adds at most \(xR\)
to the base-\(p\) logarithm. Combining this with the trivial
bound \(p^R\), the number of such slices is at most
\[
                      p^{R\min(1,3\alpha x)}.
\]
Indeed \(r/d\ge5/3\) and \(r/d\ge d/2\). At \(N=12,d=3\)
the first bound suffices. For \(d\ge4\), \((d/2)^{12}\)
dominates \(1+12\lb d\) from \(d=4\) onward by differentiation,
and the exponential grows faster at each subsequent step in \(N\).
Over an algebraically closed field, fixing the pivots fixes ranks
of initial row segments, given by vanishing and nonvanishing
minors. Each such constructible stratum projects with singleton
fibers onto its records. The fiber dimension theorem bounds its
dimension by the record length. Taking the largest dimension
over finitely many sets gives the same bound \(R\min(1,3\alpha x)\)
on dimension.

\smallskip\noindent\emph{Joint images of kernel slices.}
For \(h>0\), take ranks over the algebraic closure. Put
\[
 l_0=\lceil 1+12\beta/\tau^2\rceil,\qquad M=6l_0,\qquad
 \gamma=1-\tau/8.
\]
Let \(v\) be the maximum rank in \(\cK\), and \(w,w_-\) the
maximum ranks of horizontal concatenations of \(l_0,l_0-1\)
members. Write \(x=v/n,\ b=w/n,\ z=(w-w_-)/n\). We claim
\[
 \begin{aligned}
 x+(l_0-1)z&\le b\le a,\qquad l_0z\le b,\\
 H&\le\min\{\psi(a),\,b+\beta z,\,\psi(b)+2\beta z\}.
 \end{aligned}
\]
A product of witnessing minors is a nonzero polynomial, so we
may realize the maximal ranks simultaneously for every individual
block, the full tuple and each deletion. Appending a block to any
subset of the others adds at least as many dimensions as appending
it to all the others. The first line follows by summing increments,
since the images lie in \(\ker Z\). This last inclusion also
gives \(H\le\psi(a)\).

Let \(S\) be the joint image and \(S_-\) the joint image after
deleting \(F_1\). For \(X=F_1^\top S_-^\perp\) we have
\(X^\perp=F_1^{-1}(S_-)\) and \(\dim X=w-w_-\), using the
nondegenerate coordinate pairing. Replace \(F_1\) by \(F_1+uF\)
with \(F\in\cK\). Every minor of order \(w+1\) vanishes as a
polynomial in \(u\). In bases reducing the original concatenation
to an identity block and zeros, the linear coefficients of the
bordered minors are the entries of the variation from kernel to
cokernel. They vanish in every characteristic. A vector in
\(X^\perp\) extends to a kernel vector by canceling its first
image with the remaining blocks. Hence \(F(X^\perp)\subseteq S\),
or \(F\in S\otimes E+E\otimes X\).

Consequently in each leading box a corner outside \(J(S)\)
has its \emph{actual opposite} in \(J(X)\). Under the uniform
marginal coupling above, that opposite can differ from the
other sample. Its single-letter mass is at most
\((d+1)/r-1/d\), by subtracting the uniform sample mass from
the expected multiplicity in the pair. Its word mass is at most
\(\beta/n\). Using one sample gives \(H\le b+\beta z\).
Using both samples, either both are in \(J(S)\) or at least
one actual opposite lies in \(J(X)\). This gives the final bound.

\smallskip\noindent\emph{Small-prime sampling.}
Call an ordered \(M\)-tuple from \(\cK\) good if its joint rank
is at least \(\gamma w\). At least half the tuples over \(\FF_p\)
are good. Group independent uniform slices six at a time and
use a basis of \(\FF_{p^6}/\FF_p\) to combine each group.
This gives \(l_0\) independent uniform slices of the extended
kernel. Their joint rank cannot exceed the rank before grouping.
A nonzero \(w\)-minor of the generic concatenation is a polynomial
of degree \(w\). At joint rank \(r'<w\) its multiplicity is at
least \(w-r'\), since fewer than \(w-r'\) perturbed columns leave
dependent unperturbed columns.

For a nonzero polynomial of degree \(D\) on a grid of side \(Q\),
mean multiplicity is at most \(D/Q\) \cite[Lemma~8]{DKSS09}.
Indeed, take degree \(j\) in the last variable. At a point of the
other variables let the leading coefficient have order \(u\).
One term of order \(u\) in the translated expansion has coefficient
of degree \(j\) in the last variable. Joint order is at most \(u\)
plus the univariate root order of that coefficient. The univariate
root bound and induction give \((D-j)/Q+j/Q\). Thus at \(Q=p^6\)
Markov's inequality bounds failure by \(8/(\tau p^6)<1/2\)
since \(\tau\ge3/10\).

\smallskip\noindent\emph{Counting by kernel data.}
Fix \(t,h,v,w\) with \(h>0\). Each \(Z\) supplies at least
\(p^{Mh}/2\) good tuples. The small-rank count bounds their
total number before fixing \(Z\) by \(p^{MR\min(1,3\alpha x)}\).
For each tuple, \(Z\) factors through the quotient by its joint
image, so at most \(4p^{t(2n-t-\gamma w)}\) rank-\(t\) choices
remain. Double counting and imposing the conditions on the
multipliers bounds the failure probability for this stratum,
before dividing out scalars, by
\[
 8p^{MR\min(1,3\alpha x)+t(2n-t-\gamma w)-Mh-m(R-h)}
 \le 8p^{-n^2 B},
\]
where
\[
 B=a^2-H+\gamma\theta b-D,\qquad
 D=(M/c)\min(3\alpha x,1-H).
\]
Here \(t(2n-t)=n^2(1-a^2)\), \(mR\ge n^2\) and
\(\min(1,3\alpha x)-H\le\min(3\alpha x,1-H)\).

Over the algebraic closure of \(\mathbb Q\), choose bases for
\(\cK\) on finitely many charts by solving on nonsingular minors.
Whether a concatenation can achieve a specified rank is tested
by nonvanishing of some coefficient of a minor in its free
parameters. Thus the strata are constructible. Over each such
\(Z\), good tuples form a nonempty open subset of dimension
\(Mh\), since the first \(l_0\) can attain rank \(w\). Over
a tuple the dimension is at most \(t(2n-t-\gamma w)\). Applying
the fiber dimension theorem in both directions and adding the
linear fibers for the multipliers gives codimension at least
\(n^2B\) for the incidence relative to the dimension of
multiplier space, before removing the scalar freedom.

\smallskip\noindent\emph{Two rank ranges.}
Since \(l_0\le14\beta/\tau^2\), the sufficient condition implies
\[
 D\le\min\{\tau^2 x/6,\,\tau^2(1-H)/18\}.
\]
For \(\theta\ge\tau/3\), we have \(2\beta z\le\tau^2(b-x)/6\)
and \(\psi(b)-a^2\le(1-\tau)\theta b\), the latter with slack
\((a-b)(a+\tau b)\). Substitution yields
\[
 B\ge(7\tau/8)\theta b-\tau^2 b/6\ge\tau^2 b/8 .
\]
For \(\theta<\tau/3\), \(l_0z\le b\) gives
\(H\le(1+\tau^2/12)b\), hence \(b\ge(1-\tau^2/12)H\).
Using the second bound on \(D\), the resulting lower bound
decreases in \(H\) since
\(1-\gamma\theta(1-\tau^2/12)-\tau^2/18>0\).
At \(u=\psi(a)\) we have \(a^2-u+\theta u=\tau\theta a^2\),
\(1-u\le2\theta\) and \(a\ge2/3\). Therefore
\[
 B\ge\theta(\tau a^2-\tau/8-\tau^2/12-\tau^2/9)
       \ge\theta\tau/8 .
\]
Both cases give \(n^2 B\ge\tau^2 n/8\) since \(w,t\ge1\).

\smallskip\noindent\emph{The square sieve at all primes.}
For \(h=0\) count all nonzero \(Z\) together. For \(h>0\)
there are at most \(n^3R\) choices of \(t,h,v,w\).
Each projective class has \(p-1\) representatives, so total
failure is bounded by
\[
             \frac{p^{-1}+8n^3R\,p^{-\tau^2 n/8}}{p-1}.
\]
This is summable and below one even at two, since \(R\le n^2\)
and \(\tau^2n/8\ge9n/800>4+5\lb n\) from \(n=3^{12}\)
onward (compare derivatives). In characteristic zero we gain one
in codimension by projectivizing \(Z\). The \(h=0\) incidence
already has codimension at least one before this step. Thus the
bad locus has codimension at least two. As in the rectangular
lemma, the product of the local success probabilities is positive.
Choose two coprime minor combinations and apply the large-prime
sieve beyond a finite cutoff. One integer tuple has primitive
maximal minors and supplies a right inverse.

\smallskip\noindent\emph{Finite reduction for the integral construction.}
The smaller of the two values of \((c/(\alpha\beta))^{1/N}\)
is the centered one,
\[
 \eta_C=\frac{2d}{d+1}\frac{r_0-1}{r_0+1}.
\]
Both factors and \(\tau_C\) increase with \(d\), the latter
by differentiation. At \(d=3\) the lower bounds are \(15/14\)
and \(3/10\), and at \(d=64\) they exceed \(19/10\) and \(19/20\).
The rational inequalities
\[
 (15/14)^{180}(3/10)^4>1512,\qquad
 (19/10)^{12}(19/20)^4>1512
\]
cover \(N\ge180\) and \(d\ge64,\ N\ge12\), respectively.
For \(d\ge22528,\ N\le11\), Bernoulli's inequality gives
\(c\ge 2^N(1-N/(d+1))>2^N-1\) since \(11\cdot2^{11}=22528\).
Repetition suffices.

The remaining ranges are \(3\le d<64,\ 1\le N<180\) and
\(64\le d<22528,\ 1\le N<12\). The following gives a reproducible
integer enumeration. For each pair, compute \(n=d^N,\ R=r^N\),
\(m=\lfloor(n^2+R-1)/R\rfloor\). Count repetition first if
\(m=2^N\). Otherwise try \(j=1,\ldots,N-1\) in order with
\(i=N-j,\ k=\lfloor mr^i/d^i\rfloor-4\). Count composition at
the first success of all three comparisons
\[
             k\tau\ge d^i,\qquad n\tau\ge d^j,\qquad
             kr^j\ge(n+4)d^j .
\]
These give \(q=n\) in the two-stage construction. Record the
remaining pairs. Table~\ref{tab:integer-tests} gives the counts.
\begin{center}\small
\begin{localtable}
\caption{Integer recovery cases by first successful test.}\label{tab:integer-tests}
\begin{tabular*}{.90\linewidth}{@{\extracolsep{\fill}}lrrrr@{}}
\toprule
Form & Repeat & Compose & Remaining & Total\\
\midrule
\(I\)&206,880&51,134&9&258,023\\
\(C\)&206,902&51,110&11&258,023\\
\bottomrule
\end{tabular*}
\end{localtable}
\end{center}
Of the twenty remaining pairs, six have \(d=3\). Eleven
more use rounded estimates and three use explicit determinants.

\smallskip\noindent\emph{A rounded rectangular test.}
For a block of length \(h\), write \(n=d^h,\ R=r^h\). For \(q\)
target rows and \(l\) labels, define, for \(1\le t\le\min(n,q)\),
\[
 H_t=\left\lfloor R(1-t/n)(1-\tau t/n)\right\rfloor,\qquad
 g_t=l(R-H_t)-t(q+n-t).
\]
Suppose all \(g_t\ge1\), that \(4\sum_t p_0^{-g_t}<1\) at a
prime \(p_0\), and that a full rank tuple exists modulo each
prime less than \(p_0\). Then the map \(\cL_A\) of the integral
rectangular lemma has an integer right inverse for some tuple \(A\).

Indeed the corner bound for \(W=\ker Z\) limits the dimension of
the slices killed by a rank-\(t\) matrix \(Z\) to the integer \(H_t\).
For fixed \(Z\), the annihilation equations impose at least
\(l(R-H_t)\) independent conditions. The projective parameter
dimension is \(t(q+n-t)-1\), so the bad locus in characteristic
zero has codimension at least \(\min_t(g_t+1)\ge2\). Over \(\FF_p\)
each projective class has \(p-1\) representatives. The rank count
above therefore bounds the
failure probability by
\[
                 \frac4{p-1}\sum_t p^{-g_t}.
\]
For \(p\ge p_0\) this is less than one and summable even at gap one.
The finitely many smaller primes have positive success probabilities
by hypothesis. Thus their product with the tail is positive. The
codimension bound excludes a common polynomial factor of the maximal
minors. Applying the same large-prime sieve to two coprime combinations
of minors gives a tuple with minors of gcd one, so the adjugate
construction gives the asserted inverse.

At \(d=3\) use \((r,\tau)=(6,3/4)\) for \(I\) and
\((5,3/10)\) for \(C\). Table~\ref{tab:rounded-three} rounds the rational sums upward.
\begin{center}\small
\begin{localtable}
\caption{Rounded rectangular tests at \(d=3\).}\label{tab:rounded-three}
\begin{tabular*}{.94\linewidth}{@{\extracolsep{\fill}}lrrrrrr@{}}
\toprule
Form & \(h\)& \(q\)& \(l\)& \(p_0\)& \(\min_t g_t\)& Bound on \(4\sum_t p_0^{-g_t}\)\\
\midrule
\(I\)&2&9&3&2&4&0.289629\\
\(I\)&3&27&4&2&3&0.548036\\
\(C\)&2&30&11&3&2&0.786489\\
\(C\)&2&81&30&2&21&0.000001910\\
\(C\)&4&263&35&2&16&0.000061070\\
\(C\)&2&729&263&2&14&0.000244141\\
\bottomrule
\end{tabular*}
\end{localtable}
\end{center}
Only row three of Table~\ref{tab:rounded-three} needs a separate witness at \(p=2\). Read the first
396 bytes of SHAKE256 on the ASCII string \texttt{integer-30} as
99 consecutive little-endian four-byte words. Use each word's
low 30 bits as a column, least significant bit first, nine columns
per matrix. Binary elimination on the \(270\times275\) image
matrix of the box indicators gives rank 270.

Rows one and two give \(m=3,4\) for \(I\) at \(N=2,3\).
Compose rows three and four through 30 and rows five and six
through 263 by the two-block construction. This gives \(m=11,35\)
for \(C\) at \(N=4,6\). The intermediate dimensions stay inside
the input map. The remaining cases at \(d=3\) are the centered
powers three and five.

\smallskip\noindent\emph{An integer right inverse from maximal minors.}
Here \(r_C=5\) and the cut requires \(m\ge\lceil(9/5)^N\rceil\).
Use the integral presentation above.
Read ternary words and boxes lexicographically, last letter fastest,
using the box alphabet \(01,02,11,12,22\).
Orienting each pair of letters gives opposite words \((x,y)\)
in a box \(B\), with one orientation for a repeated letter.
For each \(y\) in the box the opposite \(x\) is unique. Hence
the column of \(M\) indexed by label \(\ell\) and box \(B\) is
the vectorization of \(A_\ell F_B\), with entry \(A_\ell[i,x]\)
at row \((i,y)\) if \(y\) belongs to \(B\), and zero otherwise.

Let \(P_k\) select columns of \(M\) to form a square matrix
\(MP_k\) using every row. When the determinants have gcd one,
B\'ezout's identity gives integers \(c_k\) with
\(\sum_k c_k\det(MP_k)=1\). The adjugate identity then gives
\begin{equation}\label{eq:bezout}
 M\left(\sum_k c_k P_k\operatorname{adj}(MP_k)\right)
   =\sum_k c_k\det(MP_k)I=I .
\end{equation}
This constructs integer preimages of all matrix units. The same
argument applies block by block after permuting rows and columns.
The token factor is unchanged and input two uses the same identity
map at every label.

\smallskip\noindent\emph{Power three.}
Use the six \(27\times27\) SplitMix64 matrices of
Appendix~\ref{sec:corner-proof} at seed one, in \((\ell,i,x)\)
order. In the \(729\times750\) matrix take columns 1 through 728
and append each of 729 through 732, numbering columns from one.
The signed determinants have residues
\[
 608088146,\quad288314081,\quad831073973,\quad932376074
       \pmod{10^9+7}.
\]
These residues check the ordering. The full integers give running
gcds \(2,2,1\) after the second, third and fourth determinants.
Thus six labels suffice.

\smallskip\noindent\emph{Power five.}
Construct nineteen \(243\times243\) binary matrices. Index
\(G=\FF_3^3\) from 0 to 26 in ternary order and put
\[
 \phi(x)=(x_1+x_4+x_5,\ x_2+x_4+2x_5,\ x_3+x_4+x_5)\pmod3 .
\]
Linearity makes \(\pi(B)=\phi(x)+\phi(y)\) constant on opposite
pairs in \(B\). Use shifts \(h_\ell\) in increasing order in \(G\)
with respective multiplicities
\[
 (1,1,0,0,0,2,1,0,1,\quad 0,1,2,1,1,0,1,1,0,\quad 2,0,0,1,1,0,0,1,1).
\]
Index \(i=(t,j)\) by \(t\in G\) and \(0\le j<9\). Read
41,553 bytes of SHAKE256 on the ASCII string \texttt{C5-0}
in \((\ell,x,j)\) order. Set \(A_\ell[(\phi(x)+h_\ell,j),x]\)
to one if the byte is nonzero modulo four and to zero otherwise.
Set all other entries to zero.

A nonzero entry has \(g=t+\phi(y)=h_\ell+\pi(B)\). Thus the
\(59{,}049\times59{,}375\) image splits into 27 independent
blocks of 2,187 rows. Within each grade order rows by \((y,j)\)
and columns by \((\ell,B)\). Table~\ref{tab:five-grades} gives the column counts.
\begin{center}\small
\begin{localtable}
\caption{Column counts by grade for the centered fifth power.}\label{tab:five-grades}
\begin{tabular*}{\linewidth}{@{\extracolsep{\fill}}lrrrrrrrrr@{}}
\toprule
\thh{Grades}&\multicolumn{9}{c}{\thh{Columns by grade}}\\
\midrule
0--8&2191&2195&2214&2194&2194&2212&2195&2196&2209\\
9--17&2194&2191&2190&2207&2199&2194&2209&2195&2196\\
18--26&2190&2214&2196&2199&2207&2194&2196&2209&2195\\
\bottomrule
\end{tabular*}
\end{localtable}
\end{center}
Scan the columns from the left, retaining each that increases
rank modulo two until 2,187 are retained. Move these columns
to the front, preserving both relative orders. Take the first
2,186 and append each remaining column in turn. This gives
\(59375-27\cdot2186=353\) determinants. Their gcd within each
block is one in 22 blocks. In each remaining block take the
first 2,185 columns and append \(i,j\) in that order. Here the
column indices in Table~\ref{tab:five-minors} are one-based in the reordered block.
\begin{center}\small
\begin{localtable}
\caption{Additional minors for the centered fifth power.}\label{tab:five-minors}
\begin{tabular*}{.94\linewidth}{@{\extracolsep{\fill}}rrrrrr@{}}
\toprule
\thh{Grade}&\thh{Initial gcd}&\thh{Prime \(p\)}&\(i\)&\(j\)&\thh{Determinant mod \(p\)}\\
\midrule
11&7&7&2187&2188&4\\
15&3&3&2187&2188&2\\
16&11&11&2187&2188&1\\
23&15&3&2187&2190&2\\
23&15&5&2187&2188&3\\
24&3&3&2189&2190&2\\
\bottomrule
\end{tabular*}
\end{localtable}
\end{center}
Each possible prime divisor fails to divide at least one extra
minor. Thus every block admits~\eqref{eq:bezout}. The grade only
permutes coordinates, so nineteen labels suffice.

\smallskip\noindent\emph{Eleven further rounded cases.}
For a direct test use \((h,q,l)=(N,d^N,m)\). An entry \(i,k\)
instead requests two tests \((i,k,m)\) and \((N-i,d^N,k)\),
composed as above. In each test evaluate \(H_t,g_t\) for the
entire indicated rank range by integer division. The last column of Table~\ref{tab:rounded-eleven} gives the minima in stage order.
\begin{center}\small
\begin{localtable}
\caption{Minimum gaps in the eleven remaining rounded tests.}\label{tab:rounded-eleven}
\begin{tabular*}{.91\linewidth}{@{\extracolsep{\fill}}lrrrcr@{}}
\toprule
Form & \(d\)&\(N\)&\(m\)& \(i,k\)& Minimum gaps\\
\midrule
\(I\)&4&2&3&direct&2\\
\(I\)&4&3&5&direct&13\\
\(I\)&5&3&5&\(2,44\)&17, 35\\
\(I\)&8&4&10&\(3,911\)&128, 28\\
\(I\)&9&3&6&\(2,149\)&59, 144\\
\(C\)&4&3&6&\(1,13\)&2, 25\\
\(C\)&4&5&18&\(1,40\)&2, 201\\
\(C\)&5&3&6&\(1,16\)&4, 11\\
\(C\)&6&3&6&\(2,66\)&7, 24\\
\(C\)&7&3&6&\(2,89\)&13, 2\\
\(C\)&19&3&7&\(2,692\)&235, 467\\
\bottomrule
\end{tabular*}
\end{localtable}
\end{center}
Take \(p_0=3\) for the four minima equal to two, and \(p_0=2\)
elsewhere. The exact check in each block is
\(4\sum_t p_0^{64-\min(g_t,64)}<p_0^{64}\), which suffices
for the rounded test. For the four binary maps, use SHAKE256
on ASCII \texttt{Aux0} for the first three in the order of Table~\ref{tab:rounded-eleven} and
\texttt{Aux1} for the fourth, restarting the stream for each.
In label then column order take \(\lceil q/8\rceil\) bytes per
column, retaining the low \(q\) bits in little-endian order.
The first bit is row zero. For each label and box form the
column of the image matrix specified above. Reduce successively
by stored columns at the highest set bit, storing the remainder
at its highest bit if nonzero. The numbers of pivots are
\(256,52,160,2401\), respectively, in each case \(q d^h\).

\smallskip\noindent\emph{Three further primitive systems of minors.}
In each block of height \(u\) move the first \(u\) independent
columns modulo two to the front, preserving relative orders
within the selected and remaining columns. Append each column
from position \(u\) onward to the first \(u-1\). Use one-based
positions in this reordered array. In all constructions order
words and boxes lexicographically, last digit fastest, with
each letter pair sorted. Order columns by label then box.

For \(I\) at \((d,N)=(5,2),(6,2)\) take three \(d^2\times d^2\)
matrices. Use one low bit per byte of SHAKE256 on the ASCII
strings \texttt{I5-1} and \texttt{I6-0}, respectively, in
\((\ell,i,x)\) order. The entry at \((i,y)\) for a box column
is \(A_\ell[i,x]\) at the opposite word, or zero outside the
box. With rows in \((i,y)\) order these arrays have sizes
\(625\times675\) and \(1296\times1323\). The respective lists
of 51 and 28 determinants each have gcd one.

For \(C\) at \((4,4)\) use ten labels. Identify the elements
of \(\FF_2^5\) with integers from 0 to 31, writing \(\oplus\)
for bitwise exclusive or. For a word \(x\) let \(\phi(x)\)
be the sum in this group of the four matrix entries selected
by its letters, one in each successive row. Use the shifts
\(h_\ell\) in the order shown.
\[
 \begin{pmatrix}
 0&2&28&30\\0&21&15&26\\0&31&27&4\\0&10&25&19
 \end{pmatrix},
 \qquad (h_\ell)=(0,3,5,5,6,17,18,20,23,23).
\]
Index a row of \(A_\ell\) by \((t,j)\) with \(0\le j<8\).
Use the SplitMix64 stream defined in Appendix~\ref{sec:corner-proof}
with initial state 6416. For each \((\ell,x)\) take two successive
64-bit outputs before the final low-bit mask and form their bitwise inclusive or. Bit \(j\),
starting at the least significant, gives the magnitude at
\([(\phi(x)\oplus h_\ell,j),x]\). Multiply by \((-1)^b\),
taking \(b\) from the low bit of one byte of SHAKE256 on ASCII
\texttt{S15} in \((\ell,x,j)\) order, consuming a byte even for
zero magnitude. All other entries are zero.

Every nonzero entry now has grade
\(t\oplus\phi(y)=h_\ell\oplus\phi(x)\oplus\phi(y)\).
Swapping the letters in any pair preserves the right side, so the
grade is fixed by the column. Within each grade take rows
in \((y,j)\) order, since \(t\) is determined. The \(65{,}610\)
columns split into 32 blocks of height 2,048. Grades 5 and 23
have 2,058 columns each, grades \(0,3,6,17,18,20\) have 2,049,
and all others have 2,050. This gives \(65610-32\cdot2047=106\)
determinants. For each nonunit initial gcd Table~\ref{tab:four-minors} gives
a minor excluding each possible prime divisor. Delete position
\(i\) from the first 2,048 columns and append position \(j\).
\begin{center}\small
\begin{localtable}
\caption{Additional minors for the centered fourth power.}\label{tab:four-minors}
\begin{tabular*}{.92\linewidth}{@{\extracolsep{\fill}}rrrrrr@{}}
\toprule
Grade&Initial gcd&Prime \(p\)&\(i\)&\(j\)&Determinant mod \(p\)\\
\midrule
1&35&5&2047&2049&1\\
1&35&7&2047&2050&3\\
6&7&7&2047&2049&6\\
12&3&3&2047&2049&2\\
15&3&3&2046&2049&1\\
21&3&3&2045&2049&2\\
23&459&3&2046&2049&2\\
23&459&17&2047&2049&13\\
24&3&3&2047&2049&2\\
\bottomrule
\end{tabular*}
\end{localtable}
\end{center}
For example \(459=3^3\cdot17\), so two residues suffice in
grade 23. Thus~\eqref{eq:bezout} applies in every grade.

\smallskip\noindent\emph{How to verify the integers.}
For a matrix of height \(n\) with squared column norms \(c_i\),
Hadamard's inequality bounds the square of each determinant
formed with the common prefix by
\[
 H^2=\left(\prod_{i=1}^{n-1}c_i\right)\max_{i\ge n}c_i .
\]
Take consecutive descending primes below \(2^{25}\) until their
product \(P\) satisfies \(P^2>4H^2\). Modulo each prime, eliminate
the first \(n-1\) columns. A dependent prefix makes every determinant
zero there. Otherwise multiply the remaining row entries by the
signed pivot product. The Chinese remainder theorem gives each
integer uniquely as the representative nearest zero. Reducing
multipliers and normalized rows before each update bounds delayed
integer sums by \(1+2187(2^{25})^2<2^{63}\). Reconstruct the
integers and take gcds with arbitrary precision.

These computations cover all remaining pairs. Restoring the token
factors gives the claimed integer site maps, with no label on
input two. The identities on the extracted presentation involve
only integers and therefore persist under change of ring.
\end{proof}

The independent checks in \path{check_integral.py} enumerate the
finite cases and verify the arithmetic of the archived minors.
The programs \path{integer_minors.py} and \path{integer_blocks.py}
reconstruct the 542 signed determinants and 15 further residues
from the specified maps using \path{integer_minors.cpp}.
A separate comparison in \path{check_modular.py} checks the
modular kernel on 336 residues, including singular examples.
The reader checks row count, prime order, width, integer fields
and residue ranges. The independent determinant comparison runs
even when Python assertions are disabled. In all three modes
(default, \texttt{-O} and \texttt{-OO}), \path{test_certificates.py}
requires rejection of a false all-zero transcript and six malformed
outputs. Checks that require assertions stop if they are disabled.
The construction gives no general bound on coefficient height,
conditioning or execution time. In particular, an inverse of a
real decoder differential need not be a lattice map.

\subsection*{Partial recovery with two simultaneous errors}
Let \(Y=\cB^{\otimes N}\) in its original coordinate basis. Allow
\[
   Y=Z+G+E,\qquad Z\in2^{-b_N}\ZZ,\quad G\in2^{a_N}\ZZ
   \quad\text{entrywise},\qquad \epsilon=\nf{E}/\nf Y .
\]
Take integers \(a_N\ge1,\ b_N\ge0,\ b_N/a_N\to0\). Let \(Z\) be a real local image of
\(\cS_P^{\otimes N}\otimes\D_{\{1,3\}}(m_N)\). The grid condition is on the resulting
array. Denote the infimum of \(\epsilon^2\) by \(D_N(m_N)\). This is a single-source
conversion. We charge the extra shared dimension.

\begin{theorem}[A uniform distortion law]\label{thm:distortion}
For each fixed \(d\ge3\), either polarization and \emph{any} sequence of positive integer dimensions \(m_N\),
\[
            \boxed{D_N(m_N)=\left(1-\frac{m_N}{\rho^N}\right)_++o(1).}
\]
The result holds also with \(G=0\), with integer local maps, or with both restrictions
together. With both errors it interpolates between the exact ceiling and loss of the
whole target in relative squared norm.

\end{theorem}
\begin{proof}
For \(Z\), the output flattening rank is at most \(m_N r^N\). For \(Y\), after deleting
zeros and permuting, the output flattening consists of \(s^N\) copies of an identity of
size \(d^{2N}\). Without \(G\) the normalized squared singular values are uniform,
giving the lower bound with no remainder.

When \(b_N=0\), choose one identity block with relative error at most \(\epsilon\).
Such a block exists by averaging the squared errors over the
disjoint copies and discarding errors on zero columns. Modulo two
the divisible term disappears. The error is integral, with at most \(\epsilon^2d^{2N}\)
nonzero entries there. Removing a matrix of that sparsity lowers rank by at most the
same number. Real rank dominates binary rank for integer matrices.

For \(b_N>0,\ \epsilon<1\), the two-error rank bound of \cite[Thm.~2.1]{AT} gives
\[
 \frac{m_N}{\rho^N}\ \ge\
 (1-\epsilon^2)\,
 \frac{a_N-\lb(1+\epsilon/\sqrt{1-\epsilon^2})}{a_N+b_N}.
\]
Along those indices \(a_N\to\infty\). For \(0<t\le1\), \(t\lb(1+1/\sqrt t)\) is
bounded. Taking \(t=1-\epsilon^2\) therefore gives the lower bound uniformly in
\(\epsilon\) and \(m_N\). For \(\epsilon\ge1\) the lower bound is immediate.

The arithmetic paper's rank theorem applies directly because \(Y\) is a product of
three wires of dimensions \(s,d,d\) per factor. We apply its cut inequality to this
target. We do not assume that an arbitrary real polarization is a product of shared
labels or that floating-point evaluation satisfies a congruence.

\smallskip\noindent\emph{Construction.}
Take \(i=\lfloor N/2\rfloor,\ j=N-i,\ n=d^N,\ \theta=\min(1,m_N/\rho^N)\). Use the
split from the proof of Theorem~\ref{thm:integral}. If both tests pass, embed the \(q\)
recovered rows into the first \(q\) coordinates of the \(n\)-word feature space.
Recover the corresponding output slices and set all the others to zero. In the product
tensor each row has exactly the same squared mass. We obtain an integral array \(Z\),
\(G=0\), and
\[
         \epsilon^2=1-q/n\le 1-\theta+(5L^j+5)/n .
\]
This is an existence construction. Finding small integer matrices efficiently is a separate problem.

\smallskip\noindent\emph{If a size test fails.}
The first-stage bound \(k\ge\theta\rho^j d^i-5\) shows that failure implies
\[
                 \theta<\rho^{-j}(1/\tau+5/d^i).
\]
If only the second stage fails, \(q\ge\theta n-5L^j-5\) gives
\[
                 \theta<d^{-i}/\tau+(5L^j+5)/n .
\]
In either case the zero approximant suffices. All remainders vanish for fixed \(d\).
The resulting upper bound is uniform in \(m_N\).

\end{proof}
\noindent\begin{localtable}
\caption{Wire budgets and squared relative error.}\label{tab:distortion}
\begin{tabularx}{\linewidth}{@{}L{.30\linewidth}Y@{}}
\toprule
\thh{Operating regime}&\thh{Implication}\\\midrule
Subcritical wire rate&If \(\limsup N^{-1}\lb m_N<\lb\rho\), optimal squared relative error tends to one even allowing both errors.\\[4pt]
Constant fraction&For \(m_N/\rho^N\to\theta\in(0,1)\), optimal squared relative error tends to \(1-\theta\).\\[4pt]
\(d=64\), ten copies&Take \(i=8,\ j=2,\ n=64^{10}\) and
\(L=r/64\). Set \(k=\lfloor mL^8\rfloor-4\) and
\(q=\min\{n,\lfloor kL^2\rfloor-4\}\). With \(m=438\) for
\(I\) and \(m=440\) for \(C\), the retained squared mass
\(q/n\) rounds to \(0.49946836\) and \(0.49934199\),
respectively. Before rounding, each fraction is within
\(5\cdot10^{-15}\) of \(m/\rho^{10}\).\\
\bottomrule
\end{tabularx}
\end{localtable}\par\medskip

The finite split in Table~\ref{tab:distortion} gives \(q_I=575847811030020502\) and
\(q_C=575702121632996255\). With \(\tau_I=64/65\) and
\(\tau_C=1984/2079\), both cases satisfy \(k\tau\ge64^8\)
and \(q\tau\ge64^2\). The deficit is \((m r^{10}-qn)/n^2\),
and \(0<10^{15}(m r^{10}-qn)<5n^2\). The balanced split in
the asymptotic proof gives the same eight decimals but a deficit
greater than \(10^{-10}\) in each case.

\smallskip\noindent\emph{Limits of transfer.}
The inverse in Theorem~\ref{thm:response} depends on learned real
weights and may be ill-conditioned or have arbitrary denominators.
The distortion law uses the stated Gram and product coordinates.
A congruence for logits would need a separate grid-preserving reduction.

\section{Reproducibility of the numerical examples}\label{sec:numerics}
\subsection{Finite dense examples}\label{sec:dense-examples}
We use the dense-score notation of Appendix~\ref{sec:appendix}.
Rank one contributes zero feature entropy. A flat positive spectrum
recovers the exact price.
At unit distances and \(m=n=128\), \(G=\diag(3,1)\) has exact price
\(15\) and approximate rate \(14+h(0.9,0.1)\simeq14.4690\).
The finite cost depends strongly on the error allowance.
At \(N=256\), retaining the words with at most \(k\) occurrences of the
less probable symbol gives a feature cost per copy \(f_k\) at unit
length and a relative norm error \(\eta_k\) satisfying
\[
 f_k=\frac1{256}\lb\!\left(\sum_{j=0}^k\binom{256}{j}\right),\qquad
 \eta_k^2=10^{-256}\sum_{j=k+1}^{256}\binom{256}{j}9^{256-j}.
\]
Indeed, the first sum counts retained words and the second expression
is the discarded probability mass. The frequency window \(N^{-1/4}\)
allows counts from \(0\) through \(89\). A narrower choice already
meets a relative norm tolerance of \(0.1\).
\begin{center}\small
\begin{localtable}
\caption{Feature cost and relative error for 256 copies.}\label{tab:word-cost}
\begin{tabular}{@{}lrrr@{}}
\toprule
Construction & \(k\) & Feature bits per copy \(f_k\) & Relative error \(\eta_k\)\\
\midrule
Frequency window & 89 & 0.919469 & \(4.51\times10^{-14}\)\\
Tolerance \(0.1\) & 37 & 0.582088 & 0.095397\\
\bottomrule
\end{tabular}
\end{localtable}
\end{center}
Both costs in Table~\ref{tab:word-cost} exclude the token contribution \(b\). The limiting feature
rate is \(h(p)\simeq0.468996\). Neither finite construction is claimed
optimal.

\smallskip\noindent\emph{A finite threshold.}
At unit distances take \(N=256\) and put the threshold at 37 or more
rare symbols for \(p=(0.9,0.1)\). Then \(u=256\lb10-219\lb9\) and
\(P_u\simeq0.0148222\). For \(\eta\le0.1\) the bound gives
\(c_N/N-b\ge0.565062-1.5\lb(M_N)/256\), rounding the constant down.
The mass here includes count 37, whereas the error of the construction
with cutoff 37 excludes it.

\smallskip\noindent\emph{A sharper finite interval.}
A diagonal contraction retains some mass on both sides of the
threshold. On the positive support let \(p_x=p^N(x)\).
For \(0<t\le1\), multiply each feature coordinate \(x\) at site \(Q\)
by \(\min(1,\sqrt{t/p_x})\) in both the unit target and the approximation.
The absolute error remains at most \(\eta\). The squared norm of
the filtered target is \(P=\sum_x\min(p_x,t)\). Its largest squared
singular value on cut \(i\) is at most \(1/D_i\), now with
\[
 D_Q=m^N/t,\qquad D_K=n^N/t,\qquad D_O=(mn)^N/P .
\]
At the two input cuts the clipped feature masses are divided by
the corresponding number of token words. At the output cut the
spectrum is flat with total mass \(P\). The contraction is local
and preserves the source budgets. Put \(W=W(S)\) and
\(q=2^{(c_N-\sum_i\alpha_i\lb D_i)/W}\).
As in the direct argument, each term can be assigned to a site
where its rank is at most \(qD_i\). Projecting away from all assigned
spans kills the sum and loses at most \(M_Nq\) squared target mass.
Thus \(\eta^2\ge P-M_Nq\), including when terms cancel. Since
\(\sum_i\alpha_i\lb D_i=Nb+\ell_{QK}\lb(1/t)-\alpha_O\lb P\),
whenever \(P>\eta^2\) we obtain
\[
 c_N\ge Nb+\ell_{QK}\lb(1/t)-\alpha_O\lb P
              +W\lb(P-\eta^2)-W\lb M_N .
\]

In the example take \(t=9^{219}/10^{256}\), the mass of one
word with 37 rare symbols. The clipped mass is
\[
 P=10^{-256}\sum_{j=0}^{256}\binom{256}{j}
                 \min(9^{256-j},9^{219})\simeq0.0159703723.
\]
For \(\eta\le0.1\) the lower bound on \(c_N/N-b\) becomes
\(0.5785246-1.5\lb(M_N)/256\), rounding down.

For an upper bound at tolerance \(0.1\), retain every word through
count 36. This gives error \(0.121747\) to six places. To reach
squared mass \(0.99\) retain an additional
\[
 L=\left\lceil
 \frac{99\cdot10^{254}-\sum_{j=0}^{36}\binom{256}{j}9^{256-j}}
      {9^{219}}\right\rceil
\]
words of count 37, about \(84.28\%\) of that class. Each added word
has the same mass, so one feature wire of dimension
\(L+\sum_{j=0}^{36}\binom{256}{j}\) suffices. The upper bound per
copy, rounded up, is \(0.5812971\) feature bits.
For comparison, the first two asymptotic terms give
\(h(p)+0.3(\lb9)\Phi^{-1}(0.99)/16\simeq0.6073\) above \(b\).
This approximation gives no bound at \(N=256\).

\noindent\emph{Optimal feature size for a single term.}
The preceding clipping inequality allows sums, since the projection
at each site removes the assigned supports of all summands. With
just one term we can use the output support together with an input
support. In the unit triangle example take \(m=n=128\), so \(b=14\).
Even with both token sizes free, every minimum-cost single term at
tolerance \(0.1\) has exactly the feature count of the truncation above.

To prove this, write \(u=128^{256}\), \(h_0=0.99\) and use the
threshold \(t\) and clipped mass \(P\) above. Put
\[
 D=1-P,\qquad k_0=(h_0-D)/t,\qquad
 k=\lceil k_0\rceil,\qquad H=D+kt,\qquad \delta=H-h_0 .
\]
The words with mass strictly above \(t\) have at most 36 rare
symbols. Their combined excess over \(t\) is \(D\). Keeping them
and enough words at the threshold to reach \(h_0\) therefore uses
\(k\) words of total mass \(H\). Let \(f,a,b'\) be the positive
integer wire dimensions on \(QK,QO,KO\), respectively, and set
\(z=ab'/u^2\). The cost per copy is \(14+\lb(fz)/256\).

In singular coordinates the unit target is
\[
 T=\frac1u\sum_{i,j=1}^u\sum_x\sqrt{p_x}\,
      e_{i,x}^Q\otimes e_{j,x}^K\otimes e_{i,j}^O .
\]
The local images of one term have orthogonal projectors
\(P_Q,P_K,P_O\) of ranks at most \(fa,fb',ab'\). Orthogonal
projection onto the product of these subspaces minimizes the error
within that product, so it must retain squared mass at least \(h_0\).
The output marginal of \(T\) is \(I/u^2\), hence projecting at
\(O\) alone retains \(y=\rank(P_O)/u^2\) with
\(h_0\le y\le\min(z,1)\).

After this output projection the unnormalized marginal at \(Q\)
is \(M\otimes\diag(p_x)\) with \(M=\tr_2(P_O)/u^2\), where the
partial trace sums over the second token. Indeed tracing over \(K\)
forces the same feature word and second token. Contracting the
two output factors gives \(P_O\T P_O=P_O\). In particular
\(\tr M=y\) and \(0\preceq M\preceq I/u\), the latter by tracing
\(0\preceq P_O\preceq I\). Split \(p_x=(p_x-t)_++\min(p_x,t)\).
The excess part has trace \(Dy\), while the clipped part has
operator norm at most \(t/u\). Projecting also at \(Q\) retains
at most \(Dy+tfa/u\). The corresponding estimate at \(K\) now gives
\begin{equation}\label{eq:joint}
 h_0\le Dy+\frac{tf}{u}\min(a,b')
 \le D\min(z,1)+tf\sqrt z .
\end{equation}

\noindent\emph{Attaining the feature count.}
Take the \(k\) heaviest feature words, all \(u\) key-token words
and \(a_*=\lceil uh_0/H\rceil\) query-token words at both ends of
their wire. Uniform token weights give retained mass
\(a_*H/u\ge h_0\). The integer comparisons below give
\[
 a_*<u,\qquad k_0^2>k(k-1),\qquad
 D-kt>0.97>(k+1)\delta .
\]
A minimum exists since feasible products \(fab'\) are positive
integers. At any minimum \(fz\le ka_*/u<k\).
By~\eqref{eq:joint}, \(f\sqrt z\ge k_0\). Thus \(f<k\)
would imply \(fz\ge k_0^2/(k-1)>k\). Hence \(f\ge k\) and \(z<1\).
If \(f\ge k+1\), then \(h_0\le z<k/(k+1)\).
On this interval \(1/\sqrt z-1=(1-z)/(\sqrt z+z)\le1-z\), so
\[
 h_0\le Dz+tf\sqrt z<Dz+tk/\sqrt z
 \le H-(D-kt)(1-z)<h_0 ,
\]
a contradiction. Therefore \(f=k\). Using \(\sqrt z\le(1+z)/2\)
in~\eqref{eq:joint} and the construction above gives
\[
 1-\frac{\delta}{D+kt/2}\le z_{\rm opt}\le a_*/u .
\]
Both endpoints give \(0.58129708432083125\) bits per copy above
14 to the precision shown. The exact minimum cost and the optimal token
dimensions remain open for this approximation problem. The integer checks (p.~\pageref{sec:joint-numbers})
give the rational comparisons and the width of this interval. This argument needs a common product of
three local supports for one term. The clipping bound for sums
remains separate.

\subsection{Integer checks for the one-term optimum}\label{sec:joint-numbers}
For the preceding one-term example, use the
notation of the joint projection bound~\eqref{eq:joint}.
Measure the masses in units of \(10^{-256}\) by setting
\[
 B=10^{256},\quad c=9^{219},\quad
 S=\sum_{j=0}^{256}\binom{256}{j}\min(9^{256-j},c),\qquad
 A=99\cdot10^{254}.
\]
Then \(t=c/B,\ P=S/B,\ h_0=A/B\). Compute \(v=S-B+A\),
\(k=\lfloor(v+c-1)/c\rfloor\), \(F=B-S+kc\) and \(u=128^{256}\).
Direct multiplication and integer division give
\[
 \begin{aligned}
 k&=626457835762012605749414658802553549077361972,\\
 95(k-1)c^2&<100\big(v^2-k(k-1)c^2\big)<96(k-1)c^2,\\
 100(B-S-kc)&>97B,\qquad 0<10^3(k+1)(F-A)<B,\\
 0&<A u\le (u-1)F .
 \end{aligned}
\]
Since \(H=F/B\), these give all three comparisons used with
\eqref{eq:joint}. The surplus \(\delta=(F-A)/B\) is about
\(2.25631\cdot10^{-49}\). Taking \(a_*=\lfloor(Au+F-1)/F\rfloor\)
saves \(\lb(u/a_*)/256\simeq1.28\cdot10^{-51}\) bits per copy over
keeping both full token wires. The cost interval has width about
\(3.88\cdot10^{-54}\) bits per copy. Evaluate its rational endpoints
before taking logarithms, since binary64 rounds both values of \(z\)
to one.
\subsection{Finite-precision recovery}\label{sec:precision}
The following tests assume rounding to nearest with ties to even and
gradual underflow. Retain the original storage format and the effective
positive offset used in the forward calculation. A later affine step
can widen the output. The companion documentation gives the full
screening procedure and tests for offset conversion, saturation, gain
and shift rounding, collisions, operation order, overflow and rank
selection. Two examples isolate errors that arise before inversion.

\smallskip\noindent\emph{Summation order on a constant Gram.}
Fill a \(1\times64\) binary32 query with \(10.1\) and form \(D=Q\T Q\).
Use unit gains, zero shifts and \(\varepsilon=10^{-6}\) converted to
binary32. On the test system (Python 3.14.6, NumPy 2.5.2), the native
calculation on \(D\) and its transpose gave the first entries in Table~\ref{tab:gram-strides}.
\begin{center}\small
\begin{localtable}
\caption{Summation order on a constant binary32 Gram.}\label{tab:gram-strides}
\begin{tabular}{@{}lrrrr@{}}
\toprule
Byte strides & Stored entry & Row mean & Native output & Reference\\
\midrule
\((256,4)\) & 102.01000977 & 102.01000977 & 0 & 0\\
\((4,256)\) & 102.01000977 & 102.00991821 & 0.09117144 & 0\\
\bottomrule
\end{tabular}
\end{localtable}
\end{center}
The stored arrays agree entrywise. If the computed mean leaves a
constant residual \(c\), its normalized value is
\(c/\sqrt{c^2+\varepsilon}\). The second layout gave
\(c\simeq9.16\times10^{-5}\). The native results depend on the
reduction implementation. The test reports them without requiring
a particular discrepancy.

For comparison, \texttt{row\_normalize\_reference} widens the saved
entries to binary64. In each row \(z\) form \(v_j=z_j-z_1\), then
\(x_j=v_j-\sum_k v_k/d\). Use the same effective offset and evaluate
the denominator as the Euclidean norm of
\((\nrm x_2/\sqrt d,\sqrt{\varepsilon})\) using scaled norms.
The subtraction of \(z_1\) cancels algebraically. A constant row
gives exact zero differences in either layout, so the reference
output must equal the shift. This comparison cannot recover errors
introduced when forming \(D\).

\smallskip\noindent\phantomsection\label{sec:wrong-gram}\emph{Exact replay with a wrong Gram.}
In binary32 take \(Q=(0,2^{-37})\), unit gains, zero shifts and
\(\varepsilon=2^{-149}\). The second centered row is \((-x,x)\) with
\(x=2^{-75}\). Thus \(x^2=\varepsilon/2\) rounds to zero, although
the denominator stays positive. The exact output magnitude is
\(1/\sqrt3\). The stored magnitude is \(v\simeq0.70710677\).
Inversion in binary64 gives
\(\widehat x=\sqrt{\varepsilon}\,v/\sqrt{1-v^2}\) with a margin near
\(1/2\). The query \((0,\sqrt{2\widehat x})\) realizes these centered
rows. Replay gives zero residual in the saved format, yet the relative
Gram error is \(|\widehat x/x-1|\simeq41.42\%\), since the only nonzero
entry is \(D_{22}=2x\). This example gives no estimate of the frequency
of such loss on checkpoints.

\smallskip\noindent\emph{Computing the gain factor.}
If \(g_{(2)}=0\), two zero gains support a centered contrast and
\(\kappa_\gamma=0\). Otherwise omit an index \(j\) of smallest
absolute gain. For \(i\ne j\), set
\[
 W_{:i}=\frac{g_{(2)}}{\gamma_i}(e_i-e_j),\quad
 r_i=\frac{\gamma_j}{\gamma_i},\quad a=\sqrt{1+r\T r},\quad
 D_r=I-\frac{rr\T}{a(a+1)} .
\]
The retained coordinates show that each centered vector has a unique
representation \(Wu\). Its squared output norm is
\(g_{(2)}^2 u\T(I+rr\T)u\). The matrix \(D_r\) acts by \(1/a\) along
\(r\) and by one on its orthogonal complement, with \(D_0=I\).
Substitution of \(u=D_rz\) gives output norm \(g_{(2)}\nrm z_2\).
Maximizing the input norm for unit \(z\) gives the identity
\[
 \kappa_\gamma=g_{(2)}/\op{WD_r}.
\]
All gain ratios have magnitude at most one. Before rescaling, compare
\(1/\op{WD_r}\) with the endpoints in Section~\ref{sec:metric}
divided by \(g_{(2)}\), evaluating the upper endpoint as
\(\sqrt{(1+(g_{(1)}/g_{(2)})^2)/2}\). If the calculation is unresolved,
use the conservative estimate~\eqref{eq:stability} on feasible data.

For an independent test take \(\gamma=(0,t,1,\ldots,1)\) at
\(d=64\) with \(t=10^{-24}\). Contrasts among the 62 unit-gain coordinates
have squared stretch one and are orthogonal to the remaining modes
before and after applying the gains. On the remaining centered plane
write \(v=(-x-62y,x,y,\ldots,y)\). The minimum quotient
\[
 \frac{t^2x^2+62y^2}{(x+62y)^2+x^2+62y^2}
\]
is the smaller root of \(64z^2-(2+63t^2)z+t^2=0\), by taking
the determinant of the two quadratic forms at level \(z\).
Using the stored \(t\) at 100-digit working precision gives
\(\kappa_\gamma\simeq7.0710678\cdot10^{-25}\). All \(4{,}032\)
placements of the two exceptional coordinates passed at relative
tolerance \(10^{-12}\) and zero absolute tolerance.

\subsection{Finite restrictions and synthetic controls}\label{sec:finite-examples}
\emph{Signed probes and the inverse of the cyclic test.}
For either family in Theorem~\ref{thm:witness}, row-normalize
the appropriate matrix to obtain \(V\) in~\eqref{eq:window-kernel}.
\[
 V_{0,2t}=\begin{pmatrix}I_t&I_t\\ \one\T&-\one\T\end{pmatrix},
 \qquad
 V_{0,2t+1}=\begin{pmatrix}I_t&I_t&0\\ \one\T&-\one\T&1\end{pmatrix}.
\]
The resulting rows are orthonormal. A cyclic window of \(t+1\)
columns either repeats a residue with opposite signs or includes
the extra column and every residue once. Subtraction in the first
case, or the extra column in the second, supplies the last
coordinate. The other coordinates follow.

Without the extra column, the window row Gram has an uncoupled
unit entry from the repeated residue. The other top entries on
the diagonal are \(1/2\). Their squared coupling to the last row
is \((t-1)/(2d)\), and its diagonal is \((t+1)/d\). For \(t>1\)
the interacting two-dimensional block has determinant \(1/d\)
and norm at most one, since the full rows are orthonormal. At
even width its trace is \(1+1/d\), so one eigenvalue is one.
At \(d=3\) the Gram here is \(\diag(1,2/3)\). With the extra
column the squared coupling is \(t/(2d)\). The block has trace
\(1+1/(2d)\) and determinant \(1/(2d)\). The remaining top directions orthogonal to the
coupling have eigenvalue \(1/2\), apart from the unit entry
already identified. The smallest singular value over windows is
therefore \(1/\sqrt d\) for even \(d\), \(1/\sqrt{2d}\) for odd \(d\).

For \(L\in\cV\) let \(u=L\one/d,\ D=B\odot(LC),\ r=\nf D\).
Columnwise inversion gives \(r\le\sqrt{2d}\nf{T(L)}\).
On each bidirectional edge \(D_{ia}-D_{ai}=u_a-u_i\).
The paths \(a,a+t+1,a+1\) use each directed entry at most twice.
Cauchy--Schwarz on the four entries of each difference and the
zero mean of \(u\) give
\[
 \sum_a(u_{a+1}-u_a)^2\le8r^2,\qquad
 \nrm u_2\le\sqrt2\,r/\sin(\pi/d).
\]
Indeed the cycle difference has squared singular values
\(4\sin^2(\pi j/d)\) on the Fourier modes \(j=0,\ldots,d-1\).
Select one available orientation of every off-diagonal pair.
Using \(L_{ia}=u_i+D_{ia}\) there, symmetry and the row sums,
\[
 \nf{L_{\rm off}}^2\le4\big((d-1)\nrm u_2^2+r^2\big),\qquad
 \nf L\le(1+\sqrt d)\nf{L_{\rm off}}+d\nrm u_2 .
\]
Here the omitted diagonal equals \(du-L_{\rm off}\one\).
Since \(\sin(\pi/d)\ge2/d\), we have \(\nrm u_2\le dr/\sqrt2\)
and \(\nf{L_{\rm off}}\le\sqrt2\,d^{3/2}r\). Thus
\[
 \nf L\le(3+2/\sqrt d)d^{5/2}\nf{T(L)}
       \le5d^{5/2}\nf{T(L)} .
\]
This bound ends before the attention and suffix factors.
For comparison, at model width \(4d\), unit floors, \(h=0.1\)
and relative cutoff \(10^{-10}\), the wider tied test in
\path{check_response.py} gave rank 2,079 in 33 calls at \(d=64\)
and retained singular value ratio \(0.00035345\).

\smallskip\noindent\emph{Repeated symbols.}
In Theorem~\ref{thm:reuse} use \(V_{0,d}\) after normalization
when \(q=d\). Otherwise use the normalized \(V_{0,q}\) for the
lower block, with \(I_2\) at \(q=2\). In \path{check_reuse.py}
we used angles per position \(10000^{-2j/d}\) starting at
\(j=0\), \(h=0.1,\nu=2\) and unit floors. In centered
coordinates nine successive normalizations send a row \(x\)
to \(x/\sqrt{1+9\nrm x_2^2/d}\), by adding \(1/d\) to the
reciprocal squared norm at each step for nonzero \(x\).
The same formula with \(2/D_{\rm m}\) in place of \(9/d\)
handles the two suffix normalizations. We differentiated on
the full symmetric basis of diagonal units and symmetric
off-diagonal pairs divided by \(\sqrt2\), using unit nonzero
embeddings. At head dimensions
\(d=3,4,5,6,7,8,15,16,31,32,63,64\) we tested both families,
including both model widths for odd \(d\). All 36 tests
retained \(r_C\) singular values above \(10^{-10}\sigma_1\).
At \(d=64\) the last retained value divided by the first was
\(1.115\cdot10^{-4}\) untied and \(7.328\cdot10^{-5}\) tied.

\smallskip\noindent\emph{Causal averages.}
For Proposition~\ref{prop:causal}, \path{check_causal.py}
checks the factorial comparison through \(k=100\) and
\eqref{eq:causal-increment} on all 21,840 rows with
\(2\le m\le7\) and \(g_j\in\{0,1,4,9\}\). Equality occurs
precisely on constant rows in this test. To enclose the
rates at \(n=128\), use
\(h_I=\lb M_n-M_n^{-1}\sum_{j=1}^n j\lb j\) and
\(h_X=\lb10-\tfrac9{10}\lb9\). Remove powers of two to reduce
the logarithm to \(1\le v\le2\). With \(z=(v-1)/(v+1)\),
the first 16 terms \(2\sum_{j=0}^{15}z^{2j+1}/(2j+1)\)
bound \(\ln v\) from below. The remaining terms sum to at most
\(2z^{33}/[33(1-z^2)]\) by the geometric series. Divide by
the corresponding positive bounds for \(\ln2\) in reverse
order. Rational arithmetic gives
\(13.70147<R_-<13.70148\) and \(13.92273<R_+<13.92274\).

\smallskip\noindent\emph{Finite slice restrictions.}
The script \texttt{verify\_examples.py} reads \texttt{examples.json}. For
Theorem~\ref{thm:polar}, take \(d=3,N=2\).
In the basis adapted to \(\one\), use diagonal units and symmetric sums
of off-diagonal units, omitting the first diagonal unit for \(C\).
The fixed invertible map on input two commutes with the signed
permutations on input one. Omitting it preserves the dimension of the
sum of translates and leaves integer generators. For the listed signed permutations the successive
ranks modulo \(101\) are \(36,68,81\) for \(I\) and \(25,49,70,81\)
for \(C\). A nonzero minor modulo \(101\) gives a lower bound on
real rank, certifying full rank \(3^4=81\) in the last step.
The output cut now proves the minima on edge \(13\) are
\(\lceil81/36\rceil=3\) and \(\lceil81/25\rceil=4\).
The same method gives \(3,4\) at \(d=4,N=2\) and \(4,6\) at
\(d=3,N=3\). For the last centered case, a dense integer construction and a
construction using only unsigned permutations both attain the cut.

In detail, at \(d=3,N=3,P_0=C\) use the five integer generators
\(E_{22},E_{33},E_{12}+E_{21},E_{13}+E_{31},E_{23}+E_{32}\).
Form their 125 threefold products. Index the 27 feature words
lexicographically, last coordinate fastest. Apply the identity and
the five permutations in \texttt{examples.json} on input one.
Entry \(u\) in position \(a\) assigns old row \(u\) to new row \(a\),
with both numbered from one. Stack the vectorized generators after
each permutation. The successive ranks modulo both 2 and 101 are
\[
        125,\quad250,\quad375,\quad499,\quad622,\quad729.
\]
The final \(750\times729\) matrix has a maximal minor of odd determinant.
Reduction modulo two acts only on the integer generators of the real
slice space, so it never requires dividing by two in that field.
The six maps attain \(\lceil729/125\rceil=6\). This finite example
implies no general equality with the rounded cut.

Additional tests at \(d=64\) compare finite sufficient bounds based
on spread, two-coordinate probabilities and a four-coordinate
selection rule with the output cut. They check rational endpoint
inequalities and integer ceilings through ten copies independently
of the proof in Appendix~\ref{sec:corner-proof}. For the all-width
argument the finite enumeration and direct binary matrices are
specified in that appendix. Separate smaller checks use the first
variation of a matrix on its kernel, projected to the cokernel.
If this variation surjects, a full minor has nonzero lowest
coefficient by block elimination at a maximal constant minor.
The direct binary certificates alone suffice.
Smaller examples
compare the projector factorizations with orthogonal projections
computed by singular value and QR decompositions.

\smallskip\noindent\emph{A family of generators.}
For~\eqref{eq:familyrank}, take the common rows of the identity
example at \(d=3\) and \(64\). At \(d=64\) the best single row
has squared error \(4{,}032\) and the error with one row per context
is zero. At \(d=3\) form the first three tensor powers explicitly.
Flattening context words against the remaining indices gives ranks
\(3,9,27\) modulo \(101\), matching the upper bounds from the
displayed decomposition. The script also tests~\eqref{eq:rowloss}
and~\eqref{eq:contextloss} on uncollapsed arrays. It evaluates every
choice in~\eqref{eq:selector}, checks the weighted identity with
unequal and zero weights and compares a single Gram row passed
through a shared nonlinear function with the corresponding output
of the full array. For~\eqref{eq:selected-head} it evaluates
all row indices on 32 families at each of \(d=3,4,7\). Each uses
six contexts with one to six allowed keys, unequal weights, the
entrywise readout in Section~\ref{sec:inference} and a collapsed
third slice. The index minimizing the sum of generator losses with
weights \(w_k b_k^2 L_k^2\) satisfies the head bound in every family.

\smallskip\noindent\emph{Recorded pairs and distances.}
On the stored coordinates, \texttt{row\_diagnostics} reports
\(L_+\), the emptiness of \(P\), the number of conflicts and their
largest gap. A conflict sets \texttt{all\_pairs\_bound} to
\texttt{None}. The distances are binary64 estimates.

For a nonzero difference write its length as
\(s\nrm{v/s}_2=m2^e\) with \(s=\max_j|v_j|\) and \(1/2\le m<1\).
Keep zero separate. Divide mantissas and subtract exponents before
rounding the ratio. Use a common exponent for the norm of all output lengths and separately
for those on \(Z\). Divide each norm by \(\sqrt d\) before restoring
the scale. By the pair identity these give \(\nf{CA}\) and
\texttt{collision\_norm} \(=R\). Trap overflowing differences and
unrepresentable results.

Take \(h=2^{-1074}\) in binary64. For 63 zero rows followed by
\(2he_1\) in \(U\) and \(h\one\) in \(A\) at \(d=64\), all 63
eligible pairs have ratio \(8h/(2h)=4\). A running norm can repeatedly
round \(\sqrt2\,h\) to \(h\), giving a spurious ratio of \(1/2\).
With all inputs zero there are 63 conflicts of size \(8h\) and
\(R=\nf{CA}=\sqrt{63}\,h\). Even correctly rounding the lengths of
\((h,h)\) and \((2h,2h)\) separately gives \(h,3h\) and a quotient
of three in place of two. The tests require ratios four and two,
and include repeated rows, mixed formats and large finite gaps.

\smallskip\noindent\emph{Exact selection of a diameter pair.}
In \texttt{diameter\_pair} a rounded length never decides a tie.
Binary16 and binary32 values convert exactly to binary64. Write the
stored coordinates of each record as \(u_{ik}/2^{e_{ik}}\) with
integer numerators and nonnegative integer exponents. For the largest
denominator \(L\), form \(b_{ik}=u_{ik}(L/2^{e_{ik}})\) using
arbitrary-precision integers. The scores
\[
       s_{ij}=\sum_k(b_{ik}-b_{jk})^2=L^2 h_{ij}(A)^2
\]
therefore rank all pairs exactly, including distances that round to
the same number. Scan \(i<j\) in lexicographic order and update only
on a strict increase. Compute the selected length by the scaled norm
above. This length is a binary64 estimate. Reuse the pair and length
for every panel on that record.

For example, number the rows \((0,0,0),(7,6,0),(9,-2,0)\) from zero.
Their squared distances in order are \(49+36=85\), \(81+4=85\)
and \(4+64=68\). Comparing rounded mantissas after scaling by seven
and nine can select \((0,2)\) in place of \((0,1)\). With
\(g=(0,1,0)\T\) the projections \(S_Xg\) are approximately
\((-2.244334,4.037643,-1.793309)\). The unadjusted width is
\(7.873291\). Pair \((0,1)\) realizes the range and gives the
adjusted estimate \(\sqrt{85}\simeq9.219544\), whereas \((0,2)\)
gives \(16.527559\). Both fixed pairs have the right expectation.
The finite result depends on the convention. The tests include all
six feature permutations, an independent rational comparison on
100 arrays and the distinct lengths \(h,\sqrt2\,h\) that both
round to \(h=2^{-1074}\).

\subsection{Output vectors in a common basis}\label{sec:output-checks}
For~\eqref{eq:output-loss}, write \(\cJ_i=B_i H_i\) in the
notation of Section~\ref{sec:pilot}, with
\(B_i=m^{-1/2}W_cS_i\). Apply the chain rule to each row
normalization \(x\mapsto\gamma\odot u+\beta\), \(u=Cx/a\),
\(a^2=\nrm{Cx}_2^2/d+\eps\). Its derivative is
\(\diag(\gamma)(C-uu\T/d)/a\), by differentiating the denominator.
For a gated product \(\operatorname{SiLU}(x)\odot y\), the two
derivatives are diagonal with entries
\(\sigma(x)(1+x(1-\sigma(x)))y\) and \(x\sigma(x)\), respectively,
where \(\sigma\) is logistic. Compose the residual derivatives and
differentiate the positive entrywise power by
\(m_0 b^{m_0-1}\dd b\) at fixed exponent \(m_0\). The attention
factor is the key-value covariance of Section~\ref{sec:response}.
Project each Gram adjoint by \(\Pi\) and keep its full matrix
coordinates, which preserve the Frobenius inner product.

Compute \(q_i=B_i(H_i W)\) in vocabulary coordinates. For
\(F=I\) or \(F=F_i\), cyclicity gives
\[
 \tr(\cJ_i\T F\cJ_i)=\tr((B_i\T F B_i)(H_iH_i\T)).
\]
For \(F_i\) use the covariance of the rows of \(B_i\) under
\(p_i\), avoiding a vocabulary-square array. A separate forward
check differentiates the Gram-to-head map along \(W\), inserts
the resulting tangent only in that head's output block, and
differentiates the suffix before applying the centered vocabulary
readout. The per-call energies and inner products of panel means
suffice for the fixed-vector summary in Section~\ref{sec:pilot-transfer}.
The files \path{pilot/output_fit.py} and \path{pilot/check_outputs.py}
give the two calculations and offline checks.

\smallskip\noindent\emph{Averaging maps and fixing an output axis.}
For~\eqref{eq:fixed-map} use the same centered-readout Cholesky
factor \(L\) across both panels in one checkpoint. Replace
\(m^{-1/2}W_cS_iH_i\) by \(LS_iH_i\) before summing. The identity
\(L\T L=W_c\T W_c/m\) preserves every cross-call inner product.
Dropping a different orthonormal factor on each call would preserve
the right Gram but could change the norm of the mean.

At the primary validation \(W\), form the leading uncentered
output axis \(y\) from the vectors \(q_i\) on validation or test.
For unit \(y\) the optimal scalar on test call \(i\) is \(y\T q_i\)
by orthogonal projection. The resulting gain
\(\sum_{i\in{\rm test}}(y\T q_i)^2/\sum_{i\in{\rm test}}e_i\)
had medians \(1.91\%\) and \(15.22\%\), respectively. Both diagnostics
use test responses to fit those scalars.

\smallskip\noindent\emph{Refining the projection bound.}
For a tensor of price below two bits on the unit triangle,
Lemma~\ref{lem:price-cut} bounds each input support dimension
by three. In the notation of~\eqref{eq:power-cut}, suppose \(\cL\) has a
simple positive eigenvalue \(\lambda\) with a symmetric positive
semidefinite eigenmatrix \(Z\), \(\nf Z=1\). Assume all other
eigenvalues have magnitude at most \(\beta<\lambda\). Write
\(z_1\ge z_2\ge z_3\) for the three largest eigenvalues of \(Z\).
We obtain
\begin{equation}\label{eq:refined-cut}
\begin{aligned}
 \kappa&=\max\{(z_1+z_2+z_3)^2,\ (z_1+z_2)^2+z_1^2\},\\
 G(T)&\le\tfrac12\{3\beta+(\lambda-\beta)\kappa\}.
\end{aligned}
\end{equation}
For the four blocks of \(P\) set \(B(P)_{ab}=\ip{Z}{P_{ab}}_{\rm F}\).
This matrix is symmetric. Rotate the two-dimensional factor to
diagonalize \(B(P)\) and use an eigenbasis of \(Z\) in the feature
factor. The two diagonal entries become \(\sum_j z_j p_{aj}\),
where \(p_{aj}\in[0,1]\) are diagonal entries of the transformed
projection with total at most three. The sum of the two squared
entries is convex in these variables and attains a maximum at an
extreme point. Such a point is binary. Two fractional entries could
be perturbed oppositely, and one fractional entry alone leaves
slack in the integer sum constraint. Since all \(z_j\ge0\),
allocating three ones as \(3+0\) or \(2+1\) gives
\(\nf{B(P)}^2\le\kappa\), and likewise for \(Q\).

Subtract \((\lambda-\beta)Z\ip{Z}{\cdot}_{\rm F}\) from \(\cL\).
The remainder has norm at most \(\beta\) by self-adjointness.
In the pairing of the two projections it contributes at most
\(3\beta\), while the removed term contributes at most
\((\lambda-\beta)\nf{B(P)}\nf{B(Q)}\).
The factor \(1/2\) in~\eqref{eq:input-cut} gives~\eqref{eq:refined-cut}.

\smallskip\noindent\emph{The closest reduced comparison.}
We computed the power and eigenmatrix bounds only where the first
bound failed to separate both fits. This occurred in model 3, head 1
on each test panel. Table~\ref{tab:reduced-bounds} reports percentages of squared test energy.
\begin{center}\small
\begin{localtable}
\caption{Retention bounds for model 3, head 1.}\label{tab:reduced-bounds}
\begin{tabular*}{\linewidth}{@{\extracolsep{\fill}}rrrrrr@{}}
\toprule
Fit calls&Test calls&Retained \(R\)&\eqref{eq:input-cut}&\eqref{eq:power-cut}&\eqref{eq:refined-cut}\\
\midrule
64&64&55.0616&62.1362&53.2337&51.5914\\
59&58&51.1147&61.4210&52.6139&51.0650\\
\bottomrule
\end{tabular*}
\end{localtable}
\end{center}
For the 58-call panel a symmetric eigensolve gave
\(\lambda\simeq0.3463466\), \(\beta\simeq0.3143506\).
With the sign chosen for positive trace, \(Z\) had leading
eigenvalues \(0.89121,0.39383,0.22312\) and smallest eigenvalue
\(4.52\cdot10^{-7}\), giving \(\kappa\simeq2.4455722\).
These spectral checks and the resulting narrow margin in
Section~\ref{sec:pilot-transfer} are post hoc binary64 estimates.
The programs \path{pilot/article_panels.py} and
\path{pilot/check_panels.py} compute and summarize the measurements.

\smallskip\noindent\phantomsection\label{par:fixed-rows}\emph{An exact comparison for two fixed arrays.}
For model 3, head 1, freeze the 64 compressed test rows per
call, unpacked as symmetric binary64 matrices in Frobenius
coordinates. Write \(F\) for their concatenation, with 58 or
64 calls in primary order. Here the target is the exact
rowwise projection \(\Pi F\), normalized globally. We compare
a nearby exact rank-two direction from each validation fit with
all tensors priced strictly below two bits as in
Section~\ref{sec:compression}. The data in \path{pilot/certificate/}
start after differentiation and orthogonal compression. The
certificate does not enclose the real decoder, upstream rounding
or the compression step.

Regenerate the rows with \path{pilot/extract_rows.py} using a
single thread. Before starting Python set the environment variables
\texttt{OPENBLAS\_NUM\_THREADS}, \texttt{MKL\_NUM\_THREADS}
and \texttt{OMP\_NUM\_THREADS} to one.
A change in summation order can alter the binary64 entries while
leaving the rounded integers unchanged. The verifier first checks
the SHA-256 digest of the full unpacked array in little-endian
row-major order, then the digests of the two rounded arrays.
A different input array requires its own certificate.

\smallskip\noindent\emph{Rounding the rows.}
Flatten each row in row-major order. Set
\(A=\operatorname{round}(2^{60}F)\) with nearest-even ties and
\(D_0=\nf A^2\). The integer energies \(D_0\) are
\(3044152980428887\) and \(3482690367686663\), respectively.
The projected rounding error is orthogonal to the discarded
constant component of \(A\), of norm \(|\sum_j A_{ij}|/64\)
in row \(i\). Each entry incurs error at most \(1/2\).
For nonzero \(X,Y\), adding and subtracting \(Y/\nf X\) bounds
the distance after normalization by \(2\nf{X-Y}/\nf X\). With
\(X=A,\ Y=2^{60}\Pi F\) this gives
\[
 \nf{\frac{A}{\nf A}-\frac{\Pi F}{\nf{\Pi F}}}
 \le\frac{2}{\sqrt{D_0}}
 \left(\frac{\#A}{4}+\frac1{4096}\sum_i\Big(\sum_j A_{ij}\Big)^2\right)^{1/2}
 <\frac1{6000},
\]
where \(\#A\) counts entries and the last check uses squared
integers after clearing denominators. It also ensures \(Y\ne0\).
Passing to slices \(I_2\otimes F_i/\sqrt2\) preserves the distance.
For any orthogonal projection the difference of squared norms
is bounded by twice this distance, by factoring the difference
of squares. Allow \(1/3000\) separately for the best gain on
each pair of supports and for the chosen input direction with
its output recomputed.

\smallskip\noindent\emph{Verifying the form bounds.}
Rounding preserves symmetry but can destroy centering.
The proof of~\eqref{eq:support-split} uses only symmetric
rows and unit total energy. It therefore applies directly to
\(A/\nf A\). Reshuffle \(A\T A\) as in Section~\ref{sec:compression} to obtain
\(M=D_0\cL\) for these normalized rows. For symmetric
integer \(H\) put \(Z=H/\sqrt{D_0}\), \(z=\operatorname{vec}H\).
With \(a_0=a-10^{-4},\ b_0=b-10^{-4}\), form
\[
 \lfloor a_0D_0\rfloor I+zz\T-M,\qquad
 \lfloor b_0D_0\rfloor I+M .
\]
From each subtract \(LL\T\) for its own integer factor \(L\)
proposed by rounding a Cholesky factor. Each symmetric residual
has maximum absolute row sum below \(1.20\cdot10^{-5}D_0\).
This bounds its spectral norm, so the slack proves both form
inequalities of~\eqref{eq:support-split}. The integer Gram kernel
sums at most 4,096 products of factors of magnitude below \(2^{25}\),
hence every partial sum fits in signed 64 bits. Corresponding
row sums of absolute residuals use entries below \(2^{48}\).

For cap \(j\), fraction-free elimination on \(u_jI\pm H\)
verifies nonzero leading minors and at most \(j-1\) negative
pivots in total. Indeed each pivot is a ratio of consecutive
leading minors starting with minor one, and symmetric elimination
preserves inertia by congruence. This counts the eigenvalues
outside \([-u_j,u_j]\). Thus \(u_j/\lfloor\sqrt{D_0}\rfloor\)
bounds \(\sigma_j(Z)\). Bisect a longest edge until all vertex
pairs for a word give \(K<0.506\) or \(K<0.513\) on the 58-
or 64-call arrays, respectively. Both subdivisions have maximum
depth two. We round the upper bounds in Table~\ref{tab:row-subdivision} upward. The achieved
fractions are rounded to nearest before the error allowances.
\begin{center}\small
\begin{localtable}
\caption{Subdivision bounds on the frozen response arrays.}\label{tab:row-subdivision}
\begin{tabular*}{.96\linewidth}{@{\extracolsep{\fill}}rrrrr@{}}
\toprule
Test calls&\((a,b)\)&Leaves&Cheaper upper&Rank-two gain\\
\midrule
58&\((0.2449,0.3146)\)&56&0.5051890&0.5111473\\
64&\((0.2615,0.3190)\)&48&0.5116422&0.5506162\\
\bottomrule
\end{tabular*}
\end{localtable}
\end{center}

\smallskip\noindent\emph{An exactly centered direction.}
From each validation fit take the two largest eigenpairs in
absolute value. Round the eigenvectors and signed eigenvalues
after scaling each by \(2^{30}\), obtaining integer columns \(B\)
and diagonal \(T\). With \(h=B\T\one\), define
\begin{equation}\label{eq:integer-direction}
 C_0=(h\T h)^2T-(h\T T h)hh\T,\quad W_0=BC_0B\T,\quad
 h\T C_0h=0 .
\end{equation}
The last equality follows by expansion. Both pairs have
\(\det(B\T B)>0,\ \det C_0\ne0\), so \(W_0\in\cV\) has rank
two. We can also bound the distance to the stored fit exactly.
Write that binary64 array as \(W_{\rm fit}=X/b\), with \(X\)
integral and \(b>0\) a common power of two. Set \(L=W_0\),
\(S=\nf L^2>0,\ A_X=\nf X^2,\ P_X=\ip X L_{\rm F}\).
Expanding the two squares gives
\[
 \delta^2=\min_{\sigma=\pm1}\nf{W_{\rm fit}-\sigma L/\sqrt S}^{\,2}
 = A_X/b^2+1-2|P_X|/(b\sqrt S).
\]
For \(e=u/v\) with integers \(0<u<v\), the condition
\(\delta<e\) is \(2b|P_X|>\sqrt S[A_X+(1-e^2)b^2]\).
The bracket is positive. Squaring and clearing denominators gives
\begin{equation}\label{eq:fit-distance}
 \delta<e\quad\Longleftrightarrow\quad
 (2bP_X v^2)^2>S[A_Xv^2+(v^2-u^2)b^2]^2 .
\end{equation}
Applying the integer test at both endpoints gives the enclosures in Table~\ref{tab:fit-distances}. Both fits pass the strict test at \(e=31/10^{10}\).
\begin{center}\small
\begin{localtable}
\caption{Distance to the exact rank-two representatives.}\label{tab:fit-distances}
\begin{tabular*}{.91\linewidth}{@{\extracolsep{\fill}}rrrc@{}}
\toprule
Fit/test calls & Fit key & \(b\) & Interval for \(10^9\delta\)\\
\midrule
59/58 & \texttt{w59} & \(2^{70}\) & \([3.0397792106,3.0397792107)\)\\
64/64 & \texttt{w64} & \(2^{74}\) & \([2.9596806401,2.9596806402)\)\\
\bottomrule
\end{tabular*}
\end{localtable}
\end{center}
Only the exact candidate enters the gain and price certificate.
For \(w=\operatorname{vec}W_0\) its rounded-data gain equals
\(\nrm{Aw}_2^2/(D_0 w\T w)\), computed with arbitrary precision
integers. The lower bound stays positive after perturbation, so
the output is nonzero. Since \(I_2\otimes W_0\) has rank four,
the single-output model costs exactly two bits at unit separation.

The strict inequalities in Table~\ref{tab:certified-gaps} for the projected frozen data include both allowances. Gaps are in percentage points.
\begin{center}\small
\begin{localtable}
\caption{Certified margins over tensors below two bits.}\label{tab:certified-gaps}
\begin{tabular*}{.94\linewidth}{@{\extracolsep{\fill}}rrrr@{}}
\toprule
Fit/test calls&Two-bit gain&Below two bits&Gap\\
\midrule
59/58&\(>51.08139\%\)&\(<50.55224\%\)&\(>0.529\)\\
64/64&\(>55.02828\%\)&\(<51.19755\%\)&\(>3.830\)\\
\bottomrule
\end{tabular*}
\end{localtable}
\end{center}
The verifier \path{pilot/certify_rows.py} checks these comparisons
as rationals from archived integer witnesses. They concern this
head and these arrays. On offset 8 for model 3, head 5 a cheaper
test-fitted tensor retained \(47.51\%\) against \(46.92\%\) for
the transferred direction (Section~\ref{sec:pilot-transfer}).

\smallskip\noindent\phantomsection\label{par:exact-directions}\emph{Exact rank and nearby directions.}
The preceding gain certificate uses the particular integer
candidates in~\eqref{eq:integer-direction}. Here we ask a
different question about the arrays themselves. The file
\path{pilot/directions64.npy} records the dense binary64 plane
projections from the 64 validation calls in model and head
order. The verifier \path{pilot/check_ranks.py} identifies the
array by its digest. A reconstruction from the validation data
matched all 70 matrices byte for byte in our environment.
An eigensolver change can affect the low bits.

For \(W_{\rm fp}=X/b\) as above put \(Y=X+X\T\). With \(d=64\)
and \(\nf E=1\), exact projection gives
\[
 \Pi W_{\rm fp}
 =\frac{4096Y-(\sum_{ij}Y_{ij})\one\one\T}{8192b}.
\]
Row elimination modulo \(1{,}000{,}003\) and column elimination
modulo \(65{,}521\) gave rank 64 for both matrices in every
case. These primes are odd, so the denominators are units.
An invertible reduction implies a nonzero determinant over the
rationals and hence over the reals. Each modular update with
reduced factors has magnitude below the square of the prime,
within signed 64-bit range. For the two fits in
\path{pilot/certificate/fits.npz} the raw and projected
determinants modulo the first prime are \((257087,945154)\)
for \texttt{w59} and \((492413,321085)\) for \texttt{w64}.
The latter fit is also the primary direction for model 3, head 1.

We constructed two nearby representatives \(W_\star=L/\nf L\)
per array using arbitrary-precision integers. First select a
principal pair \(I\) maximizing \(|\det Y_{II}|\), breaking
ties lexicographically. Let \(U=Y_{:,I}\),
\(B=\operatorname{adj}(Y_{II})\), \(h=U\T\one\). For \(h\ne0\)
put
\begin{equation}\label{eq:centered-core}
 K=(h\T h)^2 B-(h\T B h)hh\T,\qquad L=UKU\T .
\end{equation}
For \(h=0\) take \(K=B\). In both cases \(h\T K h=0\)
by expansion, so the symmetric \(L\) has zero total sum.
Both \(Y_{II}\) and \(K\) were invertible in every case.
Consequently \(U\T\) is onto and \(U\) is injective,
giving \(\rank L=2\).

For the second construction select the pair by the same rule
in \(X\) itself, take \(U=X_{:,I}\) and form the rational
projector \(P=U(U\T U)^{-1}U\T\). Start with \(PYP\) and
subtract its component along \(PEP\) when \(PEP\ne0\).
Clear denominators to get \(L\). Its columns lie in the chosen
plane. The verifier checks symmetry, zero total sum and a
nonzero minor of order two for each construction. Both pass
the strict signed distance test~\eqref{eq:fit-distance} at
\(u=1,\ v=5\cdot10^{14}\) for all 70 primary arrays and the
two stored fits. Replacing a candidate in the preceding gain
certificate would require checking its gain again. The common
integer comparison is implemented
in \path{pilot/exact_fit.py}. These witnesses need not coincide
with the output of an exact eigensolver.

For a fixed nonzero response map \(\cJ\), the operator
\(T=\cJ\Pi/\nf{\cJ}\) has norm at most one, since \(\Pi\)
is orthogonal and the operator norm is bounded by the Frobenius
norm. After choosing the nearer sign, the two output norms
differ by at most \(\delta\) and sum to at most \(2+\delta\).
Factoring their difference of squares gives
\begin{equation}\label{eq:retention-error}
 \left|\nrm{TW_{\rm fp}}_2^2-\nrm{TW_\star}_2^2\right|
 \le \delta(2+\delta)<4.1\cdot10^{-15}.
\end{equation}
The compressed calculation uses the coordinates of
\(\Pi W_{\rm fp}\), with the all-ones direction removed after
symmetrization. Equation~\eqref{eq:retention-error} applies to
this projection before any further normalization, for a fixed
nonzero map. Direct forward differentiation along the dense
stored array \(W_{\rm fp}\) provides a separate numerical check.
Initial row centering kills \(E\), but a skew component \(B\)
can survive since \(BC\) need not vanish. A derivative on
\(\cV\) alone cannot control this component. Indeed, adding
\(M\mapsto\langle B,M\rangle_F v\) to a linear extension leaves
its values on \(\cV\) fixed and changes its value at \(B\) by
\(\nf B^2v\) for any output vector \(v\). The estimate excludes
errors in fitting, differentiation and numerical compression.

\smallskip\noindent\emph{Eight offsets within each article.}
Keep the 64-call validation fit and index each test article's eight
sampled targets in increasing order. Each panel uses one index in
all articles and the input \([t-128,t)\) at target \(t\). The 464
contexts are distinct, with 400 beyond the primary panel and
\(464\cdot70=32{,}480\) head--call pairs. Panel 1 reproduces
the 64/58 comparison. Every eighth target is at least 131 tokens
after that article's last primary target. The windows on panel 8
are disjoint from the primary windows but the articles are shared.

\begin{center}\small
\begin{localtable}
\caption{Retention across eight target offsets per article.}\label{tab:offset-retention}
\begin{tabular*}{\linewidth}{@{\extracolsep{\fill}}lrrrrrrrr@{}}
\toprule
\thh{Offset order}&1&2&3&4&5&6&7&8\\
\midrule
Head median (\%)&87.38&87.71&87.19&87.62&87.61&86.92&87.27&87.40\\
Head minimum (\%)&51.17&60.27&57.05&60.26&47.25&57.96&55.82&46.92\\
Head at minimum&1&13&13&5&13&5&5&5\\
Above half (of 70)&70&70&70&70&69&70&70&69\\
\bottomrule
\end{tabular*}
\end{localtable}
\end{center}
All minima in Table~\ref{tab:offset-retention} occur in model 3. Summing energies within head over
all 464 calls before taking ratios gives median \(87.69\%\)
and minimum \(59.98\%\). For model 3, head 5 on panel 8, the
largest call supplies \(34.12\%\) of total energy and retains
\(30.60\%\) of its own. Removing it raises the fraction to
\(55.38\%\). Giving the 58 call fractions equal weight instead gives
\(66.19\%\). These summaries describe this finite set of prefixes.

\smallskip\noindent\emph{A rank-three competitor fitted on test.}
Use the unnormalized stacked differential \(\cJ\) of one head on
a fixed test panel and the output flattening \(A\) of its half
mixed derivative, with \(\nu=2\). By Theorem~\ref{thm:bottleneck},
\(\nf A^2=2\nf{\cJ}^2\). Reshape a leading unit right singular
direction of \(\cJ\) as \(V=\sum_j\theta_j u_j u_j\T\), ordering
the eigenvalues by decreasing absolute value. For
\(\theta_1\theta_2\ne0\) put \(B_j=\theta_j u_j u_j\T\) and set
\[
 s_0^2=2\theta_1^2+\theta_2^2,\qquad
 B=\frac{\diag(B_1+B_2,B_1)}{s_0},\qquad
 y=A\operatorname{vec}B,\qquad s_0>0 .
\]
The two blocks have ranks two and one. Orthogonality gives
\(\nf B=1\). For \(y\ne0\) the single-output tensor
\(T=y(\operatorname{vec}B)\T\) is equivalent by local changes of
basis on its supports to a wire of rank three. It costs \(\lb3\)
at unit input separation. The two blocks can differ because the
comparison covers arbitrary bilinear coefficients. Least squares
for fixed \(B\) gives this \(y\). The repeated blocks of \(A\)
sum the two diagonal blocks of \(B\), hence
\[
 G(T)=\frac{\nrm{A\operatorname{vec}B}_2^2}{\nf A^2}
     =\frac{\nrm{\cJ\Pi(2B_1+B_2)}_2^2}{2s_0^2\nf{\cJ}^2}
     \ge \frac{\sigma_1(\cJ)^2}{\nf{\cJ}^2}\,\frac{s_0^2}{2}.
\]
Indeed, the leading input coefficient before normalization is
\(\langle V,\Pi(2B_1+B_2)\rangle_F=s_0^2\) since \(V\in\cV\).
Keeping just this component yields the lower estimate.

The fractions below use binary64 blocks. For the two fits
on offsets 5 and 8 in \path{pilot/witnesses3.npz}, all four
stored blocks have exact rank 64 by the two modular checks
on p.~\pageref{par:exact-directions}. For each symmetric block
\(M\) choose a principal minor of largest absolute determinant,
of order two in the first block and one in the second. With
index set \(I\) replace the block by
\(M_{:,I}M_{II}^{-1}M_{I,:}\). This has rank at most
\(|I|\) and retains the invertible principal submatrix, so
the two new ranks add to three. Clear a common denominator
and normalize the blocks jointly. The signed distance test
\eqref{eq:fit-distance} on the stacked entries gives
\(\delta<2\cdot10^{-15}\) for each fit. The price \(\lb3\)
applies to an exact rank-three coefficient with nonzero output. Table~\ref{tab:offset-competitor} compares both validation fits with the competitor fitted on test.

\begin{center}\small
\begin{localtable}
\caption{Transferred fits and a rank-three fit on test.}\label{tab:offset-competitor}
\begin{tabular*}{\linewidth}{@{\extracolsep{\fill}}lrrr@{}}
\toprule
\thh{Model 3}&\thh{Fit on 64}&\thh{Rank three on test}&\thh{Refit on 59}\\
\midrule
Panel 5, head 13&47.25366\%&42.68070\%&47.55783\%\\
Panel 8, head 5&46.92418\%&47.51385\%&48.66966\%\\
\bottomrule
\end{tabular*}
\end{localtable}
\end{center}
On panel 8 the leading fraction is \(0.63404638\) and
\((\theta_1,\theta_2)\simeq(-0.71049427,0.69930761)\) up to
overall sign. The lower estimate \(47.5102\%\) already exceeds
the measured \(46.9242\%\). The gain of the fitted competitor
exceeds that of the primary direction by \(0.58967\) percentage
points. Both \(V\) and \(y\) use the test response. A single admissible
competitor suffices to refute a uniform ordering over panels.
This example provides no procedure to predict the response in advance.

\smallskip\noindent\emph{Replacing one prefix while keeping all inputs fixed.}
In model 3, head 5, keep the two validation directions \(W_{64}\)
and \(W_{59}\) and the coefficient \(B\) selected on the original
panel 8. In test article 5 replace target 3325 by 3080 (order 4).
Articles and positions start at zero, orders at one. Each input
uses the 128 tokens strictly before its target. The other 57
prefixes are unchanged. Recompute every output on its prefix.
For diagonal blocks \(C_1,C_2\) of the normalized \(B\), the
two-copy energy is twice the single-copy energy \(e_i=\nf{\cJ_i}^2\).
On a common denominator \(\sum_i e_i\) use numerators
\[
 n_i(W)=\nrm{\cJ_i W}_2^2,\qquad
 n_i(B)=\nrm{\cJ_i\Pi((C_1+C_2)/\sqrt2)}_2^2 .
\]
The projection evaluates the response. The priced coefficient
remains \(B\) in both rows of Table~\ref{tab:offset-replacement}.
\begin{center}\small
\begin{localtable}
\caption{Replacing one target in model 3, head 5.}\label{tab:offset-replacement}
\begin{tabular*}{.94\linewidth}{@{\extracolsep{\fill}}lrrr@{}}
\toprule
\thh{Test panel}&\(W_{64}\)&\(W_{59}\)&\(B\)\\
\midrule
Original panel 8&46.92418\%&48.66966\%&47.51385\%\\
One target replaced&43.86449\%&45.79176\%&48.29374\%\\
\bottomrule
\end{tabular*}
\end{localtable}
\end{center}
Divide each difference \(n_i(W_{59})-n_i(B)\) by the original
total energy. The lead of \(1.15581\) percentage points loses
\(0.06539\) points from the old call and receives \(-3.87288\)
from the new one. The sign has already reversed. Dividing by
the ratio \(1.11211\) of new to original energy gives a margin
of \(-2.50\) points. Article 49, the largest contributor on the
original panel, is unchanged. The replacement was chosen after
examining test responses. It gives no estimate of the frequency
of reversals or of the optimum at the lower price.

The binary64 calculation in \path{pilot/offset_panels.py} compares
the numerator per call, divided by two, with a vocabulary-space
forward derivative along \(\Pi(2B_1+B_2)/(\sqrt2s_0)\), using
relative tolerance \(10^{-7}\) and zero absolute tolerance.
The two gain calculations agreed within \(10^{-14}\) absolute.
The directions and upstream states are shared. The estimates
have no interval guarantee. The offline check
\path{pilot/check_offsets.py} reconstructs the factors and energy
ratios from the archived measurements.

\smallskip\noindent\emph{Both inputs selected on validation.}
A separate sensitivity check uses model 1, head 3. Form the
binary64 approximations of the two-bit and rank-three
constructions from the same leading validation direction as in
Section~\ref{sec:pilot-transfer} and this section. For each of
58 articles choose one of eight sampled calls. Minimize the
sum of the two-bit numerators minus the sum of the rank-three
numerators, divided by the total energy of the selected calls.
This joint selection uses test responses and the 64-call fits. Both inputs then use that same panel with fresh
test outputs. They retain \(66.9987\%\) and \(70.4579\%\),
respectively. On the same panel, refitting both on the earliest
calls in the 59 validation articles gives \(64.2728\%\) and
\(68.2873\%\). Thus the rank-three input can win even when
both inputs use validation. The panel was selected on test.
The search in \path{pilot/check_offsets.py} does not estimate
how often this occurs on new articles.

\smallskip\noindent\emph{Operator and directional derivative means.}
We evaluated~\eqref{eq:prefix-gain} in binary64 on all 464 offset
calls per head, including the primary 64. We propagated each
perturbation through its own head, the concatenation and the
positionwise suffix into centered vocabulary coordinates.
All 14 mean operators enter the common base of the suffix.
For evaluation the same program computes native outputs that
the predictor need not use. It shares the prefix loader, earlier
states and validation directions with the other calculations.
This implementation supplies no timing comparison.

In \path{pilot/prefix_response.py}, the squared RMS norms of
the native directional outputs matched the archived projected
energies to relative discrepancy below \(2.29\cdot10^{-13}\)
over 32,480 pairs. The comparison uses relative tolerance \(10^{-9}\)
with zero absolute tolerance. For a second calculation on the primary
panel, let \(p\) be the attention law at the mean operators and
\(s=\tilde q\T\bar T_h K\T/\sqrt d\) the row of score derivatives.
In place of differentiating softmax by forward mode, take
\(\delta p_j=p_j(s_j-\sum_l p_ls_l)\) and propagate \(\delta p V\).
Using the same suffix routine, the two gains differed by less
than \(10^{-15}\) in absolute units. Holding the operator derivative
at \(\bar T_h\) but using native attention and the native suffix
base changed the gain by at most \(0.0069\) percentage points.

\smallskip\noindent\emph{How much can a scale recover?}
For a fixed head set \(y_i=\widehat q_i,\ N_i=\|q_i\|^2,\)
\(P_i=\|y_i\|^2,\ C_i=\langle q_i,y_i\rangle\) and
\(E_h=\sum_i e_i>0\), using the same vocabulary scaling throughout.
For \(P_i>0\) the numerator of the gain from \(s y_i\) is
\[
 N_i-\|q_i-sy_i\|^2=2sC_i-s^2P_i=C_i^2/P_i-P_i(s-s_i)^2,
 \qquad s_i=C_i/P_i .
\]
If \(P_i=0\), set \(s_i=0\) and interpret ratios with that
denominator as zero. Such a call contributes zero gain at any
scale. When all predictions vanish all scaled gains are zero.
Otherwise the best common scale is
\(\bar s=\sum_i C_i/\sum_i P_i\). Fit one signed scale per
head, one signed scale per call, or one nonnegative scale per
call, respectively. The last choice clips \(s_i\) at zero.
These fits use test responses and give
\[
 g_{\rm head}=\frac{(\sum_i C_i)^2}{E_h\sum_i P_i},\quad
 g_{\rm call}=\frac1{E_h}\sum_i\frac{C_i^2}{P_i},\quad
 g_+=\frac1{E_h}\sum_i\frac{\max(C_i,0)^2}{P_i}.
\]
Since \(\sum_i P_i(s_i-\bar s)=0\), expansion about \(\bar s\)
decomposes \(R-g\) into three nonnegative terms,
\begin{equation}\label{eq:scale-gaps}
\begin{aligned}
 E_h(g_{\rm head}-g)&=(\bar s-1)^2\sum_i P_i,\\
 E_h(g_{\rm call}-g_{\rm head})&=\sum_i P_i(s_i-\bar s)^2,\\
 E_h(R-g_{\rm call})&=\sum_i(N_i-C_i^2/P_i).
\end{aligned}
\end{equation}
The last line is the squared residual orthogonal to the predicted
direction, with the whole output left over at \(y_i=0\).
Every measured \(P_i\) and \(E_h\) was positive. On both panels
the discrepancies in the three normalized identities were below
\(10^{-12}\) in absolute gain. Table~\ref{tab:scale-pools} pools model 1's percentages with weights \(E_h\) after fitting the heads separately. The 464 calls include the primary 64.
\begin{center}\small
\begin{localtable}
\caption{Effect of fitting a response scale in model 1.}\label{tab:scale-pools}
\begin{tabular*}{.96\linewidth}{@{\extracolsep{\fill}}lrrrrrr@{}}
\toprule
Heads&Calls&\(R\)&\(g\)&\(g_{\rm head}\)&\(g_{\rm call}\)&\(g_+\)\\
\midrule
1&64&80.7033&31.6277&33.1718&75.1393&62.2605\\
4&64&85.3101&32.8259&33.0137&80.2393&64.4012\\
Pooled&64&84.5001&39.4194&39.6777&80.0959&66.6535\\
Pooled&464&84.1869&47.3187&48.3460&80.3637&73.1058\\
\bottomrule
\end{tabular*}
\end{localtable}
\end{center}
For the primary pool the three contributions in~\eqref{eq:scale-gaps}
are \(0.2583,40.4182,4.4042\) percentage points. All eight negative
inner products among the 4,480 primary pairs occurred in model 1.
Allowing sign changes raised its fitted per-call gain by 13.44 points.

\smallskip\noindent\emph{One additional derivative row.}
Two exploratory rules reuse the validation fit. Write \(G_i=f(A_i)\)
and \(U_i=\dd A(D_i)[W]\). Average \(A,U,G,T\) separately over
the original 64 validation calls. Keep all mean operators, but
for the active head replace the external tangent by
\[
 \widetilde T_i=\bar T+\dd f(\bar A)[P_j(U_i-\bar U)],
\]
where \(P_j\) retains only row \(j\). The rowwise generator
requires only that row of the Gram and \(W\). Choose the
single-row alignment index of Section~\ref{sec:pilot-transfer}
or maximize the validation sum of squared Frobenius norms of
the correction. Take the first maximizing row in either rule.
Recompute attention and the suffix as in~\eqref{eq:prefix-gain}.
The variation rule improved 60 of
70 heads on the primary panel, with median paired gain change
\(+0.099\) percentage points. Model 1's pooled change was
\(-0.045\) points. Both rules were devised after inspecting
the results. They reuse articles and decoder states. The analytic readout derivative in \path{pilot/row_response.py}
was checked against a directional derivative at the mean.
Across 32,480 pairs, the native projected energy and baseline
loss each agreed with the prefix archive to within
\(3.65\cdot10^{-13}e_i\). The pilot guide gives the row choices
and both panels. We did not measure the added inference cost.

\smallskip\noindent\phantomsection\label{par:readout-entry}\emph{Which factor changes the tangent?}
We devised this diagnostic after observing the pooled loss in
model 1. For the validation direction \(W\), write \(A_i=A(D_i)\),
\(U_i=\dd A(D_i)[W]\), and use \(W_A,b_W,a,P\) from
\eqref{eq:alm} and Section~\ref{sec:inference}. The chain rule gives
\[
\begin{aligned}
 y_i&=W_A A_i+b_W, & J_i&=W_A U_i,\\
 F_i&=P\odot(\psi(y_i)+10^{-9})^{P-1}\odot\psi'(y_i),
 & T_i&=a(F_i\odot J_i).
\end{aligned}
\]
Here powers and scalar additions act entrywise, and \(J_i\)
is an internal factor distinct from \(\cJ_i\). Average \(T,F,J\)
separately over the 64 primary validation calls. For a matrix
unit \(E_{\ell k}\) consider the correction
\(\Delta_i=a[E_{\ell k}\odot(F_i-\bar F)\odot\bar J]\).
Only column \(k\) changes, by \(a_{:\ell}(F_i-\bar F)_{\ell k}
\bar J_{\ell k}\). Thus
\begin{equation}\label{eq:entry-score}
 \sum_{i\in{\rm val}}\nf{\Delta_i}^2
 =\nrm{a_{:\ell}}_2^2\,\bar J_{\ell k}^{\,2}
   \sum_{i\in{\rm val}}(F_i-\bar F)_{\ell k}^2 .
\end{equation}
For each head take the first maximizer in row-major order and
predict with \(\bar T+\Delta_i\). This selection uses validation
operator coordinates alone. The preactivation still combines
generator rows. Keep all 14 validation mean operators and
recompute attention and suffix factors in~\eqref{eq:prefix-gain}.

As controls, separately choose one scalar entry \(x_i\) of
\(D_i,A_i\) or \(U_i\) per head. On validation fit
\(\bar T+(x_i-\bar x)M\) by least squares in Frobenius norm.
The slope is \(\sum_i(x_i-\bar x)(T_i-\bar T)/\sum_i(x_i-\bar x)^2\),
or zero for a constant feature. Choose the smallest residual sum
of squares with the same ordering for ties. Table~\ref{tab:readout-controls} gives
model 1's binary64 gains in percent, pooling energy over all 14
heads. The 464 test calls include the primary 64.
\begin{center}\small
\begin{localtable}
\caption{Pooled gains for alternative tangents in model 1.}\label{tab:readout-controls}
\begin{tabular*}{.96\linewidth}{@{\extracolsep{\fill}}lrr@{}}
\toprule
Tangent at mean operators&64 calls&464 calls\\
\midrule
Validation mean \(\bar T\)&39.4194&47.3187\\
Product \(a(\bar F\odot\bar J)\)&39.5243&47.4995\\
Refresh \(J_i\) only in the product&39.5661&48.3544\\
Refresh \(F_i\) only in the product&83.9096&83.4855\\
One selected entry added to \(\bar T\)&83.9075&83.4743\\
Native tangent \(T_i\)&84.5000&84.1868\\
Linear control from \(D_i\)&40.2327&47.9500\\
Linear control from \(A_i\)&28.2558&42.4502\\
Linear control from \(U_i\)&32.0755&41.3339\\
\bottomrule
\end{tabular*}
\end{localtable}
\end{center}
Heads 1 and 4 chose \((40,4)\) and \((57,4)\), counting from
one. Their primary gains rose from \(31.63\%\) and \(32.83\%\)
to \(80.49\%\) and \(84.70\%\). Both selected preactivations
had \(|y|<3\cdot10^{-4}\) on this panel. They were positive on
1 and 52 calls, respectively. The exponents were approximately
\(0.04492,-0.04359\). For logistic \(\sigma\),
\(\psi'(y)=y\sigma(y)[2+y(1-\sigma(y))]\) changes sign at
zero. A negative power of the small positive base in \(F_i\)
can amplify this change.

In models 2--5 the one-entry rule changed each primary pooled
gain by less than \(0.00001\) percentage points. Refreshing
\(J_i\) alone in the product nearly matched the native tangent
there. Across all 70 heads the primary median moved from
\(86.3700\%\) to \(86.3738\%\). In \path{pilot/readout_response.py}
we compared \(T_i\) with forward differentiation. Across 32,480
head and call pairs the projected energy and baseline loss agreed
with the prefix archive within \(3.65\cdot10^{-13}e_i\) and
\(4.90\cdot10^{-14}e_i\), respectively. These exploratory checks
reuse the same articles and models. The inference cost and
prediction on independent checkpoints remain unmeasured.

\smallskip\noindent\phantomsection\label{par:length-transfer}\emph{Calibration length and test length.}
We held the test and validation targets fixed and varied the
number of tokens immediately preceding each target. Each call
restarts rotary positions at zero and recomputes all layers.
Even at length 67 the 66 earlier rows allow at least two null
directions. Throughout, \(W_h\) is the binary64 plane projection from
the 64 validation calls of length 128. For each calibration length
we reestimated \(\bar G,\bar T,\bar F,\bar J\) and the first
maximizer in~\eqref{eq:entry-score} on all 64 validation targets.
The mean tangent rule uses \(\bar T\). The \emph{post hoc}
one-entry update uses \(\bar T+\Delta_i\). Both use fresh
attention and suffix factors.

First use the 128-token calibration without rescaling the tangent. For each test length \(L\),
sum over the 64 calls within each head before taking medians
over the 70 heads. In Table~\ref{tab:length-transfer}, energy \(E_h=\sum_i e_i\) uses squared centered vocabulary RMS units. The next three columns give
median percentages for retention and gains. Mean and entry
denote the mean tangent and one-entry rules. The last two
columns count heads with negative gain in~\eqref{eq:prefix-gain}.
\begin{center}\small
\setlength{\tabcolsep}{2.5pt}
\begin{localtable}
\caption{Unscaled transfer from 128 tokens with rotary positions
restarting at zero on each call.}\label{tab:length-transfer}
\begin{tabular*}{\linewidth}{@{\extracolsep{\fill}}rrrrrrr@{}}
\toprule
\(L\)&Median \(E_h\)&\(R\)&Mean \(g\)&Entry \(g\)&Mean \(<0\)&Entry \(<0\)\\
\midrule
67&\(3.25\cdot10^{-19}\)&85.33&75.76&75.76&0&0\\
128&\(2.28\cdot10^{-19}\)&87.21&86.37&86.37&0&0\\
256&\(1.07\cdot10^{-19}\)&87.81&62.91&62.91&0&0\\
512&\(4.71\cdot10^{-20}\)&88.69&\(-72.05\)&\(-71.81\)&69&70\\
1,024&\(2.34\cdot10^{-20}\)&89.73&\(-580.38\)&\(-587.97\)&70&70\\
\bottomrule
\end{tabular*}
\end{localtable}
\end{center}
At 512 tokens the unscaled mean tangent lost to zero on 69 of
70 heads and the \emph{post hoc} update on all 70.
The negative counts were unchanged on the first 58 test calls,
one per article, without refitting. Even the largest one-entry
gain at length 512 was \(-7.36\%\). The native projection can
retain almost all of a small response while the predicted output
has the wrong scale. The gain has no finite lower bound.

Table~\ref{tab:length-grid} gives median gains in percent for the post hoc one-entry update.
Rows give calibration length and columns give test length.
The direction and the native denominator stay fixed down
each column.
\begin{center}\small
\begin{localtable}
\caption{Median gains for the unscaled \emph{post hoc} one-entry update.}\label{tab:length-grid}
\begin{tabular*}{.97\linewidth}{@{\extracolsep{\fill}}rrrrrr@{}}
\toprule
Calibration&\multicolumn{5}{c@{}}{Test prefix length in tokens}\\
\cmidrule(l){2-6}
Tokens&67&128&256&512&1,024\\
\midrule
67&\textbf{84.21}&65.39&\(-40.38\)&\(-430.67\)&\(-1{,}656.16\)\\
128&75.76&\textbf{86.37}&62.91&\(-71.81\)&\(-587.97\)\\
256&59.09&76.97&\textbf{86.60}&59.27&\(-107.53\)\\
512&42.36&58.07&76.32&\textbf{88.25}&53.02\\
1,024&27.85&40.80&56.47&75.25&\textbf{88.66}\\
\bottomrule
\end{tabular*}
\end{localtable}
\end{center}
Among these five unscaled calibrations, matching lengths gave
the highest one-entry gain in all 350
head and test-length pairs. The smallest advantage over the
next best length was 3.05 percentage points. The corresponding
diagonal for the mean rule was \(84.21,86.37,86.60,88.07,88.38\)
percent. That rule favored matching lengths in 349 pairs.
For model 1, head 4 at length 256, calibration at 128 gave
\(42.08\%\) against \(41.83\%\) at 256. Pooled by energy in
model 1 at test length 512, \(R\) was \(84.95\%\).
Calibration at 128 gave \(-23.00\%\) for the mean and
\(-75.28\%\) for the entry rule. Calibrating the entry rule at
512 gave \(84.63\%\).

\smallskip\noindent\emph{A scale diagnostic.}
Write \(\rho_\eps\) for the first row normalization and
\(G_\eps\) for the operator with first floor \(\eps\).
For \(c>0\), factoring \(c\) out of the denominator gives
\[
 \rho_\eps(cD)=\rho_{\eps/c^2}(D),\qquad
 \dd G_\eps(cD)[W]=c^{-1}\dd G_{\eps/c^2}(D)[W].
\]
For the second identity differentiate the composition at
\(c(D+tW)\), keeping all other floors fixed. Changing length
also changes earlier hidden states, so the Gram need not scale
with length. For each head stack the test outputs
\(q_i\) and predictions \(y_i\) as \(q,y\). Put \(c=\ip qy\)
and \(p=\nrm y_2^2\) in the same units as \(E_h\). For
\(E_h,p>0\), completing the square as in~\eqref{eq:scale-gaps}
gives the optimal signed multiplier and the sign at unit scale,
\begin{equation}\label{eq:gain-sign}
 g(s)=\frac{2sc-s^2p}{E_h},\qquad s_*=\frac cp,\qquad
 g(1)=\frac{p}{E_h}(2s_*-1)<0\ \Longleftrightarrow\ s_*<\tfrac12 .
\end{equation}
For \(s>0\), factoring the numerator as \(sp(2s_*-s)\)
gives \(g(s)>0\) exactly when \(s/2<c/p\). If \(p=0\), then
\(y=0\) and every multiplier gives zero gain. For \(p>0\) and
\(c\le0\), every positive multiplier gives negative gain.
For a finite nonempty set of heads with \(E_h,p_h>0\), taking
the most restrictive of the individual inequalities gives
\[
 \bigl(\forall h,\ g_h(s)>0\bigr)
 \quad\Longleftrightarrow\quad
 s<\min_h\frac{2c_h}{p_h}
 \qquad (s>0).
\]
Here \(c_h,p_h\) are the per-head values of \(c,p\). If the
minimum is positive, a minimizing head breaks even at that scale.
For positive prediction energy and nonzero error, the fraction of squared
directional prediction error removed by this fit is
\[
 \frac{\nrm{q-y}_2^2-\nrm{q-s_*y}_2^2}{\nrm{q-y}_2^2}
 =\frac{(p-c)^2}{p\,\nrm{q-y}_2^2}.
\]
Both \(s_*\) and this diagnostic use test responses.

For the \emph{post hoc} one-entry update calibrated at 128
tokens, Table~\ref{tab:length-scales} gives the range and median of \(s_*\),
the median cosine between \(q\) and \(y\), and the gain with
the fixed multiplier \(s_L=\sqrt{128/L}\). Each head uses the
same 64 test targets. We report the median of the 70 gains
and the number strictly below zero. A tie counts as neither
a loss nor an improvement.
\begin{center}\small
\begin{localtable}
\caption{Output scales and length correction for the one-entry update.}\label{tab:length-scales}
\begin{tabular*}{\linewidth}{@{\extracolsep{\fill}}rrrrrrr@{}}
\toprule
\thh{Test \(L\)}&\thh{Min \(s_*\)}&\thh{Median \(s_*\)}&\thh{Max \(s_*\)}&
\thh{Cosine}&\thh{Gain (\%)}&\thh{\(g(s_L)<0\)}\\
\midrule
67&1.30925&1.44463&1.73811&0.99453&83.58&0/70\\
128&0.92716&0.99474&1.06818&0.99597&86.37&0/70\\
256&0.52612&0.65497&0.72153&0.99669&86.05&0/70\\
512&0.25826&0.42516&0.49064&0.99760&85.47&0/70\\
1,024&0.11642&0.26043&0.31231&0.99833&77.05&3/70\\
\bottomrule
\end{tabular*}
\end{localtable}
\end{center}
At 512 tokens all 70 one-entry ratios lie strictly between
\(1/4\) and \(1/2\). Thus \(g(1)<0<g(1/2)\) on every head,
despite the high median cosine. Fitting one scale on test per
head removed a median \(99.725\%\) of the squared directional
prediction error and gave \(88.31\%\) median gain. The fixed
multiplier \(128/L\) gave \(72.48\%\).

The control \(\sqrt{128/512}=1/2\) uses only the two lengths.
We applied it after inspecting the unscaled gains. At fixed
\(W_h\), linearity in the external tangent scales the prediction
by the same factor. The mean tangent and one-entry update
each gave positive gain on every head, with respective medians
of \(84.65\%\) and \(85.47\%\). The corresponding medians after
512-token validation calibration were \(88.07\%\) and \(88.25\%\).

At 1,024 tokens the adjusted one-entry rule had median gain
\(77.05\%\). Gains were negative on model 2 heads 5 and 9
and model 4 head 10, where the loss was greatest
(\(-126.08\%\) gain). The adjusted mean tangent lost to zero
on the same three heads. For the one-entry rule the upper
endpoints for simultaneous improvement derived from~\eqref{eq:gain-sign}
round to \(0.51651\) at 512 tokens and \(0.23285\) at 1,024.
The fixed multiplier \(1/2\) lies below the first endpoint,
whereas \(1/\sqrt8\) exceeds the second. A high cosine cannot
prevent a loss when the predicted magnitude is too large.

With native tangents at the 128-token
mean operators the loss from \(R\) stayed below \(0.00006\)
percentage points at every length and head. That control
requires a fresh derivative.

The binary64 calculation in \path{pilot/length_response.py}
records the total and projected energies from the compressed
Jacobian on \(\cV\). For the inner product, prediction energy
and loss it uses the dense \(W_{\rm fp}\) as the generator
input tangent, factors the derivative through the readout and
differentiates attention in forward mode. For calibration at
128 and on the diagonal we also
differentiated the complete native generator and used the
explicit attention differential. The two squared losses
differed by less than \(1.9\cdot10^{-12}e_i\) per call and head.
For all pairs of lengths, \path{pilot/check_lengths.py}
checks the gain identity before aggregation. For each head and
call, \(2\ip{q_i}{y_i}-\nrm{y_i}_2^2\) agrees with
\(\nrm{q_i}_2^2-\nrm{q_i-y_i}_2^2\) to \(10^{-9}e_i\).
It checks target alignment
and the common 128-token measurements against the prefix and
readout arrays. The verifier \path{pilot/check_gains.py}
sums the archived binary64 statistics as exact dyadic rationals
over the 64 calls for each head. The two numerators give the
same sign in all \(5\times5\times2\times70=3{,}500\)
combinations of calibration length, test length, rule and
head. Their difference divided by \(E_h\) has magnitude
below \(7\cdot10^{-15}\). For both rules the verifier also
evaluates the half-scale gain at 512 tokens in rational arithmetic
and checks its sign against the strict threshold \(c/p>1/4\).
For the fixed 128-token calibration, all archived sums \(c,p,E_h\)
are positive. Since \(Ls_L^2=128\), multiplying~\eqref{eq:gain-sign}
by a positive factor gives
\[
 E_h L(2c+s_Lp)\,g_h(s_L)=s_L(4Lc^2-128p^2).
\]
Thus a rational comparison determines the sign even for irrational
\(s_L\). As a second check replace \(2c\) by \(n-D_{\rm loss}+p\),
where \(n\) is summed projected energy and \(D_{\rm loss}\)
is summed squared prediction error at unit scale. Both calculations
gave the same signs in all \(5\times2\times70=700\) comparisons
with no ties. The summary in \path{pilot/length_scales.csv}
uses these signs for the counts. Exactness applies to the stored
binary64 statistics. It does not cover the upstream derivatives.
The paired comparisons reuse articles, models
and code. They measure local derivatives only.

\smallskip\noindent\phantomsection\label{par:diagonal-check}\emph{Diagonal comparison.}
For~\eqref{eq:diagonal-gain} we evaluated \(q_i=\cJ_iW\)
and \(r_i=\cJ_iC\) in the same basis on primary test calls.
The sufficient per-call data are \(e_i\), the squared norms of
\(q_i,r_i\), their inner product and the head's \(\tr W\).
Their sums use squared RMS units. Dividing the summed squared
norm of \(r_i\) by \(\nf C^2=63\) recovers the numerator for
the unit centered trace. The checks on both directions use
the same relative tolerance \(10^{-9}\) with zero absolute tolerance.
The diagonal calculation integrates the prescribed law analytically.
The archived arrays and \path{pilot/check_prefix.py} reproduce
the pooled fractions, head medians and probe comparisons.

\subsection{Precision of finite substitution}\label{sec:precision-pilot}
The mixed path uses the difference of two softmax vectors. The
matched and extended paths compute TV from increments. For native probabilities
\(p_j\) and logit increments \(\delta_j\), use
\[
 b_j=\operatorname{expm1}(\delta_j),\qquad
 \bar b=\sum_j p_j b_j,\qquad
 \mathrm{TV}=\frac{\sum_j p_j |b_j-\bar b|}{2(1+\bar b)} .
\]
Indeed \(p'_j=p_j(1+b_j)/(1+\bar b)\). This avoids differencing two nearly identical softmax vectors.
In binary64, adding \((2^{-56},0)\) to two logits of one leaves them
equal. From the increments alone the formula gives TV \(2^{-58}\)
to working precision.

Table~\ref{tab:precision-controls} reports results for model 5 in units of \(10^{-15}\).
Replay is the mixed native control. All matched native controls
vanished. Head indices start at one.
\begin{center}\small
\begin{localtable}
\caption{Precision controls for operator substitution in model 5.}\label{tab:precision-controls}
\begin{tabular*}{\linewidth}{@{\extracolsep{\fill}}lrrrrrrrr@{}}
\toprule
&\multicolumn{4}{c}{Centered vocabulary RMS}&\multicolumn{4}{c}{Mean TV}\\
\cmidrule(lr){2-5}\cmidrule(l){6-9}
Heads&Replay&Mixed&Matched&Extended&Replay&Mixed&Matched&Extended\\
\midrule
9  &1.140&2.173&2.007&1.818&0.436&0.945&0.821&0.642\\
10 &1.151&1.724&1.488&1.252&0.427&0.598&0.439&0.264\\
11 &1.150&1.784&1.562&1.345&0.432&0.692&0.582&0.383\\
14 &1.155&4.883&4.816&4.740&0.454&1.090&1.021&0.884\\
All&1.204&78.501&78.510&78.496&0.502&26.348&26.311&26.343\\
\bottomrule
\end{tabular*}
\end{localtable}
\end{center}
Only heads 2, 5, 7 and 13 in this model cleared the RMS screen.
Only 2 and 13 cleared the mean TV screen. The repository supplies per-call arrays.
Aggregate measurements and flags for each metric appear in
\path{pilot/interventions.csv}. The mixed and matched paths also
differ in TV evaluation, so their difference cannot be attributed
solely to the batch shape.

\smallskip\noindent\emph{Rounding at two stages.}
For a joint substitution of all 14 operators, path A casts binary64
operators and final attention inputs to binary32. Path B evaluates
from the embeddings in binary32, including rotary tables and metric
generation. Both paths average their validation operators in binary64
before casting, use binary32 for final attention, suffix and readout,
and compute differences and vocabulary probabilities in binary64
from the rounded logits. Both use batches of two and the highest
float32 matrix multiplication precision setting. All matched native
repeats were identical. Table~\ref{tab:rounding-paths} compares both paths with the matched binary64 run.

\begin{center}\small
\begin{localtable}
\caption{Joint substitution under two binary32 evaluation paths.}\label{tab:rounding-paths}
\begin{tabular*}{\linewidth}{@{\extracolsep{\fill}}crrrr@{}}
\toprule
Model & Mean TV, matched 64 & Mean TV, A & Mean TV, B & Zero calls A/B\\
\midrule
1&\(2.62\cdot10^{-5}\)&\(2.62\cdot10^{-5}\)&\(2.62\cdot10^{-5}\)&0/0\\
2&\(3.16\cdot10^{-10}\)&\(3.02\cdot10^{-7}\)&\(3.03\cdot10^{-7}\)&0/0\\
3&\(6.36\cdot10^{-12}\)&\(1.09\cdot10^{-7}\)&\(2.63\cdot10^{-7}\)&41/8\\
4&\(4.42\cdot10^{-11}\)&\(2.60\cdot10^{-7}\)&\(3.02\cdot10^{-7}\)&2/0\\
5&\(2.63\cdot10^{-14}\)&0&0&64/64\\
\bottomrule
\end{tabular*}
\end{localtable}
\end{center}
The last column counts calls with zero centered-logit change out
of 64. In path B every entry of every model 5 operator agreed
with the rounded cache. The two paths test sensitivity to arithmetic
on this panel. Deployment kernels and autoregressive rollouts
remain separate experiments. See \path{pilot/precision32.csv}
for the RMS values and numbers of changed operator entries.

\subsection{Penalty selection and width on refitting}\label{sec:penalty-only}
In Section~\ref{sec:estimation} we compare adding width,
residualized width or a second copy of diameter. The duplicate
controls for shrinkage. On a segment
\(w_A=\diam A\). Even with no new information, two copies of a
standardized predictor can share the same total coefficient \(u\).
The smallest penalty on that pair is
\[
 \lambda\min_{a+b=u}(a^2+b^2)=\lambda u^2/2,
\]
half the original penalty, since \(a^2+b^2=(u^2+(a-b)^2)/2\).
Improvement over the baseline alone could therefore reflect a
change in regularization. Report the residual spread of width
and the held-out improvements for all three extensions.

As a sensitivity analysis, repeat the comparison with \(D_A^2\)
and \(D_A\sqrt{\EE(A)}\) added to each baseline and its extensions,
where \(D_A=\diam A\). This tests whether a width gain over the linear
baseline could be explained by a nonlinear dependence on scale.

Choose the penalty for each design by validation on the four fitting
checkpoints in its cell. Compare the stored grid by
\eqref{eq:paired-risk}--\eqref{eq:survival}, using the first
confirmed minimum in case of equality. Estimate every
transformation on the current fitting set alone. For a continuous predictor subtract a fixed fitting
observation before taking the weighted mean and standard deviation
of the differences. Screen columns before standardizing. Regress
the shifted width on the retained baseline columns and intercept
by weighted least squares, choosing the minimum-norm solution for
dependent columns. Keep unscaled residuals on the records available at each stage,
even when the residual column is omitted. Use only fitting and
validation records during selection. Screen both the contrasts
and the original magnitudes of computed features. Record the
decisions at fitting and refitting. Sections~\ref{sec:scaled-control}
and~\ref{sec:diagnostics} give the unit changes, resolution thresholds and sensitivity tests.

Use the fitting references, means, scales and projection coefficients
unchanged on validation records. After validation, include these prompts in the final refits
on those same four checkpoints. Recompute
all transformations and regressions there, then freeze them before
transfer. Center the design inside the slope solve so the intercept
is free even if standardized columns have small nonzero means.
Subtract a fixed fitting response from all responses before
reduction, and score predictions in these translated coordinates.
Recompute this origin on refit.

\smallskip\noindent\emph{How much of the gain comes from tuning?}
For each baseline \(B\), extension \(A\) and repeat, save the
ordered validation losses, selected penalties, retained columns,
spreads, thresholds and projection ranks at fitting and refitting.
For design \(D\) let \(R_D(\lambda)\) be the assessment MSE after
refitting. For each admissible pair, evaluate the extension at
both penalties on the same refit matrix. Resolve the signed
tuned gain into
\[
 \begin{aligned}
 R_B(\lambda_B)-R_A(\lambda_A)
 &=\underbrace{R_B(\lambda_B)-R_A(\lambda_B)}_{\text{common penalty}}\\
 &\quad+\underbrace{R_A(\lambda_B)-R_A(\lambda_A)}_{\text{change in penalty}} .
 \end{aligned}
\]
Keep every paired comparison. For each baseline and extension give
the count and signed contribution of each case in Table~\ref{tab:refit-cases} to
the overall mean of each term, with the same weights as the total.
Report gains in MSE units even at zero baseline loss.

\begin{center}\small
\begin{localtable}
\caption{Interpretation of a predictor kept or dropped at refitting.}\label{tab:refit-cases}
\begin{tabularx}{\linewidth}{@{}llY@{}}
\toprule
Fit & Refit & Interpretation of the added column\\
\midrule
Kept&Kept&Compare the two gains and the duplicate-diameter control. Even at a common penalty, a correlated feature can change shrinkage.\\[3pt]
Kept&Omitted&Check equality of the final designs. Any remaining gain then comes from penalty selection.\\[3pt]
Omitted&Kept&With identical tuning designs and the same tie rule the penalties coincide. Identify the feature as entering only on refit.\\[3pt]
Omitted&Omitted&Identical designs must yield equal penalties and zero gain. Investigate any discrepancy.\\
\bottomrule
\end{tabularx}
\end{localtable}
\end{center}

\smallskip\noindent\emph{A worked example.}
Take balanced independent signs \(z,s\) in each block of 48 fitting, 24 validation
and 64 assessment records. In units of \(10^{-10}\), use diameter \(D=4.25+0.25z\)
and width \(w=5+0.011as\). Set \(a=1,1/2,0\) and responses \(4+z+2s,\ 4+z-2s,\ 4\),
respectively.

These are feasible row geometries. Put \(h=\sqrt{w(w-D)}\). The
triangle with first two vertices \((\pm D/2,-h/3)\) in that order
and third vertex \((0,2h/3)\) is centered. Its equal sides have
length \(w-D/2\), so the half perimeter is \(w\). Add two interior points \((\pm
r,0)\) and 59 centroid copies, where \(2r^2=12-D^2/2-2h^2/3\). The 64 rows have zero
mean and constant energy in these units. Only diameter varies in the baseline.
Indeed \(0<r<D/3\) and \(D<w<3D/2\), so the added points are
interior and the base is a longest side. Embed in 64 dimensions,
multiply the rows by \(10^{-10}\) and undo that factor in the first
left multiplier. Set the biases to zero. Then \(G_{11}=\psi(D/2)+\epsilon_+\) with unit
exponent and second multiplier the identity. The two diameters give
distinct values. Against their balanced calibration average \(c_{11}\),
use keys \(\pm e_1\) and query \(8Y e_1/|G_{11}-c_{11}|\) to realize
each specified score RMS \(Y\). No trained-model reachability is assumed.

The fitting signs are orthogonal, so residual width has the same contrast as width.
Write \(c=1/(1+\lambda)\). On validation, the standardized width is \(s/2\). The
baseline predicts \(4+cz\) and the width fit predicts \(4+cz+cs\). Their validation
losses are
\[
       (1-c)^2+4,\qquad (1-c)^2+(2+c)^2 .
\]
On the grid \(0.01,0.1,1,10\) these select opposite endpoints. The width spread
falls from \(1.10\cdot10^{-12}\) to \(1.10\sqrt{3/4}\cdot10^{-12}\) after pooling,
below the \(10^{-12}\) cutoff. Both refits use only \(z\) and an intercept.
Assessment MSE is now \(c^2\). Table~\ref{tab:penalty-control} separates the effect of retuning from the gain at a common penalty.
\begin{center}\small
\begin{localtable}
\caption{Assessment error when both refitted designs coincide.}\label{tab:penalty-control}
\begin{tabular*}{\linewidth}{@{\extracolsep{\fill}}lccrrr@{}}
\toprule
\thh{Design}&\thh{Fit}&\thh{Refit}&\thh{Penalty}&\thh{MSE}&\thh{MSE at \(0.01\)}\\
\midrule
Baseline&1&1&0.01&0.980296&0.980296\\
With width&2&1&10&0.008264&0.980296\\
Residual width&2&1&10&0.008264&0.980296\\
\bottomrule
\end{tabular*}
\end{localtable}
\end{center}
Fit and refit count retained slopes. At screening multipliers
\(32,64,128\) the signed MSE gain is \(0.972032\), all from penalty
selection. With the same refit designs and common penalty the gain
is exactly zero. The fitting decision alone cannot tell us whether
the fitted predictor uses width at assessment.

\par\smallskip\noindent\phantomsection\label{par:ranking}\emph{Comparing the validation losses.}
For each cell, outcome, repeat and design, store the ordered
penalties in the split manifest before measuring outcomes.
The decimal names in Table~\ref{tab:penalty-grid} denote the corresponding stored binary64
numbers, decoded exactly.
\begin{center}\small
\begin{localtable}
\caption{Binary64 encodings of the ridge penalties.}\label{tab:penalty-grid}
\begin{tabular}{@{}rl@{\qquad}rl@{}}
\toprule
\thh{Penalty}&\thh{Encoding}&\thh{Penalty}&\thh{Encoding}\\
\midrule
\(0.01\)&\texttt{0x1.47ae147ae147bp-7}&\(1\)&\texttt{0x1.0000000000000p+0}\\
\(0.1\)&\texttt{0x1.999999999999ap-4}&\(10\)&\texttt{0x1.4000000000000p+3}\\
\bottomrule
\end{tabular}
\end{localtable}
\end{center}
On common validation records with normalized weights \(w_i\),
let \(r_{ij}\) be the fitted residual at penalty \(j\).
Distributing the sum and factoring each difference of squares gives
\begin{equation}\label{eq:paired-risk}
 D_{jk}=L_j-L_k=\sum_i w_i(r_{ij}-r_{ik})(r_{ij}+r_{ik}),
 \qquad L_j=\sum_i w_i r_{ij}^2 .
\end{equation}
Recompute all six pairs, including those with distinct rounded
losses. Factoring cannot restore precision lost in the fits.
Save the weights, precision, both loss curves, paired gaps or
bounds, changes in ranking and the reasons for retaining each choice.

For an exact reference, take the retained continuous columns
\emph{before} standardization. Let \(x_{ij}\) be their centered
values and \(d_j>0\) their weighted fitting standard deviations.
Write \(o_i\) for the unpenalized contribution and \(\omega_i\)
for normalized fitting weights. Replacing the standardized slope
by \(d_j b_j\) gives
\begin{equation}\label{eq:unscaled-ridge}
 \begin{aligned}
 &\sum_i\omega_i\Big(o_i+\sum_j (x_{ij}/d_j)(d_j b_j)-y_i\Big)^2
       +\lambda\sum_j(d_j b_j)^2\\
 &\qquad=\sum_i\omega_i\Big(o_i+\sum_j x_{ij} b_j-y_i\Big)^2
       +\lambda\sum_j d_j^2 b_j^2 .
 \end{aligned}
\end{equation}
Indeed each scale cancels in the prediction and squares in the
penalty. This substitution is invertible. Since a free intercept
absorbs centering, use the original columns together with intercept
and indicators in \(X\). Write \(W=\diag(\omega_i)\), and let \(P\)
be diagonal with entries \(d_j^2\) on the continuous columns and
zeros elsewhere. Differentiation gives the normal equations
\[
       (X\T W X+\lambda P)b=X\T W y ,
\]
now including the unpenalized coefficients in \(b\).
For positive weights and penalty a null vector must vanish in
the penalized coordinates. Independence of the unpenalized columns
then forces it to vanish everywhere. With rational weights, stored
dyadic inputs and the indicated grid, all variances and equations
are rational. Exact elimination and evaluation therefore suffice
without taking square roots. This calculation conditions on the
recorded features, projection residuals and screening decisions.
It cannot correct errors in the upstream scores or widths.

Choose the first exact minimizer. If exact computation is
unavailable, use validated bounds for the paired gaps, including
fit error. For sound lower bounds \(\ell_{jk}\le D_{jk}\),
\begin{equation}\label{eq:survival}
   a\in\arg\min_j L_j\quad\Longrightarrow\quad
   \ell_{ak}\le L_a-L_k\le0\quad\text{for every }k .
\end{equation}
The first inequality is soundness and the second is minimality.
Thus a positive lower bound against any competitor eliminates a
candidate safely. A missing bound or an interval containing zero
and other values leaves that comparison unresolved. Use grid
order only for proved equality. Retain every remaining possibility.

\par\smallskip\noindent\phantomsection\label{par:penalty-reversal}\emph{A reversal with width retained in both fits.}
Alternate \(b=0,1\) within each split. Take constant baseline
\((64,25/8,\sqrt{25/8},2,0)\), duplicate diameter 2, supplied
width \(2+b/2\) and cutoff \(10^{-12}\). Only the intercept
survives in the baseline. Width standardizes to \(2b-1\).
Table~\ref{tab:reversal-data} gives the exact stored responses.
\begin{center}\small
\begin{localtable}
\caption{Stored responses for the penalty reversal.}\label{tab:reversal-data}
\begin{tabular*}{.92\linewidth}{@{\extracolsep{\fill}}lrcl@{}}
\toprule
\thh{Split}&\thh{Records}&\(b=0\)&\(b=1\)\\
\midrule
Fitting&48&0&1\\
Validation&24&\(1/8\)&\(z=\)\texttt{0x1.1318a7bf7b46cp+0}\\
Assessment&64&0&\(15/32\)\\
\bottomrule
\end{tabular*}
\end{localtable}
\end{center}

For a geometric realization let \(v=e_{1+b}\) in four dimensions.
The rows \(e_1,3v/4,-e_1,-3v/4\) have zero mean, energy \(25/8\)
and diameter 2. The segment has width 2 and the rhombus has
half-perimeter \(5/2\). In~\eqref{eq:g} take
\(W_A=4e_1e_2\T/3,\ b_W=0\), all exponents one,
\(a=2e_1e_1\T/\psi(1)\) and \(b_a=-\epsilon_+a\one\one\T\).
The first row of \(W_A A\) is \(v\T\), with all others zero,
so \(G_v=2e_1v\T\). Use their balanced mean \(e_1(e_1+e_2)\T\)
as cache. With query \(2ye_1\) and 32 copies of each key \(\pm e_1\),
the score changes after scaling by \(1/\sqrt4\) are \(\pm y\),
with RMS \(y\) for these nonnegative responses. This tests the
readout on synthetic inputs.

The fitting intercept is \(1/2\). Minimizing
\((c-1/2)^2+\lambda c^2\) gives \(c_\lambda=1/[2(1+\lambda)]\).
Write \(a_1=c_{0.01}\), \(a_2=c_{0.1}\) and
\(r=z-1/8=1069148876434715/1125899906842624\).
On validation the common intercept error cancels and the slope
target is \(r/2\), giving
\[
 L_{0.01}-L_{0.1}=(a_1-a_2)(a_1+a_2-r)
        \simeq-1.554169\cdot10^{-18}.
\]
The other losses exceed \(0.06\). Pooling the 48 and 24 records
changes the response contrast to \((2+r)/3\), so the refitted
slope is \(s_\lambda=c_\lambda(2+r)/3\). The two refits have the
same intercept. Subtracting the squared errors of slopes zero
and \(s_\lambda\) against the assessment target \(15/64\)
gives the signed gain \(s_\lambda(15/32-s_\lambda)\). Table~\ref{tab:reversal-gains} shows how the validation ordering affects its sign.

\begin{center}\small
\begin{localtable}
\caption{Validation rounding and the sign of the assessment gain.}\label{tab:reversal-gains}
\begin{tabular*}{\linewidth}{@{\extracolsep{\fill}}lrr@{}}
\toprule
\thh{Calculation}&\(\lambda=0.01\)&\(\lambda=0.1\)\\
\midrule
Binary64 validation MSE&0.010369681488850958&0.010369681488850953\\
Exact MSE, rounded for display&0.010369681488850958&0.010369681488850960\\
Assessment gain&\(-0.00875233\)&\(+0.00976123\)\\
\bottomrule
\end{tabular*}
\end{localtable}
\end{center}
Here separately evaluating the losses in binary64 selected \(0.1\).
The exact calculation selects \(0.01\) and gives a negative gain.
If only this pair remained unresolved, the reported range would be
\([-0.00875233,+0.00976123]\), rounded. Lowering \(z\) by one
binary64 step changes the exact gap to \(+7.439537\cdot10^{-18}\).
This last change reflects sensitivity to the input itself.

\subsection{Scale and units of the sensitivity controls}\label{sec:scaled-control}
The score bound~\eqref{eq:operator-bound} is invariant under
\((\tilde q,K)\mapsto(2^j\tilde q,2^{-j}K)\). For \(d=k=2\)
take \(G=\diag(1,0), c=0,\tilde q=2^j e_1\) and key rows
\(\pm2^{-j}e_1\T\). The keys are centered and their operator norm
is \(\sqrt2\,2^{-j}\). Hence \(u=1\) and \(Y=v=uv=1/\sqrt2\).
Computing the squared query norm first in binary64 gives zero at
\(j=-550\) and overflows at \(j=513\). Even scaling all keys
before centering can lose a contrast. With rows
\((2^{1000},\pm2^{-550})\), \(G=\diag(0,1)\), \(\tilde q=2^{550}e_2\)
and \(c=0\), the same answer comes entirely from the second
coordinate.

For small controls use a common dyadic grid for the two stored
operators and subtract in integers. On a separate grid form
\(k K_{ia}-\sum_j K_{ja}\) in integers, keeping the factor \(1/k\).
Scale the difference, query and key contrasts separately by
powers of two so that each nonzero array has maximum absolute
entry in \([1/2,1)\). Keep exponents through the norm products
and restore \(u,v,uv\) independently. Reject a nonzero coordinate
outside the supported normal range under scaling, nonfinite values
and positive results rounded to zero. True zero contrasts remain
zero. The scaled computation gave \(0.7071067811865476\) for \(v\)
at all three reciprocal scalings and with the large common offset. The cases \(j=-550,0,513\) agreed with
the analytic result to relative tolerance \(2\cdot10^{-15}\)
with zero absolute tolerance. Tests on 200 further random problems
at each of these scales agreed with the unscaled reference at
\(j=0\) to relative tolerance \(10^{-13}\). The numerical norm
is an estimate without outward rounding. This control enters only
the prospective analysis.

\smallskip\noindent\emph{An exact outcome for stored inputs.}
The sensitivity calculation bounds \(Y\) but discards alignment.
For a finite query \(q=\tilde q_i\), allowed keys \(K\), native
operator \(G\) and stored cache \(c\), let \(d,k\ge1\) be the width
and number of keys. Treat the binary64 entries as exact dyadic
numbers. Subtract the operators exactly, contract
\(s_j=q\T(G-c)K_{j,:}\T\) and put \(S=\sum_j s_j\). Then
\begin{equation}\label{eq:score-square}
 Y^2=\frac{\sum_j(ks_j-S)^2}{d k^3}
    =\frac{\sum_{i<j}(s_i-s_j)^2}{d k^2}.
\end{equation}
Indeed \(ks_j-S=k(s_j-S/k)\). Expanding the unordered pair
sum gives \(k\sum_j s_j^2-S^2\). Both expressions thus equal
\((\sum_j s_j^2-S^2/k)/(dk)\). The ordered pair sum has twice the
numerator of the second expression and requires denominator
\(2dk^2\). Singleton support and equal scores give exact zero.

The reference in \path{score_reference.py} keeps the square rational.
For reporting it accepts zero or a positive RMS between \(2^{-1022}\)
and \((2-2^{-52})2^{1023}\), inclusive. For a positive square \(r\)
set \(e=\lfloor\tfrac12\lb r\rfloor-52\) and write \(r2^{-2e}=a/b\).
With \(j=\lfloor\sqrt{\lfloor a/b\rfloor}\rfloor\), compare
\(4a\) with \(b(2j+1)^2\) to choose \(j\) or \(j+1\), breaking ties
toward the even integer. Multiply by \(2^e\). This rounds the root
without converting \(r\) to binary64. Outside that range keep the
square and flag the RMS. The procedure cannot undo input rounding.
In \path{verify_examples.py}, the pair calculation agreed exactly
on 100 random problems and 320 additional cases with signed or
zero entries and binary exponents drawn from \(-1072\) to \(1023\).
For each \(e=-1022,\ldots,1023\), we also tested the first two
midpoints between consecutive binary64 values starting at \(2^e\).
All 4,092 squared midpoints gave the even neighbor.

\smallskip\noindent\emph{Two failures of a dense score product.}
Take \(d=k=2,\ q=2^{-1022}e_1,\ G=\diag(1,0),\ c=0\) and keys
\(\pm2^{1023}e_1\). The scores before normalization are \(2,-2\),
hence \(Y^2=2\). The first column of \(L_i\) in
Section~\ref{sec:estimation} is \((1,-1)\T\) and all others vanish.
Yet subtracting the first key in binary64 forms \(-2^{1024}\)
before the small query can cancel the scale.

Next take \(q=e_1,\ c=0,\ M=2^{54}\) and
\[
 K=\begin{pmatrix} M&M\\1&-1\\-1&1\end{pmatrix},\qquad
 G=\begin{pmatrix}1&-1\\0&0\end{pmatrix}.
\]
The raw scores \(0,2,-2\) give \(Y^2=4/3\) in every ordering.
Centering by differences from the first key and then multiplying
the rounded binary64 design gave \(Y=0\) in both orders with the
large key first and \(Y=1.5\) in the other four. Finiteness alone
misses this failure. We use~\eqref{eq:score-square} for synthetic
outcomes and small cache assessments. The checkpoint derivatives
and substitutions in Section~\ref{sec:pilot} use separate programs.

\smallskip\noindent\emph{A cache fitted to centered attention scores.}
The weighted mean in~\eqref{eq:risk} minimizes squared Frobenius error.
The score outcome of Section~\ref{sec:prediction} can ignore
directions in the operator that the native
queries or centered keys do not probe. As a secondary comparison, fit a
constant \(c\) for each layer and head to minimize the calibration average
of \(Y_i(c)^2\), replacing \(c_{\rm mean}\) by \(c\) in \(Y_i\).
Write \(C_i=C_{k_i}\). With column vectorization, put
\[
 L_i=\frac{(C_iK_i)\otimes\tilde q_i\T}{\sqrt{dk_i}},\qquad
 H_i=L_i\T L_i
 =\frac{(K_i\T C_iK_i)\otimes(\tilde q_i\tilde q_i\T)}{dk_i}.
\]
The identity \(\operatorname{vec}(AXB)=(B\T\otimes A)\operatorname{vec}X\)
gives \(Y_i(c)^2=\nrm{L_i\operatorname{vec}(G_i-c)}_2^2\). Differentiating
the sum with nonnegative calibration weights \(\lambda_i\) totaling
one gives
\[
 \left(\sum_i\lambda_i H_i\right)\operatorname{vec}c
        =\sum_i\lambda_i H_i\operatorname{vec}G_i .
\]
Use the same calibration calls and weights \(\lambda_i=\lambda_{pj}\)
as for the mean cache. Stack blocks vertically to obtain
\[
 D_L=\operatorname{stack}_i\sqrt{\lambda_i}L_i,\qquad
 y=\operatorname{stack}_i\sqrt{\lambda_i}L_i\operatorname{vec}G_i .
\]
The exact minimum-norm least-squares solution is \(D_L^\dagger y\).
A singleton contributes zero. Each block has rank at most
\(\min(d,k_i-1)\) by centering. All its rows lie in the tensor product
of the key space with the common query span. Hence
\[
 \rank D_L\le\min\left\{d^2,\ d\dim\operatorname{span}\{\tilde q_i\}_i,\
                         \sum_i\min(d,k_i-1)\right\}.
\]
At \(d=64\), sixteen calls with 64 allowed keys give rank at most
\(1008\), leaving at least \(4096-1008=3088\) operator directions
unconstrained.

For example, let \(G_i=I_2\) throughout. A calibration query \(e_1\)
with keys \(\pm e_1\) tests only \(c_{11}\). The minimum-norm fit
\(\diag(1,0)\) has zero calibration error. On query \(e_2\) with keys
\(\pm e_2\) the score changes are \(\pm1/\sqrt2\), giving
\(Y_i(c)=1/\sqrt2\). The mean cache \(I_2\) is exact on both calls.

Now calibrate on both calls with equal mass, scaling the second query
by \(10^{-6}\). The positive singular values of \(D_L\) are \(1/2\)
and \(5\cdot10^{-7}\). Relative cutoffs \(10^{-5}\) and \(10^{-8}\)
give ranks one and two, returning \(\diag(1,0)\) and \(I_2\),
respectively. Truncation can increase calibration loss. Prespecify
the cutoff and report it, the numerical rank and the singular values
on either side of the cutoff when present.

For a separate sensitivity check, put \(g=\operatorname{vec}c_{\rm mean}\).
The exact least-squares solution nearest \(g\) is
\(g+D_L^\dagger(y-D_Lg)\). Indeed, all solutions differ from
\(D_L^\dagger y\) by a vector in \(\ker D_L\), and
\((I-D_L^\dagger D_L)g\) is the orthogonal projection of \(g\)
onto that kernel. Freeze the fitted caches before assessment and
report their local errors separately. The primary comparison of
predictors uses \(c_{\rm mean}\).

For both solves use a single scale for the weighted design and its
right side. Report the scale and check each positive-weight residual
against an independent score at the \emph{stored} cache, including
the final addition of the anchor. At study scale repeat
the check at higher precision, withhold unresolved fits and report
the number of failures. Agreement of the residuals alone cannot
establish rank or optimality.

\smallskip\noindent\emph{Checking a fitted cache.}
For the small secondary fits of Section~\ref{sec:prediction} take
\(G_0=0\) or the stored calibration mean. Require conforming finite
inputs, nonnegative finite weights of positive total and a declared
relative singular-value cutoff in \((0,1)\). Form the augmented
blocks
\[
 D_i=\sqrt{\lambda_i}L_i,\qquad
 b_i=D_i\operatorname{vec}(G_i-G_0).
\]
For each key coordinate form \(k_i K_{ij,a}-\sum_l K_{il,a}\)
and its query products exactly. For \(b_i\) use the scalar scores
with \(c=G_0\). Keep the centering divisor \(k_i\) in both blocks.
Store each entry by its sign and exact square, incorporating
\(\lambda_i/(dk_i)\) after centering. Stack all positive-weight
blocks, then divide the augmented array by \(2^e\) so its largest
absolute entry lies in \([1/2,1)\), taking \(e=0\) for a zero array.
Use the root rule on the scaled squares. A separate exponent per
call would change the weights. Reject an unsupported nonzero entry,
nonfinite result or solver failure.

Solve for the correction \(x\) by truncated SVD and report \(e\),
the cutoff, rank and adjacent singular values where present.
Round \(\widehat c=G_0+\operatorname{unvec}x\) in column order.
For each included call undo the common scaling of the squared
solver residual and compare with \(\lambda_i Y_i(\widehat c)^2\)
from~\eqref{eq:score-square}. Flag an absolute discrepancy greater
than \(10^{-12}\) times the latter value, with no absolute tolerance.
Any mismatch with exact zero fails. Even an accurate cache can
have unresolved dense residuals near zero. Retain its exact scores
separately.

For an example of final rounding, use \(d=k=2\), query \(e_1\)
and keys \(\pm e_1\). Let \(a=2^{54}\). Two operators vanish except
at entry \((1,1)\), where they equal \(a,a+4\) with weights
\(3/4,1/4\). Use the first as anchor. The optimum adds one since
the weighted squared error in this entry is minimized at \(a+1\).
The stored value rounds back to \(a\). The two squared scores
are now 0 and 8, giving weighted loss 2 in place of \(3/2\).
Both dense residuals fail the comparison.

\smallskip\noindent\emph{Changing predictor units.}
A change of row units by \(a>0\) multiplies energy, squared
diameter and the product of diameter with root energy by \(a^2\).
It multiplies root energy, diameter, mean displacement, width
and residual width by \(a\). Transport each absolute cutoff with
its column, leaving dimensionless multipliers unchanged. For
the balanced regression test in \path{verify_examples.py}, scaling
by \(2^{-12}\) or \(2^{12}\) preserved inclusion decisions, standardized
columns and assessment gains with fixed score targets. An unchanged
absolute cutoff across different units would have no such invariance.

\subsection{Synthetic states and score errors}\label{sec:synthetic-states}
In each pair of states the mean row \(\mu\T\) is common. Both
controls prescribe the same reference within a pair by applying
the readout \(f\) to the collapsed rows,
\(c_{\rm ref}=f(\one\mu\T)\). We compare this choice with the
balanced mean of the two native operators \(G_1,G_2\).

For a negative control use the matched segments of
Section~\ref{sec:inference} at \(t=0.4\) and \(\mu=\one\).
The baseline columns and true width are constant. With \(c_{\rm ref}\)
the centered attention score error \(\nrm{\delta_i}_2/\sqrt{k_i}\) is
\(\psi(1.4)-\psi(1)\simeq0.841222\) in the first state and zero in
the second. A common panel applied directly to \(X\) gives distinct
estimates almost surely. In one draw they are \(0.900\) and \(1.017\)
times the true width. A small discrepancy can have a large effect
after scaling.

In a balanced split, standardizing any retained pair of distinct
estimates gives values \(-1,1\) up to sign. Normalize the two distinct
response levels to \(0,1\). For intercept \(a\), slope \(b\) and penalty
\(\lambda\ge0\), completing the square gives
\[
 \frac{(a-b)^2+(a+b-1)^2}{2}+\lambda b^2
 = (a-\tfrac12)^2+(1+\lambda)
   \left(b-\frac{1}{2(1+\lambda)}\right)^2+\frac{\lambda}{4(1+\lambda)} .
\]
Ridge fits the mean and \(1/(1+\lambda)\) of the contrast. On the
same balanced levels its mean squared error is
\((\lambda/(1+\lambda))^2/4\), compared with \(1/4\) for the intercept
alone. An affine change of response scales both errors by the same
squared factor. The fractional reduction is therefore
\(1-(\lambda/(1+\lambda))^2\). Changing panels can reverse the order
of the estimates, but refitting then reverses the slope too.

As a positive control, take the segment and rhombus from
Section~\ref{sec:rows} in row order \(e_1,v/2,-e_1,-v/2\),
where \(v=e_1\) or \(e_2\). Energy and diameter agree while the
widths are \(2,\sqrt5\). Here \(\mu=0\). Use the same entrywise
readout, query \(2e_2\) and keys \(\pm e_2\). Every entry of
\(c_{\rm ref}\) equals \(\psi(0)+\epsilon_+\). The two errors are
zero and \(\psi(1/2)\), respectively.

\smallskip\noindent\emph{What changes with the cache.}
The pairs in Table~\ref{tab:cache-rms} give the root mean square changes in allowed,
centered attention scores in state order. Only the reference changes across
columns.
\begin{center}\small
\begin{localtable}
\caption{Centered score changes under two cache choices.}\label{tab:cache-rms}
\begin{tabular}{@{}lcc@{}}
\toprule
States & Collapsed \(c_{\rm ref}\) & Native mean \((G_1+G_2)/2\)\\
\midrule
Two segments & \((0.841222,\,0)\) & \((0.420611,\,0.420611)\)\\
Segment and rhombus & \((0,\,0.155615)\) & \((0.077807,\,0.077807)\)\\
\bottomrule
\end{tabular}
\end{localtable}
\end{center}
Within each pair the observation \(L\) is common. Write
\(a=\nrm{L\operatorname{vec}(G_1-G_2)}_2\).
For \(c_\pi=\pi G_1+(1-\pi)G_2\) with \(0\le\pi\le1\), the two
operator differences are \(1-\pi\) and \(-\pi\) times \(G_1-G_2\).
The errors are therefore \((1-\pi)a\) and \(\pi a\). A constant fit
on balanced states predicts \(a/2\), with balanced assessment MSE
\((1-2\pi)^2a^2/4\). At equal mixing both outcomes coincide.
The intercept fits exactly with or without width, so the reduction
in MSE units is zero and a percentage is undefined.

A fixed panel on \(X\) can appear predictive even on congruent
segments. At \(\lambda=0.01\) the two-level calculation explains a
\(99.9902\%\) reduction. Reversing the sampled ordering reverses
the fitted slope. Panels on \(S_X\) remove the orientation effect
in exact arithmetic at fixed row labels.
\smallskip\noindent\emph{Four states with the mean cache.}
Does the orientation effect persist with \(c_{\rm mean}\)? In each
family, use both signs of each direction \(v\), giving four states
with equal calibration weights. For the segments take query
\(\sqrt{3/2}(e_1-e_2)\) and keys \(\pm e_1\). For the segment and
rhombus take query \(\sqrt2(e_2-e_4)\) and keys \(\pm e_2\).
Changing the sign of \(v\) exchanges the two rows compared by the
query. The score contrasts therefore cancel in the mean operator.
The four root mean square errors are \((a,a,0,0)\) and
\((0,0,b,b)\), respectively, where
\[
 a=\frac{\psi(1.4)-\psi(0.6)}{\sqrt2}\simeq0.947413,\qquad
 b=\frac{\psi(1/2)-\psi(-1/2)}{\sqrt2}\simeq0.043296 .
\]
The baseline predictors are constant within each family. The
balanced assessment MSEs are then \(a^2/4\) and \(b^2/4\).

\smallskip\noindent\emph{A paired control using the diameter.}
Choose a pair \(a,b\) attaining \(D_A=\diam A\) before drawing the panel,
breaking ties by the lexicographic order of \(a<b\). Select on the
stored rows before centering by comparing squared distances exactly.
Only the reported length and subsequent projections require
floating-point estimates.
For \(z_j=S_Xg_j\), put \(R_j=\max_i z_{ji}-\min_i z_{ji}\) and
\(B_j=|z_{ja}-z_{jb}|\). Compare~\eqref{eq:invariantwidth} on the
same directions with
\[
 \widehat w_{\rm adj}=D_A+\frac{\sqrt{\pi/2}}{J}\sum_{j=1}^J(R_j-B_j).
\]
The Gaussian difference has variance \(D_A^2\), so
\(\sqrt{\pi/2}\,\E B_j=D_A\). This control variate leaves the estimate
unbiased. Since \(R_j\ge B_j\), the estimate is at least \(D_A\).
On a segment its endpoints realize every projected range. Even one
direction then suffices for exact width, including the constant case.

The variance can increase. Write \(R,B\) for one draw. The change is
\(\pi[\operatorname{Var}(B)-2\operatorname{Cov}(R,B)]/(2J)\).
Take the 200 rows \(\{\pm e_i:1\le i\le100\}\) in \(\R^{200}\), with
the first pair attaining the diameter. By equality in law with \(Xg\)
we may write \(B=2|g_1|\), \(M=2\max_{2\le i\le100}|g_i|\) and
\(R=\max(B,M)\). Since \(M\) is independent of \(B\) and
\(0\le R-M\le B\one_{\{B\ge M\}}\), Cauchy--Schwarz gives
\[
 \operatorname{Cov}(R,B)\le\E[B^2\one_{\{B\ge M\}}]
 \le\sqrt{48/100}<2(1-2/\pi)=\tfrac12\operatorname{Var}(B).
\]
Here \(\E B^4=48\) and \(\Pr(B\ge M)=1/100\).
We therefore keep~\eqref{eq:invariantwidth} as the primary estimator
and report both on paired panels.

\smallskip\noindent\emph{A floor for the energy of recorded rows.}
Capture \(A\) in its native format before computing means and
contrasts in higher precision. Let \(H_{ij}\) be the larger of the
available gaps from \(A_{ij}\) to its adjacent finite representable
numbers. For rounding to nearest within the finite range with gradual
underflow, the storage perturbation \(E\) obeys
\[
 |E_{ij}|\le H_{ij}/2,\qquad
 \nf{CE}^2\le\nf E^2\le \tau_E,\qquad \tau_E=\nf H^2/4 .
\]
This uses only that \(C\) is an orthogonal projector. With corresponding row labels,
the maximum of projected sums is bounded by the sum of the projected
maxima. Thus mean width is subadditive. Applying this in both directions,
using \(w_{-E}=w_E\) by Gaussian symmetry and the sharp population
bound below, gives
\[
 |w_{A+E}-w_A|\le w_E\le\tfrac32\,\nf{CE}\le\tfrac32\sqrt{\tau_E}.
\]
This bound measures storage error alone. It excludes errors in earlier
operations and sampling error in the width estimate.
For each split report counts and fractions of records with identical
rows, with \(0<\EE(A)\le\tau_E\) and with \(\EE(A)>\tau_E\).
Retain the absolute measurements throughout the primary analysis.
Use \(w_A/\sqrt{\EE(A)}\) only in a separate analysis above the floor.

\par\smallskip\noindent\phantomsection\label{sec:ratio}\emph{A benchmark for the ratio.}
For \(d\ge2\) rows with \(E_0=\EE(A)>0\), the population mean width satisfies
\[
 \sqrt{\frac{d}{\lfloor d^2/4\rfloor}}
 \ \le\ \frac{w_A}{\sqrt{E_0}}\ \le\ \frac32 .
\]
Let \(z=CAg\) for standard Gaussian \(g\). Gaussian symmetry and
the probabilistic form of the propeller bound
\cite[Thms.~1.1, 1.3, Eq.~(1.3)]{He26} sharpen the elementary
upper estimate in~\eqref{eq:rows} to
\[
 w_A^2=2\pi(\E\max_i z_i)^2\le
 2\pi\frac{9}{8\pi}\sum_i\E z_i^2=\frac94 E_0 .
\]
For \(d\ge3\) choose three unit rows at mutual angles \(120^\circ\)
and set the remaining rows to zero. Their sum vanishes and \(E_0=3\).
The zero rows lie inside the triangle, so the width is its half
perimeter \(3\sqrt3/2\). This attains the upper bound.

For the lower bound let \(R=\max_i z_i-\min_i z_i\).
On a fixed interval of length \(R\), the centered sum of squares of
\(d\) numbers is convex in each number separately. Moving each to a
suitable endpoint never decreases the sum. With \(k\) at one endpoint
the sum is \(k(d-k)R^2/d\). Since \(z\) is centered,
\(\nrm z_2^2\le\lfloor d^2/4\rfloor R^2/d\).
The eigenvalues \(\lambda_j\) of the covariance of \(z\) divided by
\(E_0\) sum to one. For independent standard normals \(g_j\), concavity
of the square root gives
\[
 \E\nrm z_2/\sqrt{E_0}
   =\E\sqrt{\textstyle\sum_j\lambda_j g_j^2}
   \ge\sum_j\lambda_j\E|g_j|=\sqrt{2/\pi}.
\]
Now use \(w_A=\sqrt{\pi/2}\,\E R\). Two distinct row values repeated
as evenly as possible attain the lower bound, since their width is
their separation. For two rows the ratio is always \(\sqrt2\).
For 64 rows, centering and rescaling to unit energy preserve the
ratio. The sphere \(\{X:CX=X,\ \nf X=1\}\) is connected, and the
perturbation bound above makes the population mean width \(w_X\)
continuous on it. Since both endpoints are attained, the ratio
takes every value in \([1/4,3/2]\). A finite Gaussian panel can
give a ratio outside this population interval.

\subsection{Numerical controls for prediction}\label{sec:diagnostics}
\emph{Variation across Gaussian panels.}
Use the full set of unscaled residuals even in repeats where the
residual column was omitted. Compare the spread across records of their panel averages with the root mean
square of their within-record standard deviations across panels.
Report variation of the held-out improvement across panels separately
from uncertainty due to sampling prompts.

Even at zero true spread, a finite average across panels retains
noise. For \(L\) equally weighted records, center the vector \(v_j\) of
unscaled residual widths across records in each independent repeat
\(j\). For \(J_0>1\) repeats identically distributed conditional on the
data, put \(\bar v=J_0^{-1}\sum_jv_j\) and report
\[
 \frac{\nrm{\bar v}_2^2}{L}
 -\frac{\sum_j\nrm{v_j-\bar v}_2^2}{LJ_0(J_0-1)}.
\]
The expected first term is \(\nrm{\E v_j}_2^2/L\) plus the trace
of the covariance of \(v_j\) divided by \(LJ_0\). The second term
estimates that last quantity without bias. Dependence across records
within a repeat is allowed. A negative result signals unresolved
spread at this simulation precision. This diagnostic is separate
from the prompt-weighted prediction error.

\noindent\phantomsection\label{par:unbalanced}\emph{Unequal numbers of prefixes.}
Use two checkpoints with offsets \(\delta=-1,1\). At each,
prompt A contributes one prefix, B three. Cross both layer levels
\(l=0,1\) and head levels \(h=0,1\) at each prefix. Set \(x=-1\)
on A and \(x=1\) on B. For \(Y=5+2l+3h+2x+\delta\), give each
row weight \(1/(2\cdot2\cdot n_p\cdot4)\), accounting for the two
checkpoints, two prompts, \(n_p\) prefixes and four layer--head
pairs. The weighted mean and variance of \(x\) are zero and one.
The design balances \(x\) independently of \(l,h,\delta\).
Fit an intercept and the two nonreference indicators without
penalty. Penalize only the slope \(b\) on \(x\), at penalty one.
Its objective up to a constant is \((2-b)^2+b^2\), so \(b=1\).
The other coefficients are \(5,2,3\). The unpenalized MSE is 2,
one unit each from \(x\) and \(\delta\).

The calculation in \path{verify_examples.py} reproduces the fit
after duplicating all B records and splitting their weights equally.
For a matrix of paired gains \(\left(\begin{smallmatrix}1&3\\5&7
\end{smallmatrix}\right)\) with prompts in rows and checkpoints in
columns, resampling two whole prompts gives averages \(2,4,4,6\)
for AA, AB, BA, BB. Each draw keeps both checkpoint columns.

\smallskip\noindent\phantomsection\label{par:calibration}\emph{Calibration before and after fitting.}
Take \(H=e_1e_1\T\) in dimension two. Use the two sources in
the example following~\eqref{eq:calibration-mass} and a third
missing a raw matrix in one paired condition. Exclude the third
in both conditions before fitting. At multiplicities \(1,1,1\)
the mean is \(H\). At \(1,3,0\) it is \(3H/2\). At \(0,0,3\)
no mass remains. If a required stored-cache residual fails for
a secondary score fit, retain the mean and its original weights
and withhold that secondary comparison. Record the effective
rank, cutoff and adjacent singular values for each solve. Check
the weighted squared residuals by Section~\ref{sec:scaled-control},
separately from the local RMS test. The conditional resampling
analysis holds both the caches and the resulting flags fixed.

\smallskip\noindent\phantomsection\label{par:recalibrate}\emph{An eligibility change after recalibration.}
Take \(d=2\), query \(e_1\), keys \(\pm e_1\) and two assessment
sources with operators \(0\) and \(2e_1 e_1\T\). Each has two
records. Two separate calibration sources supply the same two
operators. A draw taking both copies of either calibration source
gives its operator as the mean cache. The local RMS scores are
then \(0,\sqrt2\) or \(\sqrt2,0\) in source order. Inject
\(2^{-46}\) into the first measured score of each source, leaving
the second intact. This is a controlled discrepancy. The positive
reference passes both tolerances of Section~\ref{sec:prediction}
and the zero reference fails exact agreement. One record fails
directly and its partner is removed. Recalibrating on the other
source reverses eligibility. Retesting only the surviving source
would leave an empty comparison. With discrepancy \(2^{-40}\),
the relative error at \(\sqrt2\) lies between \(10^{-13}\)
and \(10^{-12}\). The primary rule retains one source, the
stricter rule none, and the shared estimate is unavailable.

For the configurations of Section~\ref{sec:synthetic-states} we distinguish repeated-state recovery from prediction on unseen states.
\smallskip\noindent\emph{Regression results for the collapsed reference.}
With \(c_{\rm ref}\) the baseline MSEs are \(0.176914\) and
\(0.006054\), respectively. Table~\ref{tab:collapsed-width} gives mean percentage reductions
in assessment MSE relative to these baselines on balanced synthetic
prompts. The settings on p.~\pageref{sec:reg-settings} specify the
splits, penalties and draws.
\begin{center}\small
\begin{localtable}
\caption{Mean width prediction with the collapsed reference.}\label{tab:collapsed-width}
\begin{tabular}{@{}lrr@{}}
\toprule
Synthetic width predictor & Two segments & Segment and rhombus\\
\midrule
Exact width & \(0\%\) & \(99.9902\%\)\\
Shared directions on \(X\) & \(99.9902\%\) & \(99.9902\%\)\\
Shared directions on \(S_X\) & \(0\%\) & \(99.9902\%\)\\
Independent panels by prompt on \(S_X\) & \(-0.9080\%\) & \(44.4801\%\)\\
Same independent panels, diameter adjustment & \(0\%\) & \(92.8731\%\)\\
\bottomrule
\end{tabular}
\end{localtable}
\end{center}
Each split repeats the same states, so a scalar distinguishing the
two balanced response levels can explain \(99.9902\%\) of the error
at \(\lambda=0.01\) without demonstrating prediction on new states.
The shared panel on \(X\) nearly eliminates the error even for
congruent segments. At this scale the shared panel on \(S_X\)
gives zero gain on the segments.
With independent panels the mean error increases slightly on segments.
On the shape pair, adjustment for diameter reduces panel variation
and improves prediction.

\smallskip\noindent\emph{Four states with the mean cache.}
The last three columns of Table~\ref{tab:mean-cache} give percentage reductions in MSE using
exact width or one shared panel of 128 directions.
\begin{center}\small
\begin{localtable}
\caption{Prediction gains for four states with the mean cache.}\label{tab:mean-cache}
\begin{tabular}{@{}lrrrr@{}}
\toprule
Four equally weighted states & Base MSE & Exact width & Panel on \(X\) & Panel on \(S_X\)\\
\midrule
Congruent segments & \(0.224398\) & \(0\%\) & \(99.9902\%\) & \(0\%\)\\
Segment and rhombus & \(0.000469\) & \(99.9902\%\) & \(99.9902\%\) & \(99.8942\%\)\\
\bottomrule
\end{tabular}
\end{localtable}
\end{center}
These splits also repeat the same four states, so the percentages
measure recovery of familiar contrasts. A shared panel on \(X\) can
still make orientation alone appear predictive. At fixed row labels
\(S_X\) removes the effect of feature rotation in exact arithmetic.
In the shape family,
however, the two segments differ by a row permutation. The shared
panel gives widths \(1.96295,1.95282\) on them and \(2.18898\) on
both rhombi, explaining the \(99.8942\%\) entry.
The four-state calculation (p.~\pageref{sec:four-settings}) gives the
settings. These synthetic tests leave predictive value on trained
networks open.

\smallskip\noindent\emph{A change of scale with a fixed outcome.}
Even a shared panel on the computed \(S_X\) can distinguish
congruent segments. For \(d=3,64\) let \(u=e_1-e_2,\ v=e_2-e_3\)
and take \(r=u,-u,v,-v\). At scale \(t>0\) set
\[
 A_r=\one\one\T+t u r\T,\quad X_r=CA_r=t u r\T,\quad
 X_rX_r\T=2t^2uu\T,\quad S_{X_r}=tuu\T .
\]
Indeed \(r\T r=u\T u=2\), so the last matrix is positive semidefinite
and squares to the prescribed Gram. All four states have the same
mean, energy \(4t^2\), diameter and width \(2\sqrt2\,t\). For any
fixed panel the projected ranges agree state by state.

Hold the response fixed by setting \(W_A=(0.4/t)I\) and
\(b_W=(1-0.4/t)\one\one\T\) in~\eqref{eq:alm}, with unit
exponents and identity final multiplication. The argument of
\(\psi\) is then \(\one\one\T+0.4u r\T\). With the balanced
mean operator, query \(\sqrt{d/2}\,u\) and keys \(\pm e_1\), the
four outcomes are again \((a,a,0,0)\).

For one shared panel at seed 14, Table~\ref{tab:width-floor} shows the fitting
standard deviation of the numerical widths. The last columns
give the assessment MSE reductions in both dimensions. The
contrast test uses only shifted differences and the absolute
cutoff. The extra test also uses the unshifted width scale.
\begin{center}\small
\begin{localtable}
\caption{Numerical width variation and the storage threshold.}\label{tab:width-floor}
\begin{tabular}{@{}rrrrr@{}}
\toprule
\(t\)& SD at \(d=3\)& SD at \(d=64\)& Contrast test & With extra test\\
\midrule
1 & \(8.882\cdot10^{-16}\)& \(6.661\cdot10^{-16}\)&0&0\\
1024 & \(9.095\cdot10^{-13}\)& \(6.821\cdot10^{-13}\)&0&0\\
2048 & \(1.819\cdot10^{-12}\)& \(1.364\cdot10^{-12}\)&0.2243757961&0\\
4096 & \(3.638\cdot10^{-12}\)& \(2.728\cdot10^{-12}\)&0.2243757961&0\\
\bottomrule
\end{tabular}
\end{localtable}
\end{center}
At the two larger scales rounding creates a two-level contrast.
After scaling it explains \(99.9902\%\) of the baseline MSE
\(a^2/4\). Projection on the constant baseline leaves the contrast
intact. The extra test changed four of eight inclusion decisions
for each of width and residual in each fitting phase. All eight
gave zero gain for all three multipliers. The analytic root and
the diameter adjustment also gave zero gain. These last-bit
effects depend on the library. A shared-panel control measures
sensitivity to rounding. Its frequency under independent prompt
panels remains unknown.

\par\smallskip\noindent\phantomsection\label{sec:anchor-control}\emph{Two queries and an anchored fit.}
At \(d=2\) use keys \(\pm e_1\), equal weights and
\[
 \tilde q_+=(1,t)\T,\qquad \tilde q_-=(1,0)\T,\qquad
 G_\pm=\begin{pmatrix}a&0\\ \pm h&0\end{pmatrix},\qquad G_0=\diag(a,0).
\]
The two equations give \(c_{11}=a\) and \(c_{11}+t c_{21}=a+th\), hence \(c_{21}=h\)
for \(t>0\). At \(t=1\) the two positive singular values are \(0.809017\) and
\(0.309017\). Both orders in Table~\ref{tab:anchor-order} retained rank two in every case at relative cutoff \(10^{-13}\).

\noindent\begin{localtable}
\caption{Order of operations in the anchored two-query fit.}\label{tab:anchor-order}
\begin{tabular*}{\linewidth}{@{\extracolsep{\fill}}lllll@{}}
\toprule
\thh{\(a\)} & \thh{\(t\)} & \thh{\(h\)} & \thh{Project first, \(c_{21}\)} & \thh{Difference first, \(c_{21}\)}\\
\midrule
\(2^{54}\)&1&1&0&1\\
1&1&\(2^{-54}\)&0&\(2^{-54}\)\\
1&\(2^{-32}\)&\(2^{-22}\)&0&\(\simeq 2^{-22}\)\\
\bottomrule
\end{tabular*}
\end{localtable}

On the assessment query \(e_2\) with the same keys and native \(G_+\), the centered
attention score root mean square (RMS) error is \(|h-c_{21}|/\sqrt2\). It falls from \(0.707107\)
to zero in the first row. Projecting first loses the entire coefficient
in the second row too, with a very small absolute error. Using the
stored cache gives RMS errors \(0,0,7.49\cdot10^{-23}\) in row
order for the difference-first solve. The strict relative check in
Section~\ref{sec:scaled-control} flagged both calibration residuals
in each row in our binary64 run.

The distinction matters even at the study scale. For head dimension \(d=64\), sixteen calls with 64 keys each
constrain at most \(16\cdot63=1008\) of the 4096 coordinates. The anchor supplies the
unobserved component.

In each difference-first solve the recovered \(c_{21}\) agrees with
\(h\) at relative tolerance \(2\cdot10^{-14}\) and zero absolute
tolerance. The checks also cover invalid anchors, a single allowed
key, deficient rank and an anchor in a discarded direction.

\smallskip\noindent\emph{Permuting features.}
Take \(d=64\), \(u=e_1-e_2\), \(r=(128,2^{-20},\ldots,2^{-20})\T\) and let \(r'\)
reverse \(r\). Set \(A_v=\one\one\T+uv\T\) for \(v=r,-r,r',-r'\) in order. The row
labels are fixed. All four stored arrays give the same exact squared pair distances. In
particular,
\[
 \EE(A_v)=\nf{CA_v}^2
 =\frac1d\sum_{i<j}\nrm{(A_v)_{i,:}-(A_v)_{j,:}}_2^2
 =32768+126\cdot2^{-40}.
\]
Apply \(z\mapsto z^2/(1+e^{-z})+10^{-9}\) entrywise to \(\one\one\T+(0.4/128)uv\T\),
compare to the mean of the four operators and use query \(\sqrt{32}\,u\) with keys
\(\pm e_1\). The two levels of score error, about \(0.947413\) and
\(6.99\cdot10^{-9}\), reflect which coordinate the keys read. True energy and width are
constant.

We cycled the states over 48 fitting, 24 validation and 64 assessment records with 128
shared directions and seed 14. The offsets in Table~\ref{tab:energy-order} are measured from 32768 in units of
\(2^{-37}\). The exact offset before rounding is \(15.75\) in every state.

\noindent{\small\begin{localtable}
\caption{Rounding of row energy and baseline prediction error.}\label{tab:energy-order}
\begin{tabularx}{\linewidth}{@{}Yrrr@{}}
\toprule
\thh{Calculation}&\thh{States 1, 2}&\thh{States 3, 4}&\thh{Base assessment MSE}\\
\midrule
Sum of centered squares in binary64&14&15&0.0000219976\\
Exact pair sum, rounded once&16&16&0.2243977904\\
\bottomrule
\end{tabularx}
\end{localtable}\par}

The first spread, \(2^{-38}\), exceeds \(10^{-12}\). With penalty \(0.01\) this produces an apparent \(99.9902\%\) fall in baseline mean squared error (MSE). The incremental width gain is zero in both calculations. These offsets describe one reduction order. They give no frequency estimate for trained networks.

The first row uses just the difference screen. To avoid dependence
on summation order in small controls, form the exact rational sum
of squared pair distances of the stored numbers, divide by the
row count, then round once. Test invariance of the reference,
omissions and predictions under permutation and also force a
one-spacing contrast to check the resolution screen independently
of the native reduction order.
\par\smallskip\noindent\phantomsection\label{sec:reg-settings}\emph{Regression settings.}
In \texttt{width\_controls.py} each record represents one synthetic
prompt at fixed length, layer and head. Use disjoint balanced sets of
48 fitting, 24 validation and 64 assessment records. Choose the penalty
separately for each design by validation on the ordered grid
\(0.01,0.1,1,10\) (p.~\pageref{par:ranking}). Use
\path{ridge_reference.py} for the exact comparisons
\eqref{eq:paired-risk}--\eqref{eq:survival}, then refit on all
72 training records. The single panel on the
congruent segments uses NumPy's default generator with seed 14 and
128 directions. For Table~\ref{tab:collapsed-width}, reset the seed to 20261213
for each control and sampling scheme. Use 512 replicates of 128
directions per panel. A shared panel spans all splits. The programs
check the collapsed reference and the balanced native mean separately.
In each two-state test the latter has a constant target in exact
arithmetic. Use half the observed contrast for both states to avoid
a spurious difference from rounding. These tests require no checkpoint
weights. The checkpoint study additionally requires prompt weights
and unpenalized layer and head indicators.

\smallskip\noindent\emph{Centering and numerical resolution.}
For each fitting set \(F\) (48 records, then 72), choose its first
record \(i_0\). For a continuous column \(x\), set \(x'=x-x_{i_0}\one\).
Subtract the fitting mean of \(x'\) and divide by its fitting population
standard deviation only if
\[
 \operatorname{sd}_F(x')>\max\{10^{-12},\,a e\|x'_F\|_\infty\},
 \qquad e=2^{-52},\quad a=64 .
\]

For each computed baseline and the duplicate also require
\(\operatorname{sd}_F(x')>a e\|x_F\|_\infty\) before retaining
the column. Flag borderline results for recomputation from the
stored inputs at higher precision. Retain verified differences in
resolved coordinates. For an independently supplied resolved
column omit only the extra unshifted test. Record the source,
precision and decision for each column at fit and refit.
Otherwise omit the column. Apply the same transformation on held-out
rows. Let the \(h\) columns of \(H\) be the intercept and retained
baseline predictors. Put \(v=w-w_{i_0}\one\) for the estimated
width \(w\). Project \(v_F\) onto the column space of \(H_F\) by
minimum-norm least squares with relative singular-value cutoff
\(e\max(|F|,h)\). With coefficients \(\hat b\) keep
\(r=v-H\hat b\) on all records. For adding \(r\) to the fit
apply the column test above and also require
\[
 \operatorname{sd}_F(r)>
 \tau_r=\max\{10^{-12},\,ae(\|v_F\|_\infty+
              \|\,|H_F|\,|\hat b|\,\|_\infty)\}.
\]
Here absolute values inside the product are entrywise. This screen
allows for cancellation. It does not certify an ill-conditioned solve.
Record the scales, tolerances, rank and omissions. In a prompt-weighted
fit use the same reference rule with weighted means and spreads and
multiply the least-squares rows and responses by square roots of their
weights. Keep the layer and head indicators unscaled and unpenalized.

For estimates using a numerical \(S_X\), including the paired
adjustment, compute
\[
 \tau_{\rm num}=ae\|w_F\|_\infty
\]
on the original width column before any subtraction. Require
\(\operatorname{sd}_F(v)>\tau_{\rm num}\) for the width extension
and \(\operatorname{sd}_F(r)>\tau_{\rm num}\) for the residual
extension in addition to the tests above. The residual uses
the width floor even though it is formed by cancellation.
At \(t=4096\) the two floors are \(1.4812\cdot10^{-10}\) and
\(1.5487\cdot10^{-10}\). Store the original and effective
thresholds, both spreads, projection rank and changes in each
decision. These numerical tolerances, the storage floor for
\(\EE(A)\) and panel sampling variation address distinct effects.

For a geometric reference in the rescaling test, compare all
labeled squared row distances exactly using the integer grids
for the diameter calculation. Divide each squared integer distance
by the square of that record's grid denominator before comparing
records. The squared-distance matrix \(\Delta\) determines the row
Gram \(XX\T=-C\Delta C/2\) by double centering. Identical matrices
therefore permit one reference square root across the states.
Compare the analytic \(tuu\T\) on the shared panel with four
independent factorizations. This check retains row labels and does
not pool independent prompt panels.

\smallskip\noindent\phantomsection\label{sec:free-intercept}\emph{A free intercept.} For the synthetic regression with retained design \(Z\), let
\(Z_c=Z_F-\one\bar z_F\T\). An unpenalized intercept gives
\[
 (Z_c\T Z_c/|F|+\lambda I)\hat\beta
  = Z_c\T(y_F-\bar y_F\one)/|F|,
 \qquad \hat y_i=\bar y_F+(z_i-\bar z_F)\T\hat\beta .
\]
Recenter even after standardization. For a free intercept \(\alpha\)
and any fixed shift \(c\),
\[
 ((\alpha-c)+z_i\T\beta-(y_i-c))^2=(\alpha+z_i\T\beta-y_i)^2 .
\]
Translation is a bijection on intercepts, so this preserves every
weighted loss and leaves the slope penalty unchanged. In binary64
set \(y'_i=y_i-y_{i_0}\) locally for each fit, before any mean or
constant test. Substitute \(y'\) for \(y\) in the solve and compute
\(\bar y'_F+(z_i-\bar z_F)\T\hat\beta-y'_i\) directly in scoring.
Restoring the absolute level can lose the slope contribution.
A constant fitting response gives prediction zero in these
coordinates, with held-out loss still computed against \(y'_i\).

For \(b_i=i\bmod2\), \(0\le i<136\), take a constant baseline
and duplicate, extra predictor \(2+b_i\), and response \(c+h b_i\).
The standardized predictor is \(2b_i-1\), so the balanced calculation
in Section~\ref{sec:synthetic-states} gives the MSE reduction
\[
 \frac{h^2}{4}\left[1-\left(\frac{\lambda}{1+\lambda}\right)^2\right],
 \qquad \lambda=0.01 .
\]
For \(2^{-52}b_i\), \(1+2^{-52}b_i\) and \(2^{52}+b_i\), all input
levels are exactly representable. In the last two cases the exact
mean is halfway between adjacent floats. Computing and scoring
at absolute levels gave zero improvement in those cases.
Translation gives \(99.990197\%\) for all three. The first two
absolute reductions are \(1.2324743\cdot10^{-32}\), the third
is \(0.24997549\). Check the signed differences with relative
tolerance \(10^{-13}\) and zero absolute tolerance, including
reversed levels. Shifting cannot restore lost input precision.

\smallskip\noindent\emph{Supplied contrasts and cancellation.}
An externally supplied, exactly resolved predictor has no SVD
step. Use the contrast and cancellation tests alone.
For \(y_i=i\bmod 2\) with a
constant baseline, \(w_i=2^{14}+2^{-38}y_i\) has spread \(2^{-39}\).
The exact mean lies halfway between two adjacent binary64 values.
Rounding it before subtracting can give standardized levels \(0,2\).
Subtracting the fitting reference first gives \(-1,1\). The reduction
in assessment MSE is \(99.990197\%\) at \(\lambda=0.01\), also when
the offset is removed.

As a redundancy test set both width and diameter to
\(v_i=2^k(10^5+y_i)\) and include \(v_i^2/2,v_i/\sqrt2,v_i\)
alongside constants in the baseline. The exact residual is zero.
At \(k=16\) one refit gave spread \(5.46\times10^{-12}\), above
the absolute cutoff but below \(\tau_r\simeq1.86\times10^{-9}\).
For \(k=0,16,20,35\) both fits omit the residual. Its gain is zero,
while the deliberate duplicate gives about \(43.6564\%\) through
changed shrinkage. To test a genuine contrast, use baseline \(1+y_i\)
and add the repeated pattern \((-1,-1,1,1)\) times \(2^{-40}\)
or \(2^{-39}\) to form the width column. This pattern is orthogonal
to the intercept and baseline. Only the larger residual is retained.
These decisions agree for \(a=32,64,128\). The last digits of
floating-point residuals may depend on the numerical library.

To isolate the extra floor, use \(b_i\) in the baseline and pass
\(2^{14}+b_i+h s_i\) through the computed-width rule, with \(s_i\)
repeating \((-1,-1,1,1)\). The width passes. Orthogonality gives
residual \(hs\) exactly over the reals. The three multipliers
omit the residual at \(h=2^{-34}\) and retain it at \(2^{-30}\).
At \(2^{-31}\) only \(128\) omits it. Thus even a true contrast
can be sensitive to the resolution convention.

\smallskip\noindent\emph{Diagnostics for the collapsed reference.}
The shared direct panel ranked the first segment higher in 263 of
512 trials. Reversing the order changes the sign of the fitted slope.
Using \(S_X\) dropped the width and residual columns on congruent
segments in every shared-panel fit. With independent panels on these
segments, 200 of 512 unadjusted fits improved on baseline despite a
negative average. The spread of panel averages was \(0.00335\),
close to \(0.07565/\sqrt{512}\). The companion program reports
panel variation and the noise correction for each fit design.

\smallskip\noindent\phantomsection\label{sec:four-settings}\emph{Four states with a mean cache.}
Use the same split sizes and penalties for the function
\texttt{example\_four\_state\_mean} in \texttt{verify\_examples.py}.
Repeat each group of four equally often in each split. For \(A_v\)
at \(t=0.4\), take \(v\) in the order
\(e_1-e_2,e_2-e_1,e_2-e_3,e_3-e_2\). For rows
\(e_1,v/2,-e_1,-v/2\), use \(v=e_1,-e_1,e_2,-e_2\).
Compute the arithmetic mean of the four operators after applying
the readout to each configuration. Use the queries and keys in
Section~\ref{sec:synthetic-states} to check each error against the stated
contrast. Reset the generator to seed 14 for each family and share
one panel of 128 directions across all states and splits.

For an independent-panel check of the mean cache, reset the generator
to seed 110064 per family. Draw 128 directions per record in each of
512 refits. Reuse the draws for the diameter adjustment. Table~\ref{tab:independent-panels} gives the mean reductions in assessment MSE with Monte Carlo standard errors.
\begin{center}\small
\begin{localtable}
\caption{Mean error reductions with independent Gaussian panels.}\label{tab:independent-panels}
\begin{tabular}{@{}lrr@{}}
\toprule
States & \(S_X\) & With diameter adjustment\\
\midrule
Congruent segments & \(-0.002154\ (0.000295)\) & \(0\ (0)\)\\
Segment and rhombus & \(0.0002100\ (0.00000172)\) & \(0.0004346\ (0.00000036)\)\\
\bottomrule
\end{tabular}
\end{localtable}
\end{center}
Here each standard error is the sample standard deviation of the
paired reductions divided by \(\sqrt{512}\). It describes variation
over direction panels conditional on the synthetic states. The
assessment prompts in the proposed checkpoint study are a separate
source of uncertainty.

\section{Correspondence with the Lean formalization}\label{sec:lean}

The companion repository provides the Lean library, proof map,
research code, pilot measurements, synthetic data and instructions
for reproducing the checks.
\begin{center}
\url{https://github.com/burcgokden/PLDR-LLM-Tensor-Geometry}
\end{center}
This article uses commit
\href{https://github.com/burcgokden/PLDR-LLM-Tensor-Geometry/tree/423284acdc9763b8d3bf08ec21499f97377474fa}{\texttt{423284acdc9763b8d3bf08ec21499f97377474fa}}.

Table~\ref{tab:lean} lists independent checks with Lean 4.19.0 and
Mathlib v4.19.0. In the table, width 64 means head dimension \(d=64\). Modules denote files in \texttt{PLDRGeometry/}.
Within a row, declarations are grouped in module order.
Declarations have prefix \texttt{PLDR.}, followed by \texttt{Wires.}
for the wire modules and \texttt{Coding.} for Proposition~\ref{prop:rate}.
The rows for \texttt{FiniteSelector} use the full prefix
\texttt{PLDR.Wires.FiniteSelector.} The seven modules
\texttt{Response}, \texttt{CommonRows}, \texttt{Panel},
\texttt{Integral}, \texttt{OutputFit}, \texttt{Consequences} and
\texttt{AllWidths} include their names in the declaration column.
The namespace \texttt{OddPanel} also belongs to module \texttt{Panel}.

\newcommand{\leanname}[1]{\texttt{\detokenize{#1}}}
\begingroup
\renewcommand{\leanname}[1]{\begingroup
  \sbox0{\fontsize{8.4}{10.2}\selectfont\texttt{\detokenize{#1}}}\ifdim\wd0>\linewidth\resizebox{\linewidth}{!}{\usebox0}\else\usebox0\fi
  \endgroup}
\fontsize{9}{10.2}\selectfont
\setlength{\tabcolsep}{3pt}\renewcommand{\arraystretch}{1.03}
\setlength{\LTcapwidth}{\linewidth}
\begin{longtable}{@{}L{.13\linewidth}L{.183\linewidth}L{.32\linewidth}L{.322\linewidth}@{}}
\caption{Scope of the formal checks by result.}\label{tab:lean}\\
\toprule
\textbf{Result} & \textbf{Module} & \textbf{Declaration} & \textbf{Scope}\\
\midrule
\endfirsthead
\multicolumn{4}{@{}l}{\small\textsc{Table \thetable.} Scope of the formal checks by result (continued).}\\[4pt]
\toprule
\textbf{Result} & \textbf{Module} & \textbf{Declaration} & \textbf{Scope}\\
\midrule
\endhead
\eqref{eq:anchor}, \eqref{eq:right}
& Gram\par Rows
& \leanname{gram_dist}\par \leanname{anchor}\par \leanname{right_center}
& Feature distances, anchored reconstruction and centering within each row.\\\addlinespace[3pt]
Thm.~\ref{thm:fiber}
& Gram\par Examples
& \leanname{radial_center_sum}\par \leanname{recover_coordinate}\par \leanname{gram_fiber_one_zero}\par \leanname{gram_fiber}\par \leanname{shared_map}\par \leanname{two_zero_gains}
& Positive offset and at most one zero gain. Includes the all-nonzero case, a shared function and failure for two missing gains.\\\addlinespace[3pt]
Ex.~\ref{ex:translation}
& Examples
& \leanname{translation}\par \leanname{appended_row}
& Two translated inputs and invariance under a constant appended row.\\\addlinespace[3pt]
Cor.~\ref{cor:short}
& FixedLength
& \leanname{fixed_length}
& Both directions at fixed length. The completion formula is proved in the text.\\\addlinespace[3pt]
\eqref{eq:gainfloor}
& Gram
& \leanname{centered_gain_lower}\par \leanname{centered_gain_pair}
& Gain lower bound and a centered contrast for the upper bound. The full estimate in \eqref{eq:stability} is proved in the text.\\\addlinespace[3pt]
Thm.~\ref{thm:response}\par\eqref{eq:response}
& Response
& \leanname{Response.gram_panel}\par \leanname{Response.gram_cross}\par \leanname{Response.response_retraction}\par \leanname{Response.panel_rank}
& Gram and cross term identities, retraction given a left inverse and a rank bound given a factorization. No differentiation.\\\addlinespace[3pt]
\eqref{eq:response}
& Response
& \leanname{Response.mixed_quadratic}
& Iterated derivative along a quadratic path given local differentiability and continuity of the differential at the base point.\\\addlinespace[3pt]
Thm.~\ref{thm:witness}
& Response
& \leanname{Response.row_visibility}
& Vanishing centered rows force zero on the symmetric quotient. No decoder construction or analytic argument.\\\addlinespace[3pt]
Thm.~\ref{thm:witness}
& Panel
& \leanname{Panel.call_bound}\par \leanname{Panel.embedding_room}\par \leanname{Panel.selected_zero}\par \leanname{Panel.common_means}\par \leanname{Panel.cyclic_kernel}\par \leanname{Panel.patterned_kernel}
& Call inequality, embedding dimension and cyclic Vandermonde kernel. The analytic realization is separate.\\\addlinespace[3pt]
\eqref{eq:odd-count}
& Panel
& \leanname{OddPanel.call_bound}\par \leanname{OddPanel.patterned_kernel}
& Odd-width call inequality and cyclic kernel. Positional maps and analyticity are separate.\\\addlinespace[3pt]
\eqref{eq:window-kernel}
& Panel
& \leanname{Panel.selected_kernel}\par \leanname{Panel.window_kernel}
& Kernel from vanishing entries or injective windows and zero moments. The signed window estimates are separate.\\\addlinespace[3pt]
Thm.~\ref{thm:reuse}
& Panel
& \leanname{Panel.anchored_means}
& Common row means given a shared column and entries drawn from the means. The decoder construction is separate.\\\addlinespace[3pt]
Thm.~\ref{thm:bottleneck}
& Response
& \leanname{Response.response_covariance}
& Matrix covariance given the scaled row identity. No spectral optimization or coding limit.\\\addlinespace[3pt]
\eqref{eq:probe-rank}
& CommonRows
& \leanname{CommonRows.repeated_rank}
& Rank of a repeated diagonal block over the reals. The price argument is separate.\\\addlinespace[3pt]
Prop.~\ref{prop:width}
& Rows\par Width
& \leanname{pair_energy}\par \leanname{width_bounds}\par \leanname{collapse_iff}
& Pair identity, bounds under the stated projection hypotheses and fixed-\(d\) limit.\\\addlinespace[3pt]
\eqref{eq:rows}\par\eqref{eq:recorded-energy}
& RecordedPairs
& \leanname{recorded_energy}
& Energy bound with the contribution of coincident inputs. No row map assumed.\\\addlinespace[3pt]
\eqref{eq:gram-energy}
& Rows\par Identities
& \leanname{gram_energy}\par \leanname{centered_fourth}
& Double centering and fourth powers of the singular values.\\\addlinespace[3pt]
Thm.~\ref{thm:transfer}\par\eqref{eq:sensitivity}
& Transfer
& \leanname{radial_difference}\par \leanname{radial_weighted}\par \leanname{radial_bound}\par \leanname{weighted_sensitivity}\par \leanname{sensitivity}
& Finite difference identity and both energy bounds, assuming the pairwise estimate for the row map.\\\addlinespace[3pt]
Thm.~\ref{thm:transfer}\par\eqref{eq:transport}--\eqref{eq:allprices}
& Transfer
& \leanname{transport}\par \leanname{price_energy}
& Centered transport for a fixed nonzero tensor under the placement law.\\\addlinespace[3pt]
\eqref{eq:recorded-bound}
& RecordedPairs
& \leanname{secantSq_nonneg}\par \leanname{distinct_pair_bound}\par \leanname{recorded_bound_iff}\par \leanname{consistent_bound}
& Largest squared secant, zero-distance criterion and specialization to consistent records.\\\addlinespace[3pt]
\eqref{eq:recorded-bound}\par Examples
& Examples
& \leanname{recorded_conflict}\par \leanname{recorded_scale64}
& Three-row conflict and exact squared lengths for the 64-coordinate test. No floating-point assumptions.\\\addlinespace[3pt]
Thm.~\ref{thm:common}\par\eqref{eq:rowloss}
& CommonRows
& \leanname{CommonRows.retract}\par \leanname{CommonRows.fixed_iff}\par \leanname{CommonRows.energy_iff}\par \leanname{CommonRows.projection_loss}\par \leanname{CommonRows.best_rows}
& The same row maps work at each context. Zero row energy, exact recovery and the unique best fit.\\\addlinespace[3pt]
Thm.~\ref{thm:common}\par\eqref{eq:familyrank}
& CommonRows
& \leanname{CommonRows.expanded_rank}\par \leanname{CommonRows.family_rank}\par \leanname{CommonRows.matrix_rank_pow}\par \leanname{CommonRows.power_rank}\par \leanname{CommonRows.rank_limit}
& Real tensor rank after row collapse, rank at every power and the limit of the roots.\\\addlinespace[3pt]
Thm.~\ref{thm:common}\par\eqref{eq:contextloss}
& CommonRows
& \leanname{CommonRows.constant_loss}\par \leanname{CommonRows.constant_iff}\par \leanname{CommonRows.gain_rank}
& Loss for a fixed row and its zero test. Rank bound after centering with fixed gains and shift.\\\addlinespace[3pt]
Cor.~\ref{cor:selector}\par\eqref{eq:selector}
& CommonRows
& \leanname{CommonRows.select_iff}\par \leanname{CommonRows.sum_selected}\par \leanname{CommonRows.one_index}
& Any fixed index works at collapse. For general arrays one index gives at most twice the best total squared error.\\\addlinespace[3pt]
Cor.~\ref{cor:selector}\par Weights
& CommonRows
& \leanname{CommonRows.weighted_one_index}
& One index for the weighted sum. The averaging argument works for arbitrary real weights.\\\addlinespace[3pt]
Prop.~\ref{prop:cross}\par\eqref{eq:cost}
& Wires\par Center\par Bridge
& \leanname{gram_price}\par \leanname{frame_projection}\par \leanname{centered_price}\par \leanname{contract}\par \leanname{polar_gram}
& Frame, retraction, calibrated product and contraction with actual inputs.\\\addlinespace[3pt]
Prop.~\ref{prop:tight}
& Consequences
& \leanname{Consequences.entropy_balance}
& Scalar balance after adding wires. The diagonal extraction uses the tight support theorem.\\\addlinespace[3pt]
Lemma~\ref{lem:price-cut}
& Consequences
& \leanname{Consequences.pivot_price}
& Limit of a supplied price bound given the pivot inequalities. No slice construction.\\\addlinespace[3pt]
\S\ref{sec:compression}
& Consequences
& \leanname{Consequences.rank_lt_two_bits}
& Rank at most three given the cut bound and price below two. No projections.\\\addlinespace[3pt]
\eqref{eq:support-split}
& Consequences
& \leanname{Consequences.support_split}
& Scalar estimate given the two form bounds and the squared norm sum. No spectral or subdivision argument.\\\addlinespace[3pt]
Thm.~\ref{thm:polar}\par\eqref{eq:polarbound}
& Output
& \leanname{output_action}\par \leanname{output_upper}
& Upper bound under product calibration and output monotonicity for a nonzero polarization.\\\addlinespace[3pt]
Thm.~\ref{thm:polar}\par Balance
& Balance
& \leanname{symmetric_balance}\par \leanname{centered_balance}\par \leanname{balanced_product}
& Partial traces given the diagonal blocks in an adapted basis. Density multiplies on regrouping.\\\addlinespace[3pt]
Thm.~\ref{thm:polar}\par Projectors
& SliceProjectors
& \leanname{polar_projector}\par \leanname{centered_projector}
& Both slice arrays give balanced symmetric projectors with the stated factorization, including the centered change of basis.\\\addlinespace[3pt]
Thm.~\ref{thm:polar}\par Average
& Balance
& \leanname{sign_sum}\par \leanname{permutation_sum}\par \leanname{signed_average}\par \leanname{translated_projector}
& First-input average for a balanced matrix and preservation of the projector identities.\\\addlinespace[3pt]
Thm.~\ref{thm:polar}\par Spanning
& WireRate\par Coverage
& \leanname{greedy}\par \leanname{cover_stop}\par \leanname{trace_gain}\par \leanname{coverage}
& Partial check. Coverage at the stated ceiling given balance, projection identities and integer traces.\\\addlinespace[3pt]
Thm.~\ref{thm:polar}\par Full span
& BalancedRecovery
& \leanname{full_span}
& Given a balanced symmetric idempotent and positive density at most one, constructs the uncovered projections and proves spanning at the stated ceiling.\\\addlinespace[3pt]
Thm.~\ref{thm:polar}\par Tokens
& TokenWire
& \leanname{token_action}\par \leanname{FeatureRecovery.with_tokens}
& Local feature maps preserve the common input factor. Its identity case restores the token wire.\\\addlinespace[3pt]
Thm.~\ref{thm:polar}
& Consequences
& \leanname{Consequences.strict_rank_gap}
& Strict scalar comparison for the two slice counts. No entropy theorem.\\\addlinespace[3pt]
Cor.~\ref{cor:wire}\par One copy
& OneCopy
& \leanname{OneCopy.one_fails}\par \leanname{OneCopy.two_exist}
& One selector value fails and two suffice for the feature block with a common second identity. No span hypothesis.\\\addlinespace[3pt]
Cor.~\ref{cor:wire}\par Products
& FiniteSelector
& \leanname{pair_translates}\par \leanname{pair_recovers}\par \leanname{two_copies}
& Regrouped feature recoveries share a pair of selectors on one edge. Two copies use four values with a common second map.\\\addlinespace[3pt]
Cor.~\ref{cor:wire}\par Width 64
& FiniteSelector
& \leanname{width64}
& Integer conclusion for \(1\le N\le4\) given \(64^{2N}\le mr^N\), \(m\le2^N\) and \(r=2080\) or \(2079\).\\\addlinespace[3pt]
Cor.~\ref{cor:wire}\par Pivot
& FiniteSelector
& \leanname{pivot_mass64}\par \leanname{width64_spread}\par \leanname{width64_endpoints}\par \leanname{width64_choice}
& Scalar mass step and exact spread and rank comparisons at width 64. The minima for five and six copies assume the cut and pivot bound.\\\addlinespace[3pt]
Cor.~\ref{cor:wire}\par\eqref{eq:wiremin}
& OneWire\par WireRate
& \leanname{full_slices}\par \leanname{uses_one_wire}\par \leanname{recover_product}\par \leanname{cut_bound}\par \leanname{wire_rate}
& Partial check. One wire with a common second map, recovery given span, cut after compression and limit given size bounds.\\\addlinespace[3pt]
Cor.~\ref{cor:wire}\par Recovery
& BalancedRecovery
& \leanname{balanced_recovery}
& Given that projector and its factorization through the transformed slices, constructs a local recovery with a common second map.\\\addlinespace[3pt]
Cor.~\ref{cor:wire}\par Powers
& SliceProjectors
& \leanname{regroup_projectors}\par \leanname{Slices.power_projector}
& Regrouping and finite powers preserve the factorization and multiply the densities.\\\addlinespace[3pt]
Cor.~\ref{cor:wire}\par Slices
& SliceProjectors
& \leanname{polar_two_copies}\par \leanname{polar_recovery}
& For either polarization at \(3\le d\), two copies and arbitrary powers admit feature recovery at the covering bound with a common second map.\\\addlinespace[3pt]
Cor.~\ref{cor:wire}\par Tokens
& TokenWire
& \leanname{polar_token_recovery}
& Both polarizations at all powers with the token wire and a common second action at the covering bound.\\\addlinespace[3pt]
Cor.~\ref{cor:wire}\par Cut and tokens
& TokenWire
& \leanname{full_token64}\par \leanname{centered_token64}\par \leanname{cut_with_tokens}
& Covering construction at width 64 for both ranks. The cut uses a nonempty token type and compressed outputs.\\\addlinespace[3pt]
Cor.~\ref{cor:wire}\par Output rank
& TokenWire
& \leanname{raw_cut_with_tokens}
& Cut by the actual rank of uncompressed slices, with a nonempty token type. The text computes the two ranks.\\\addlinespace[3pt]
Cor.~\ref{cor:wire}\par Pairs
& FiniteSelector
& \leanname{certificate_endpoints}\par \leanname{extra_ceilings}\par \leanname{width64_extension}
& Two-coordinate test. Rational endpoints and ceilings. The conclusions assume the cut and the upper bound with constant 1249/1250.\\\addlinespace[3pt]
Cor.~\ref{cor:wire}\par Four slots
& FiniteSelector
& \leanname{ordinary_endpoints}\par \leanname{ordinary_cut}\par \leanname{ordinary_ten}
& Four-coordinate test. Given integral bounds, check the endpoints. The ordinary minimum 877 assumes the cut and the stronger ceiling.\\\addlinespace[3pt]
Cor.~\ref{cor:wire}
& Consequences
& \leanname{Consequences.ceiling_of_cut}\par \leanname{Consequences.rounded_rate}
& Ceiling from a cut and attainability, and the limiting rate from supplied bounds.\\\addlinespace[3pt]
\eqref{eq:polarcorrelation}\par Correlation
& Output
& \leanname{recover_centered}\par \leanname{full_overlap}\par \leanname{centered_overlap}\par \leanname{identity_interval}\par \leanname{centered_interval}
& Overlap and the separate intervals for \(\PS_\R\) under the correlation hypothesis.\\\addlinespace[3pt]
\S\ref{sec:inference}
& Rank\par Examples
& \leanname{rank_jump}\par \leanname{readout_defect}\par \leanname{cache_pairs}
& Rank example, readout defect and weighted cache identity. The softmax arguments are in the manuscript only.\\\addlinespace[3pt]
\eqref{eq:selected-head}\par Selection
& CommonRows
& \leanname{CommonRows.selected_head}
& One index for all contexts given the local squared loss estimate and nonnegative weights.\\\addlinespace[3pt]
\S\ref{sec:pilot}.2
& Panel
& \leanname{Panel.right_gram}
& Column Gram after removing a factor with orthonormal columns. Exact arithmetic only.\\\addlinespace[3pt]
\S\ref{sec:pilot-transfer}
& OutputFit
& \leanname{OutputFit.retention_boundary}
& Undefined fraction for a zero map. For a nonzero map the fraction vanishes exactly on its kernel.\\\addlinespace[3pt]
\eqref{eq:output-loss}\par\eqref{eq:prefix-gain}
& OutputFit
& \leanname{OutputFit.residual}\par \leanname{OutputFit.constant_output}\par \leanname{OutputFit.pooled_loss}
& Unit direction and finite arrays. The residual applies per prediction, the mean to a nonempty panel. No measured gains.\\\addlinespace[3pt]
\eqref{eq:prefix-gain}\par\eqref{eq:scaled-gain}
& OutputFit
& \leanname{OutputFit.scaled_loss_gain}
& Gain numerator for finite real arrays with one multiplier per call. The choice of scales and the measurements are separate.\\\addlinespace[3pt]
\eqref{eq:scale-gaps}
& OutputFit
& \leanname{OutputFit.scale_square}\par \leanname{OutputFit.scale_variance}\par \leanname{OutputFit.scale_nonneg}
& Square completion, weighted variance and the nonnegative scale bound for positive predicted energies. No measurements.\\\addlinespace[3pt]
\eqref{eq:fixed-map}\par \S\ref{sec:output-checks}
& OutputFit
& \leanname{OutputFit.fixed_map_loss}
& Coordinatewise sum of squared residuals about a common map on a nonempty panel. Supplied real arrays only.\\\addlinespace[3pt]
\eqref{eq:operator-bound}
& OutputFit
& \leanname{OutputFit.sensitivity}
& Two continuous linear maps and a positive divisor. No rounding analysis.\\\addlinespace[3pt]
\eqref{eq:score-square}\par Numerators
& OutputFit
& \leanname{OutputFit.score_numerators}
& Nonempty score array. The squared numerator sum equals the centered sum of squares times the squared count.\\\addlinespace[3pt]
\eqref{eq:score-square}\par Pairs
& OutputFit
& \leanname{OutputFit.score_pairs}
& Ordered pair formula with twice the unordered denominator for positive width and a nonempty array. No rounding claim.\\\addlinespace[3pt]
\S\ref{sec:finite-examples}\par \S\ref{sec:synthetic-states}
& Examples
& \leanname{diameter_tie_85}\par \leanname{ridge_square}\par \leanname{balanced_gain}
& Three squared distances, the balanced ridge objective and its gain over the mean. Exact real identities only.\\\addlinespace[3pt]
\S\ref{sec:scaled-control}
& Response
& \leanname{Response.anchor_difference}
& Linearity of a weighted correction. No precision guarantee.\\\addlinespace[3pt]
\eqref{eq:invariantwidth}\par \S\ref{sec:diagnostics}
& Examples
& \leanname{scaled_segment}\par \leanname{shifted_loss}
& Segment Gram at any scale and weighted loss under translation of a free intercept. Real arithmetic only.\\\addlinespace[3pt]
\S\ref{sec:penalty-only}
& Consequences
& \leanname{Consequences.tuned_gain}
& Paired risk identity at two penalties. No fitting or assessment procedure.\\\addlinespace[3pt]
\eqref{eq:calibration-mass}
& OutputFit
& \leanname{OutputFit.prompt_mass}
& Normalization of retained multiplicities at positive total mass. Eligibility and resampling are separate.\\\addlinespace[3pt]
\eqref{eq:paired-risk}
& OutputFit
& \leanname{OutputFit.paired_risk}
& Weighted loss difference on common records. Supplied residuals.\\\addlinespace[3pt]
\eqref{eq:unscaled-ridge}
& OutputFit
& \leanname{OutputFit.unscaled_ridge}
& Slope rescaling and variance penalty for supplied positive scales.\\\addlinespace[3pt]
\eqref{eq:survival}
& OutputFit
& \leanname{OutputFit.minimizer_survives}
& A minimizer survives strict elimination given sound lower bounds.\\\addlinespace[3pt]
App.~\ref{sec:appendix}\par Masks
& Mask
& \leanname{score_factor}\par \leanname{causal_bounds}
& Regrouping and causal rectangles under the mask law.\\\addlinespace[3pt]
Thm.~\ref{thm:maskprice}
& Consequences
& \leanname{Consequences.middle_mask}
& Coincidence of the two objectives in the middle placement. No optimization over laws.\\\addlinespace[3pt]
Thm.~\ref{thm:maskrate}
& Consequences
& \leanname{Consequences.mask_gap}\par \leanname{Consequences.component_gap}
& Scalar differences of both rate bounds given the entropy splits. No coding or converse argument.\\\addlinespace[3pt]
Thm.~\ref{thm:maskrate}\par Support
& Consequences
& \leanname{Consequences.uniform_component_iff}
& On active vertices the uniform edge law factors exactly for complete support. The entropy argument is separate.\\\addlinespace[3pt]
\eqref{eq:edge-gap}
& Consequences
& \leanname{Consequences.edge_label_gap}
& Scalar gap given the joint entropy split for a deterministic label. No coding argument.\\\addlinespace[3pt]
\eqref{eq:stochastic-gap}
& Consequences
& \leanname{Consequences.stochastic_label_gap}
& Scalar gap with common rate given by joint entropy minus conditional entropy. No coding argument.\\\addlinespace[3pt]
Prop.~\ref{prop:bridge}\par\eqref{eq:bridge-saving}
& Consequences
& \leanname{Consequences.bridge_incidence}\par \leanname{Consequences.bridge_saving}
& Counts by vertex and scalar simplification given the conditional entropies. The optimality proof is separate.\\\addlinespace[3pt]
\eqref{eq:bridge-pair}
& Consequences
& \leanname{Consequences.two_edge_ratio}
& Exact rational comparison given the class sizes and degree products. No partition enumeration.\\\addlinespace[3pt]
\eqref{eq:block-description}
& Consequences
& \leanname{Consequences.block_lower}
& Weighted sum given the chain rule, entropy inequalities and individual minima. No covering argument.\\\addlinespace[3pt]
Prop.~\ref{prop:causal}\par\eqref{eq:causal-prefix}\par\eqref{eq:causal-moment}\par\eqref{eq:causal-increment}
& Consequences
& \leanname{Consequences.causal_moment}\par \leanname{Consequences.causal_increment}\par \leanname{Consequences.causal_telescope}
& Scalar steps given the moment bound and index sum. Summing the supplied increments and testing equality at the last step.\\\addlinespace[3pt]
Prop.~\ref{prop:rate}\par Arrays
& Dense
& \leanname{dense_split}\par \leanname{both_mask}\par \leanname{masked_wire}\par \leanname{both_contracts}\par \leanname{both_overlap}
& Separate token equalities, masked wire and local feature projections preserving overlap and bounding the norm.\\\addlinespace[3pt]
Prop.~\ref{prop:rate}\par Rate
& Typical\par Blocks\par Model\par Rate\par Scores
& \leanname{Source.tail_limit}\par \leanname{cosine_bound}\par \leanname{rescale_good}\par \leanname{fixed_penalty}\par \leanname{converse}\par \leanname{achievability}\par \leanname{eventual_lower}\par \leanname{dense_rate}\par \leanname{score_rate}\par \leanname{score_eventual_lower}
& Concentration, rescaling, the infimum over finite upper limits and the eventual bound for every admissible sequence in singular coordinates under the wire laws.\\\addlinespace[3pt]
\eqref{eq:blowup}
& OneWire
& \leanname{eval_row}
& Row expansion by symmetry and exchange of sums. No assertion of surjectivity.\\\addlinespace[3pt]
Prop.~\ref{prop:corners}\par App.~\ref{sec:corner-proof}
& AllWidths
& \leanname{AllWidths.thresholds}\par \leanname{AllWidths.rounding}\par \leanname{AllWidths.normalize_count}\par \leanname{AllWidths.uniform_contradiction}
& Thresholds, rounding, normalization and contradiction given the scalar bounds. No dimension or probability proof.\\\addlinespace[3pt]
Prop.~\ref{prop:pivot}
& AllWidths
& \leanname{AllWidths.rectangular}
& Scalar bound from the corner mass and size assumptions. No matrix existence proof.\\\addlinespace[3pt]
Thm.~\ref{thm:integral}
& Integral
& \leanname{Integral.row_lift_zero}\par \leanname{Integral.lift_symmetrizes}\par \leanname{Integral.integer_lift_slice}\par \leanname{Integral.rectangular_slack}
& Integer lift and rectangular slack given the size and corner bounds. The shift and sieve are separate.\\\addlinespace[3pt]
Thm.~\ref{thm:integral}
& Integral
& \leanname{Integral.high_gap}\par \leanname{Integral.low_gap}\par \leanname{Integral.grid_cuts}
& Two scalar rank estimates under hypotheses and three cutoff comparisons. No incidence count, sieve or finite search.\\\addlinespace[3pt]
\eqref{eq:integral-compose}
& Integral
& \leanname{Integral.compose_entry}
& Integer entry formula for two stages. Both spanning hypotheses are separate.\\\addlinespace[3pt]
\eqref{eq:bezout}
& Integral
& \leanname{Integral.bezout_inverse}
& Integer right inverse given the determinant identity. No computation of minors.\\\addlinespace[3pt]
Thm.~\ref{thm:distortion}
& Integral
& \leanname{Integral.two_stage_loss}
& Rounding loss for a split. The arithmetic rank theorem and lattice realization are separate.\\\addlinespace[3pt]
Thm.~\ref{thm:distortion}
& Consequences
& \leanname{Consequences.distortion_cap}
& Retained fraction gives the scalar upper bound. No proof of convergence.\\\addlinespace[3pt]
After\par Thm.~\ref{thm:distortion}
& Integral
& \leanname{Integral.width64_split}
& Width 64, ten copies. Both floors, size tests, deficit and rounding for the fixed split. No spanning claim.\\\addlinespace[3pt]
\eqref{eq:integer-direction}
& Consequences
& \leanname{Consequences.centered_pair}
& Centering identity in two integer coordinates. Rank, gains and the array certificate are separate.\\\addlinespace[3pt]
\eqref{eq:fit-distance}
& OutputFit
& \leanname{OutputFit.fit_signed_sq}\par \leanname{OutputFit.fit_distance_iff}
& Signed squares and the squared test for a positive bracket. Decoding and integer evaluation are separate.\\\addlinespace[3pt]
\eqref{eq:centered-core}
& Consequences
& \leanname{Consequences.centered_symmetric_pair}
& Centering identity for a symmetric two by two integer matrix. No rank or distance test.\\\addlinespace[3pt]
\eqref{eq:retention-error}
& OutputFit
& \leanname{OutputFit.retained_energy_bound}
& Squared norm difference for a contraction given a unit reference and a distance bound.\\\addlinespace[3pt]
\eqref{eq:entry-score}
& OutputFit
& \leanname{OutputFit.entry_score}
& Squared norm sum for a single column correction given its factors. No readout derivative or selection test.\\\addlinespace[3pt]
\eqref{eq:gain-sign}
& OutputFit
& \leanname{OutputFit.gain_negative_iff}\par \leanname{OutputFit.scaled_gain_pos_iff}
& Negative gain at unit scale and positive gain at a positive scale, given positive total and predicted energies.\\\addlinespace[3pt]
After\par\eqref{eq:gain-sign}
& OutputFit
& \leanname{OutputFit.all_scaled_gain_pos_iff}
& Common positive scale threshold for positive energies given a minimizing head.\\\addlinespace[3pt]
After\par\eqref{eq:gain-sign}
& OutputFit
& \leanname{OutputFit.sqrt_gain_sign}
& Sign including ties for positive scale, energies, inner product and length satisfying the scale relation. No stored data.\\\addlinespace[3pt]
\bottomrule
\end{longtable}
\endgroup

\subsection*{From finite arrays to prices}
Theorem~\ref{thm:fiber} allows different finite token types.
Corollary~\ref{cor:short} fixes one. Its independent check uses a
right inverse of \(QC\) to obtain a square isometry between same-sized
factors. Conversely, any \(w\) with \(w\T QC=0\) gives two translations
\(Q\pm w\one\T\) with unchanged normalized input. If the Gram is unique,
both offsets vanish. Their sum is \(2\nrm w_2^2\), forcing \(w=0\).
This verifies the equivalence independently of the pseudoinverse formula.
For~\eqref{eq:gainfloor}, \leanname{centered_gain_lower} checks the
squared inequality for any omitted index and any nonnegative lower
bound on the other absolute gains. The restricted singular value \(\kappa_\gamma\), the
derivative, the completion
estimate and the floating-point analysis are outside this check.

The width bounds assume integrable projections with isotropic second moments, an integrable range
attained by a pair, range calibration and domination of pair prices.
The limit fixes the row count. \leanname{PlacementLaw} supplies
centering invariance, movement control, nonnegativity and the price
at a common location. The Gaussian comparison in
\eqref{eq:widthtransfer}, the population ratio and the storage bound
are separate mathematical arguments.

In \leanname{CommonRows} the context, row and feature types are
separate. The two linear maps act on the row index alone.
\leanname{HasTerms} expresses an array as a finite sum of pure
three-factor arrays. \leanname{expanded_rank} exhibits a decomposition
of the stated size and bounds every decomposition below by reading
one row. \leanname{matrix_rank_pow} lifts a matrix factorization
and inverses on its image to words. \leanname{rank_limit} takes
the limit for the actual tensor powers. The price formula uses
the calibration law in the text. \leanname{gain_rank} assumes
zero sums before the final affine step. The selection check places
the choice of row outside the sum over contexts.
\leanname{CommonRows.weighted_one_index} even permits real signed
weights, since averaging over indices is linear. The interpretation
as a weighted error uses nonnegative weights.
For~\eqref{eq:selected-head}, \leanname{CommonRows.selected_head}
uses nonnegative weights and the pointwise squared loss estimate
as hypotheses. Substituting \(b_kL_k\) for the scale gives the
weighted conclusion. The softmax and readout bounds are proved
in Section~\ref{sec:inference}.

For the controls in Sections~\ref{sec:finite-examples},
\ref{sec:synthetic-states} and~\ref{sec:diagnostics},
\leanname{diameter_tie_85} checks the three squared distances over
the reals. \leanname{ridge_square} checks the completed square and
\leanname{balanced_gain} gives the gain at the optimum.
The lemma \leanname{scaled_segment} checks the row Gram
entrywise given a direction of squared length two.
\leanname{shifted_loss} checks the weighted objective for a free
intercept and an unchanged penalty. These identities are over
the reals. The numerical tests separately exercise norm rounding,
endpoint selection, the SVD and the least-squares solver.

On recorded arrays, \leanname{secantSq} takes the maximum of
squared distance ratios over ordered pairs. Division by zero in
Lean's real field returns zero, so this maximum is \(L_+^2\)
even if every input agrees. The separate implication at zero
distance in \leanname{recorded_bound_iff} is essential. Taking
the squared multiplier \(b=L^2\) gives~\eqref{eq:recorded-bound}.
The sum in \leanname{recorded_energy} runs over unordered pairs
with equal inputs, including terms of value zero. Its contribution
is exactly \(R^2\) in~\eqref{eq:recorded-energy}. These checks on
real arrays assume no particular storage format. The examples verify
the contradiction on the two equal inputs and the exact squared
lengths at arbitrary real scale. The scaled singular value calculation,
floating-point operations and diagnostic thresholds are outside
the formal checks.

For the Gram coefficients, one block represents the repeated token
contribution. \leanname{Prices} calibrates the product and allows maps
at both ends of the projected wire. \leanname{OutputLaw} permits a
joint map on the output and fixes the full product price, sufficient
for the upper bound in Theorem~\ref{thm:polar}. The intervals
in~\eqref{eq:polarcorrelation} assume \leanname{FullCorrelation}
for \(\PS_\R\) via~\eqref{eq:correlation}.

\begin{samepage}
\smallskip\noindent\emph{What the one-wire checks assume.}
With the common token wire suppressed, \leanname{blockSlices} places
the coefficient \(X_{aijb}\) in row \((a,b)\), column \((i,j)\).
For the full product the result is the identity. More generally let
\(T\) have rows in \(I\times I\) and columns in \(O\), and let \(J\)
index the wire. The enlarged matrix has entries
\[
 \widehat T_{((j,a),b),(k,o)}=\mathbf 1_{j=k}\,T_{(a,b),o}.
\]
The first map sends the block indexed by \(j\) through \(A_j\).
The second map is a single \(B\). The resulting matrix has consecutive
blocks \((A_j\otimes B)T\). Given full row rank,
\leanname{recover_product} constructs a right inverse whose transpose
acts on the output. Conversely, after compression to \(|O|\) output
coordinates, even an arbitrary joint input map cannot yield the identity
unless \(|I|^2\le |J||O|\). In the application \(|I|=d^N\) and
\(|O|=r^N\).
\end{samepage}

For \(n=d^N\), set \(p=r^N/d^{2N}\). The two single-copy balance
lemmas compute partial traces given diagonal blocks.
\leanname{polar_projector} and \leanname{centered_projector} supply
these blocks for the actual polarization arrays. Each proves symmetry,
idempotence, balance, the density bounds and the factorization through
the slice matrix. For \(C\), the feature indices have type
\leanname{Option K} of size \(d\ge3\). An orthonormal basis places
the constant direction at \leanname{none}. The mixed weights are
\((d-2)/(2d)\) and \((d+2)/(2d)\). Orthogonal conjugation transports
the factorization and the partial trace back to the original centering
matrix.

Regrouping multiplies densities. Given \(\tr_1 T=npI\),
\leanname{signed_average} sums first-input signed conjugates to
\(|\mathcal G|pI\) for the full signed permutation group \(\mathcal G\).
The conjugates of a symmetric idempotent matrix are again symmetric
and idempotent.

The lemma \leanname{coverage} takes projections with integer traces,
nested differences and annihilation of the added translates as inputs.
The bound \leanname{trace_gain} compares dimension gain to overlap.
Together with \leanname{greedy} and \leanname{cover_stop} this gives
zero deficit after \(\lceil(1+\ln h_0)/p\rceil\) choices for initial
deficit \(h_0>0\) and \(0<p\le1\).

\smallskip\noindent\emph{From balance to a recovery map.}
For a balanced symmetric idempotent \(T\) on the \(n^2\) feature pairs,
\leanname{full_span} constructs the span of the selected images in
Euclidean space and the orthogonal projector onto its complement.
Its trace is the remaining dimension, initially \(h_0=n^2\).
Nested projections absorb each other in either order, so their
difference is a symmetric idempotent. The new complement annihilates
the added translate. These facts supply the inputs to
\leanname{coverage}, proving that the selected images span.

For a slice matrix \(X\) and a common second map \(B\),
\leanname{balanced_recovery} assumes in addition
\(T=(I_n\otimes B)XR_0\) for some \(R_0\).
Each translate of \(T\) then factors through the block
\((g_j\otimes B)X\) of the concatenation. Its full row rank follows
from spanning, giving the output map at the same selector count.
List positions label the wire even if a permutation occurs twice.

\smallskip\noindent\emph{Application to the two polarizations.}
The lemma \leanname{regroup_projectors} combines the two factorizations. Induction in
\leanname{Slices.power_projector}
uses words of length \(N\) as indices. For both polarizations,
\leanname{polar_two_copies} treats a pair of copies explicitly and
\leanname{polar_recovery} gives one \(B\) that works for all powers.
At each \(N\) the selector has \(\lceil(1+\ln(n^2))/p\rceil\) positions
and input two uses \(B^{\otimes N}\). This proves feature recovery
at the covering bound without a span or projector hypothesis.

\smallskip\noindent\emph{Restoring the token wire.}
For any square matrix \(T\) on token indices, \leanname{tokenBlocks}
has entries \(T_{tu}X_{(i,j),o}\). The identity
\leanname{token_action} leaves this factor intact when the input
maps act only on features. With \(T=I\),
\leanname{FeatureRecovery.with_tokens} carries the recovery over
to any finite token type. In \leanname{polar_token_recovery} the
second action \(B\) is chosen before the power \(N\). For each
\(N\), the selector list and output map are chosen before the token
type, which can then be the words of length \(N\).

At \(d=64\), \leanname{full_token64} and
\leanname{centered_token64} specialize the construction at densities
\((2080/4096)^N\) and \((2079/4096)^N\). For the converse,
\leanname{cut_with_tokens} selects one diagonal token block of the
target and the corresponding rows of an arbitrary joint input map.
For uncompressed outputs, \leanname{raw_cut_with_tokens} factors
\(X=AB\) through a space of dimension \(\rank X\). Using \(B\)
within each selector block and absorbing it into the output map
gives \(|I|^2\le |J|\rank X\), including joint input maps that mix
tokens and features. The token type must be nonempty.
Section~\ref{sec:arith} computes \(\rank X=r^N\) for the two
polarizations and applies the spectral laws.
The covering count can exceed the minimum.
The limit in \leanname{wire_rate} assumes
\(a^N\le m_N\le a^N K N\) eventually for \(a,K>0\).
The dimension count for general real maps and the modular certificates
are separate from these checks.

\smallskip\noindent\emph{One copy without a span assumption.}
For the feature block, \leanname{OneCopy.one_fails} rules out a
single selector value even for a joint map on the two input indices.
The polarized slice matrix has equal rows at \((i,j)\) and \((j,i)\)
for \(i\ne j\), so it has no right inverse.
For either projector, \leanname{OneCopy.two_exist} supplies a Boolean
selector and an output map with a common identity on input two.
It uses an annihilator calculation independent of the intersection
argument in Corollary~\ref{cor:wire}. If a matrix \(Z\) annihilates
the two translates for \(I,D_0\) on input one, then
\[
 (Z+Z\T)P_0=0,\qquad (D_0Z+Z\T D_0)P_0=0.
\]
Both symmetric matrices multiplying \(P_0\) have constant rows, hence
constant entries. The first diagonal forces all \(Z_{ii}\) equal,
and the distinct diagonal entries of \(D_0\) force that common value
to vanish by the second diagonal. The two off-diagonal equations give
\(Z_{ij}=Z_{ji}=0\). This check permits one diagonal multiplier to be
zero. The token identity also applies to this construction.

\smallskip\noindent\emph{Products of feature recoveries.}
For two slice matrices with selectors \(i,j\), first maps \(A_i,F_j\)
and shared second maps \(B,D\), \leanname{pair_translates} regroups
the input features by site. Its first map is \(A_i\otimes F_j\) and
its second map \(B\otimes D\) is independent of \((i,j)\).
The two right inverses also tensor and regroup, giving
\leanname{pair_recovers}. Applying this identity to two copies of
the Boolean construction yields \leanname{two_copies} for both
projectors. The integer lemma \leanname{width64} uses the output cut
and repetition bound as hypotheses through four copies. For the
pivot estimate, \leanname{pivot_mass64} proves the scalar inequality
from \(p-q\le j/2\), while \leanname{width64_spread} checks the
centered spread at five and six copies. For both powers,
\leanname{width64_endpoints} checks the integer comparisons at
ranks 2080 and 2079 directly. The conclusion
\leanname{width64_choice} assumes the output cut and the improved
ceiling as inputs.
The two-coordinate and four-coordinate calculations in
\leanname{FiniteSelector} are independent finite tests. The endpoint
and ceiling lemmas check rational arithmetic. The conclusions
\leanname{width64_extension} and \leanname{ordinary_ten} take the
cut and the respective upper estimates as hypotheses. They do not
establish the matrix argument of Appendix~\ref{sec:corner-proof}.
The module \leanname{AllWidths} checks the scalar contradictions,
rounding and uniform thresholds conditional on the dimension and
mass bounds. The finite enumeration and rank certificates are
computational checks outside the formalization.

The flattening obstruction and star bound are proved in
Section~\ref{sec:arith}. The separate calculation in \leanname{Polar}
uses \leanname{Equilateral}, which assumes correlation, a midpoint
inequality and equal prices for the two product orientations.

\subsection*{Scope of the fixed-score model}
\leanname{MaskLaw} assumes rectangle prices and monotonicity under
selection of allowed pairs, with zero-based threshold \(t-1\) in
Appendix~\ref{sec:appendix}. The feature rank factorization is a
mathematical input.

At each block length \leanname{WireLaw.feasible} represents a sum of
at most \(M_N\) restrictions of wire products costing at most \(c_N\)
each. The laws supply cost nonnegativity, one-term masked construction,
diagonal row scaling, the sum bound and masked correlation. The token
words stored together in \leanname{dense} have separate equality tests.
The array checks include local feature projections. The spectral and
correlation theorems, the singular-basis reduction and the interpretation
of feasibility as network operations remain external inputs.

The formal converse uses concentration of the log probability at fixed
tolerance \(\delta>0\). Once the atypical mass is at most \(1/4\) and
the total squared error at most \(1/8\), the typical rows with squared
error at most half their mass carry total mass at least \(1/2\).
There are at least \(2^{N(h(p)-\delta)-1}\) such rows. A diagonal map
on the first feature leg rescales them by reciprocal amplitudes and
zeros the other rows. For the rescaled array \(X\) and the masked target
\(Y\) on that set, \(2\nf{X-Y}^2\le\nf Y^2\). Writing
\(a=\nf X^2\), \(b_0=\nf Y^2>0\) and \(u=\ip XY_{\rm F}\), we obtain
by expanding the square
\[
 4u\ge 2a+b_0>0,\qquad
 16u^2\ge(2a+b_0)^2=8ab_0+(2a-b_0)^2 .
\]
The inverse squared cosine is therefore at most two. With
\(\ell=\ell_{QK}\), the cost eventually obeys
\[
 \frac{c_N}{N}\ge b+\ell(h(p)-\delta)
     -W(S)\frac{\lb M_N}{N}-\frac{\ell+W(S)\lb 2}{N}.
\]
For every \(q<b+\ell h(p)\) one can fix \(\delta>0\) such that
\(q<b+\ell(h(p)-\delta)\). The two penalties vanish, giving
\(q<c_N/N\) eventually, even for unbounded rates.
\leanname{eventual_lower} proves this form of the lower limit and
\leanname{score_eventual_lower} specializes it to the positive singular
support of \(G\). The infimum in \leanname{score_rate} uses finite
upper limits, since a divergent positive upper limit cannot reduce
the finite infimum. The count-class and direct support arguments
appear in Appendix~\ref{sec:appendix}. The strong converse, second-order estimate,
finite clipping bound and truncations there are outside the formal
rate check.

\subsection*{Decoder and integral checks}
\leanname{Response} checks the Gram polynomial and output
identities. Its retraction assumes a left inverse on symmetric matrices
with \(EME=0\). The visibility identity uses the same quotient.
The panel rank lemma takes a matrix factorization.
\leanname{Panel} proves the integer call bounds and injectivity of
the cyclic test for distinct real nodes and symmetric directions
satisfying \(ELE=0\). For general probes the kernel proof
assumes injective selected windows. The signed matrices and
conditioning estimates are treated in Section~\ref{sec:finite-examples}.
The same kernel argument covers \(d=2t\)
with \(t\ge2\) and \(d=2t+1\) with \(t\ge1\). The right Gram identity assumes
an orthonormal column factor. It supplies no rounding guarantee.
The mixed derivative check treats a quadratic path through
a differentiable map with differential continuous at the base
point. Neither the analytic decoder witness nor the differentiation of
the network is formalized. The covariance calculation assumes the
scaled row identity. The anchored correction is an exact linear
identity without a rounding analysis.

\leanname{OutputFit} takes a unit direction and supplied arrays.
It splits the squared loss into the projection residual, variation
over a nonempty panel and error in the mean, before division by
the total energy. For a full fixed map it sums the mean identity
over coordinates. For supplied real scores it checks centering
before division and the ordered-pair expression. Its sensitivity
lemma applies to two continuous linear maps with a positive divisor.
These statements leave the computation of derivatives, singular
values, rounding and residual diagnostics outside the formalization.
The residual identity applies to each supplied prediction
in~\eqref{eq:prefix-gain}. Equation~\eqref{eq:scaled-gain}
is checked as a sum of coordinatewise differences of squares
with supplied multipliers. The Gaussian moments and the construction
of the predictor are separate arguments.

For~\eqref{eq:scale-gaps} the scalar calculations use positive
predicted energies. They check the completed square, the weighted
variance identity and an upper bound under nonnegative scaling.
The zero cases and the tests on actual responses are separate.
For~\eqref{eq:calibration-mass} the input to \leanname{prompt_mass}
is the retained multiplicity of each prompt, after summing over
its prefixes, with positive total mass.

\leanname{OutputFit} also checks the paired difference of
squares, the change of slope variables for supplied centered
columns and positive scales, and the survival of a minimizer
under sound lower bounds. These statements assume the inputs.
They give no guarantee for screening, an interval solver, floating
arithmetic or statistical coverage.

\leanname{Integral} checks integer coordinates, rectangular
slack, composition loss and the adjugate construction given
the determinant identity. Its rank estimates assume the kernel
parameter bounds. \leanname{grid_cuts} checks the three numerical
cutoffs. For the example after Theorem~\ref{thm:distortion},
\leanname{width64_split} checks the \(8+2\) split and both
eight-place roundings by clearing denominators. The incidence
proof, enumeration and determinant reconstructions are separate. \leanname{Consequences} checks
the limit given the pivot inequalities, the rank implication
given the cut bound and the paired risk identity.
Component and deterministic label identities assume entropy
splits. For Theorem~\ref{thm:maskrate},
\leanname{uniform_component_iff} takes the two active vertex
sets of one component as given. It checks the product law
by multiplying through by the squared edge count.
The stochastic identity uses \(h(I,J)-h(I,J\mid U)\)
as the common rate. For~\eqref{eq:bridge-saving} the finite
check counts both internal types and the bridge at each vertex
starting at index zero. The scalar check assumes the conditional
entropy formulas and \(h_2(1/2)=1\).
Equation~\eqref{eq:block-description} uses the chain rule
and two entropy inequalities as hypotheses. The dual inequality,
subdivision, probability laws, codebook, restriction and converse
are treated in Appendix~\ref{sec:appendix}.

For Theorem~\ref{thm:reuse} the row argument assumes a common
column and entries drawn from the row means. The rotations,
covariance and analytic rank argument remain in the proof.
For Proposition~\ref{prop:causal} the scalar calculation assumes
the H\"older and reciprocal square bounds, and the increment
uses the weighted sum identity. The sum check takes the
increments as hypotheses and shows that equality forces a tight
last increment. The series, integral, information inequality and
classification of minimizers are proved in the text.

The form bounds in~\eqref{eq:support-split} and readout factors
in~\eqref{eq:entry-score} are inputs. The centering identities
\eqref{eq:integer-direction} and~\eqref{eq:centered-core}
do not check ranks, inertia or residuals. The signed comparison
\eqref{eq:fit-distance} assumes finite real arrays and positivity
of the denominator, squared norm and bracket. Clearing denominators
and evaluating the archived data are separate. For Section~\ref{sec:pilot-transfer},
\leanname{OutputFit.retention_boundary} distinguishes an undefined
fraction from a defined zero using a finite real matrix. The check
for~\eqref{eq:retention-error} assumes a contraction. The checks
following~\eqref{eq:gain-sign} take a minimizing head or a positive
scale satisfying the squared length relation as input. They do
not read the arrays or differentiate the generator. The integral
spanning proof, prime sieve, number theory, information limits,
spectral calibration, tight-support theorem and fitted results
remain outside these checks.

\subsection*{Verification boundary}
Both checkers compare 25 numbered headings and the 103 rows of
Table~\ref{tab:lean} with \texttt{correspondence.json}, then
resolve 221 theorems and their defining modules in Lean.
The source check verifies label positions, display order and
the figure labels after their captions. The public checker uses
\texttt{pdftotext} and \texttt{pdf-labels.json} with the
separately distributed PDF. It ignores whitespace, flattens
scripts and cannot recover source positions. Both check the
factor \(1/2\) in~\eqref{eq:response}. Other coefficient or
inequality changes can escape detection. Hypotheses and
conclusions require mathematical comparison.

The axiom checks cover 653 theorem declarations in the
\texttt{PLDR} namespace and 688 across 37 \texttt{PLDRGeometry}
modules, with overlap. The latter includes private and generated
theorems outside the namespace. Both allow only \texttt{propext},
\texttt{Classical.choice} and \texttt{Quot.sound}. Neither
covers model execution, checkpoint measurements or the proposed
experiment.

\section*{Acknowledgments}
I am grateful to my parents for their support and patience. This research
was conducted independently without support from a grant or corporation.

\section*{Disclosure of the Use of AI Tools}
The author used (Codex, GPT-6.3-Astra, OpenAI) to help develop and check arguments,
draft and edit the article, write formal proofs and numerical tests, and
prepare the typeset manuscript.

\begingroup
\let\alphabibitem\bibitem
\renewcommand{\bibitem}[2][]{\setlength{\itemsep}{1.4pt plus .3pt minus .2pt}\alphabibitem[#2]{#2}}
\raggedright
\urlstyle{tt}
\def\UrlBigBreaks{\do\:\do\-}
\bibliographystyle{alpha}
\bibliography{plga-tensor-restriction}
\endgroup

\end{document}